\pdfoutput=1 %

\documentclass[10pt,twocolumn,letterpaper]{article}

\usepackage[pagenumbers]{cvpr} %

\usepackage{comment}
\usepackage{placeins}

\definecolor{cvprblue}{rgb}{0.21,0.49,0.74}
\usepackage[pagebackref,breaklinks,colorlinks,allcolors=cvprblue]{hyperref}
\hypersetup{pdftitle={Space between Views}, pdfauthor={Gurutva Patle, Nilay Girgaonkar, Aayush Bansal, Rajiv Soundararajan}}

\def\confName{CVPR}
\def\confYear{2027}

\usepackage{makecell}

\newcommand{\projecturl}{\url{https://gurutvapatle.github.io/space-between-views/}}

\title{Space between Views}

\author{Gurutva Patle$^{1}$ \quad Nilay Girgaonkar$^{1}$ \quad Aayush Bansal$^{2}$ \quad Rajiv Soundararajan$^{1}$\\
$^{1}$Indian Institute of Science \quad $^{2}$FourDee World\\
{\tt\small \{gurutvac, rajivs\}@iisc.ac.in \quad nilay.girgaonkar@gmail.com \quad aayushb@4dee.ai}\\
{\small \projecturl}%
}

\begin{document}
\raggedbottom

\twocolumn[{%
\maketitle
\renewcommand\twocolumn[1][]{#1}%
\begin{center}
    \vspace*{-18pt}%
    \includegraphics[width=0.85\textwidth]{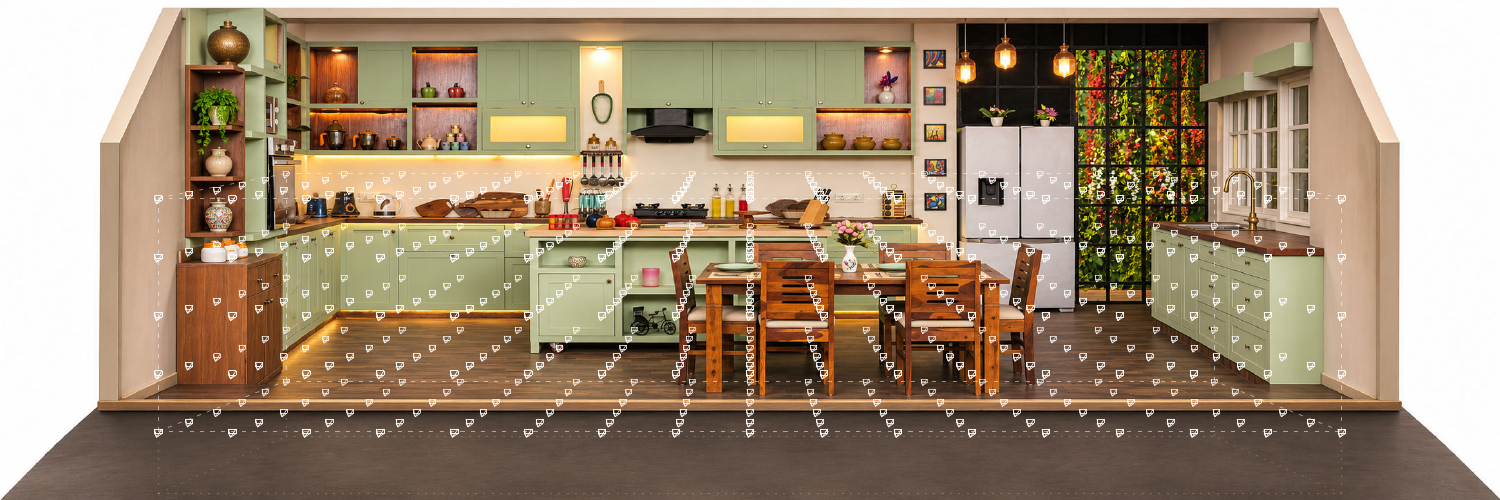}
    \captionof{figure}{\textbf{How should we capture a scene for a virtual walkthrough?} A user wants to photograph this space and later move through its virtual reconstruction. How many images are needed, how far apart should they be, and where are additional observations necessary? Our database enables controlled study of these choices using a forward-facing 3D camera grid, illustrated by the white frustums, and independently captured continuous test trajectories. These sequences reveal how synthesis quality changes throughout a virtual walkthrough, including between captured viewpoints and across depths.}
    \label{fig:teaser}
\end{center}
}]

\begin{abstract}

\vspace{-0.5em}
Reliable virtual walkthroughs require consistent reconstruction
between captured viewpoints, yet practical requirements for sparse
capture remain difficult to establish. We introduce a real-world
database that combines measured, forward-facing camera grids with independently captured dense trajectories and
off-grid test views. These captures enable controlled studies of
camera spacing, view count, and spatial arrangement across lines,
planes, and volumes. Our evaluation shows that view count alone
does not characterize sparsity, and that aggregate scores obscure
localized failures between training views. Analyzing recurring artifacts motivates RoMa-based geometric initialization, which improves reconstruction particularly between training views. A fixed-budget placement study further shows that
distributing cameras according to scene content can
improve quality along a test trajectory. These studies
demonstrate how controlled benchmarking can inform practical
capture and algorithm development. Our database provides an
experimental foundation for evaluating future view synthesis
methods throughout the space of a virtual walkthrough.

\end{abstract}

\section{Introduction}
\label{sec:intro}

\begin{figure*}[t]
    \centering
    \includegraphics[width=\textwidth]
    {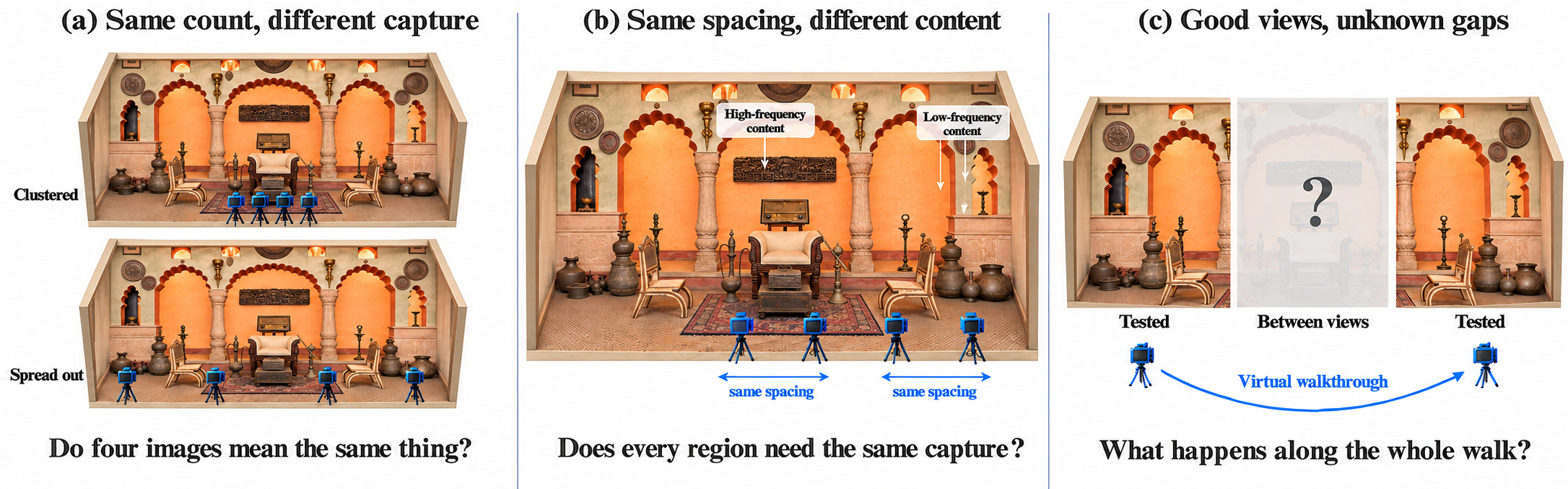}
    \vspace{-0.8cm}
    \caption{
        \textbf{What do we need to know before capturing a room?}
(a) The same number of images can correspond to different camera
spacings and spatial coverage.
(b) Uniform spacing encounters different reconstruction challenges:
the central radio, carving, and furnishings contain fine detail, while the wall within the right arch provides a comparatively low-frequency region.
(c) Good reconstructions at isolated test views do not establish
quality between them.
These unknowns motivate a benchmark with controlled camera
configurations and densely captured reference trajectories.
    }
    \vspace{-0.5cm}
    \label{fig:challenges}
\end{figure*}

Turning a photographed room into a virtual walkthrough requires
deciding where to place cameras before reconstruction begins.
Recent view synthesis methods produce compelling novel views
\cite{mildenhall2020nerf,kerbl2023gaussians,barron2022mipnerf360}, but their performance
offers limited guidance for this decision. How far apart can
cameras be placed? When are additional views necessary? Should
a fixed capture budget be concentrated on one plane or distributed
through depth? Most importantly, will the reconstruction remain
reliable as the viewer moves between captured viewpoints
(Fig.~\ref{fig:teaser})? Sampling theory and practical capture
guidelines provide foundations
\cite{chai2000plenoptic,mildenhall2019llff}, but these questions
require controlled validation in real scenes.

\noindent\textbf{Challenges.} Answering them is difficult because capture density, scene
content, and reconstruction quality are intertwined
(Fig.~\ref{fig:challenges}). Changing the number of images can also
change camera spacing, coverage, and proximity to test views.
Sparse capture affects the observations available for
rendering and the geometry used to initialize reconstruction~\cite{schoenberger2016sfm,kerbl2023gaussians}.
Evaluation at isolated viewpoints can conceal failures
between training cameras: similar average scores(e.g., PSNR, SSIM~\cite{wang2004SSIM}, LPIPS~\cite{zhang2018perceptual}) need not imply
similarly reliable virtual walkthroughs. Studying these effects
requires measured capture configurations and dense, independently
captured test sequences.

\begin{figure*}[t]
    \centering
    \includegraphics[width=0.96\textwidth]{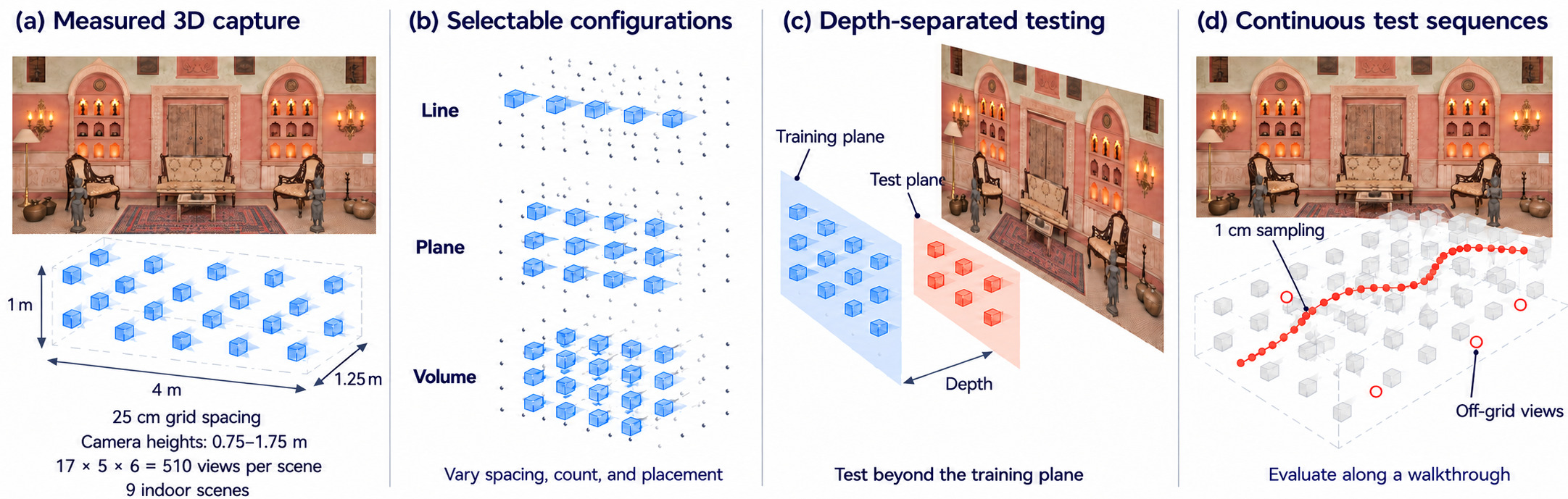}
    \caption{
        \textbf{Salient aspects of our database.}
        \textbf{(a)} Nine indoor scenes are captured on a measured 3D
        grid with 25\,cm spacing, spanning a
        $4\,\mathrm{m} \times 1.0\,\mathrm{m} \times 1.25\,\mathrm{m}$
        volume at heights of 0.75--1.75\,m.
        \textbf{(b)} Subsampling enables line, planar, and volumetric
        training configurations with controlled spacing and placement.
        \textbf{(c)} Separately captured test views enable evaluation
        at depths different from the training plane.
        \textbf{(d)} Dense continuous trajectories and off-grid test
        views reveal quality throughout the capture volume.
        All cameras face forward.
    }
    \vspace{-.3cm}
    \label{fig:database}
\end{figure*}

\noindent\textbf{A database for studying the space between views.}
We introduce a database of nine indoor scenes (Salon, Studio, Piano Lounge, Office, Niche Room, Arched Hall, Kitchen, Staircase Lounge, and Auditorium) captured on a
forward-facing three-dimensional camera grid
(Fig.~\ref{fig:database}). Each scene contains $510$ grid images,
spaced 25\,cm apart within a
$4.0\,\mathrm{m}\times1.0\,\mathrm{m}\times1.25\,\mathrm{m}$ volume.
These measurements allow us to construct training configurations
along lines, across planes, and throughout volumes. Separately
captured dense trajectories and off-grid views reveal how
reconstruction quality changes between sampled positions,
including away from training planes. These captures
support controlled study of view count, spacing, initialization,
and placement.

\begin{figure*}[t]
    \centering
    \includegraphics[width=0.95\textwidth]{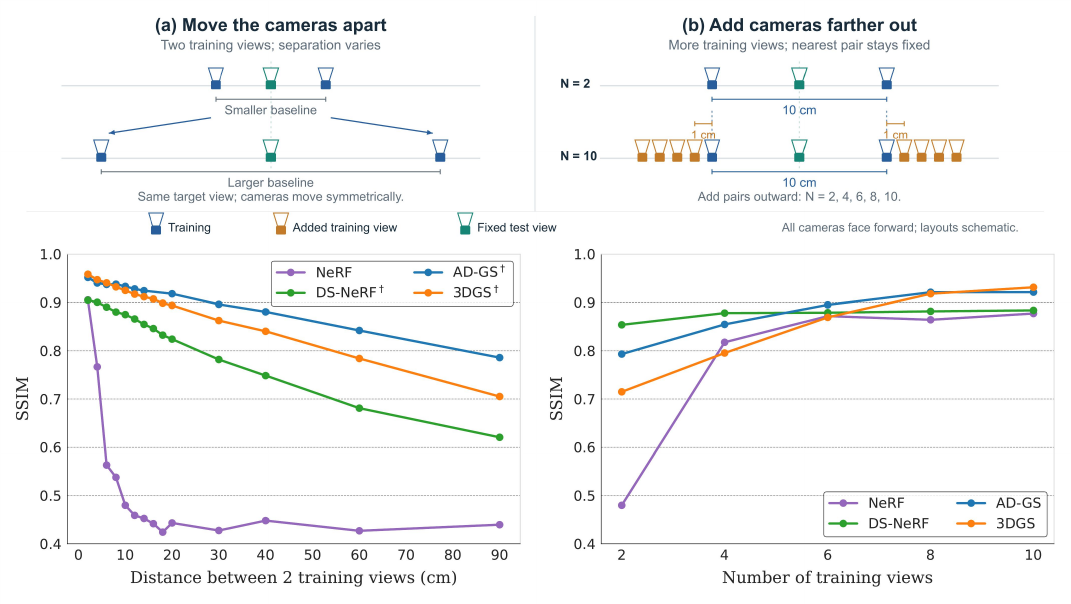}
    \vspace{-0.5cm}
    \caption{\textbf{View count alone does not characterize sparsity.} \textbf{(a) Fixed count, increasing separation.} Two training cameras move symmetrically away from a fixed test view, increasing their separation from $2$ to $90$\,cm while keeping the input count at two. The dagger denotes improved two-view variants of DS-NeRF, 3DGS, and AD-GS (See Appendix ~\ref{sec:appendix-view-count-separation}). \textbf{(b) Increasing count, fixed nearest pair.} The nearest training cameras remain $5$\,cm on either side of the test view. Additional symmetric pairs are added outward at $1$\,cm intervals, increasing the input count from two to ten. Both plots report SSIM at the fixed test view, averaged across scenes. The green camera denotes the test view; camera layouts are schematic.}
    \vspace{-0.5cm}
    \label{fig:view-count}
\end{figure*}

\noindent\textbf{View count alone does not characterize sparsity.}
With a fixed number of training views, increasing camera separation generally reduces reconstruction quality; adding nearby observations can improve reconstruction despite highly overlapping scene coverage (Fig.~\ref{fig:view-count}). Dense evaluation further reveals quality peaks near training viewpoints and valleys between them (Fig.~\ref{fig:analysis-scalloping}), with fine-detail regions particularly vulnerable (Fig.~\ref{fig:frequency-50cm}). These findings show why sparsity must be characterized through camera geometry and scene content alongside image count, and why average scores alone do not establish reliable walkthrough quality.

\noindent\textbf{Initialization affects the gaps between views.}
Our analysis reveals recurring replication and fragmentation artifacts between training viewpoints, motivating denser geometric initialization from RoMa correspondences\cite{edstedt2024roma} (Fig.~\ref{fig:init}). Replacing COLMAP initialization\cite{schoenberger2016sfm} 
improves reconstruction particularly in these intervening regions (Fig.~\ref{fig:colmap_vs_roma_init}). These results identify initialization as one contributor to sparse-view failure and show how controlled capture and dense evaluation can guide practical improvements to pipelines.

\noindent\textbf{Camera placement shapes walkthrough quality.} Under the same 12-camera budget, frequency-aware placement improves reconstruction over uniform and center-constrained layouts for two methods (Fig.~\ref{fig:analysis-spatial}). Denser sampling farther from the intended viewing region can also perform worse than sparser nearby observations (Fig.~\ref{fig:placement-versus-density}). These results motivate allocating observations according to scene content and the intended walkthrough, rather than image count or density alone.

\noindent\textbf{Toward reliable virtual walkthroughs.} Our contribution is a benchmark that makes spatial reconstruction
behavior measurable and connects it to practical capture
decisions. We advocate using these sequences to evaluate future
methods along dense test trajectories with controlled
relationships to training views. This protocol enables
researchers to assess spatial generalization, examine sensitivity
to initialization, and measure reconstruction quality throughout
the space of a virtual walkthrough.

\section{A Brief History of Virtual Walkthroughs}
\label{sec:related}

\noindent\textbf{Image-based rendering and sampling.}
Light field rendering and the Lumigraph established view
synthesis as the reconstruction of new views from sampled
rays \cite{levoy1996light,gortler1996lumigraph}. Plenoptic
sampling theory connected the required sampling density to
scene depth and image bandwidth \cite{chai2000plenoptic}.
Local Light Field Fusion (LLFF) subsequently combined learned
multiplane representations with explicit capture guidelines
for forward-facing scenes \cite{mildenhall2019llff}.
Our study builds on these foundations by examining the empirical
sampling requirements of modern representations under controlled
real-world capture conditions.

\noindent\textbf{Neural and explicit radiance fields.}
NeRF represents a scene as a continuous function of position
and viewing direction, optimized through differentiable volume
rendering \cite{mildenhall2020nerf}. Subsequent methods extended
this formulation to more challenging capture settings, including
unbounded scenes with substantial variation in depth and scale
\cite{barron2022mipnerf360}. 3D Gaussian Splatting introduced
an explicit representation with efficient optimization and
real-time rendering \cite{kerbl2023gaussians}. These advances
motivate a complementary question: what observations are needed
to maintain reconstruction quality throughout the intended
viewing space?

\noindent\textbf{From virtualized reality to walkable spaces.}
Virtualized Reality~\cite{kanade1997virtualized} used multi-camera observations and recovered geometry to render real events from user-selected viewpoints, establishing a vision of exploring captured reality beyond the original camera positions. VR-NeRF~\cite{xu2023vrnerf} advanced this goal toward high-fidelity room-scale walkthroughs through an integrated system for multi-camera capture, radiance-field reconstruction, and immersive rendering. Our work complements these systems by studying the acquisition choices that support a walkthrough. A measured camera grid and independently captured test trajectories enable controlled analysis of view count, spacing, geometric initialization, and placement, revealing how reconstruction quality varies between captured viewpoints and across depths.

\noindent\textbf{Learning from sparse observations.}
Sparse-view methods address the ambiguity of reconstructing
a scene from limited evidence. DS-NeRF uses sparse depth
supervision from structure-from-motion \cite{deng2022dsnerf},
while RegNeRF regularizes geometry and appearance at unobserved
viewpoints \cite{niemeyer2022regnerf}. For Gaussian
representations, FSGS combines densification with depth priors
\cite{zhu2024fsgs}; CoR-GS uses co-regularization
\cite{zhang2024corgs}; 
and DropGaussian and AD-GS address
sparse-input reconstruction through structural regularization
and alternating densification
\cite{park2025dropgaussian,patle2025adgs}. Our benchmark
complements comparisons based on input count by examining
these methods as camera spacing and train--test geometry change.

\noindent\textbf{Initialization and geometric priors.}
Reconstruction also depends on the geometry supplied before
optimization. The original 3DGS pipeline initializes Gaussians
from structure-from-motion points
\cite{kerbl2023gaussians,schoenberger2016sfm}. Learned stereo
and multi-view geometry models provide additional sources
of geometric information \cite{yang2019hsm,wang2025vggt,wang2024dust3r,leroy2024mast3r},
while dense matchers such as RoMa estimate correspondences
between images \cite{edstedt2024roma}. These methods have been used to eliminate densification in 3DGS \cite{Kotovenko_2026_CVPR} and to build feed-forward 3DGS \cite{jiang2025anysplat}. We use existing
geometric tools to examine how initialization interacts with
camera spacing and reconstruction quality between observations.
This allows the benchmark to reveal sensitivities of the
reconstruction pipeline beyond the scene representation.

\noindent\textbf{Camera placement and view selection.}
Sampling guidelines relate camera spacing to scene structure
\cite{chai2000plenoptic,mildenhall2019llff}. Active view
selection additionally uses the current reconstruction to
choose informative observations. For example, FisherRF uses
Fisher information to select candidate views by expected
information gain \cite{jiang2024fisherrf}. Our study compares
prescribed camera layouts under a fixed image budget and
evaluates them on independently captured dense test regions.
The database provides a controlled setting for investigating
placement strategies and how their benefits vary across
scenes and evaluation regions.

\noindent\textbf{From benchmark images to continuous evaluation.} Datasets introduced with LLFF, NeRF, and Mip-NeRF 360 support
evaluation across forward-facing, synthetic, and unbounded
scenes \cite{mildenhall2019llff,mildenhall2020nerf,
barron2022mipnerf360}. Our database emphasizes controlled
variation within a fixed scene: measured camera positions
support systematic changes in training configurations,
while dense reference sequences reveal quality between
observations and across depths. This connects benchmark
performance to the capture requirements of a virtual walkthrough. Please see Appendix ~\ref{sec:history-virtual-walkthroughs} for a detailed history.

\section{Data: Capturing the Space Between Views}
\label{sec:data}

\noindent\textbf{Designing for capture questions.}
Our database is designed to study how camera placement affects the quality of a virtual walkthrough. Sampling theory relates view density to scene geometry and texture~\cite{chai2000plenoptic}, and LLFF translates sampling analysis into practical capture guidelines for its representation~\cite{mildenhall2019llff}. We provide a controlled setting for examining these relationships empirically across view synthesis methods. The database contains nine real indoor scenes, each captured using a measured three-dimensional grid and additional dense trajectories and off-grid views (Fig.~\ref{fig:database}). These observations allow us to vary the training configuration while evaluating the same scene at fixed test locations.

\begin{figure*}[t]
    \centering
    \includegraphics[width=0.95\textwidth]{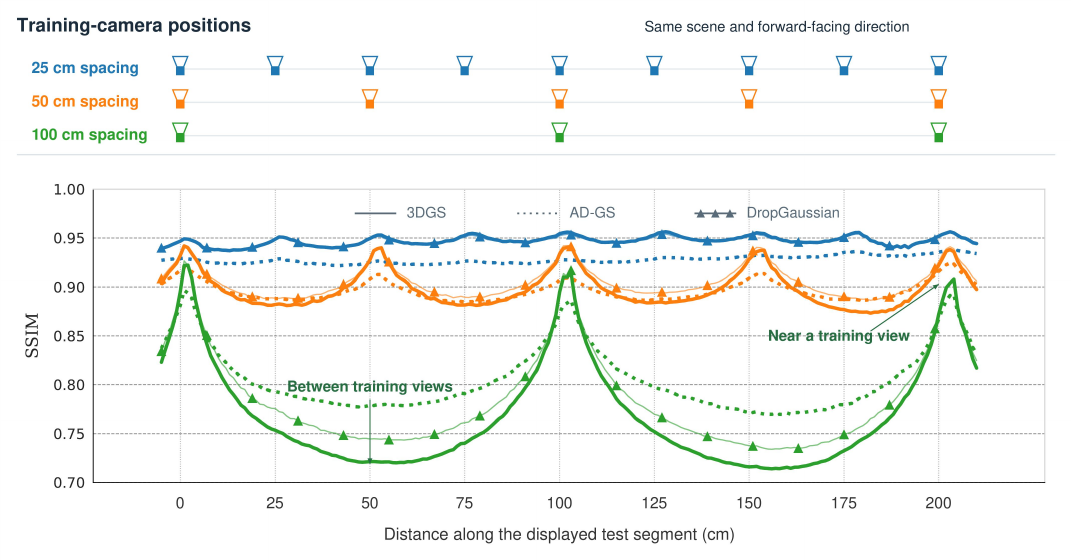}
    \vspace{-0.5cm}
    \caption{\textbf{Quality near captured views can conceal failures between them.} We evaluate vanilla 3DGS, AD-GS and DropGaussian along a densely sampled test line for training-camera spacings of $25$, $50$, and $100$\,cm. Camera rows indicate input positions within the displayed segment and share colors with the corresponding SSIM curves. Quality peaks near training-camera positions and falls between them, producing a scalloping pattern that becomes more pronounced at wider spacing. Training-aligned positions indicate reconstruction fit; intervening held-out views reveal performance between observations. Distance is measured from the first displayed reference position, with test images sampled every $1$\,cm.}
    \vspace{-0.5cm}
    \label{fig:analysis-scalloping}
\end{figure*}

\noindent\textbf{A measured volume of observations.}
For each scene, we capture a forward-facing grid spanning $4\,\mathrm{m}$ horizontally, $1\,\mathrm{m}$ vertically, and $1.25\,\mathrm{m}$ in depth, with adjacent positions separated by $25\,\mathrm{cm}$ along each axis (Fig.~\ref{fig:database}a). Camera heights range from $0.75\,\mathrm{m}$ to $1.75\,\mathrm{m}$ above the ground. The resulting $17\times5\times6$ grid contains $510$ images per scene. We acquire these views sequentially by repositioning a camera, maintaining a common forward-facing direction. Scene content and illumination are kept stable during acquisition.

\noindent\textbf{Controlled sparsity and placement.}
Subsets of the grid define line, planar, and volumetric training configurations (Fig.~\ref{fig:database}b). Selecting different grid intervals varies camera spacing; selecting different depth layers varies the position of the capture relative to the scene. These choices support comparisons of spacing, view count, and arrangement under explicitly specified training configurations. Two additional $4\,\mathrm{m}$ horizontal sequences, sampled every $1\,\mathrm{cm}$ on adjacent depth planes, support finer baseline studies than the grid alone permits. They also provide dense observations between potential training positions.

\noindent\textbf{Testing beyond the training plane.}
We capture test observations throughout the volume, allowing evaluation at depths different from those used for training (Fig.~\ref{fig:database}c). For depth-separated experiments, the closest plane serves as a fixed evaluation plane while training views are selected from other depth layers. The database also supports same-plane comparisons. Train--test relationships are therefore defined by each experimental configuration, allowing us to distinguish lateral movement between observations from movement away from a training plane.

\noindent\textbf{Evaluating a walkthrough.}
For each scene, we additionally capture ten $1\,\mathrm{m}$ trajectories at $1\,\mathrm{cm}$ intervals: five on the closest depth plane and five traversing the capture volume. We also acquire 100 handheld or tripod-mounted views at locations that avoid the discrete grid positions (Fig.~\ref{fig:database}d). The densely sampled trajectories provide real reference images along continuous paths, enabling evaluation of how quality changes with camera position and where localized failures occur. The off-grid images complement these paths with additional viewpoints. These sequences are central to the benchmark: a method intended for virtual walkthroughs should be assessed throughout movement, including the space between its input views.

\noindent\textbf{Acquisition and scope.}
Images are captured at $6000{\times}4000$ resolution and evaluated at $1500{\times}1000$. Our setting focuses on static indoor scenes and forward-facing camera translation, with strongly specular surfaces minimized during scene selection. This controlled scope supports analysis of spatial sampling; it does not establish capture requirements for unrestricted viewing directions or dynamic scenes. Appendix~\ref{app:data} provides the equipment, acquisition procedure, and capture breakdown.

\section{Analysis: What Makes a Capture Useful?}
\label{sec:analysis}

We use the database to examine three practical questions: how sparsity should be characterized, how geometric priors affect reconstruction, and where cameras should be placed to support a walkthrough. Each experiment specifies the spatial relationship between training and evaluation views. Our aim is to identify the conditions under which methods succeed or fail, and to connect those to capture decisions.

\noindent\textbf{Methods and evaluation.}
We study NeRF~\cite{mildenhall2020nerf}, DS-NeRF~\cite{deng2022dsnerf}, 3DGS~\cite{kerbl2023gaussians}, and sparse-view Gaussian methods DropGaussian~\cite{park2025dropgaussian} and AD-GS~\cite{patle2025adgs}. %
We use SSIM~\cite{wang2004SSIM}, PSNR and LPIPS~\cite{zhang2018perceptual}, alongside qualitative comparisons. 
Appendix~\ref{app:analysis} extends this section with experimental details, and quantitative and qualitative analysis omitted from the main paper due to space constraints. %

\subsection{View count alone does not characterize sparsity}
\label{sec:analysis-sampling}

\noindent\textbf{Fixed view count, increasing baseline.}
We fix a target viewpoint and bracket it symmetrically with two training cameras. Increasing their separation from $2$ to $90$\,cm keeps the input count and target unchanged. Reconstruction quality generally decreases with increasing separation, although the rate differs across methods (Fig.~\ref{fig:view-count}a). NeRF deteriorates rapidly, while depth supervision and geometrically initialized Gaussian representations retain higher quality over a wider range. View count alone does not characterize sparsity: the same number of observations can provide substantially different support for reconstructing the same target. Appendix~\ref{sec:appendix-view-count-separation} provides additional metrics and qualitative examples (Figs.~\ref{fig:view-count-separation-metrics}--\ref{fig:view-count-separation-qualitative}) and examines the effect of method configuration (Figs.~\ref{fig:view-count-configuration-comparison}--\ref{fig:view-count-configuration-qualitative}).

\begin{figure}[t]
\centering
\includegraphics[width=\columnwidth]{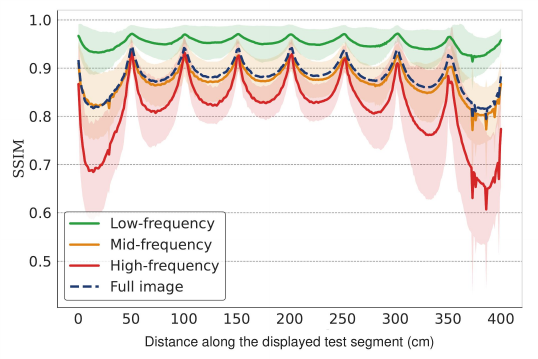}
\vspace{-0.8cm}
\caption{\textbf{Fine detail deteriorates most between captured views.} Frequency-band analysis of 3DGS with training cameras spaced $50\,\mathrm{cm}$ apart. Curves show SSIM along a reference line sampled every $1\,\mathrm{cm}$, averaged across scenes. Ground-truth regions are grouped by local contrast into low-, mid-, and high-frequency content. High-frequency regions exhibit deeper quality valleys between training positions, while low-frequency regions remain comparatively stable. The dashed curve reports full-image SSIM.}
\vspace{-0.5cm}
\label{fig:frequency-50cm}
\end{figure}

\noindent\textbf{Fixed nearest views, increasing view count.} A complementary experiment starts with two views separated by $10\,\mathrm{cm}$ around a fixed test view. We increase the input count from two to ten by adding views outward at $1\,\mathrm{cm}$ increments, leaving the nearest pair unchanged. These closely spaced observations provide highly overlapping scene coverage and limited additional information about the target, yet improve reconstruction. NeRF improves sharply with the first additional observations and then exhibits smaller gains; DS-NeRF changes comparatively little, while 3DGS and AD-GS improve more gradually. This suggests that additional views can help constrain optimization even when they contribute little new scene coverage. Appendix~\ref{sec:appendix-view-count-additional} provides additional metrics and qualitative examples (Figs.~\ref{fig:view-count-additional-views-metrics}--\ref{fig:view-count-additional-views-qualitative}).

\noindent\textbf{Quality varies between captured viewpoints.}
We next evaluate reconstruction along a densely sampled test segment, rather than at a single target viewpoint. Figure~\ref{fig:analysis-scalloping} compares 3DGS, AD-GS, and DropGaussian at training-camera spacings of $25$, $50$, and $100$\,cm. Quality generally peaks near training viewpoints and declines between them, producing a scalloping pattern that becomes more pronounced at wider spacing. Strong performance near captured viewpoints can conceal failures encountered during a virtual walkthrough. Method rankings can also change along the segment: a method that preserves detail near training views may produce more artifacts between them. Appendix~\ref{sec:appendix-analysis-scalloping} extends this analysis across metrics and provides qualitative comparisons (Figs.~\ref{fig:analysis-scalloping-metrics}--\ref{fig:analysis-scalloping-auditorium}).

\begin{figure}[t]
\centering
\includegraphics[width=\columnwidth]{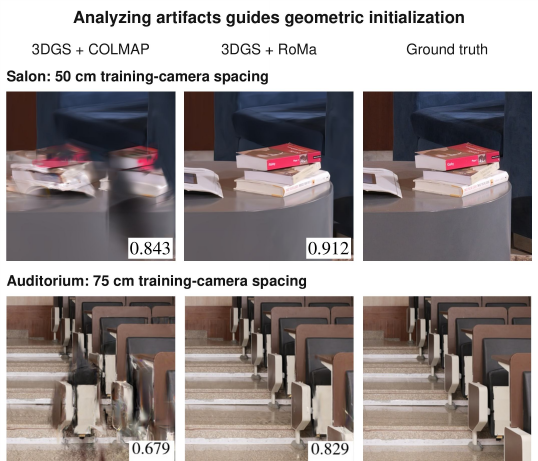}
\vspace{-0.5cm}
\caption{Matched crops from the Salon (50\,cm training-camera spacing) and Auditorium (75\,cm spacing) compare COLMAP-initialized 3DGS, RoMa-initialized 3DGS, and ground truth. RoMa initialization reduces replication and ghosting around the book (scene: Salon) and auditorium seats (scene: Auditorium). Insets report SSIM.} 
\vspace{-0.3cm}
\label{fig:init}
\end{figure}

\begin{figure}[t]
    \centering
    \includegraphics[width=\columnwidth]{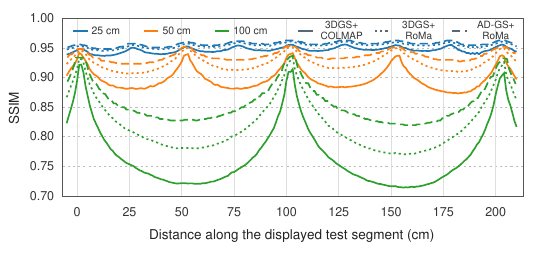}
    \vspace{-0.8cm}
    \caption{\textbf{Geometric initialization and reconstruction method affect quality between training views.} We compare 3DGS initialized with COLMAP (solid), 3DGS initialized with RoMa (dotted), and AD-GS initialized with RoMa (dashed) along the same densely sampled test segment. Colors indicate training-camera spacings of $25$, $50$, and $100$ cm. RoMa initialization improves 3DGS particularly between training viewpoints. AD-GS with RoMa further raises quality in these regions at wider spacings.}
    \vspace{-0.5cm}
    \label{fig:colmap_vs_roma_init}
\end{figure}

\noindent\textbf{Fine detail is vulnerable to sparse observations.}
We examine where reconstruction deteriorates by grouping ground-truth pixels into low-, mid-, and high-frequency regions based on local contrast. At $50$\,cm training-camera spacing, high-frequency regions exhibit substantially deeper SSIM valleys between training viewpoints than low-frequency regions (Fig.~\ref{fig:frequency-50cm}). This disparity grows at wider spacings. The fixed-target experiments show a complementary trend: high-frequency regions suffer the largest degradation as the two training cameras move apart and receive the largest improvement when nearby observations are added. Thus, full-image scores can obscure the greater vulnerability of fine detail. Appendix~\ref{sec:appendix-analysis-frequency} provides the extended quantitative and qualitative analysis (Figs.~\ref{fig:view-count-frequency}--\ref{fig:frequency-spacing-qualitative}).

\begin{figure*}[t]
    \centering
    \includegraphics[width=.9\textwidth]{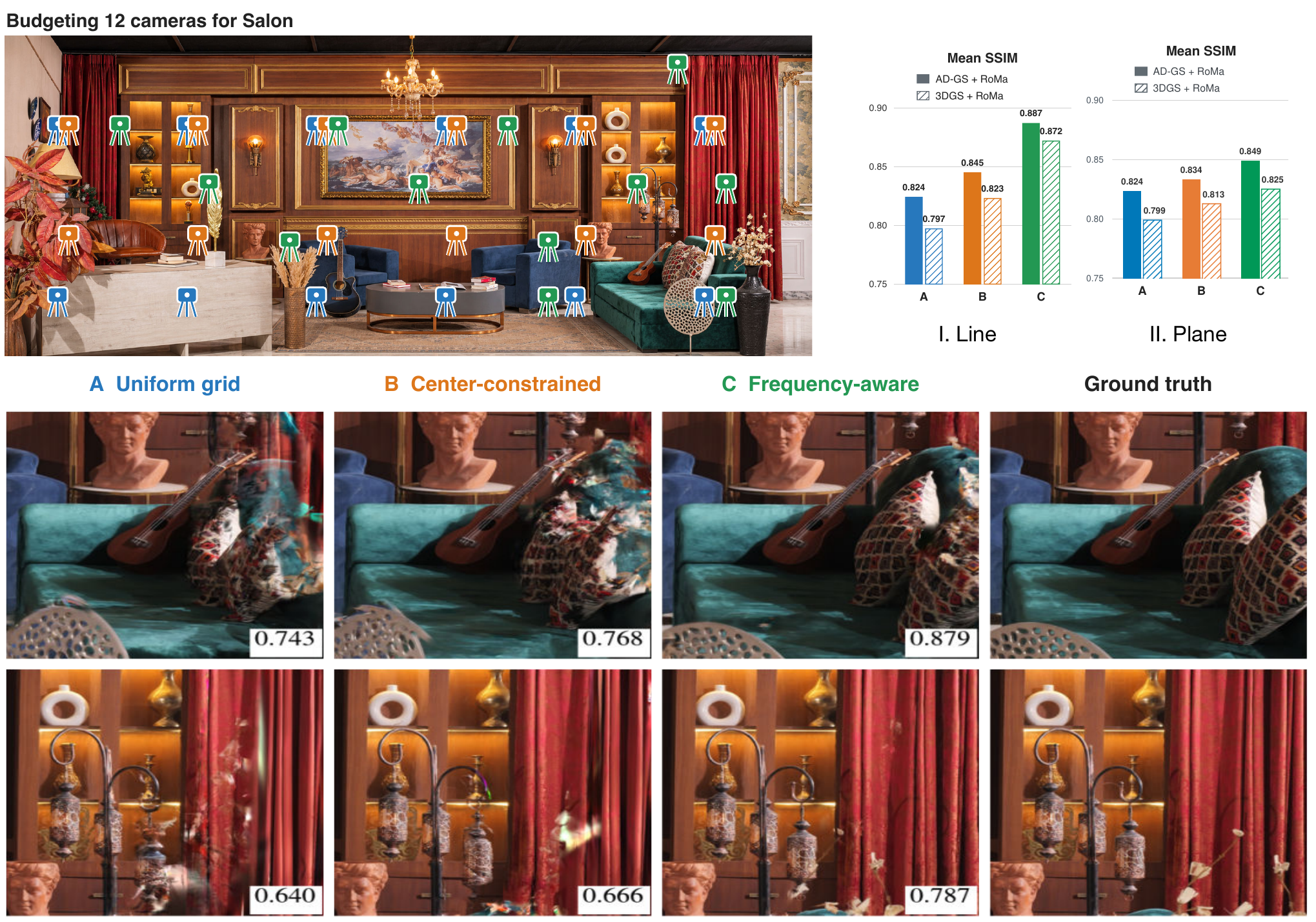}
    \vspace{-0.3cm}
    \caption{Better camera placement benefits different reconstruction methods. We compare uniform-grid (A), center-constrained (B), and frequency-aware (C) placements under the same 12-camera budget in Salon. Colors identify placements; solid and hatched bars report mean SSIM for AD-GS and 3DGS, respectively, both initialized with RoMa and evaluated along the same densely sampled test line. Frequency-aware placement yields the highest mean SSIM for both methods. The qualitative examples show AD-GS + RoMa results for these placements alongside ground truth; inset numbers report per-view SSIM.}
    \vspace{-0.5cm}
    \label{fig:analysis-spatial}
\end{figure*}

\noindent\textbf{Sparsity depends on spatial support \& scene content.} These experiments show that sparsity is a relationship between the captured observations, the target viewpoint, and scene content. View count alone neither specifies the available spatial support nor predicts quality throughout a walkthrough. Characterizing a capture therefore requires reporting camera spacing and placement, evaluating between captured viewpoints, and examining whether fine scene detail survives reconstruction.

\subsection{Initialization affects the sampling limit}
\label{sec:analysis-priors}

\noindent\textbf{Artifact analysis points to initialization.}
The continuous evaluations in Sec.~\ref{sec:analysis-sampling} reveal a recurring failure pattern between training viewpoints: COLMAP-initialized Gaussian methods replicate or fragment scene content, even when nearby training views are reconstructed accurately. Examining the initial geometry reveals sparse point coverage in affected regions, motivating the use of denser geometry triangulated from RoMa correspondences. Fig.~\ref{fig:init} shows that replacing COLMAP initialization with RoMa reduces replication and ghosting in Salon and Auditorium without adding training images. These results identify geometric initialization as a practical factor contributing to sparse-view failure, rather than attributing the observed degradation to camera spacing or the scene representation alone.

\noindent\textbf{Better initialization improves quality between observations.}
Fig.~\ref{fig:colmap_vs_roma_init} compares 3DGS initialized with COLMAP and RoMa along the same densely sampled test segment. RoMa raises quality particularly between training viewpoints, with larger gains at wider camera spacings. The figure also compares 3DGS and AD-GS under RoMa initialization: AD-GS further improves SSIM in the intervening regions at wider spacings. Nevertheless, quality still varies with proximity to training cameras. Better initial geometry reduces failures but does not eliminate the dependence on observational support.

\begin{figure}[t]
\centering
\includegraphics[width=0.9\columnwidth]{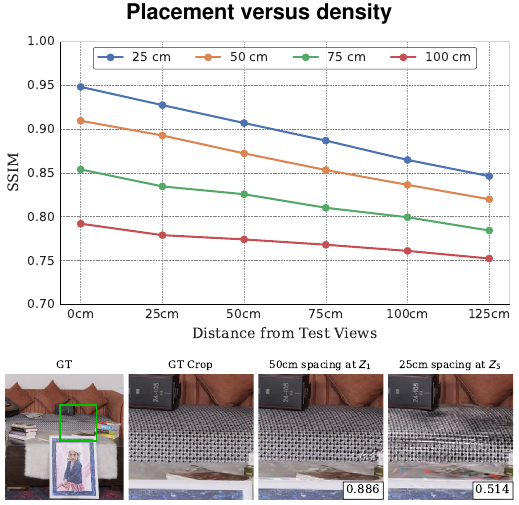}
\vspace{-0.3cm}
\caption{SSIM decreases as the training views move farther from the test views, across all four camera spacings. The Studio example shows that training views with $50\,\mathrm{cm}$ spacing at the nearer plane \(Z_1\) preserve the fine sofa texture, the text on the black box and the book
better than views with $25\,\mathrm{cm}$ spacing at the farther plane \(Z_5\). 
Denser sampling alone does not compensate for unfavorable placement relative to the test views. 
}
\vspace{-0.5cm}
\label{fig:placement-versus-density}
\end{figure}

Our controlled captures connect recurring artifacts to limitations in initial geometry and allow an initialization change to be evaluated using the same training observations. Appendix~\ref{sec:appendix-initialization-diagnosis} provides implementation details, additional metrics, and comparisons with alternative initialization pipelines.

\subsection{Camera placement shapes walkthrough quality}
\label{sec:analysis-placement}

\noindent\textbf{Same camera budget, different spatial support.}
We fix a budget of 12 training cameras in Salon and compare a uniform grid, a center-constrained layout, and a frequency-aware layout on the same capture plane (Fig.~\ref{fig:analysis-spatial}). We evaluate each configuration along a dense continuous test line and over a two-dimensional set of planar test viewpoints. Frequency-aware placement achieves the highest mean SSIM for both AD-GS and 3DGS, initialized with RoMa, under both evaluations. Relative to the uniform grid, it raises line-evaluation SSIM from 0.824 to 0.887 for AD-GS and from 0.797 to 0.872 for 3DGS; planar-evaluation scores increase from 0.824 to 0.849 and from 0.799 to 0.825, respectively. Qualitative examples show better preservation of patterned cushions, hanging lamps, and curtain detail. These results demonstrate that placement benefits extend beyond a single test trajectory and across both methods without increasing the image budget.

\noindent\textbf{Proximity can matter more than sampling density.}
We next vary the depth of the training-camera plane relative to a fixed test line, evaluating lateral camera spacings of $25$, $50$, $75$, and $100$\,cm (Fig.~\ref{fig:placement-versus-density}). Quality generally decreases as the training plane moves farther from the test viewpoints. A more densely sampled but distant plane can perform worse than a nearby plane with wider camera spacing: in the illustrated Studio example, $50$\,cm sampling at \(Z_1\) preserves the high spatial frequencies on sofa better than $25$\,cm sampling at \(Z_5\). Thus, increasing image density does not necessarily compensate for placing observations farther from the intended walkthrough. Appendix~\ref{app:other_metrics} provides the full metric comparisons for COLMAP and RoMa initialization.

\begin{figure}[t]
\centering
\includegraphics[width=\columnwidth]{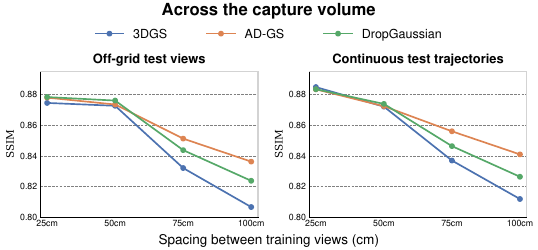}
\caption{\textbf{Evaluation across the capture volume (RoMa initialization):} SSIM decreases with increasing training-view spacing for both off-grid test views (left) and continuous test trajectories (right). The similar trends across these evaluation settings show that the effect of camera spacing extends beyond the sampled grid.}
\vspace{-0.5cm}
\label{fig:across-capture-volume-roma}
\end{figure}

\noindent\textbf{Evaluating throughout the capture volume.}
We extend the analysis beyond individual lines and planes by training on three-dimensional camera grids at spacings of $25$, $50$, $75$, and $100$\,cm. We evaluate on independently captured off-grid viewpoints and continuous trajectories through the volume (Fig.~\ref{fig:across-capture-volume-roma}). Both evaluations show declining quality as grid spacing increases, with differences across reconstruction methods. These complementary evaluations measure performance at distributed locations and along connected walkthroughs, testing whether the spatial sampling trends persist beyond a single test segment.

\noindent\textbf{Capture should account for the intended walkthrough.} A capture should be assessed relative to the region a user intends to traverse. View count and an average image score do not reveal whether quality remains consistent along that region. Our sequences make this behavior measurable, providing a basis for evaluating future methods by their performance between observations and across depth, as well as at individual test views.

\section{Discussion}
\label{sec:conclusion}

\noindent\textbf{A benchmark for the complete pipeline.}
Practical view synthesis depends on a sequence of decisions:
which images to capture, how to estimate camera poses and
scene geometry, how to optimize the representation, and how
to render and evaluate the result. Many interactions between
these stages remain insufficiently understood. Our experiments
examine only a few: sampling, initialization, and placement.
Systematic investigation has been difficult without a benchmark
that combines measured capture configurations with dense
reference observations. Our database provides this foundation,
allowing future work to examine individual stages and their
interactions under controlled conditions.

\noindent\textbf{An experimental foundation for future work.}
We demonstrate what controlled evaluation can reveal;
they do not exhaust the questions the database can address. The database also supports further investigations beyond these experiments, including full-resolution reconstruction, HDR imaging, pose estimation, and single-image view synthesis (see Appendix~\ref{app:future}).  We encourage future work to use these sequences to study the
complete capture-to-synthesis pipeline and to evaluate quality
throughout the intended viewing space. Connecting acquisition
choices to reconstruction behavior is essential for turning
view synthesis into a dependable tool for virtual walkthroughs.

\clearpage
\renewcommand{\topfraction}{0.9}\renewcommand{\dbltopfraction}{0.9}\renewcommand{\bottomfraction}{0.8}
\renewcommand{\textfraction}{0.07}\renewcommand{\floatpagefraction}{0.7}\renewcommand{\dblfloatpagefraction}{0.7}
\setcounter{topnumber}{3}\setcounter{dbltopnumber}{3}\setcounter{totalnumber}{5}

\makeatletter
\let\supp@addcontentsline\addcontentsline
\renewcommand{\addcontentsline}[3]{%
  \def\supp@ext{#1}\def\supp@toc{toc}%
  \ifx\supp@ext\supp@toc\supp@addcontentsline{apx}{#2}{#3}\else\supp@addcontentsline{#1}{#2}{#3}\fi}
\twocolumn[{%
  \centering
  {\Large\textbf{\thetitle}}\\[0.5em]
  {\Large Appendix}\\[1.2em]
  \raggedright
  {\large\textbf{Overview}}\\[0.4em]
  \small
  This appendix extends the main paper.
  It describes the history of virtual walkthroughs, the acquisition and organization of the database, and additional
  analyses and experimental details, including the effect of initialization. It then reports PSNR and LPIPS for the
  main-paper plots, studies camera placement, and gives a per-scene analysis.
  The project page (\projecturl) provides capture examples, virtual walkthroughs, and video comparisons of COLMAP and RoMa initialization, reconstruction methods, camera spacing, near and far camera configurations, camera placement, and reconstruction across the capture volume.
  The database is available on request for non-commercial research under the Pixophilia-IISc Dataset License Agreement, described on the project page.
  The sections and their subsections are listed below.\par
  \vspace{0.6em}
  \setcounter{tocdepth}{2}%
  \@starttoc{apx}%
  \vspace{1.2em}
}]
\makeatother

\appendix
\setcounter{dbltopnumber}{1}

\begin{figure*}[t]
\centering
\includegraphics[width=\textwidth]{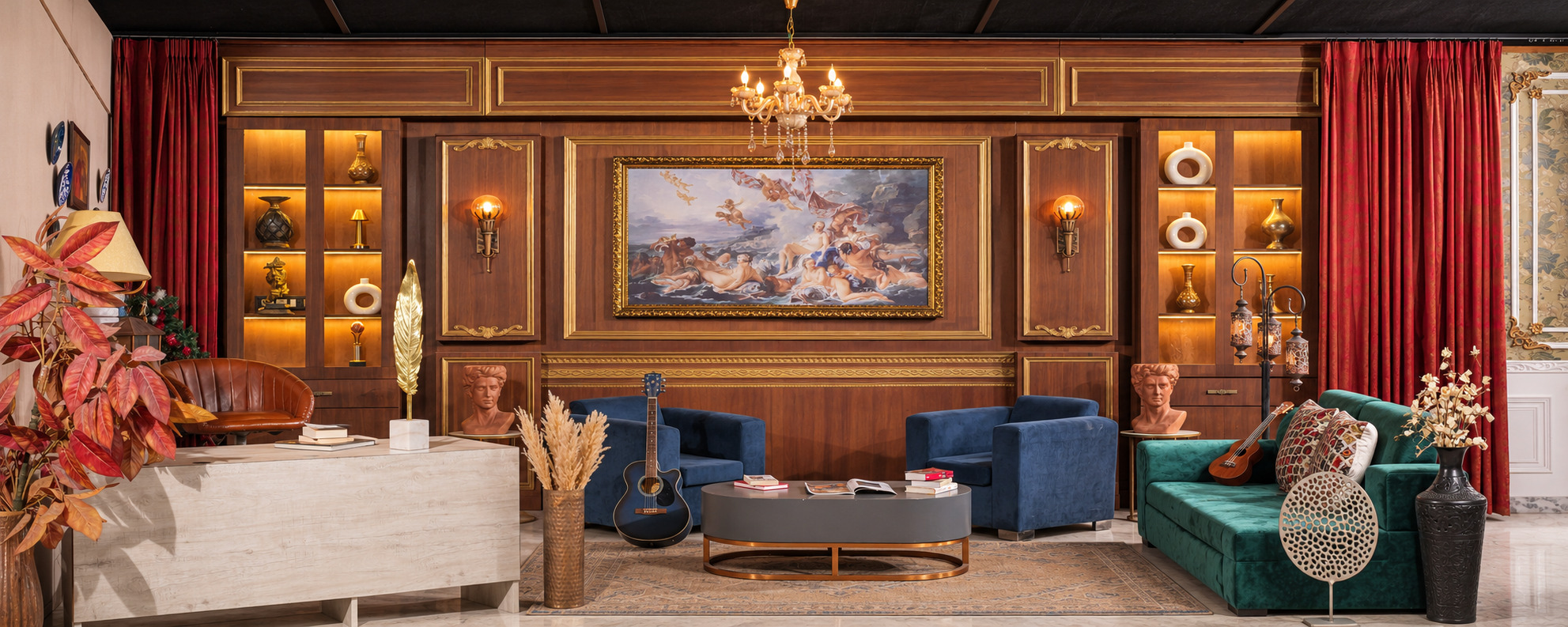}
\caption{\textbf{Salon.} A wide montage showing layered seating and decorative objects against an ornate wood-paneled backdrop. The classical painting, gilded moldings, chandelier, lanterns, and dried foliage provide fine detail alongside broad counter and upholstery surfaces. Foreground furniture, instruments, and perforated ornaments introduce depth variation and overlapping silhouettes, while illuminated shelves and reflective decorations add appearance contrast.}
\label{fig:scene-salon}
\end{figure*}

\section{A History of Virtual Walkthroughs}
\label{sec:history-virtual-walkthroughs}

The history of virtual walkthroughs centers on a persistent question: how can discrete photographs or videos support continuous movement through a captured space? Different approaches address this question through explicit geometry, image correspondence, layered representations, sampled rays, and learned scene representations. These developments form complementary research directions, with different requirements for acquisition, reconstruction, and rendering.

\begin{figure*}[t]
\centering
\includegraphics[width=\textwidth]{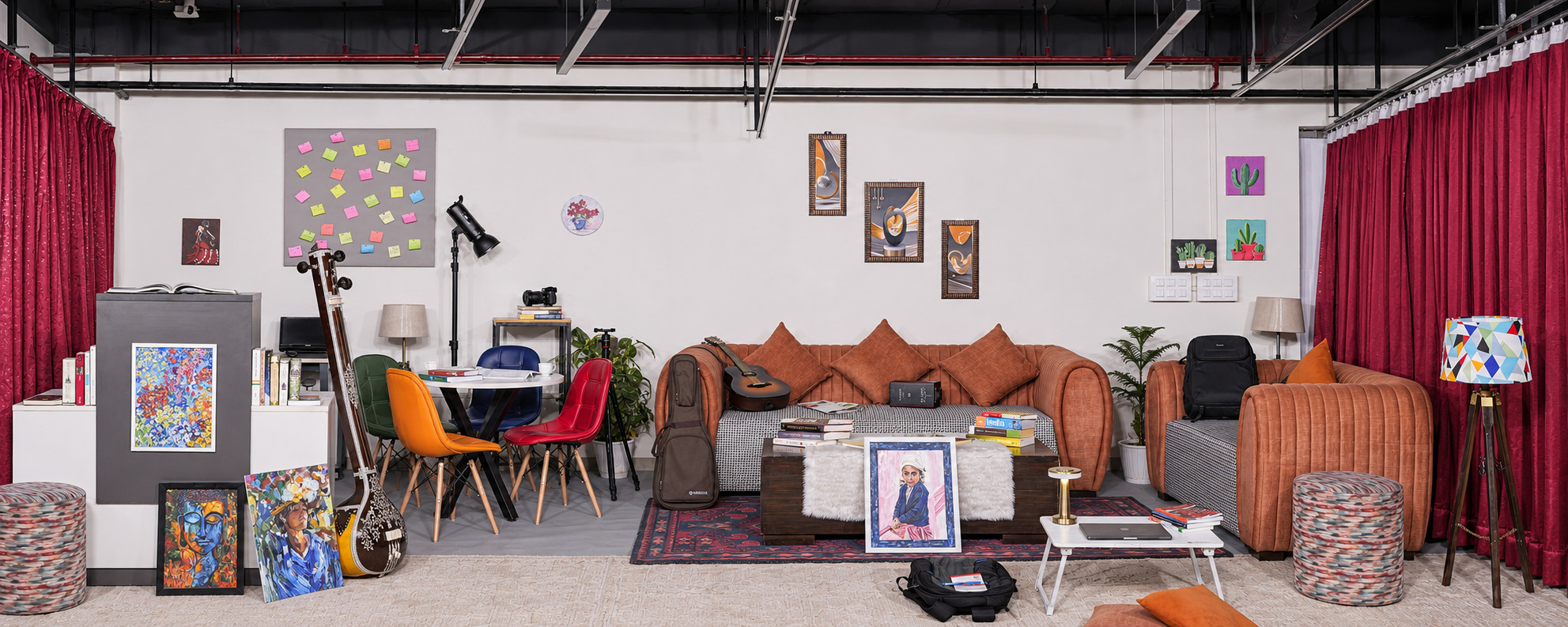}
\caption{\textbf{Studio.} A wide montage showing artworks, a tall stringed instrument, and dining and lounge furniture beneath exposed ceiling pipes and beams. Paintings, plant leaves, slender furniture structures, and a patterned rug provide localized detail alongside broad wall, floor, and upholstery surfaces. Objects at multiple depths create overlapping silhouettes and opportunities to examine visibility changes across viewpoints.}
\label{fig:scene-studio}
\end{figure*}

\begin{figure*}[t]
\centering
\includegraphics[width=\textwidth]{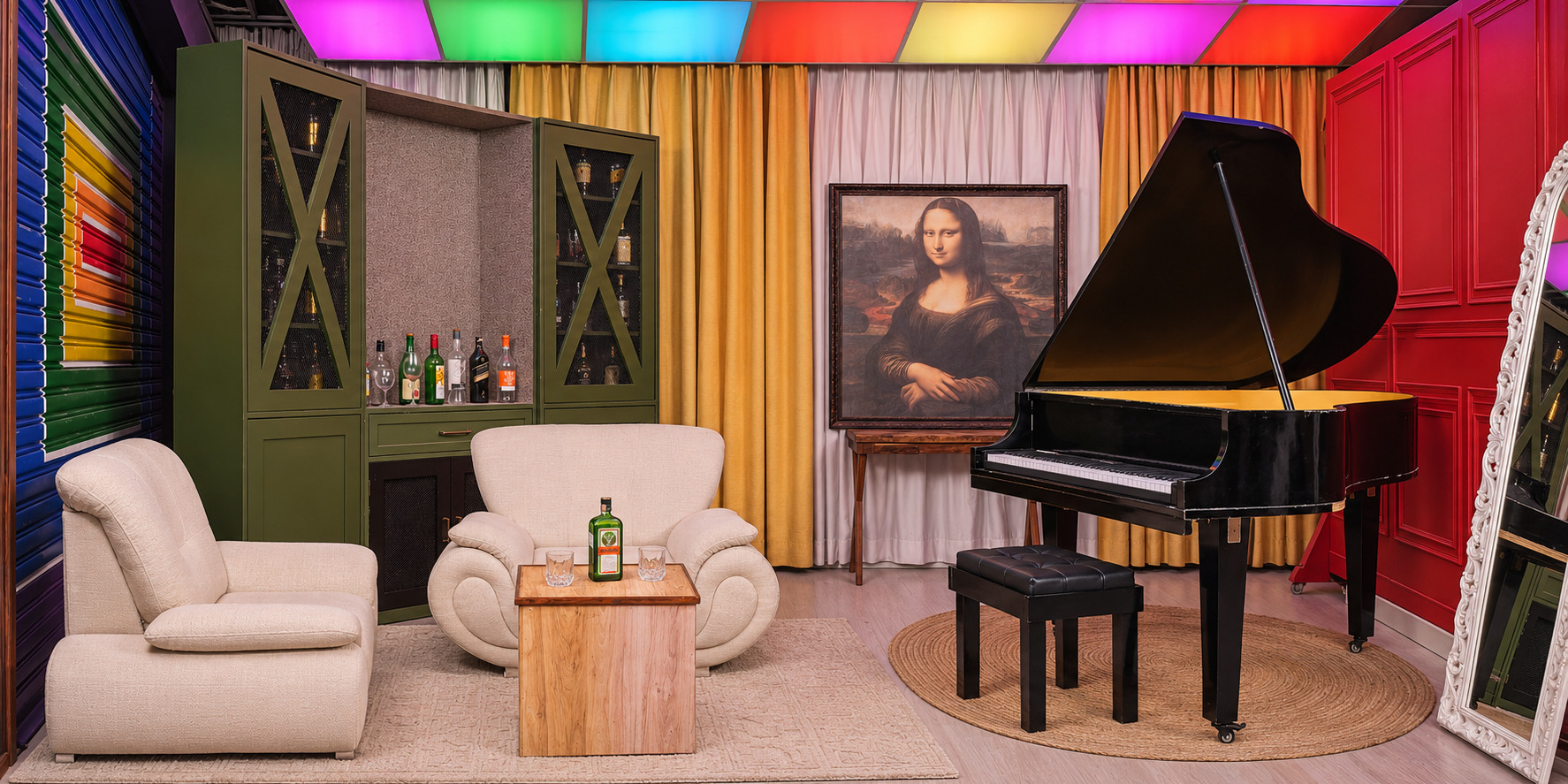}
\caption{\textbf{Piano Lounge.} A wide montage showing upholstered seating, a mesh-front bar cabinet, and a grand piano against curtains and a red paneled wall. The keyboard, cabinet crossbars, glassware, curtain folds, and woven rug provide fine and repeated detail alongside broad upholstery and glossy piano surfaces. The raised piano lid and foreground furnishings create layered occlusions, while the portrait and colored ceiling panels add distinctive visual texture and contrast.}
\label{fig:scene-piano-lounge}
\end{figure*}

\noindent\textbf{From recorded journeys to virtual exploration.}
The ambition to explore a real place through recorded imagery predates modern three-dimensional reconstruction. The Aspen Movie Map, developed in the late 1970s and described by Lippman~\cite{lippman1980moviemaps}, allowed users to navigate a photographed environment by selecting recorded routes and viewpoints. Its central idea was to make visual experience interactive: the viewer could choose where to go instead of following a predetermined film. Navigation nevertheless remained tied to the available recordings. This established a distinction that continues to shape virtual walkthroughs: selecting among captured views differs from synthesizing the appearance of a scene at an uncaptured position.

\noindent\textbf{View interpolation and plenoptic modeling.}
Image-based rendering made the synthesis of intermediate viewpoints an explicit computational problem. Chen and Williams~\cite{chen1993view} investigated generating new images from existing views using geometric information and image correspondence. McMillan and Bishop~\cite{mcmillan1995plenoptic} subsequently formulated image-based scene exploration through the sampling and reconstruction of the plenoptic function. From this perspective, photographs provide observations of light at particular positions and directions, and rendering a new view requires reconstructing the appropriate observations between them. This formulation connected virtual navigation directly to acquisition: the captured collection must provide sufficient information to support the requested viewpoint changes.

\noindent\textbf{Virtualized reality and reconstructed events.}
In parallel, Virtualized Reality pursued the reconstruction of real scenes and events using multiple cameras~\cite{kanade1997virtualized}. Multi-camera observations and recovered geometry allowed an event to be rendered from a virtual camera, extending the viewer's role beyond choosing a recorded stream. The viewpoint could instead be selected during playback. This also connected virtual navigation to dynamic content, where both scene motion and camera motion matter. Virtualized Reality established a research direction in which capture systems, geometric reconstruction, and rendering are designed together to provide viewpoints unavailable to any individual recording camera.

\noindent\textbf{Light fields and the geometry--sampling tradeoff.}
Light Field Rendering~\cite{levoy1996light} and the Lumigraph~\cite{gortler1996lumigraph}, both introduced in 1996, demonstrated another route to novel-view synthesis: representing captured appearance as a four-dimensional collection of rays. Under appropriate assumptions about the scene and light propagation, new views could be rendered by resampling these observations. The Lumigraph additionally used approximate geometry to improve reconstruction at lower sampling densities. These developments exposed a relationship between geometric knowledge and observation density. Geometry can help align observations across viewpoints, whereas approaches that rely more directly on sampled rays generally require denser observations to reproduce changes in appearance.

\noindent\textbf{Depth layers, visibility, and disocclusion.}
Layered Depth Images~\cite{shade1998layered} combined captured appearance with geometric support for viewpoint changes by storing multiple color and depth samples along an image ray. Surfaces hidden behind foreground objects could therefore contribute when a new viewpoint revealed them. This addressed a fundamental difficulty in walkthroughs: camera translation changes visibility and exposes regions absent from a single reference image. Layered representations explicitly accommodated this depth complexity. Their effectiveness nevertheless depended on whether the relevant surfaces had been observed and whether their depths and visibility relationships were estimated sufficiently well.

\noindent\textbf{Sampling theory and acquisition requirements.}
Plenoptic Sampling~\cite{chai2000plenoptic} formalized relationships among scene depth, texture bandwidth, image sampling, and rendering resolution. This analysis explained why image count alone cannot determine whether a collection adequately samples a scene. Sampling requirements depend on how appearance changes across viewpoints, which is influenced by both geometry and image content. The theory provided a foundation for reasoning about acquisition density under its modeling assumptions. For learned reconstruction methods, these relationships remain an important conceptual reference, while empirical performance also depends on the representation, geometric estimates, optimization procedure, and evaluation region.

\noindent\textbf{Free-viewpoint video.}
During the 2000s, free-viewpoint video developed methods for navigating recorded performances and events. Carranza et al.~\cite{carranza2003free} combined synchronized video with a fitted human model to render performers from new viewpoints. Zitnick et al.~\cite{zitnick2004high} combined stereo reconstruction, layered representations, and boundary matting to produce intermediate video views. These systems illustrate complementary uses of geometry: explicit models constrain reconstruction, while depth layers preserve captured appearance and support visibility changes. Dynamic capture also introduces synchronization and temporal-consistency requirements, since disagreement between observations may arise from scene motion as well as viewpoint change.

\noindent\textbf{Exploration from unstructured photographs.}
Photo Tourism~\cite{snavely2006photo} demonstrated that personal and Internet photo collections could be organized using recovered camera poses and sparse scene geometry. Its interface allowed users to explore a collection according to the spatial relationships among photographs. This broadened acquisition beyond carefully arranged camera arrays and connected virtual exploration to images collected by different people. It also highlighted the distinction between organizing photographs spatially and reconstructing a continuously navigable scene: a collection may support useful browsing while providing uneven coverage of the viewpoints and surfaces needed for novel-view synthesis.

\noindent\textbf{Learned image-based rendering.}
Neural rendering introduced learned mechanisms for combining observations and compensating for imperfect reconstruction. Deep Blending~\cite{hedman2018deep} learned to combine image-based rendering contributions for free-viewpoint exploration. Stereo Magnification~\cite{zhou2018stereo} predicted multiplane images from stereo observations, using layered representations to support viewpoint changes. Local Light Field Fusion~\cite{mildenhall2019llff} combined local multiplane representations inferred from an irregular collection of photographs. LLFF also extended plenoptic sampling analysis to derive capture guidelines for its representation and demonstrated an acquisition interface that guided users. Capture design was therefore already an explicit concern in learned view synthesis, alongside improvements in reconstruction and rendering.

\noindent\textbf{Neural radiance fields.}
NeRF~\cite{mildenhall2020nerf} represented a static scene through a continuous function of spatial position and viewing direction, predicting density and view-dependent radiance. Differentiable volume rendering allowed this representation to be optimized against photographs with known camera poses. Novel views could consequently be rendered from an optimized volumetric representation. However, continuity of the representation does not establish uniform reconstruction accuracy throughout space. Its predictions remain conditioned on the observations and constraints available during training, preserving the importance of acquisition geometry and evaluation between captured viewpoints.

\noindent\textbf{High-fidelity walkable spaces.}
VR-NeRF~\cite{xu2023vrnerf} brought capture, reconstruction, and rendering together for room-scale exploration in virtual reality. Its system combined multi-camera acquisition and high-dynamic-range photography with a radiance-field representation and a rendering pipeline designed for immersive display. This broadened the objective beyond producing individual novel images: a walkable experience also requires spatial coverage, stable detail during movement, and rendering performance appropriate for a headset. VR-NeRF is an important precedent for dense capture of real environments and for treating acquisition, reconstruction, and display as parts of one system.

\noindent\textbf{Gaussian splatting and interactive rendering.}
3D Gaussian Splatting~\cite{kerbl2023gaussians} represented scenes using optimized anisotropic Gaussians and an efficient visibility-aware splatting pipeline. Its combination of explicit primitives, adaptive density control, and fast rendering supported high-quality interactive novel-view synthesis. This changed the practical cost of rendering reconstructed environments while retaining a dependence on acquisition and reconstruction conditions. In particular, initialization from points recovered during camera calibration connects the final representation to the geometric evidence available before optimization.

\begin{figure*}[t]
\centering
\includegraphics[width=\textwidth]{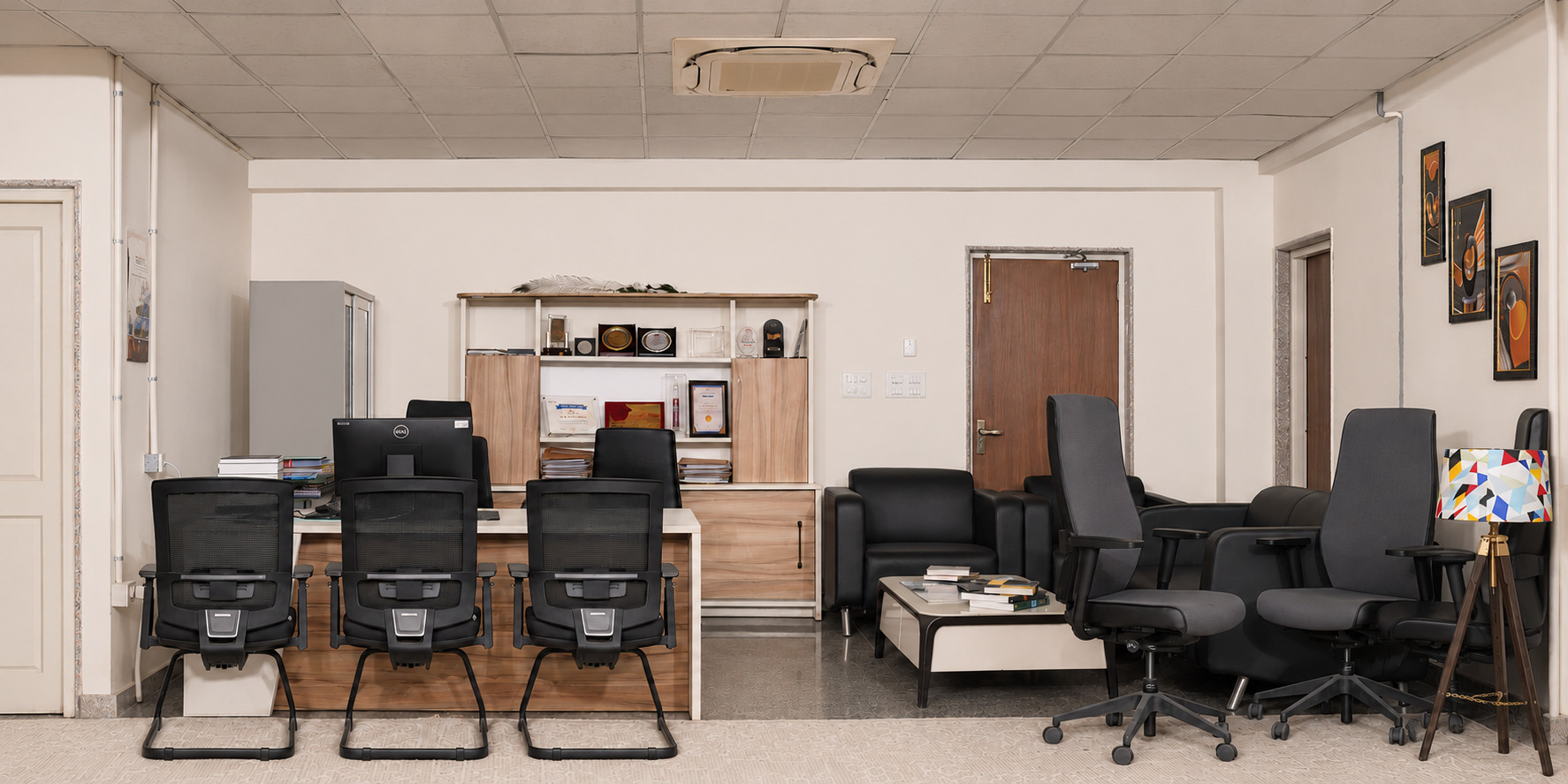}
\caption{\textbf{Office.} A wide montage showing a desk, award-filled shelving, and clusters of visitor and swivel chairs. Mesh chair backs, armrests, slender supports, and caster bases provide fine and repeated structure, while books, plaques, and the patterned lampshade add localized detail. Overlapping furniture creates layered occlusions against broad pale walls and dark upholstery surfaces.}
\label{fig:scene-office}
\end{figure*}

\noindent\textbf{Positioning our database.}
Across these developments, virtual walkthroughs repeatedly connect three problems: acquiring observations, constructing a representation, and rendering the views encountered during movement. Our database builds on this history by making acquisition choices experimentally controllable. A measured three-dimensional camera grid allows us to vary view count, spacing, and placement, while independently captured continuous trajectories and off-grid views expose reconstruction behavior between observations and across depths. This supports controlled study of how capture geometry, scene detail, geometric initialization, and optimization jointly affect walkthrough quality.

\section{Database Acquisition and Organization}
\label{app:data}

\begin{figure*}[t]
\centering
\includegraphics[width=\textwidth]{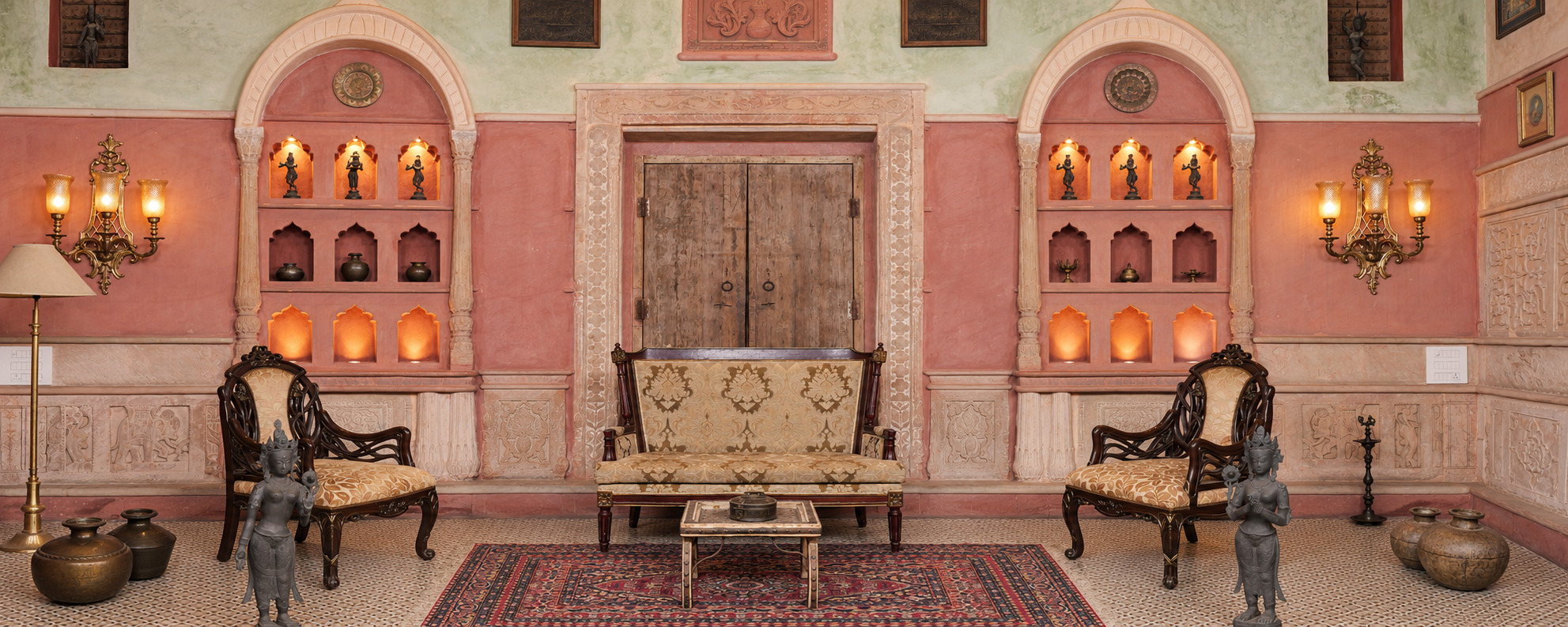}
\caption{\textbf{Niche Room.} A wide montage showing illuminated wall niches, carved furnishings, and bronze statues. Repeated niche openings, patterned upholstery, and floor tiles coexist with broad plaster surfaces. The foreground statues and furniture overlap the recessed background, providing opportunities to examine fine structures, visibility changes, and appearance variation across viewpoints.}
\label{fig:scene-niche-room}
\end{figure*}

\subsection{Visual character of the nine scenes}

\label{app:scene-guide}

The nine scenes cover contrasting arrangements of furniture, architecture, and surface detail. We refer to them as Salon, Studio, Piano Lounge, Office, Niche Room, Arched Hall, Kitchen, Staircase Lounge, and Auditorium. Figures~\ref{fig:scene-salon}--\ref{fig:scene-auditorium} show montages of each scene. %

The montages characterize four aspects of the captured content: its spatial layout, fine structures and textures, broad surfaces with less local variation, and changes in visibility across viewpoints. Detail is unevenly distributed within each room. A wall may carry a painting or repeated molding, and a floor may contain a dense pattern. Thus, object categories alone do not identify regions of high or low spatial frequency. Here, these descriptions are qualitative observations of the photographs, rather than measured frequency statistics or rankings of reconstruction difficulty.

The scenes include irregular object groupings, repeated architectural elements, thin structures, patterned surfaces, and substantial regions of comparatively uniform appearance. Their shared capture protocol allows sampling configurations to be studied across these different visual settings. %

\subsubsection{Salon}

\label{app:scene-salon}

Figure~\ref{fig:scene-salon} presents a wide montage of the Salon. %

\noindent\textbf{Spatial layout.} A wood-paneled backdrop with a large framed painting and illuminated display shelves sits behind blue armchairs and a low oval table. A pale counter occupies the left foreground, while green upholstered seating, a guitar, and decorative objects enter toward the right. These overlapping layers give the scene substantial variation in foreground and background coverage.

\noindent\textbf{Fine structure and texture.} Fine structure appears in the chandelier, picture frame, wall moldings, dried stems, and perforated chair backs. The painting and patterned floor add detail over extended image regions, alongside the smaller silhouettes of books and ornaments.

\noindent\textbf{Broad surfaces.} The pale counter, broad upholstery, and larger wood panels provide comparatively uniform regions next to the detailed decorations. This variation in surface detail appears across both the foreground furniture and the architectural backdrop.

\noindent\textbf{Changes across views.} The foreground furniture shifts relative to the painting and shelves. The counter and right-hand seating alternately conceal parts of the middle ground, making the scene useful for inspecting object boundaries and changes in visibility.

\subsubsection{Studio}

\label{app:scene-studio}

Figure~\ref{fig:scene-studio} presents a wide montage of the Studio. %

\noindent\textbf{Spatial layout.} The Studio combines a dining or work area on the left with an upholstered seating area on the right. Framed artworks, a tall stringed instrument, books, and smaller objects occupy several depths in front of a mostly pale rear wall. Exposed ceiling pipes and beams span the upper part of the views.

\noindent\textbf{Fine structure and texture.} Colorful paintings, instrument ornamentation, slender chair legs, plant leaves, and the patterned rug supply localized fine structure. Small framed pictures and colored notes form separate clusters of detail on the otherwise broad wall.

\noindent\textbf{Broad surfaces.} The light foreground floor, open wall areas, and larger cushions provide lower-variation regions. Their spatial extent changes with viewpoint as the denser groups of objects move into and out of the frame.

\noindent\textbf{Changes across views.} The tall instrument and leaning paintings dominate the earlier views, while the sofa, low tables, and floor cushions become more prominent in later ones. Their displacement relative to the wall separates foreground detail from distant decoration without changing the physical arrangement of the room.

\subsubsection{Piano Lounge}

\label{app:scene-piano-lounge}

Figure~\ref{fig:scene-piano-lounge} presents a wide montage of the Piano Lounge. %

\noindent\textbf{Spatial layout.} A dark green cabinet and pale armchairs occupy one side of the Piano Lounge, and a grand piano and bench occupy the other. A framed Mona Lisa reproduction stands between them against folded curtains. Colored ceiling panels and a red paneled wall provide distinctive large-scale boundaries.

\noindent\textbf{Fine structure and texture.} The piano keyboard, cabinet crossbars, bottles, curtain folds, picture frame, and narrow furniture legs form detailed edges and repeated structures. The portrait adds image texture within a clearly bounded surface, while the piano lid creates a large, curved silhouette.

\noindent\textbf{Broad surfaces.} The armchair upholstery, floor, and broad dark piano surfaces contrast with the finer elements. Glossy highlights are visible on the piano, adding appearance variation beyond its outline and the keyboard detail.

\noindent\textbf{Changes across views.} As the viewpoint changes, the piano increasingly overlaps the portrait and curtains, while the cabinet and armchairs move toward the edge of the frame. These views provide examples of changing visibility around a large foreground object and its thin supporting legs.

\begin{figure*}[t]
\centering
\includegraphics[width=\textwidth]{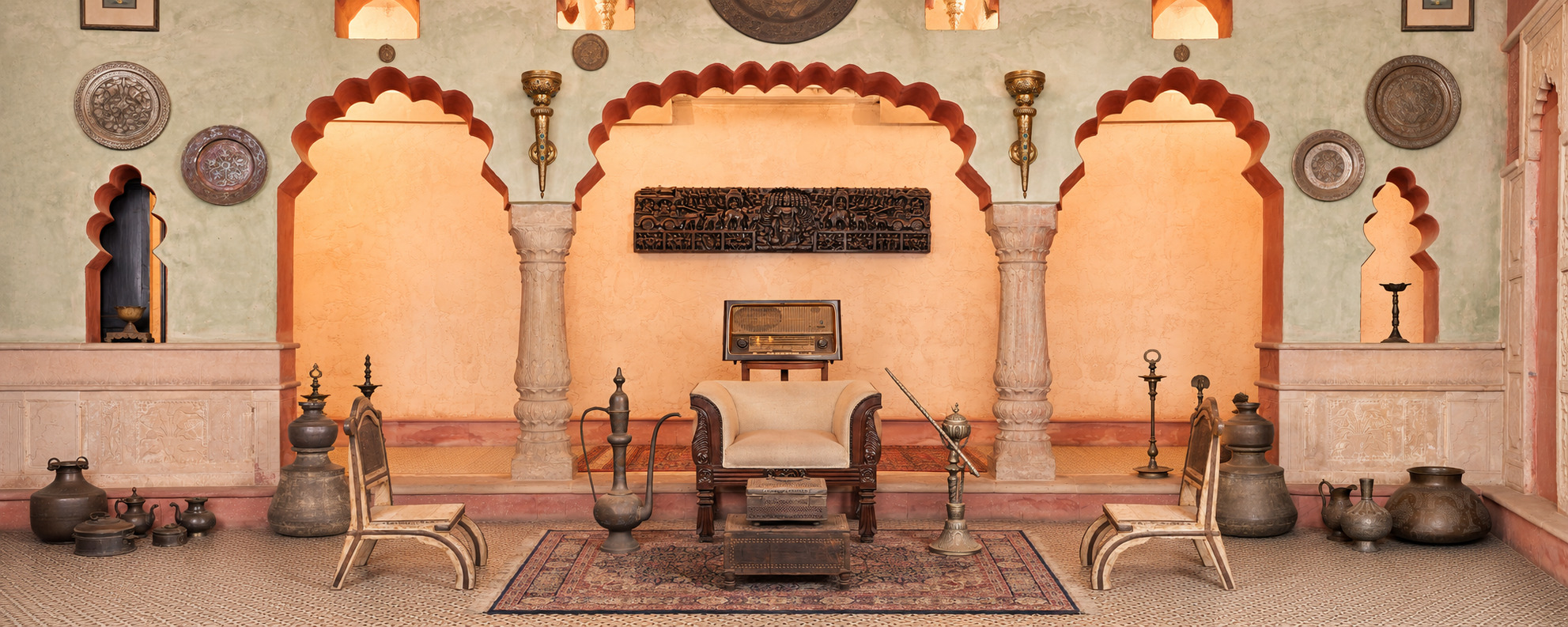}
\caption{\textbf{Arched Hall.} A wide montage showing scalloped arches, carved stone columns, and antique furnishings. The carved wall relief, patterned rug, and tiled floor provide fine and repetitive detail, while the illuminated plaster recesses contain more slowly varying appearance. Foreground chairs, vessels, and slender metal objects introduce depth variation and occlusion boundaries.}
\label{fig:scene-arched-hall}
\end{figure*}

\begin{figure*}[t]
\centering
\includegraphics[width=\textwidth]{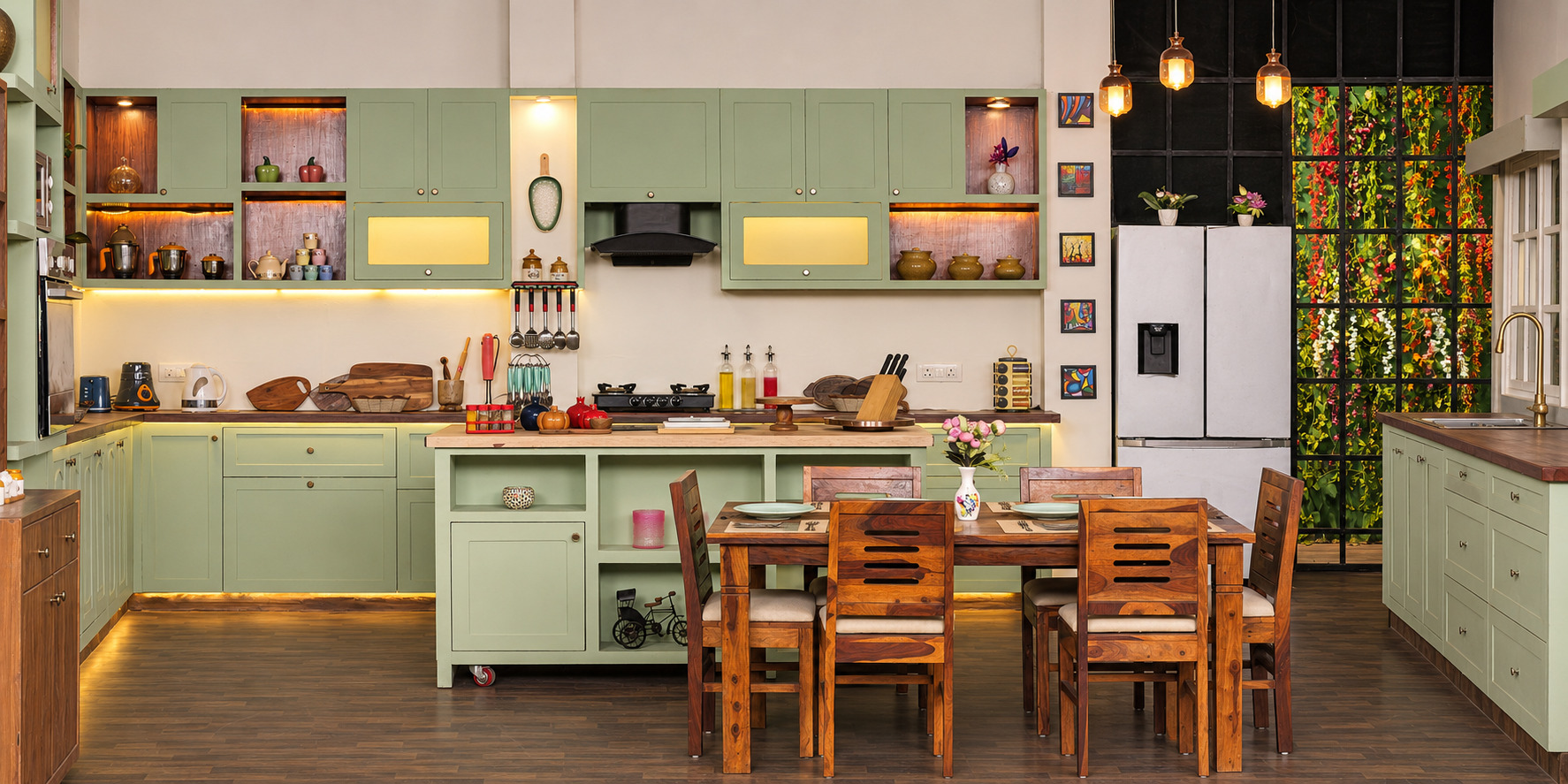}
\caption{\textbf{Kitchen.} A wide montage showing sage-green cabinetry, a freestanding island, and wooden dining furniture. Hanging utensils, countertop objects, chair-back openings, and wood grain provide fine and repeated detail alongside broad cabinet and appliance surfaces. Foreground chairs and the island create layered occlusions, while illuminated shelves, glass pendants, and foliage add texture and appearance contrast.}
\label{fig:scene-kitchen}
\end{figure*}

\begin{figure*}[t]
\centering
\includegraphics[width=\textwidth]{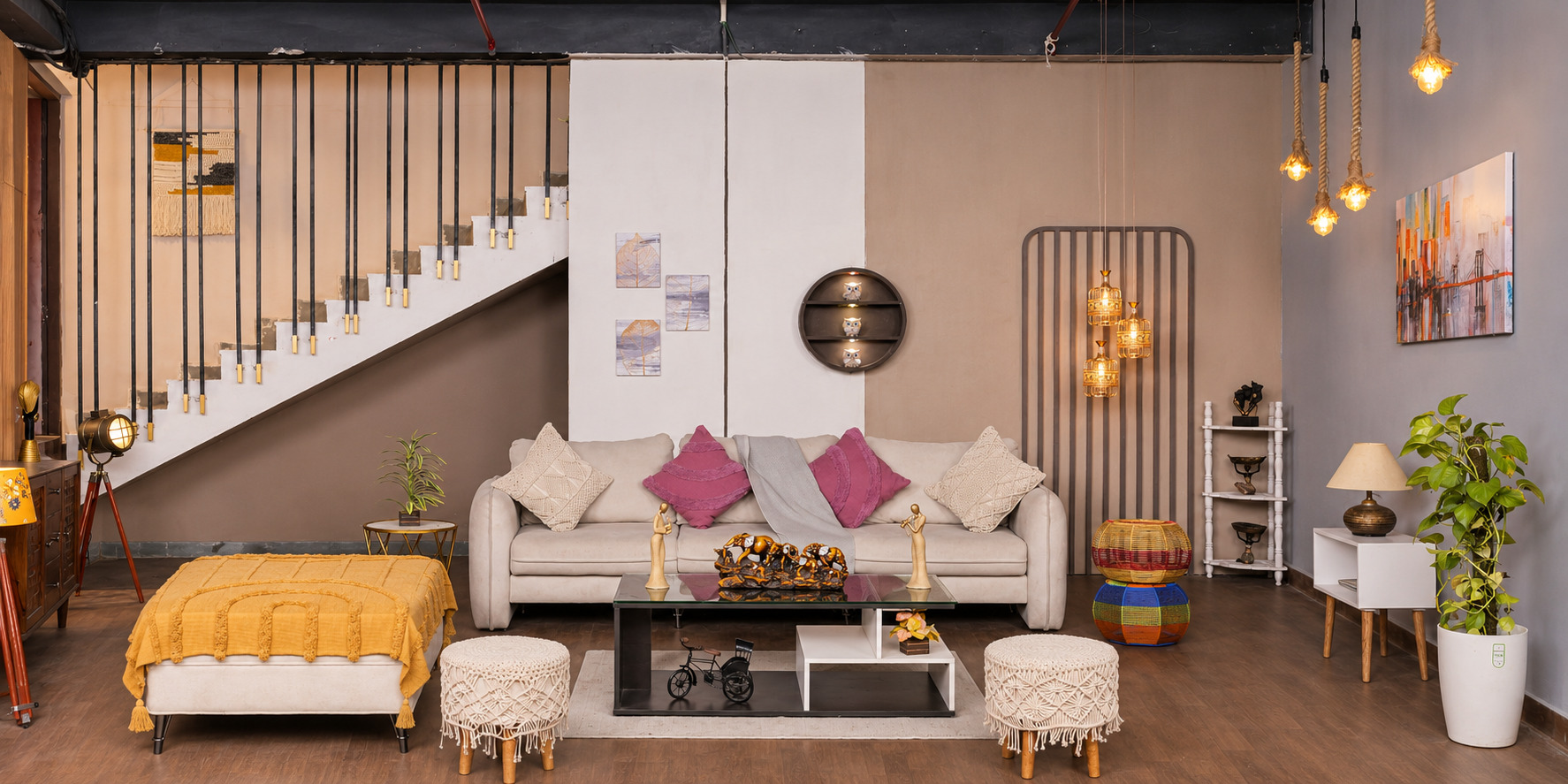}
\caption{\textbf{Staircase Lounge.} A wide montage showing a diagonal staircase, upholstered seating, and a glass-topped table with decorative objects. Slender staircase rods, pendant cords, woven stools, and textured textiles provide fine and repeated structure alongside broad wall and sofa surfaces. Foreground furnishings and tabletop ornaments introduce depth variation and occlusion boundaries.}
\label{fig:scene-staircase-lounge}
\end{figure*}

\begin{figure*}[t]
\centering
\includegraphics[width=\textwidth]{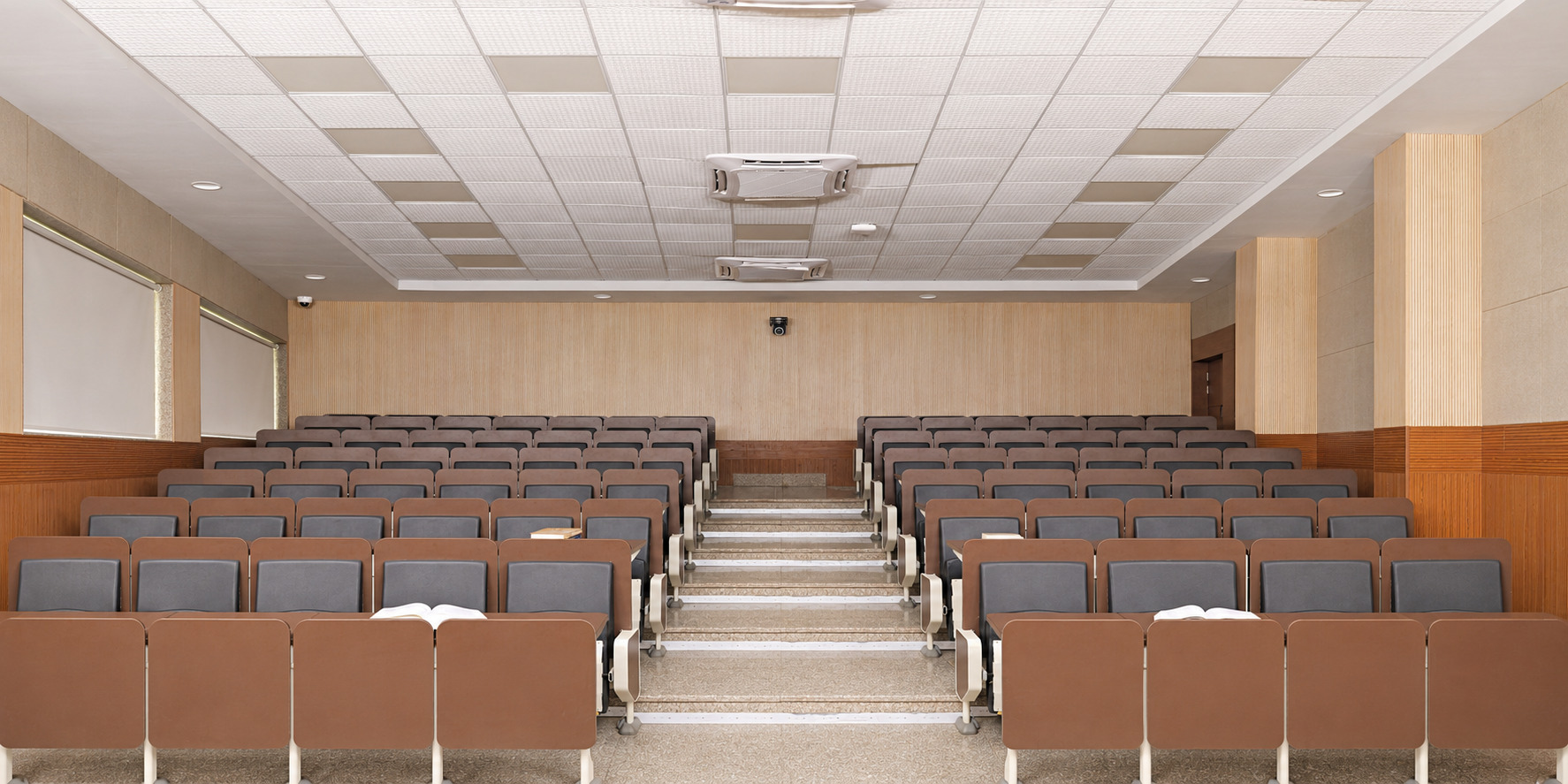}
\caption{\textbf{Auditorium.} A wide montage showing tiered rows of seats and writing surfaces separated by a central stepped aisle. Repeated seat outlines, narrow supports, ceiling grids, and grooved wall panels provide structure at multiple scales, contrasting with broad upholstery and tabletop surfaces. Successive seating rows create layered occlusions and depth-dependent changes in visibility across viewpoints.}
\label{fig:scene-auditorium}
\end{figure*}

\subsubsection{Office}

\label{app:scene-office}

Figure~\ref{fig:scene-office} presents a wide montage of the Office. %

\noindent\textbf{Spatial layout.} Several black visitor and swivel chairs fill the foreground and middle ground of the Office. A desk, monitor, and storage shelves stand behind them, with a wooden door on the rear wall. A suspended ceiling grid and a colorful floor lamp complete the visible layout.

\noindent\textbf{Fine structure and texture.} Chair backs, armrests, legs, and caster supports create repeated thin structures and small gaps. Books and framed items on the shelves, ceiling seams, and the angular lamp pattern add detail at other depths.

\noindent\textbf{Broad surfaces.} Pale walls, the light floor, the door, and larger dark chair surfaces offer broad regions with less local variation. The repeated chair forms therefore have to remain distinct even where their colors are similar and their silhouettes overlap.

\noindent\textbf{Changes across views.} Different chairs cover the desk and shelving as the viewpoint shifts. Openings between chair backs and legs expose changing portions of the background, while the doorway and shelving provide larger, more stable structural references across the sequence.

\subsubsection{Niche Room}

\label{app:scene-niche-room}

Figure~\ref{fig:scene-niche-room} presents a wide montage of the Niche Room. %

\noindent\textbf{Spatial layout.} The Niche Room places carved chairs, an upholstered bench, and a small table in front of a wooden double door. Illuminated recesses flank the door within a pink and cream architectural backdrop. A patterned rug and a freestanding figure occupy the lower and foreground parts of the views.

\noindent\textbf{Fine structure and texture.} Carved chair frames, patterned upholstery, rug motifs, niche outlines, and small displayed vessels provide detail at several scales. Repeated recesses organize the background, while the chairs introduce curved edges and openings closer to the camera.

\noindent\textbf{Broad surfaces.} The larger plaster areas and door panels offer broader, comparatively less intricate surfaces. Bright recess interiors and darker carved furniture also create strong local contrasts under the captured lighting.

\noindent\textbf{Changes across views.} The foreground figure and chair frames shift against the doorway and niches. Their changing overlap exposes different portions of the bench, rug, and lower wall, allowing inspection of both fine surface patterns and visibility around open furniture structures.

\subsubsection{Arched Hall}

\label{app:scene-arched-hall}

Figure~\ref{fig:scene-arched-hall} presents a wide montage of the Arched Hall. %

\noindent\textbf{Spatial layout.} Scalloped arches and slender columns divide the rear of the Arched Hall into several bays. An armchair, small tables, low seating, and metal vessels occupy the space in front. A radio and wall-mounted decorations add objects at intermediate and background depths.

\noindent\textbf{Fine structure and texture.} The scalloped arch profiles, column contours, narrow vessel stems, patterned rug, and dense floor pattern contribute fine and repeated structure. The silhouettes of individual metal objects contrast with the broader architectural openings behind them.

\noindent\textbf{Broad surfaces.} The large pale wall areas inside the arches and the seat cushions are comparatively uniform. The floor, despite occupying a broad continuous region, contains a repeated small-scale pattern and should not be treated as uniformly low-detail content.

\noindent\textbf{Changes across views.} Columns and foreground vessels shift relative to the chair and rear wall. Different bays and clusters of objects become visible across the views, providing a combination of architectural depth boundaries, thin foreground structures, and textured ground surfaces.

\subsubsection{Kitchen}

\label{app:scene-kitchen}

Figure~\ref{fig:scene-kitchen} presents a wide montage of the Kitchen. %

\noindent\textbf{Spatial layout.} Green cabinetry and a long worktop line the rear of the Kitchen. A freestanding counter occupies the middle ground, while a wooden dining table and chairs stand closer to the camera. A refrigerator and a window with visible foliage appear toward the right of the sequence.

\noindent\textbf{Fine structure and texture.} Utensils, bottles, jars, handles, chair-back slots, and wood grain provide small structures and texture. Repeated cabinet edges organize the background, while the foreground chair legs and backs form narrow openings through which other surfaces remain visible.

\noindent\textbf{Broad surfaces.} Broad cabinet fronts, the refrigerator door, and open upper wall areas have less local variation than the countertop objects. The floor adds directional texture, so the room contains both extended smooth surfaces and structured detail across several depths.

\noindent\textbf{Changes across views.} Dining chairs and the freestanding counter change their overlap with the rear cabinets. Viewpoint changes reveal different parts of the worktop and the spaces between furniture, while the refrigerator and window become more prominent toward one side.

\subsubsection{Staircase Lounge}

\label{app:scene-staircase-lounge}

Figure~\ref{fig:scene-staircase-lounge} presents a wide montage of the Staircase Lounge. %

\noindent\textbf{Spatial layout.} A white sofa extends along the rear wall of the Staircase Lounge, beneath a diagonal staircase at one side. A low table, an ottoman with a yellow throw, and woven stools occupy the foreground. Hanging lights, a circular wall shelf, and a vertical metal divider appear across the background and side of the room.

\noindent\textbf{Fine structure and texture.} Closely spaced staircase rods, pendant cords, woven stool surfaces, textile fringe, and small tabletop ornaments create fine structure. Cushion edges, the table compartments, and the staircase diagonal add larger contours with different orientations.

\noindent\textbf{Broad surfaces.} Broad wall areas and pale sofa upholstery contrast with these detailed elements. The floor and relatively open space around the furniture remain visible, creating an uneven distribution of detail across the image.

\noindent\textbf{Changes across views.} The ottoman and table move relative to the sofa, while the staircase recedes from view and the vertical divider becomes more prominent. Small foreground objects and the openings beneath the table provide localized visibility changes against the larger wall and seating surfaces.

\subsubsection{Auditorium}

\label{app:scene-auditorium}

Figure~\ref{fig:scene-auditorium} presents a wide montage of the Auditorium. %

\noindent\textbf{Spatial layout.} Rows of seats and writing surfaces extend through the Auditorium on either side of a stepped central aisle. Wood-paneled walls enclose the seating, and a suspended ceiling grid with fixtures spans the room. The repeated rows establish a depth arrangement distinct from the more irregular furniture groups in the other scenes.

\noindent\textbf{Fine structure and texture.} Seat edges, armrests, writing-surface outlines, aisle steps, and ceiling seams form repeated geometric patterns. Similar structures occur at multiple depths and occupy progressively different image scales, providing many closely related but spatially distinct boundaries.

\noindent\textbf{Broad surfaces.} Large writing surfaces, seat backs, and wall panels have relatively uniform interiors. Their repeated outlines carry much of the visible structure, in contrast to scenes where detail is concentrated in paintings, small ornaments, or richly patterned textiles.

\noindent\textbf{Changes across views.} Nearby seat backs shift against the more distant rows, and the visible alignment of the aisle changes across the five views. Repeated foreground occlusions and long receding rows make preservation of individual boundaries and spatial ordering particularly visible.

\subsection{Why real-world capture?}
\label{app:real-world}

Synthetic scenes provide precise control over geometry, lighting,
materials, and camera placement. They are useful for isolating
individual factors in view synthesis. However, conclusions about
capture density remain conditional on the scene and imaging models
used to render the observations. Our objective is to establish
capture requirements for physical environments. This requires
testing camera configurations against real photographs.

\noindent
\textbf{Complexity without explicit modeling.}
Real scenes contain small geometric and material details that need
not be specified before acquisition. The Salon combines chandelier
ornaments, dried foliage, gilded moldings, and textured furnishings
(Figure~\ref{fig:scene-salon}). The Arched Hall contains carved columns,
slender metal vessels, and patterned surfaces
(Figure~\ref{fig:scene-arched-hall}).
Reproducing their joint appearance synthetically requires accurate
models of these details, their materials, and their illumination.
Physical capture records their combined effects directly.

\noindent
\textbf{Visibility changes across depth.}
Camera movement reveals and conceals surfaces at several scales.
Overlapping chairs in the Office
(Figure~\ref{fig:scene-office}), staircase rods and woven furnishings
in the Staircase Lounge
(Figure~\ref{fig:scene-staircase-lounge}), and carved furniture in the
Niche Room (Figure~\ref{fig:scene-niche-room}) create narrow openings
and layered occlusions. These configurations test whether the
selected training views provide sufficient observations of surfaces
encountered during a walkthrough.

\noindent
\textbf{View-dependent appearance.}
Additional views do not always provide identical observations of
a surface. Reflections and highlights change with viewpoint.
The Piano Lounge contains glossy piano surfaces and glassware
(Figure~\ref{fig:scene-piano-lounge}), while the Kitchen combines metal
utensils, bottles, and glazed vessels
(Figure~\ref{fig:scene-kitchen}).
Although these effects can be simulated, their accuracy depends
on the material and lighting models. Real photographs provide
physical observations against which reconstruction can be tested.

\noindent
\textbf{Geometry recovered from photographs.}
Sampling also affects the evidence available for geometric
initialization. Repeated seating in the Auditorium
(Figure~\ref{fig:scene-auditorium}) and the uneven distribution of
texture in the Studio (Figure~\ref{fig:scene-studio}) present different
correspondence conditions. Optical blur, sensor sampling, and image
processing further affect whether small features remain usable.
Real capture enables evaluation of the relationship between camera
configuration, estimated geometry, and synthesis quality.

\noindent
\textbf{Independent physical validation.}
Our dense test trajectories and off-grid photographs provide
independently acquired observations at viewpoints excluded from
training. Evaluation therefore measures agreement with physical
images rather than additional outputs of the same renderer.
The measured grid supplies experimental control, while the test
captures establish whether sampling conclusions hold in practice.

We do not claim that these phenomena are impossible to simulate. The purpose of real capture is to validate practical recommendations without assuming that a synthetic approximation sufficiently represents them. %

\subsection{Capture apparatus and scene conditions}
\label{app:data-apparatus}

\noindent\textbf{Camera and positioning.}
We capture all scenes using a Panasonic Lumix S5II camera at a resolution of $6000\times4000$ pixels. Images are downsampled to $1500\times1000$ for the experiments. A custom quadruped support provides stable camera placement, while floor markings specify the horizontal and depth coordinates of the discrete grid. Repositioning the camera across the marked locations and capture heights produces the multi-view observations sequentially. The grid represents camera positions rather than a simultaneous array of physical cameras.

\noindent\textbf{Scene conditions.}
The database contains nine indoor scenes. Acquisition is conducted with stable illumination and without object motion, so comparisons between camera configurations concern the same scene. Strongly specular surfaces are minimized to reduce the influence of reflections on the sampling study. The team responsible for scene selection and acquisition is separate from the team evaluating the view synthesis methods.

\noindent\textbf{Quality Assurance.} We use a capture record to track completion of every planned camera position and to check that the scene and acquisition setup remain consistent throughout each session. Physical line markings identify the prescribed grid positions. All natural light sources are blocked
using black paper to maintain consistent illumination.

We verify acquisition completeness and consistency using COLMAP pose
estimation together with manual inspection of the captured scene.
Any detected discrepancy, even a minor one, results in the entire
capture session being discarded and repeated. For example, we
 discarded a session because a single grid view was missing. In
another session, a continuous video light failed during acquisition,
and we replaced the light and repeated the complete capture. We also
repeated an entire session the following day after a painting fell
from the wall near the end of acquisition, and repeated another
session after a pillow fell from a sofa. These checks are intended
to ensure that all views within an accepted capture depict the same
static scene under consistent illumination.

Each complete capture required approximately nine hours of work by a
four-person team. We discarded 15 full capture sessions to obtain the
nine accepted captures in the database, reflecting the acquisition
effort required to maintain completeness and scene consistency.

\subsection{Grid coordinates and capture components}
\label{app:data-components}

\noindent\textbf{Coordinate convention.}
We denote horizontal position by $X$, height above the ground by $Y$, and depth by $Z$. The plane $Z_0$ is closest to the scene, and successive depth planes are separated by $0.25\,\mathrm{m}$ and extend away from it. The nominal grid coordinates, in meters, are
\begin{equation}
\begin{split}
X_i &= 0.25i, \qquad i\in\{0,\ldots,16\},\\
Y_j &= 0.75+0.25j, \quad j\in\{0,\ldots,6\},\\
Z_k &= 0.25k, \qquad k\in\{0,\ldots,6\}.
\end{split}
\end{equation}
Here, the origin of $Z$ is the closest capture plane, not a scene surface. All grid cameras face forward. Including both endpoints of each axis yields 510 grid images per scene. Table~\ref{tab:data-components} summarizes the capture components.

\begin{table}[t]
\centering
\small
\caption{Capture components for each scene. Dense paths are specified by their length and nominal sampling interval, and their exact image counts depend on endpoint inclusion and the retained frames.}
\label{tab:data-components}
\begin{tabular}{@{}p{0.30\linewidth}p{0.64\linewidth}@{}}
\hline
Component & Configuration \\
\hline
Discrete grid & 510 views; $17\times5\times6$ positions at $25\,\mathrm{cm}$ spacing \\
Dense horizontal lines & Two $4\,\mathrm{m}$ paths on $Z_0$ and $Z_1$, sampled every $1\,\mathrm{cm}$ \\
Planar trajectories & Five $1\,\mathrm{m}$ paths on $Z_0$, sampled every $1\,\mathrm{cm}$ \\
Volumetric trajectories & Five $1\,\mathrm{m}$ paths through the volume, sampled every $1\,\mathrm{cm}$ \\
Off-grid observations & 100 handheld or tripod-mounted views avoiding discrete grid positions \\
\hline
\end{tabular}
\end{table}

\noindent\textbf{Dense horizontal lines.}
The two $4\,\mathrm{m}$ sequences run horizontally at a fixed height on the adjacent planes $Z_0$ and $Z_1$. Their $1\,\mathrm{cm}$ sampling supports experiments that vary small camera baselines and inspect reconstruction quality between more widely spaced training observations. Unlike the shorter trajectories, these sequences span the full horizontal extent of the capture grid.

\noindent\textbf{Planar and volumetric trajectories.}
We use a $1\,\mathrm{m}$ camera slider supported by two tripods to acquire densely sampled paths. Five paths lie on $Z_0$ and vary camera position within the horizontal--vertical plane. Five additional paths traverse the volume, allowing depth to vary along the path. Start and end locations vary across sequences, extending evaluation beyond the grid-aligned horizontal lines. These captures sample spatial paths through a static scene, and the $1\,\mathrm{cm}$ interval specifies spatial sampling rather than a playback speed or temporal frame rate.

\noindent\textbf{Off-grid observations.}
An additional 100 images per scene are acquired at irregular locations within the capture volume using handheld or tripod-mounted cameras. Their positions explicitly avoid the discrete grid points. They provide reference views beyond the prescribed lines and slider trajectories.

\subsection{Using the database for controlled evaluation}
\label{app:data-evaluation}

\noindent\textbf{Training configurations.}
A line fixes two grid coordinates, a plane fixes one, and a volumetric configuration varies all three. Subsampling these configurations changes camera spacing in multiples of $25\,\mathrm{cm}$, while the dense horizontal sequences additionally support centimeter-scale baseline choices. Keeping evaluation locations fixed while changing the training subset makes the comparison spatially interpretable. Camera count, spacing, and spatial extent remain geometrically related: the database enables explicit comparisons of these factors, rather than making every combination independently variable.

\noindent\textbf{Spatial relationship to test views.}
The closest plane is used for evaluation in depth-separated experiments, but it also supplies observations for same-plane studies. Its role is therefore experiment dependent. A view inside the overall capture volume need not lie inside the spatial extent of a particular training subset. In particular, testing on a different depth plane from a single training plane should not automatically be described as interpolation. The selected training positions determine this relationship.

\noindent\textbf{Dense spatial evaluation.}
Ordered reference images allow reconstruction quality to be inspected as a function of position along a path, revealing variations that a single aggregate score can obscure. Same-plane diagnostics can also compare behavior at positions aligned with training cameras and at positions between them. These locations should be distinguished when interpreting results: agreement at a training-camera position does not establish generalization between observations. The trajectories provide the reference observations needed for this analysis without prescribing a particular scene representation.

\begin{figure*}[!tp]
  \centering
  \begin{subfigure}{0.32\textwidth}\includegraphics[width=\linewidth]{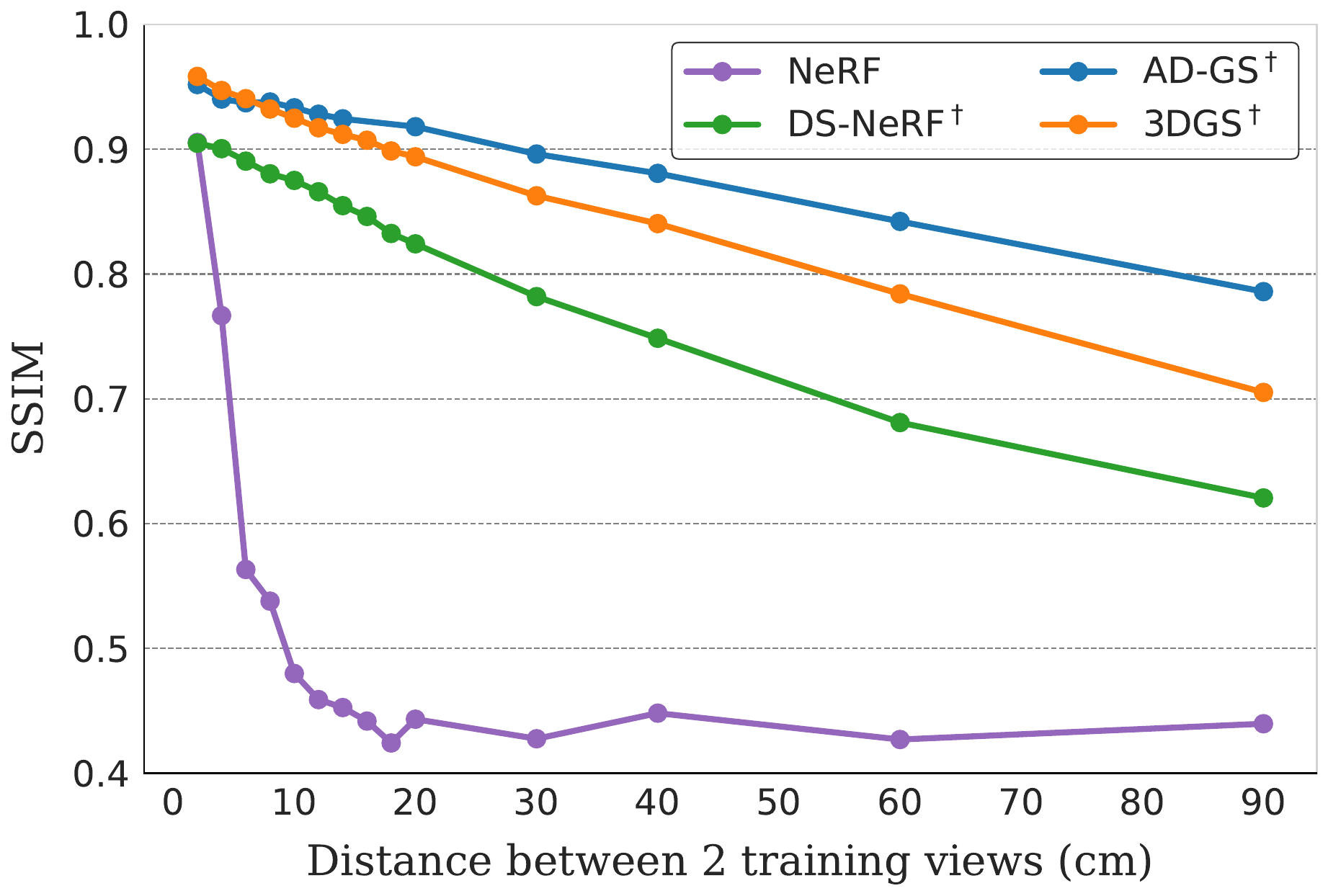}\caption{SSIM}\end{subfigure}\hfill
  \begin{subfigure}{0.32\textwidth}\includegraphics[width=\linewidth]{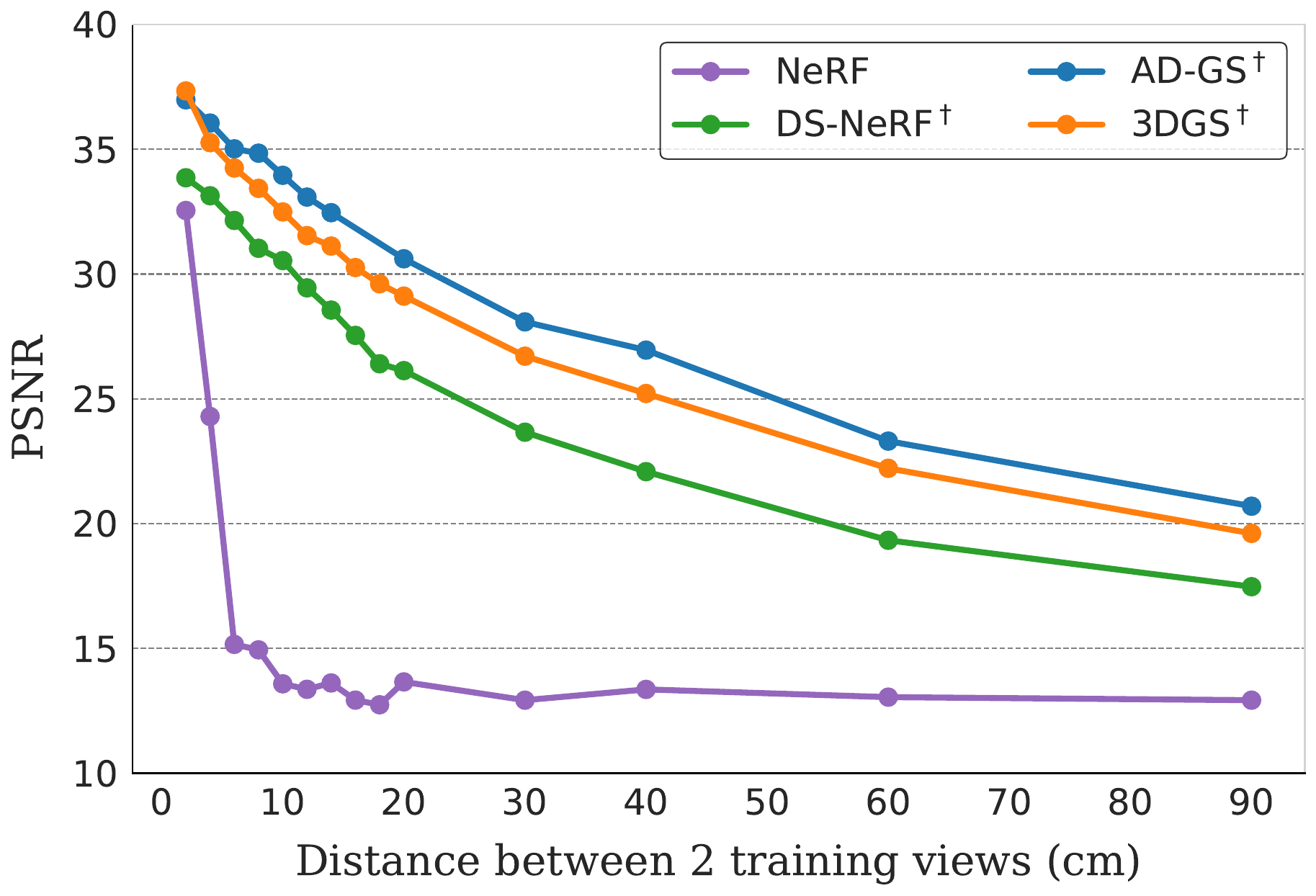}\caption{PSNR}\end{subfigure}\hfill
  \begin{subfigure}{0.32\textwidth}\includegraphics[width=\linewidth]{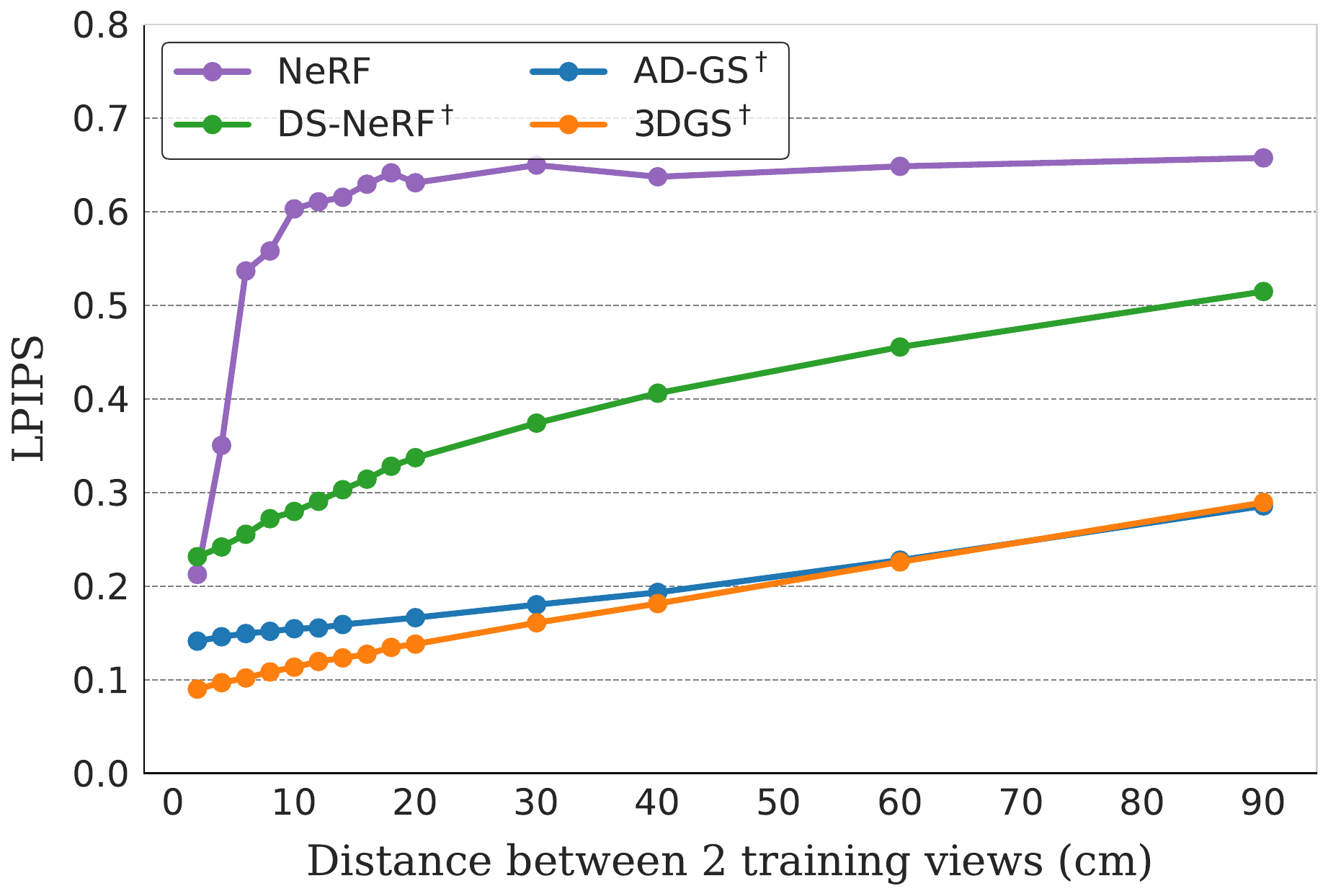}\caption{LPIPS}\end{subfigure}
  \caption{\textbf{Fixed view count, increasing camera separation.} Extended quantitative results for Figure~\ref{fig:view-count}(a). Two training cameras symmetrically bracket a fixed target viewpoint, with their separation increasing from $2$ to $90$\,cm. We report (a) SSIM, (b) PSNR, and (c) LPIPS for NeRF, DS-NeRF, 3DGS, and AD-GS~\cite{patle2025adgs}. Reconstruction quality generally deteriorates as separation increases, despite the unchanged input count. The dagger denotes the improved method configurations described in Appendix~\ref{sec:appendix-view-count-separation}. Higher SSIM and PSNR and lower LPIPS indicate better quality.}
  \label{fig:view-count-separation-metrics}
\end{figure*}

\subsection{Additional database capabilities}
\label{app:future}

The experiments in the main paper use selected components and processing settings of the database. The acquired images and trajectories also support the following investigations, which we describe here as capabilities of the database rather than evaluated results.

\noindent\textbf{Full-resolution and HDR reconstruction.}
The original 24-megapixel images support evaluation at capture resolution, allowing investigation of fine textures and small structures that may be suppressed by downsampling. The HDR captures additionally support studies of reconstruction and rendering across a wider intensity range, including sensitivity to exposure and tone mapping. These capture components enable examination of how image resolution and radiometric processing affect reconstruction quality and computational cost.

\noindent\textbf{Pose estimation and reconstruction.} The measured camera configurations provide a spatial reference for studying how pose estimation depends on the number, spacing, and arrangement of input images. Different subsets of the same capture can be used to examine pose-estimation robustness and the consequences of estimated poses for subsequent reconstruction.

\noindent\textbf{Single-image view synthesis.} The database also permits evaluation with a single selected input image. The independently captured trajectories include lateral movement and movement toward the scene, sampled at 1 cm intervals. The remaining observations provide reference images for assessing changes in perspective, visibility, and reconstructed detail as the camera moves away from the input viewpoint. This setting supports evaluation of predictions in newly visible regions and their consistency throughout movement, beyond comparisons at isolated target views.

\FloatBarrier%
\setcounter{dbltopnumber}{3}
\renewcommand{\dblfloatpagefraction}{0.9}%
\section{Additional Analysis \& Experimental Details}
\label{app:analysis}

\begin{figure*}[!tp]
    \centering
    \includegraphics[width=0.60\textwidth]{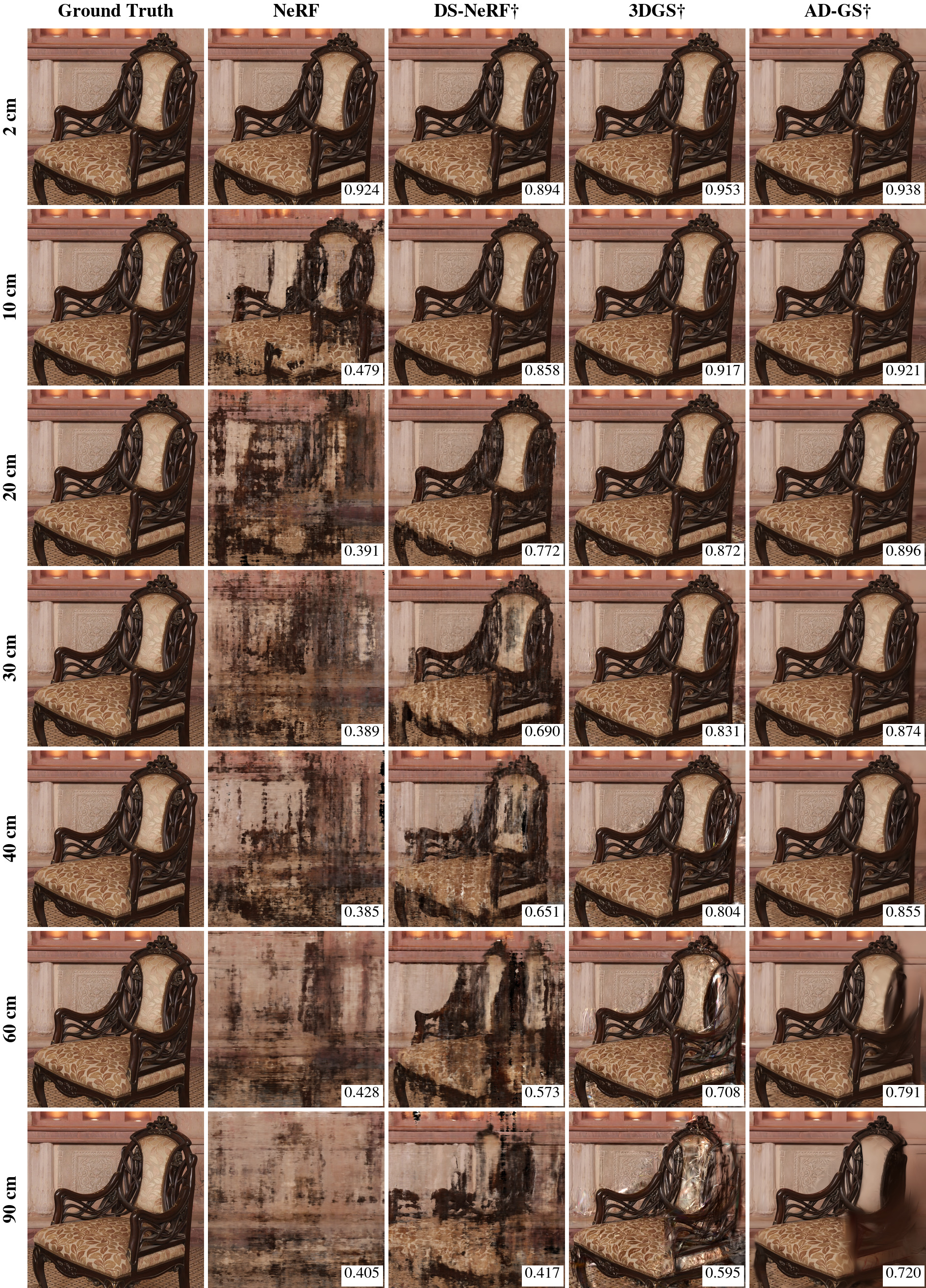}
    \caption{\textbf{Qualitative example for Figure~\ref{fig:view-count}(a) and Figure~\ref{fig:view-count-separation-metrics}: fixed count, increasing separation.}
    The same crop of the fixed test view (\emph{Niche Room} scene) as the distance between the two training views grows from $2$\,cm to $90$\,cm.
    NeRF loses the chair from $10$\,cm onward and DS-NeRF$^\dagger$ breaks it apart beyond about $20$\,cm, while 3DGS$^\dagger$ and AD-GS$^\dagger$ degrade more gracefully until $60$--$90$\,cm, where 3DGS$^\dagger$ shows shattered artifacts on the chair back and AD-GS$^\dagger$ smooths its right side. The dagger denotes the improved configurations described in Appendix~\ref{sec:appendix-view-count-separation}. Insets report SSIM.
    }
    \label{fig:view-count-separation-qualitative}
\end{figure*}

\begin{figure}[!tbp]
    \centering
    \includegraphics[width=\columnwidth]{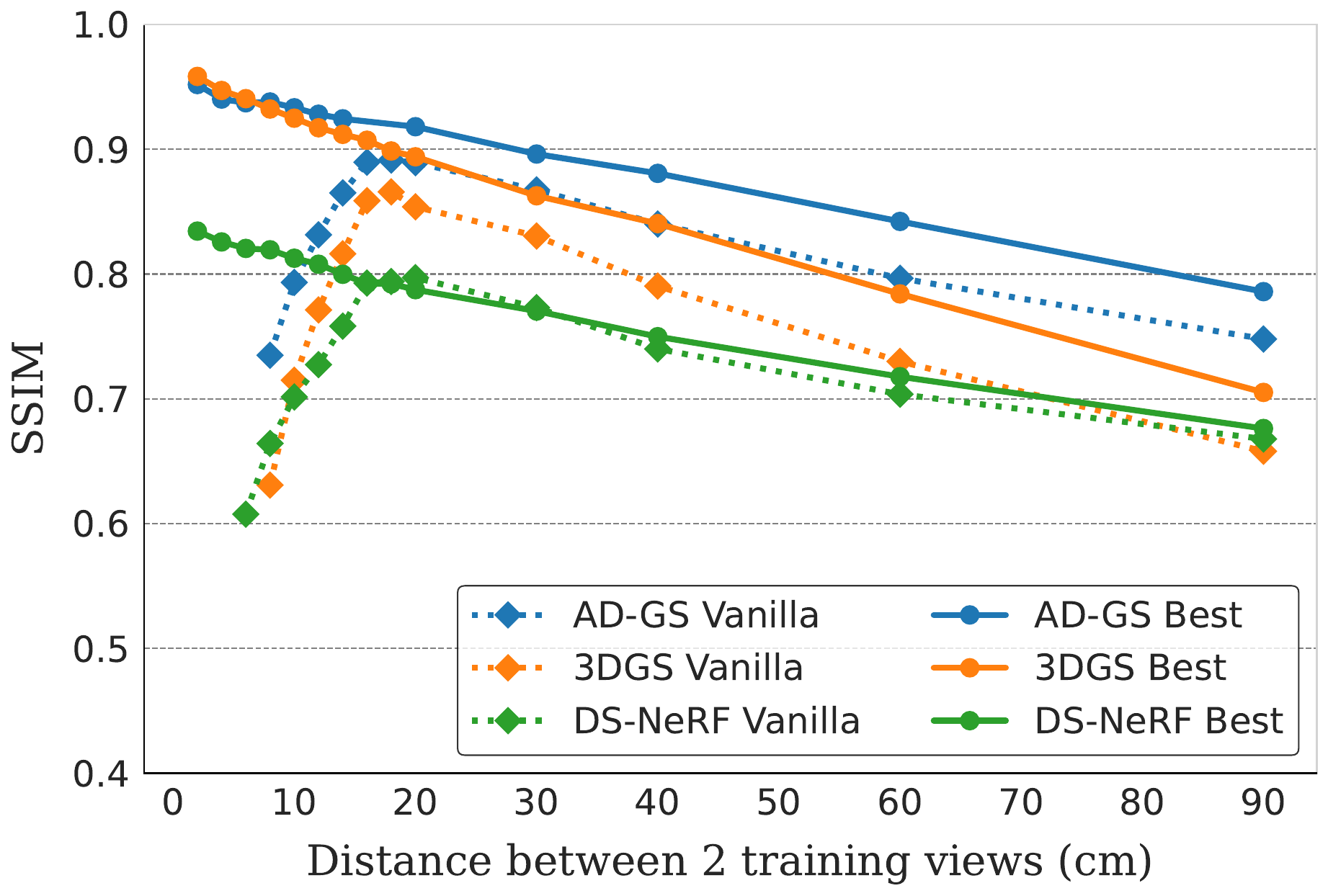}
    \caption{\textbf{The response to camera separation depends on method configuration.} We compare the original and improved configurations of DS-NeRF, 3DGS, and AD-GS under the fixed-target, two-view protocol of Figure~\ref{fig:view-count}(a). Original configurations use COLMAP initialization, while improved configurations use RoMa~\cite{edstedt2024roma} for 3DGS and AD-GS and the hierarchical deep stereo model (DSM) for DS-NeRF. Improved configurations provide substantial gains at small separations, where COLMAP-based reconstruction can be unreliable. These results show that an apparent sampling limit reflects both observational support and the reconstruction pipeline.}
    \label{fig:view-count-configuration-comparison}
\end{figure}

\begin{figure*}[!tp]
    \centering
    \includegraphics[width=0.70\textwidth]{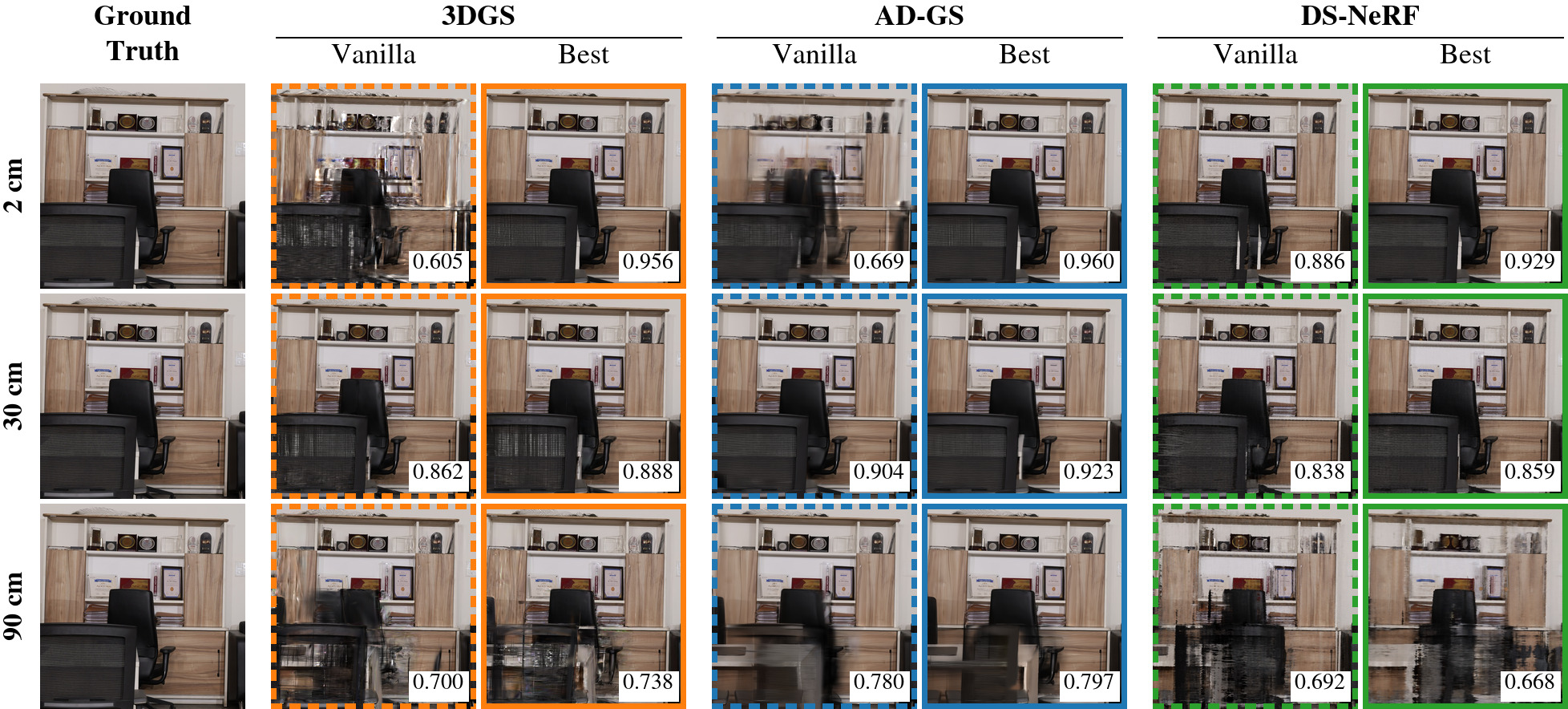}
    \caption{\textbf{Initialization changes the failure patterns of two-view reconstruction.} Qualitative examples accompanying Figure~\ref{fig:view-count-configuration-comparison}. We show the same fixed target-view crop in Office for training-camera separations of $2$, $30$, and $90$\,cm. Original configurations use COLMAP initialization, while improved configurations use RoMa for 3DGS and AD-GS and DSM for DS-NeRF. At $2$\,cm, the original Gaussian configurations exhibit severe ghosting and fragmented geometry, while the improved configurations recover substantially cleaner structure. At larger separations, both configurations increasingly lose detail and exhibit artifacts. Insets report SSIM.}
    \label{fig:view-count-configuration-qualitative}
\end{figure*}

\begin{figure*}[!tp]
  \centering
  \begin{subfigure}{0.32\textwidth}\includegraphics[width=\linewidth]{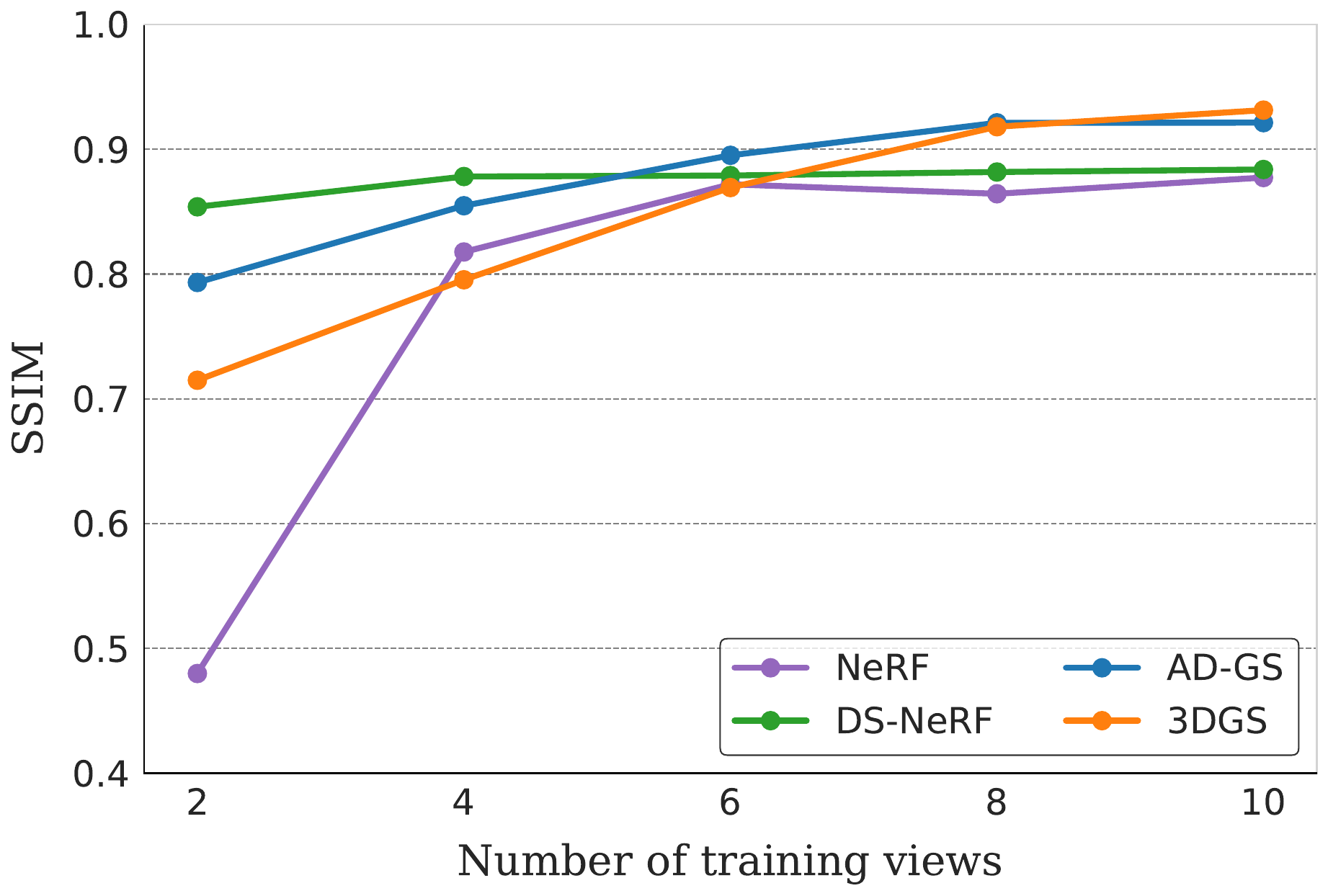}\caption{SSIM}\end{subfigure}\hfill
  \begin{subfigure}{0.32\textwidth}\includegraphics[width=\linewidth]{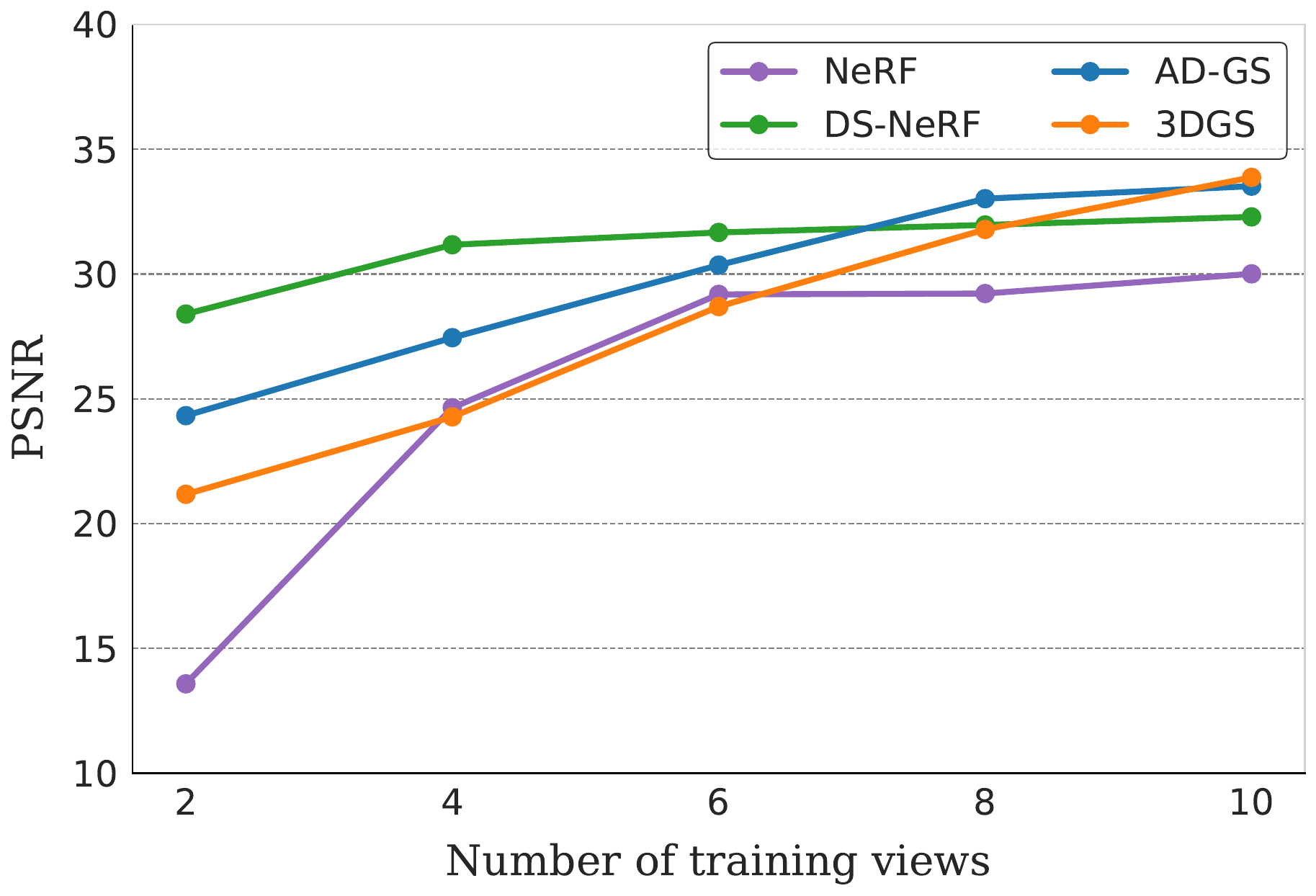}\caption{PSNR}\end{subfigure}\hfill
  \begin{subfigure}{0.32\textwidth}\includegraphics[width=\linewidth]{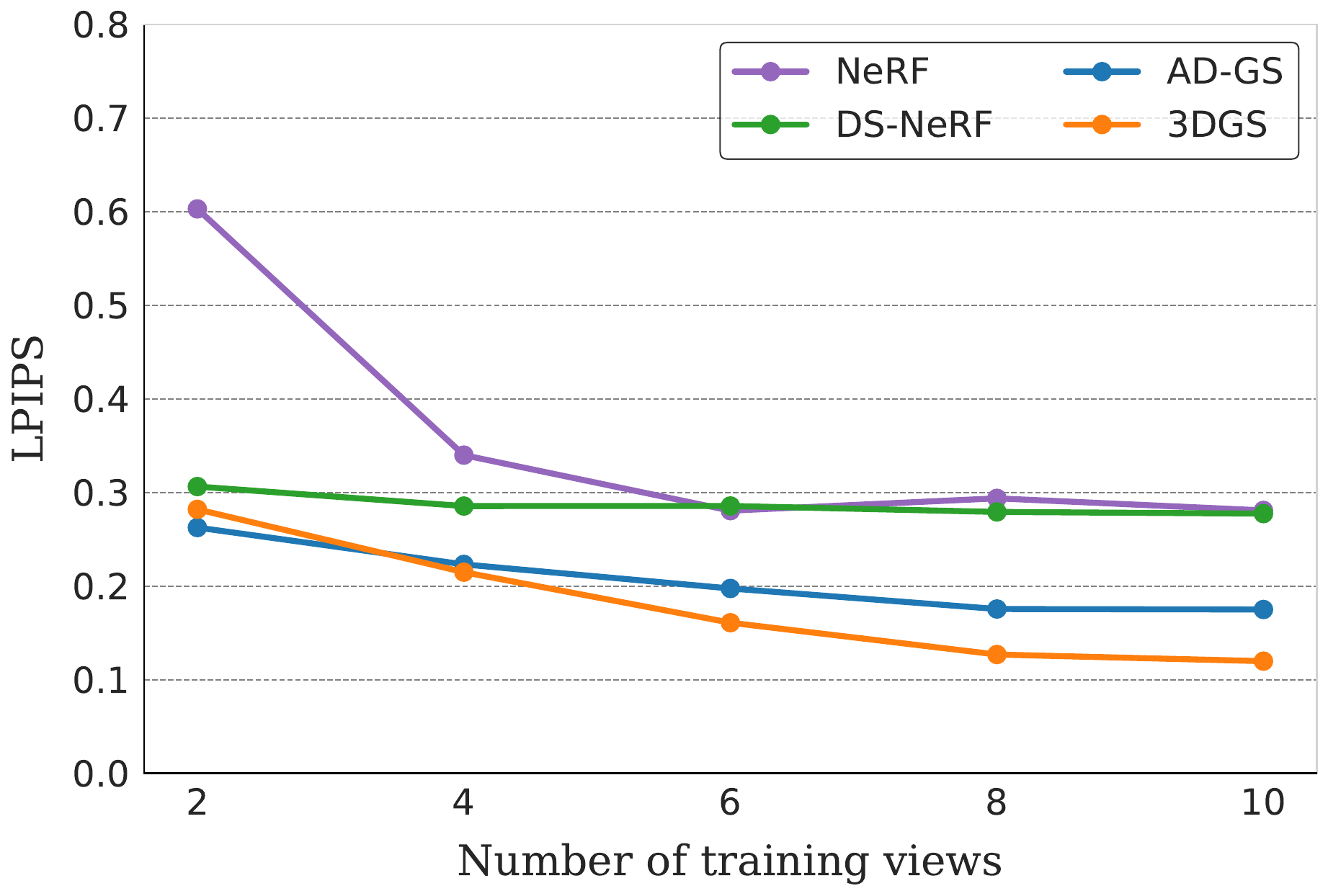}\caption{LPIPS}\end{subfigure}
  \caption{\textbf{Increasing view count while fixing the nearest observations.} Extended quantitative results for Figure~\ref{fig:view-count}(b). Starting with two training views separated by $10$\,cm around a fixed target viewpoint, we increase the input count from two to ten by adding views outward at $1$\,cm increments. The nearest pair remains unchanged, while the total capture extent grows. We report (a) SSIM, (b) PSNR, and (c) LPIPS. Additional observations improve reconstruction to different extents across methods, showing that the benefit of increasing view count depends on the reconstruction pipeline and the positions of the added views.}
  \label{fig:view-count-additional-views-metrics}
\end{figure*}

\begin{figure*}[p]%
    \centering
    \includegraphics[width=0.80\textwidth]{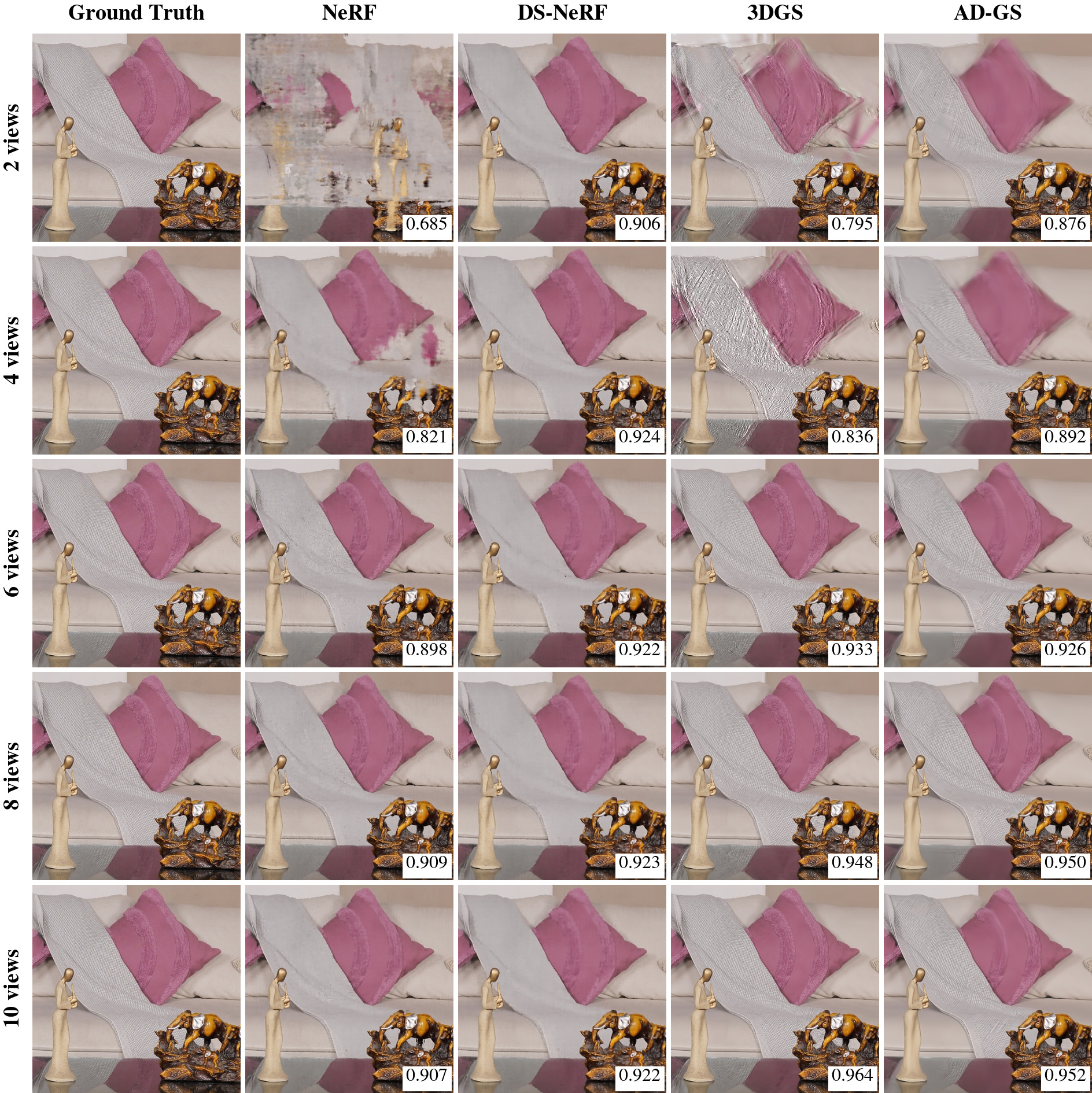}
    \caption{\textbf{Additional observations improve reconstruction while the nearest pair remains fixed.} Qualitative support for Figure~\ref{fig:view-count}(b) and Figure~\ref{fig:view-count-additional-views-metrics}. We show the same target-view crop in Staircase Lounge as the training set grows from two to ten views. The nearest cameras remain 10 cm apart, and additional views are added outward at 1 cm increments. With two views, NeRF exhibits severe artifacts, 3DGS duplicates the pillow, and AD-GS smooths its texture. Additional observations progressively improve structure and detail, with different gains across methods. Insets report SSIM.}
    \label{fig:view-count-additional-views-qualitative}
\end{figure*}

\begin{figure*}[!tp]
  \centering
  \begin{subfigure}{0.32\textwidth}\includegraphics[width=\linewidth]{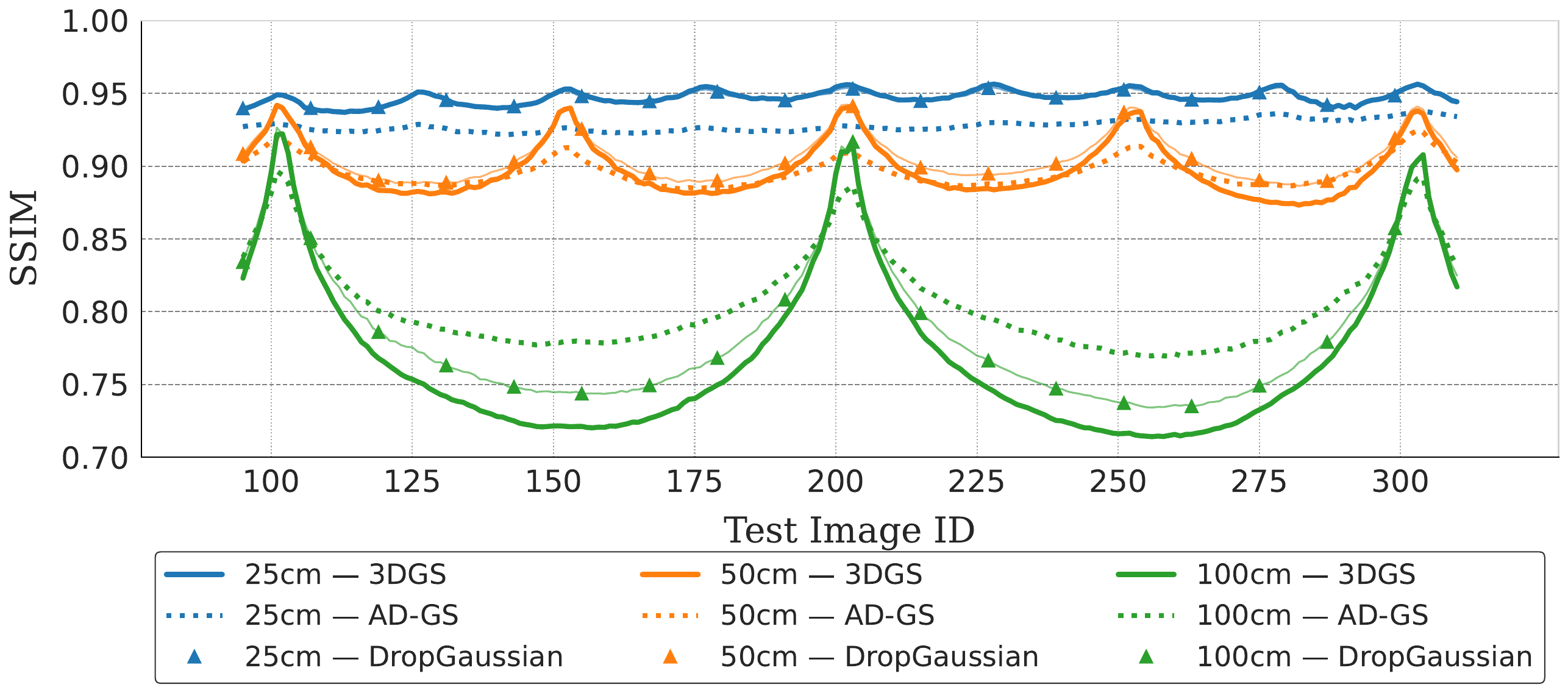}\caption{SSIM}\end{subfigure}\hfill
  \begin{subfigure}{0.32\textwidth}\includegraphics[width=\linewidth]{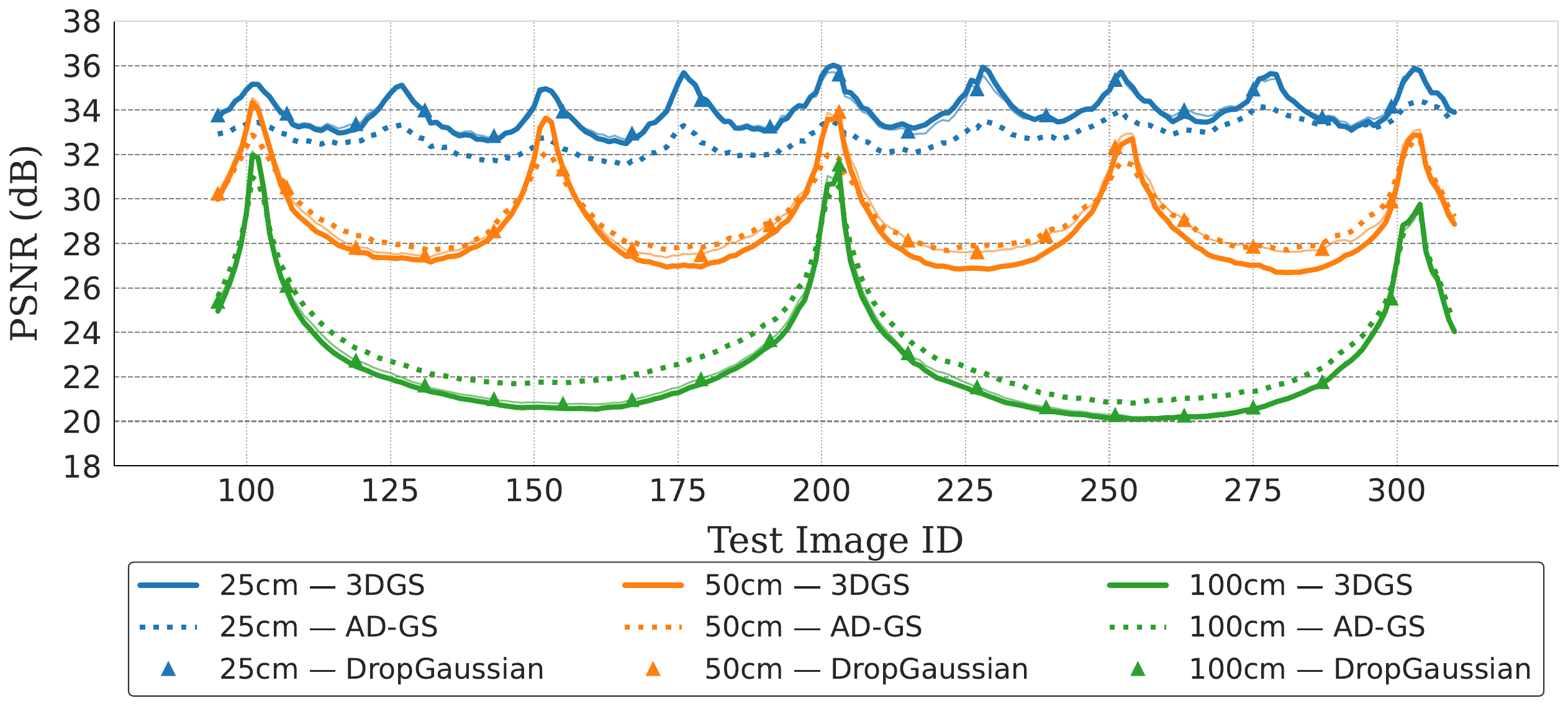}\caption{PSNR}\end{subfigure}\hfill
  \begin{subfigure}{0.32\textwidth}\includegraphics[width=\linewidth]{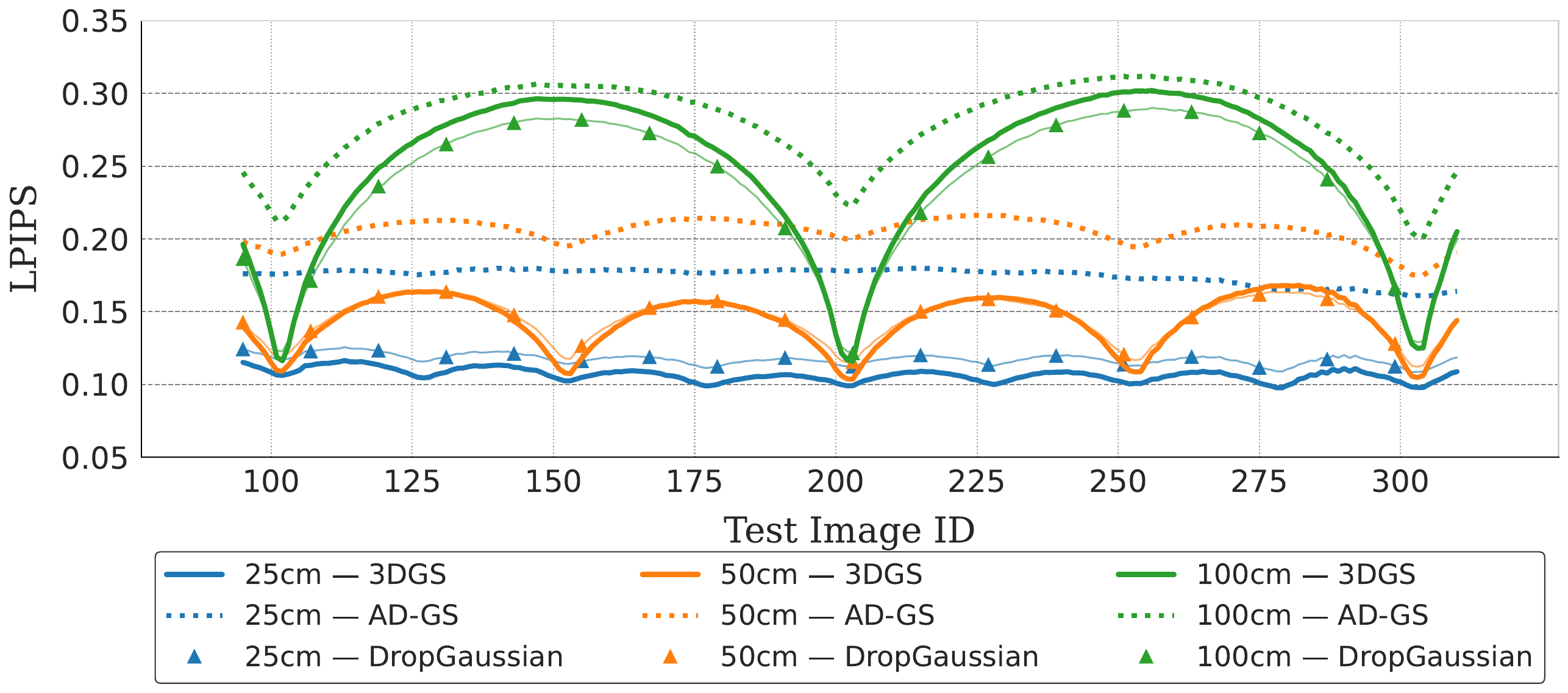}\caption{LPIPS}\end{subfigure}
  \caption{\textbf{Quality between training viewpoints across three evaluation metrics.} Extended results for Figure~\ref{fig:analysis-scalloping}. We evaluate COLMAP-initialized 3DGS, AD-GS, and DropGaussian~\cite{park2025dropgaussian} along the same densely sampled test segment at training-camera spacings of 25, 50, and 100\,cm. Colors denote spacing, and line styles or markers distinguish methods. Curves report per-view scores averaged across scenes. SSIM and PSNR generally peak near training viewpoints and decline between them, while LPIPS shows the corresponding increases in perceptual error. Wider spacing makes these variations more pronounced.}
  \label{fig:analysis-scalloping-metrics}
\end{figure*}

\begin{figure*}[!tp]
    \centering
    \includegraphics[width=0.66\textwidth]{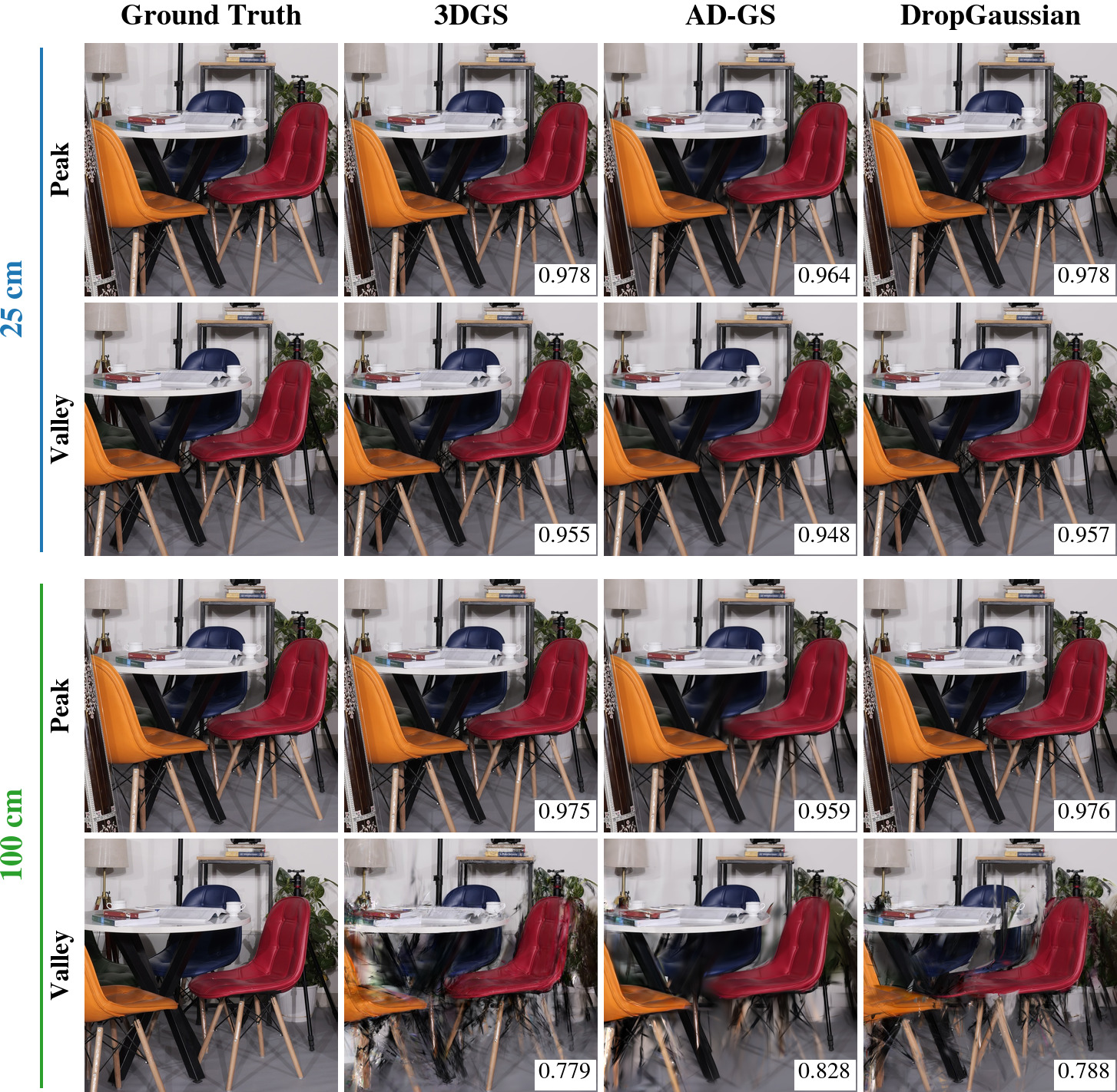}
    \caption{\textbf{Studio: accurate reconstruction near training views can conceal intervening artifacts.} Qualitative support for Figure~\ref{fig:analysis-scalloping} and Figure~\ref{fig:analysis-scalloping-metrics}. We compare 3DGS, AD-GS, and DropGaussian at a training-aligned test position (Peak) and a position midway between adjacent training cameras (Valley), using 25 and 100\,cm spacing. At 25\,cm, all three methods retain the chair and table structure at both positions. At 100\,cm, peak views remain comparatively accurate, while valley views exhibit floaters and fragmented chair legs and table supports. AD-GS achieves higher valley SSIM in this example. Crops follow the same scene region as the viewpoint changes, and insets report SSIM.}
\label{fig:analysis-scalloping-studio}
\end{figure*}

\begin{figure*}[!tp]
    \centering
    \includegraphics[width=0.66\textwidth]{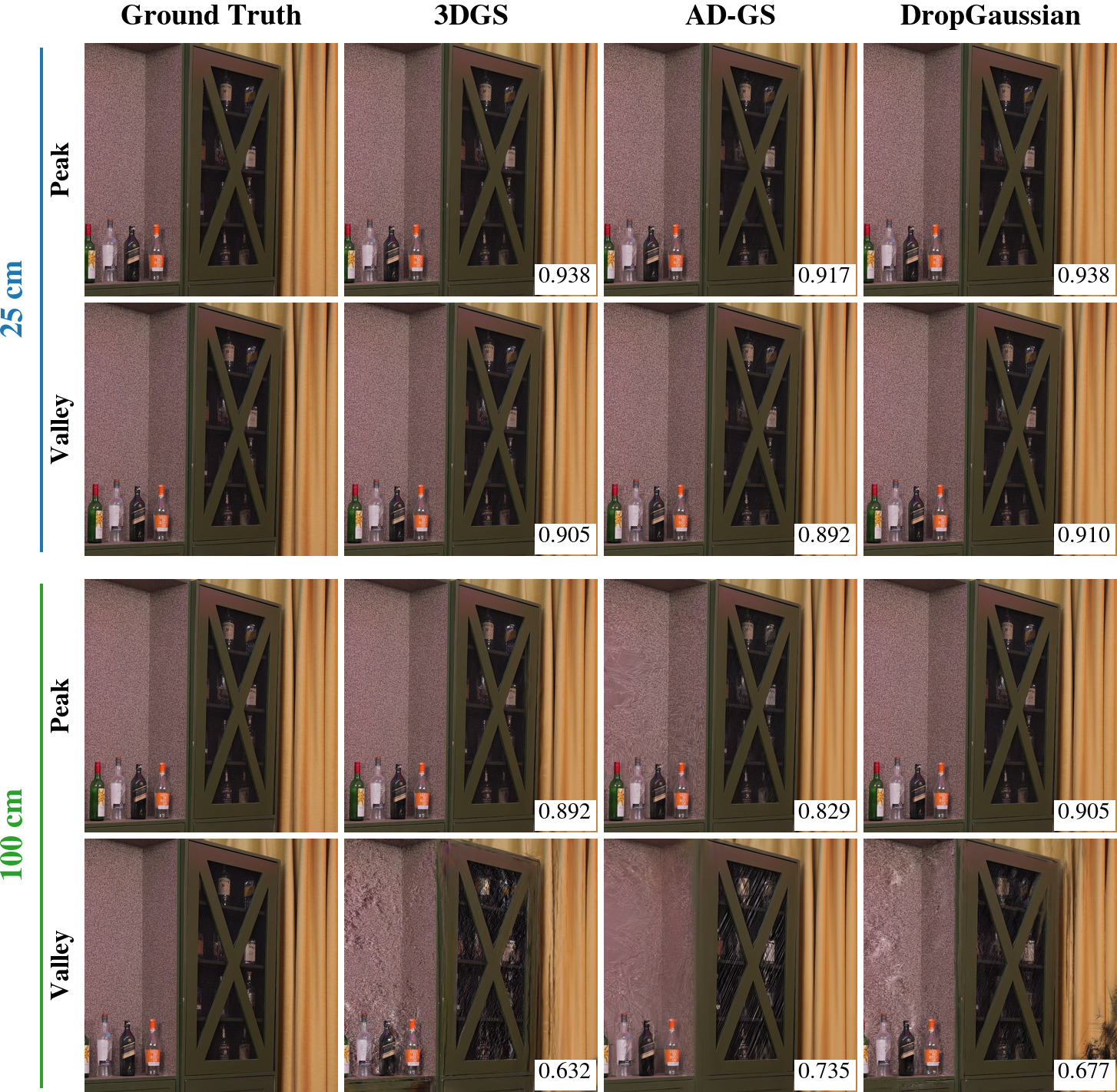}
\caption{\textbf{Piano Lounge: wider spacing exposes texture and geometry failures between training views.} Using the layout of Figure~\ref{fig:analysis-scalloping-studio}, we compare training-aligned and intervening test views at 25 and 100\,cm spacing. Dense sampling preserves the cabinet and surrounding wall more consistently across viewpoints. At 100\,cm, valley views reveal speckle, streaking, and floaters in 3DGS and DropGaussian, while AD-GS suppresses some artifacts but smooths wall texture. These differences illustrate the tradeoff between artifact suppression and detail preservation. Insets report SSIM.}
\label{fig:analysis-scalloping-piano-lounge}
\end{figure*}

\begin{figure*}[!tp]
    \centering
    \includegraphics[width=0.66\textwidth]{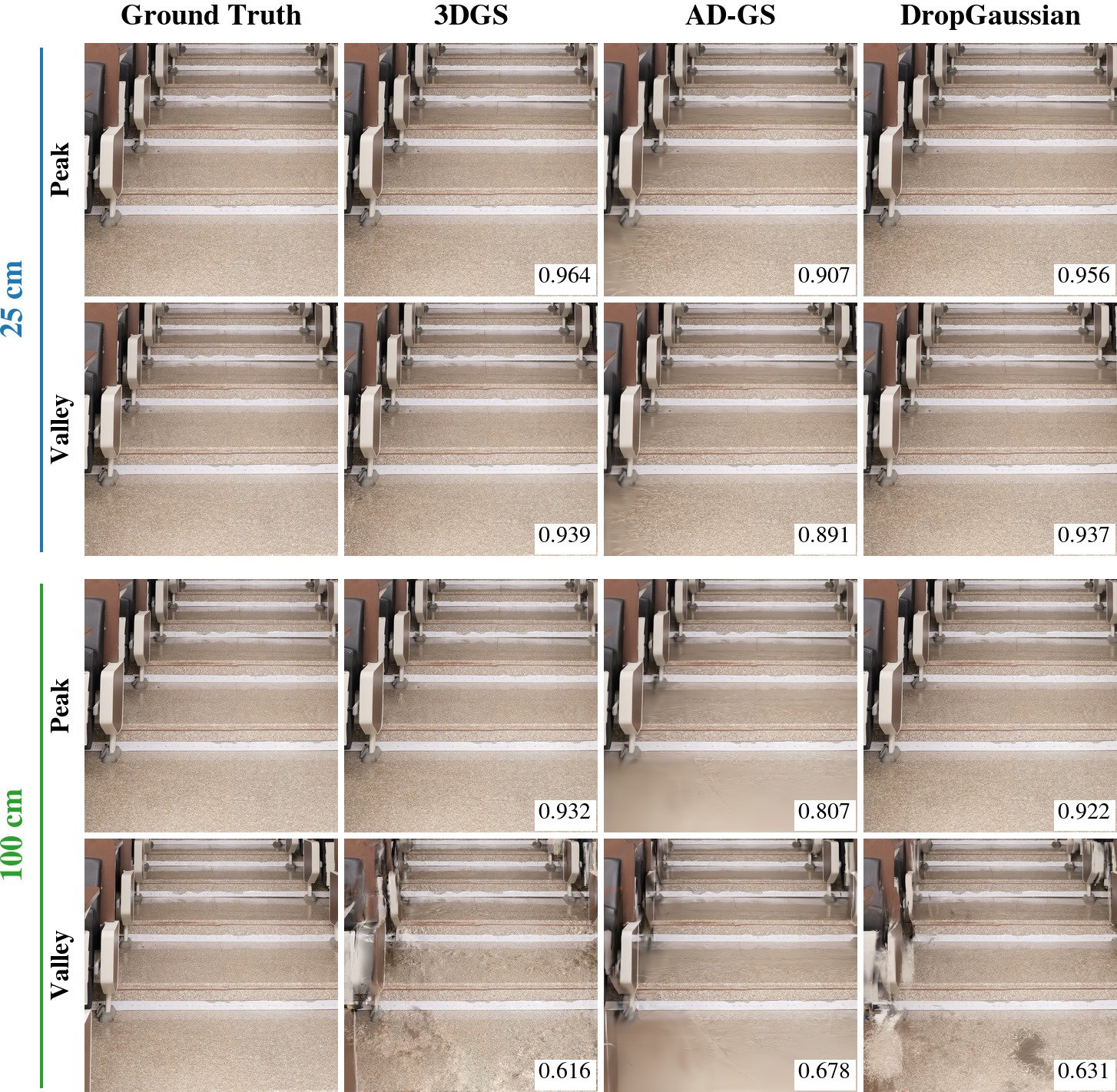}
    \caption{\textbf{Auditorium: intervening views expose failures in nearby steps and seat boundaries.} Using the layout of Figure~\ref{fig:analysis-scalloping-studio}, we compare training-aligned and intervening test views at 25 and 100\,cm spacing. At 25\,cm, the methods preserve the steps and seating more consistently. At 100\,cm, quality declines between training viewpoints: 3DGS and DropGaussian produce fragmented boundaries and floaters, while AD-GS yields smoother but blurred floor and step regions. Insets report SSIM.}
\label{fig:analysis-scalloping-auditorium}
\end{figure*}

\begin{figure*}[!tp]
    \centering
    \includegraphics[width=0.49\textwidth]{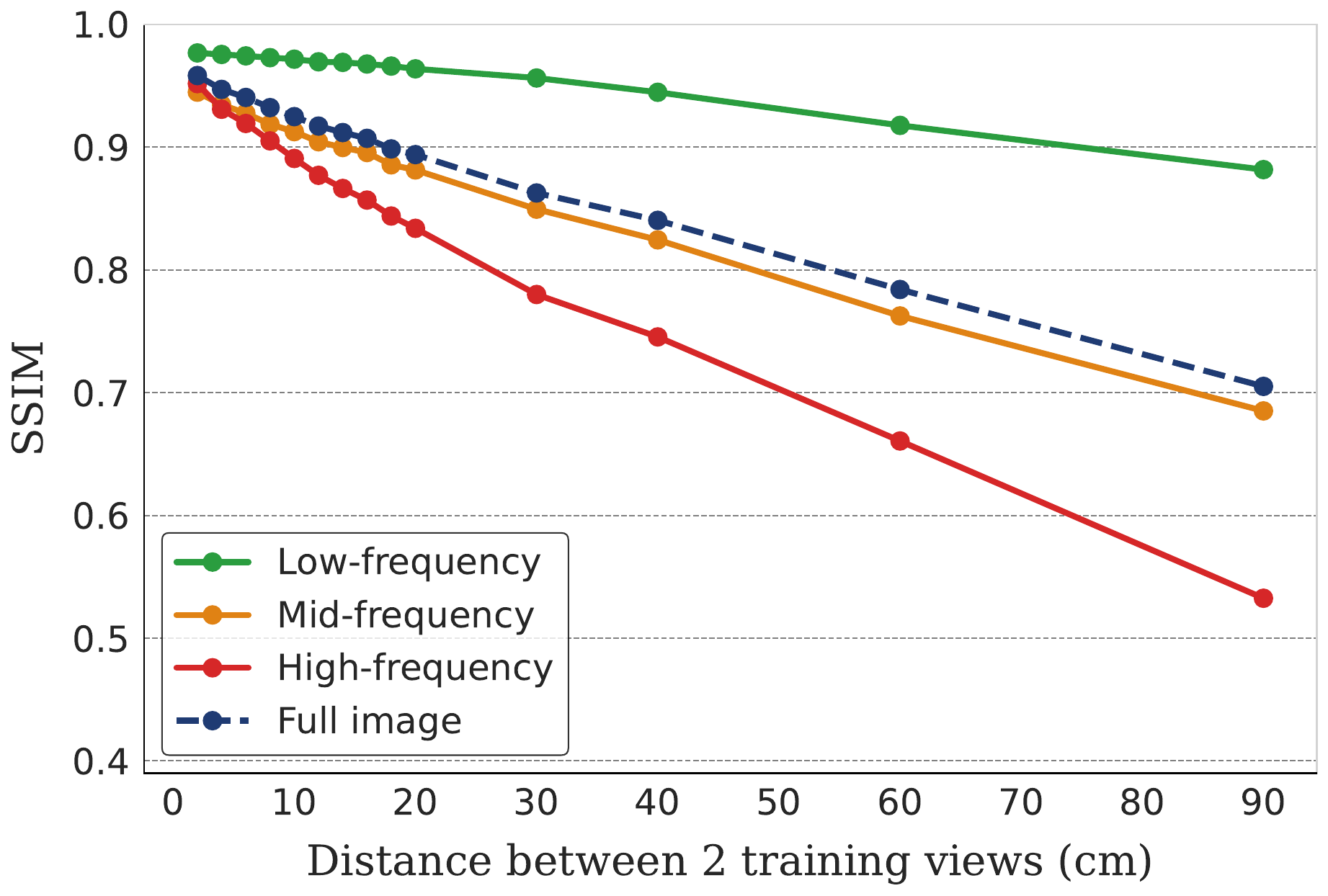}
    \hfill
    \includegraphics[width=0.49\textwidth]{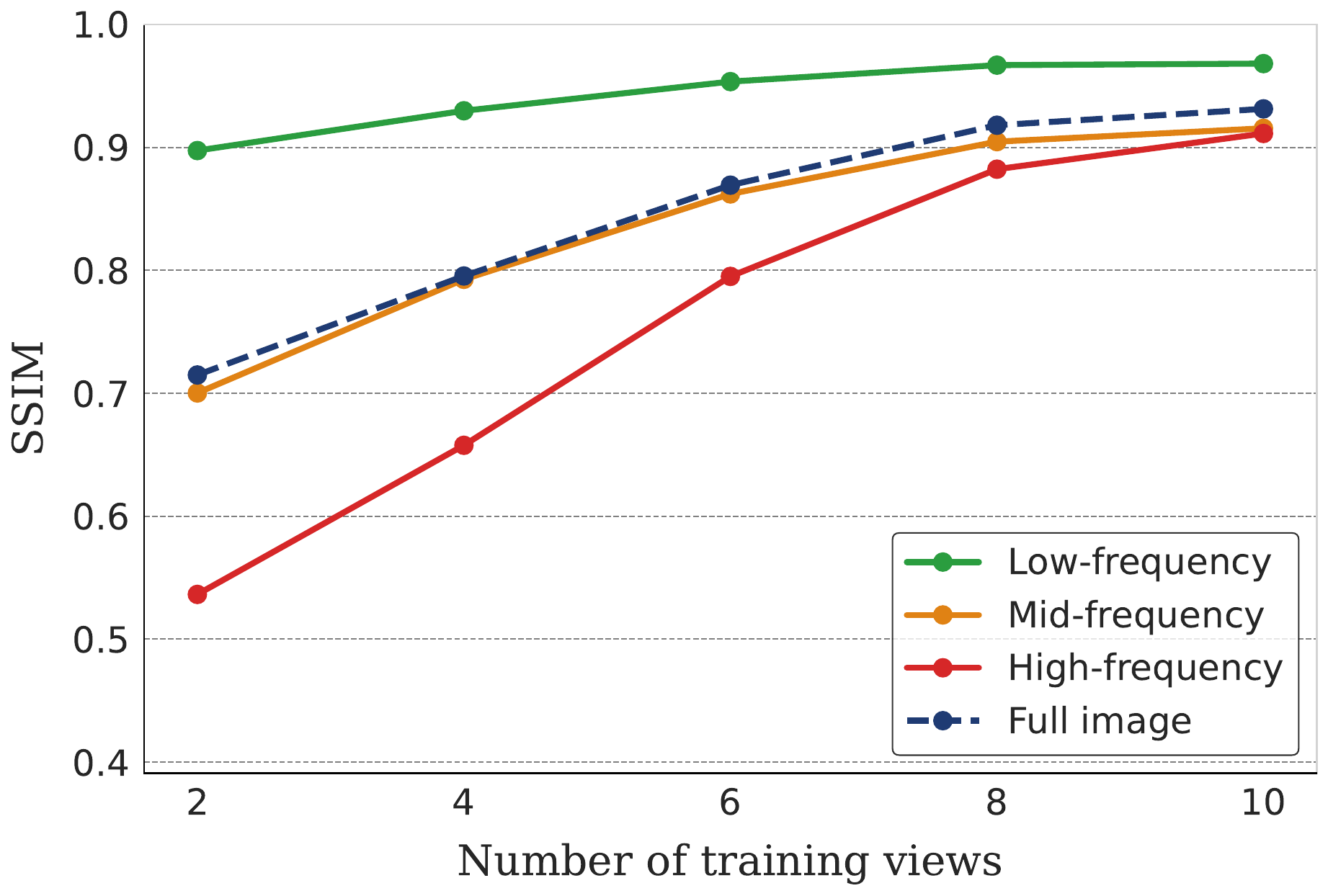}
    \caption{\textbf{Fine detail is particularly sensitive to camera separation and additional observations.} Frequency-region analysis of the 3DGS experiments in Figure~\ref{fig:view-count}. Left: two training views move symmetrically away from a fixed target. Right: additional training views are introduced while the nearest pair remains fixed. Curves report target-view SSIM averaged across scenes for low-, mid-, and high-frequency regions and for the full image. High-frequency regions show the largest degradation as separation increases and the largest improvement as observations are added.}
    \label{fig:view-count-frequency}
\end{figure*}

\begin{figure*}[!tp]
  \centering
  \begin{subfigure}{0.38\textwidth}\includegraphics[width=\linewidth]{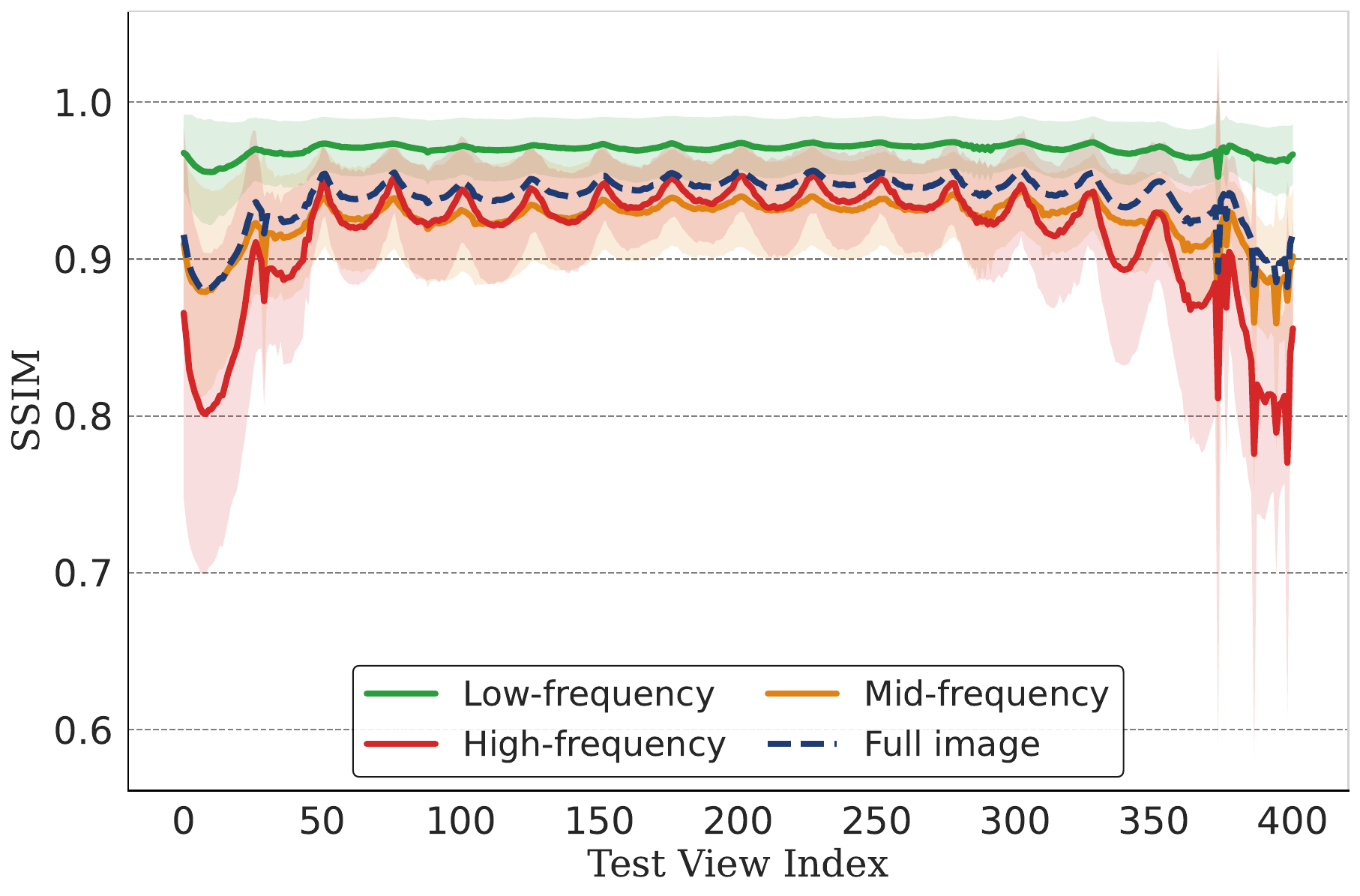}\caption{25\,cm, SSIM}\end{subfigure}\hspace{0.04\textwidth}
  \begin{subfigure}{0.38\textwidth}\includegraphics[width=\linewidth]{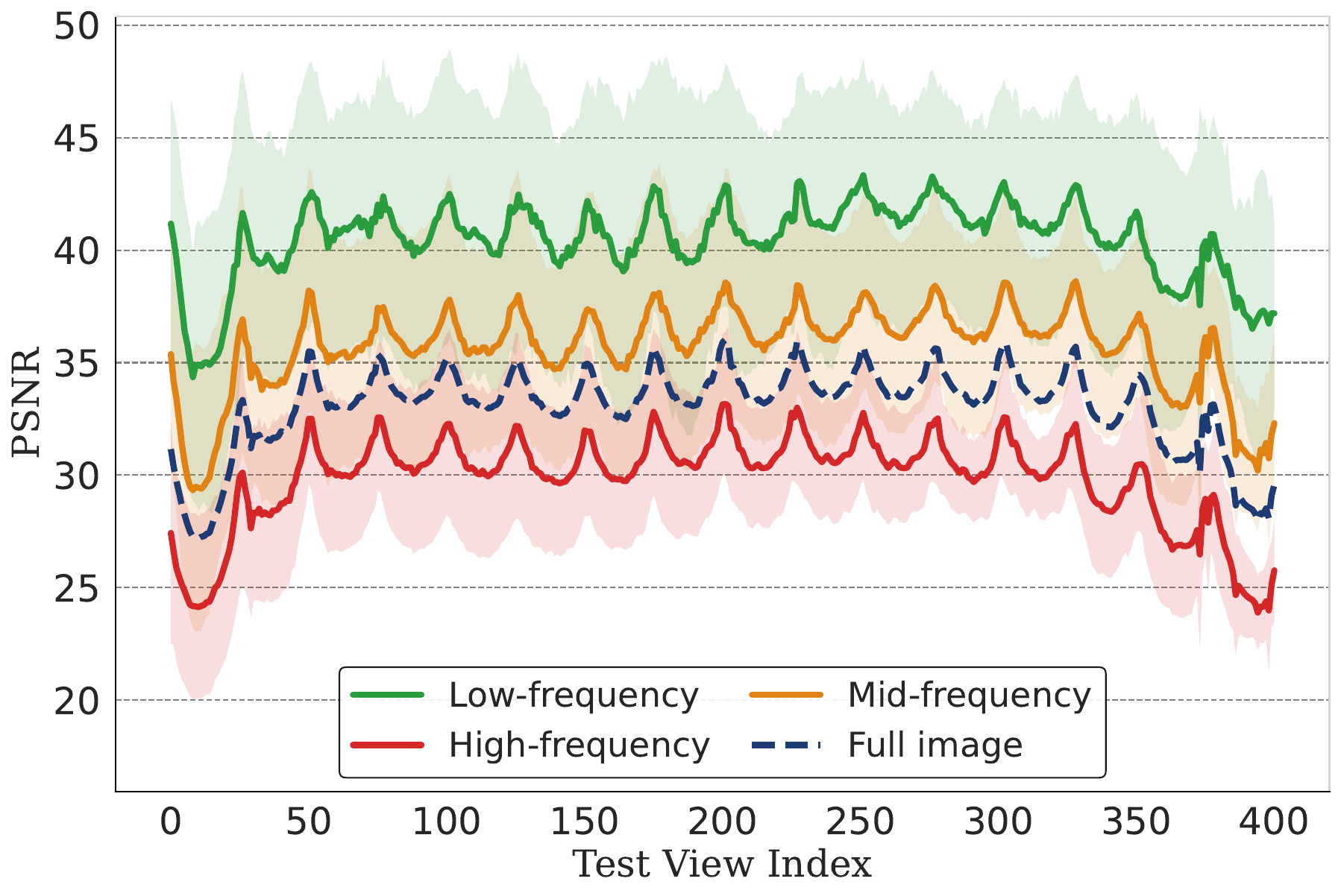}\caption{25\,cm, PSNR}\end{subfigure}\\[2pt]
  \begin{subfigure}{0.38\textwidth}\includegraphics[width=\linewidth]{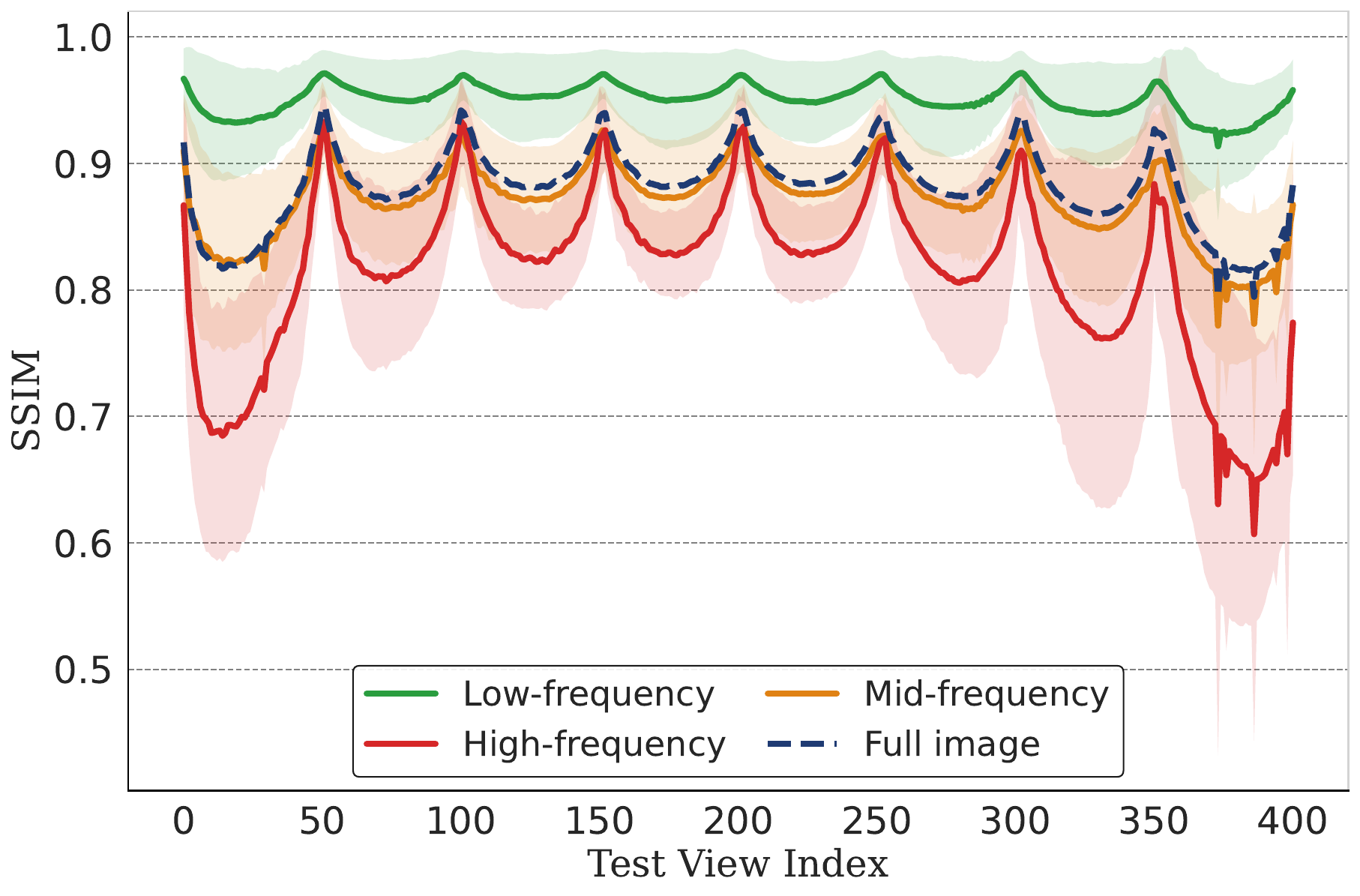}\caption{50\,cm, SSIM}\end{subfigure}\hspace{0.04\textwidth}
  \begin{subfigure}{0.38\textwidth}\includegraphics[width=\linewidth]{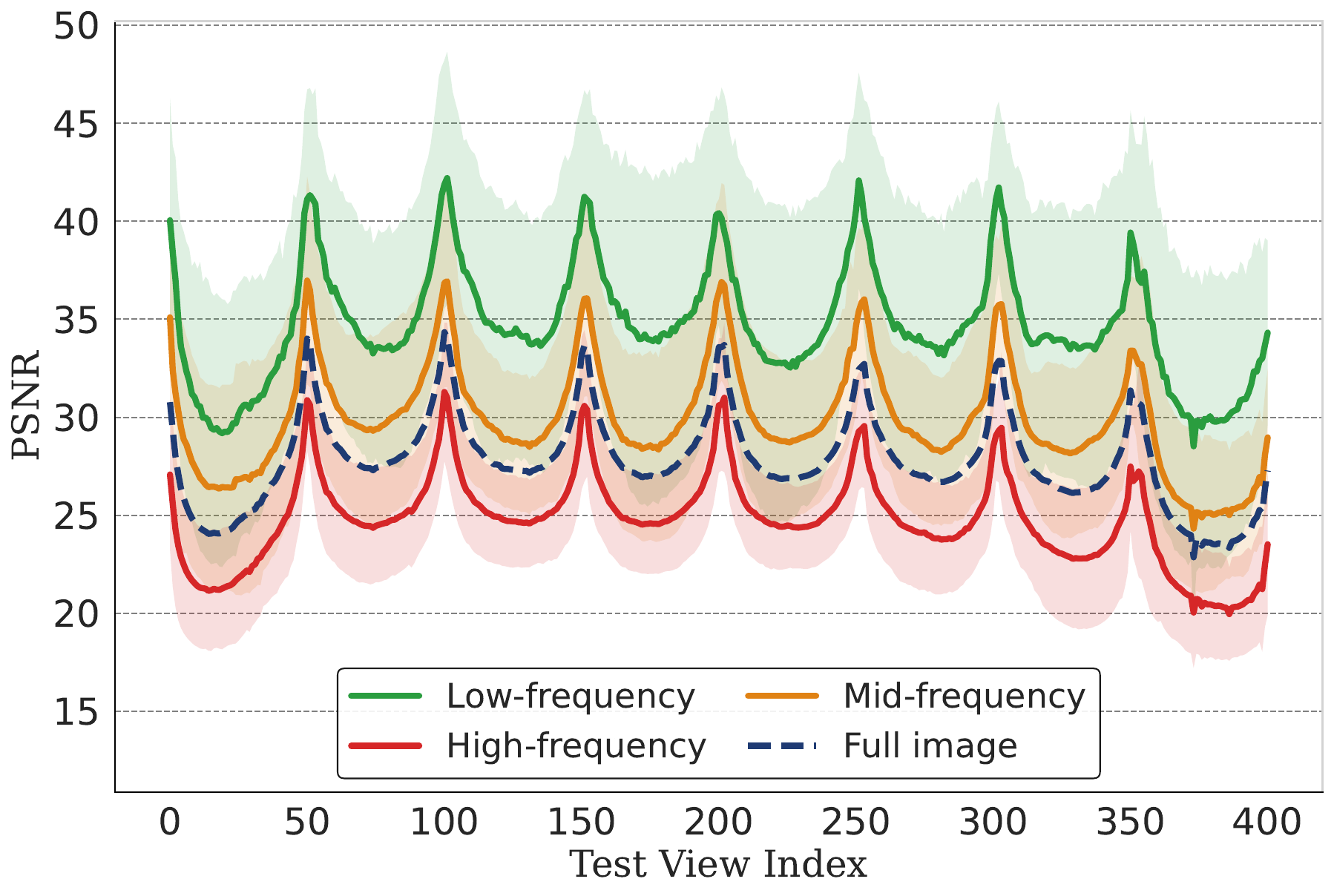}\caption{50\,cm, PSNR}\end{subfigure}\\[2pt]
  \begin{subfigure}{0.38\textwidth}\includegraphics[width=\linewidth]{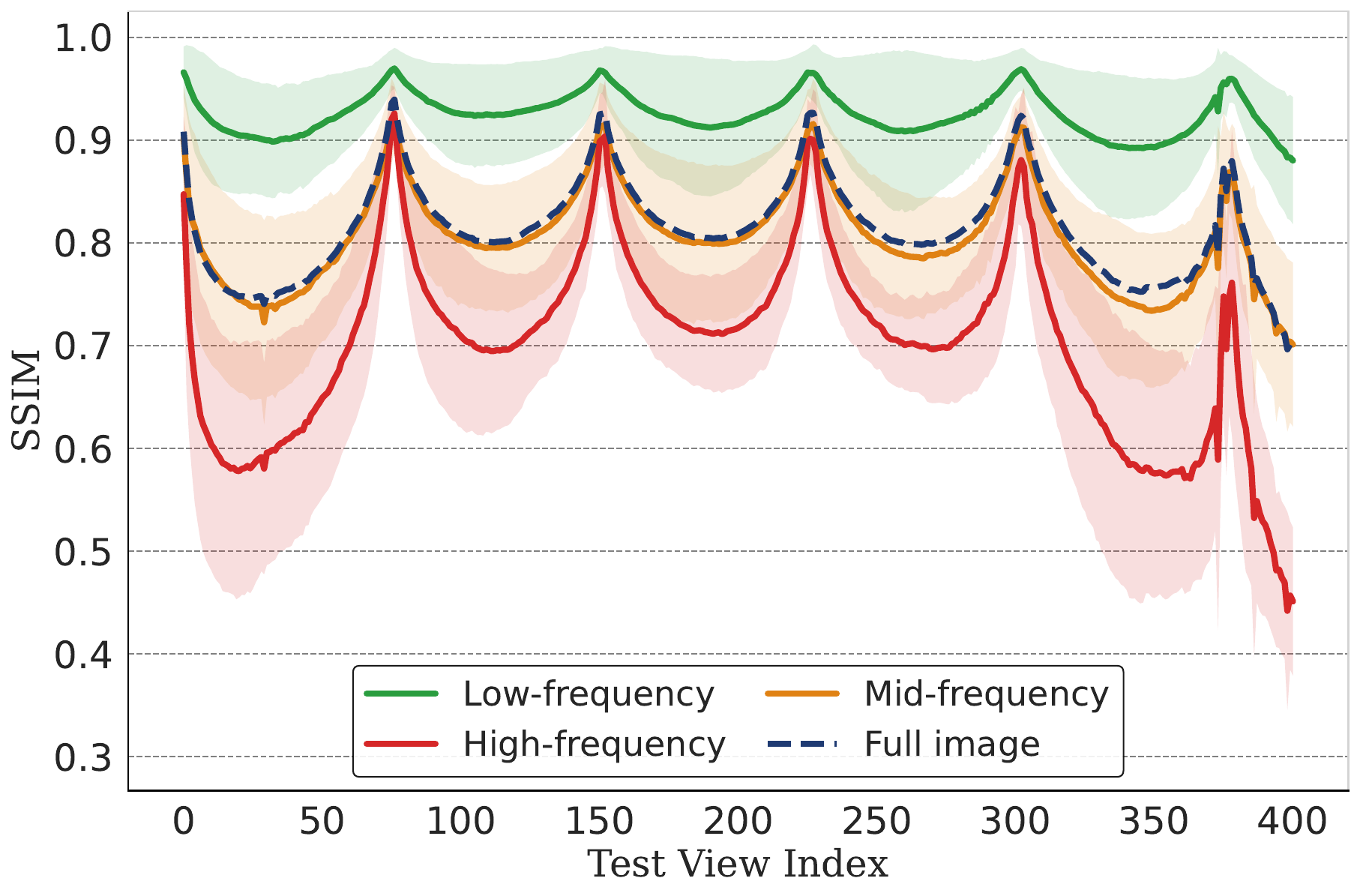}\caption{75\,cm, SSIM}\end{subfigure}\hspace{0.04\textwidth}
  \begin{subfigure}{0.38\textwidth}\includegraphics[width=\linewidth]{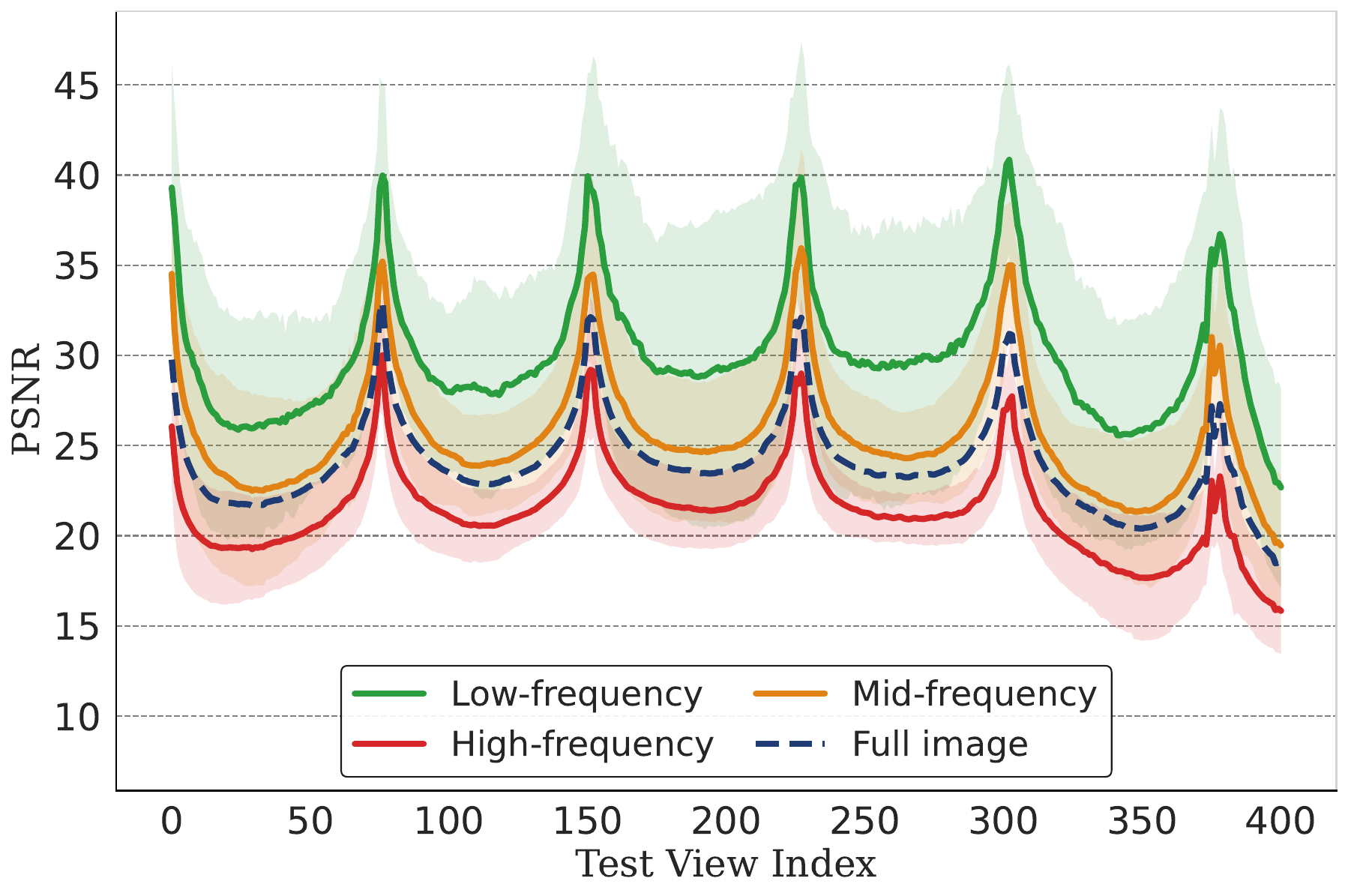}\caption{75\,cm, PSNR}\end{subfigure}\\[2pt]
  \begin{subfigure}{0.38\textwidth}\includegraphics[width=\linewidth]{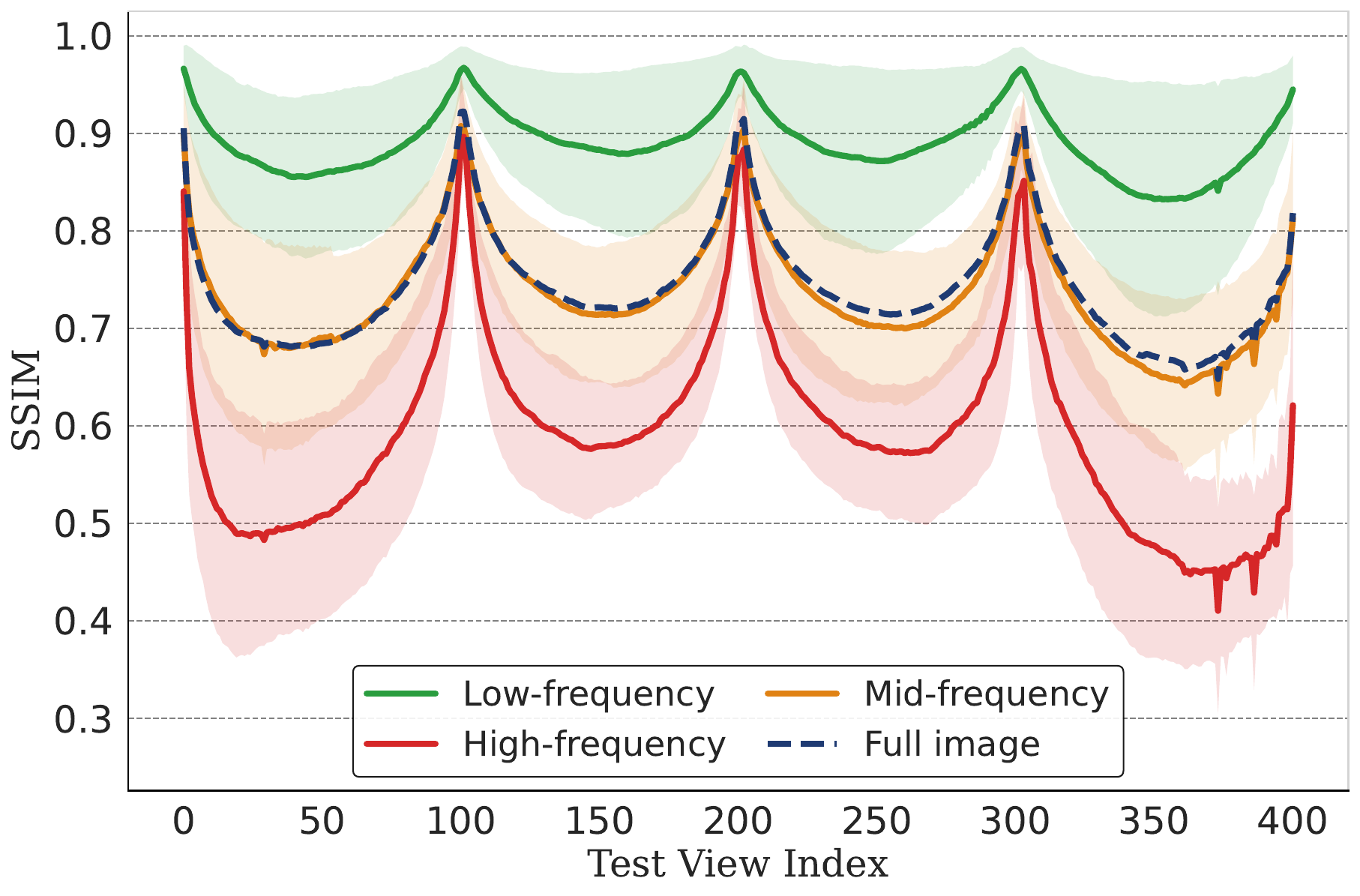}\caption{100\,cm, SSIM}\end{subfigure}\hspace{0.04\textwidth}
  \begin{subfigure}{0.38\textwidth}\includegraphics[width=\linewidth]{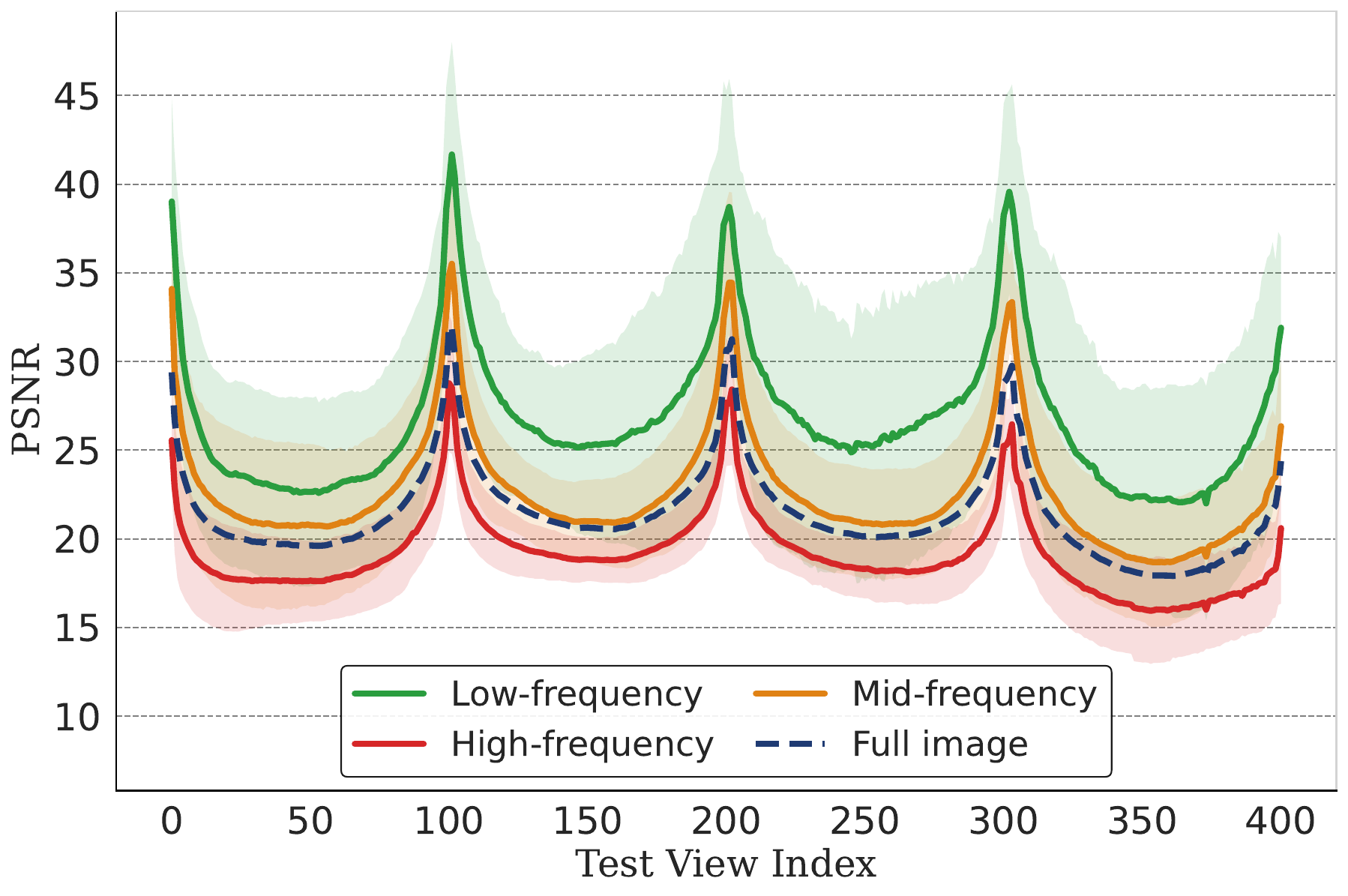}\caption{100\,cm, PSNR}\end{subfigure}
  \caption{\textbf{Frequency-dependent degradation between training viewpoints.} Extended results for Figure~\ref{fig:frequency-50cm}. We evaluate COLMAP-initialized 3DGS along a densely sampled test sequence at training-camera spacings of 25, 50, 75, and 100\,cm. Each row reports SSIM (left) and PSNR (right) for low-, mid-, and high-frequency regions, alongside full-image scores. High-frequency regions exhibit the largest quality drops between training viewpoints, with stronger degradation at wider camera spacings. Full-image scores obscure the greater vulnerability of fine detail. Panel (c) corresponds to the 50\,cm SSIM analysis in the main paper.}
  \label{fig:frequency-spacing-profiles}
\end{figure*}

\begin{figure*}[!tp]
    \centering
    \textbf{Example 1}\\[2pt]
    \includegraphics[width=0.80\textwidth]{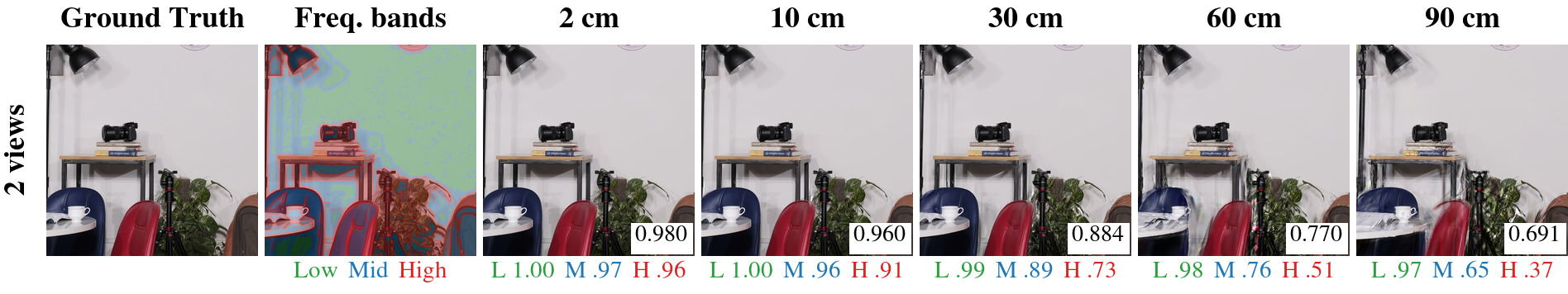}\\[2pt]
    \includegraphics[width=0.80\textwidth]{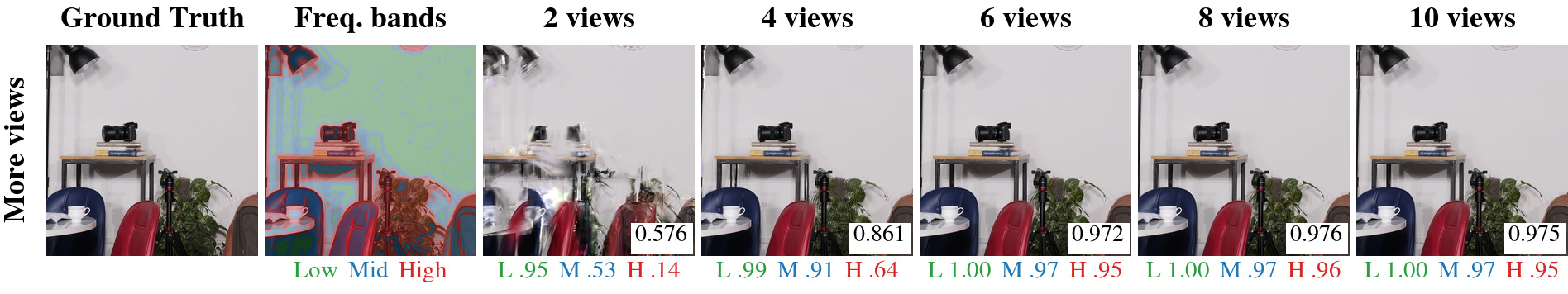}

    \vspace{0.3cm}

    \textbf{Example 2}\\[2pt]
    \includegraphics[width=0.80\textwidth]{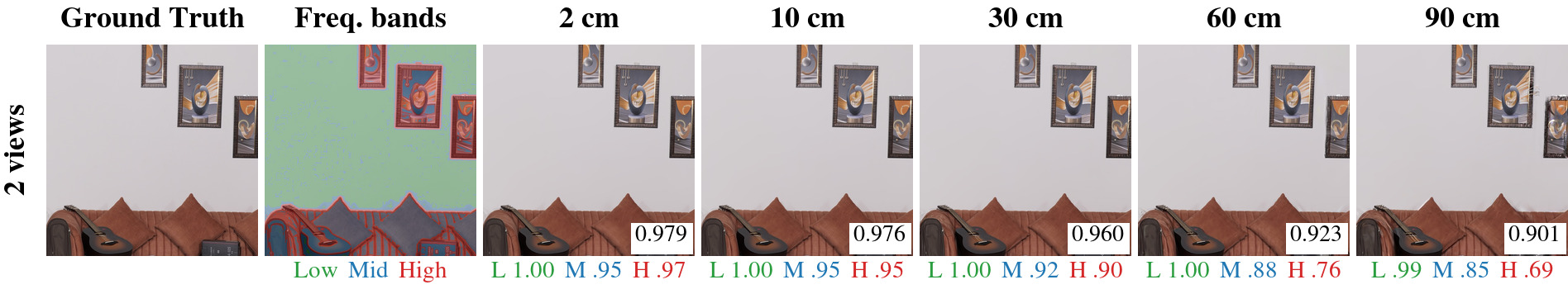}\\[2pt]
    \includegraphics[width=0.80\textwidth]{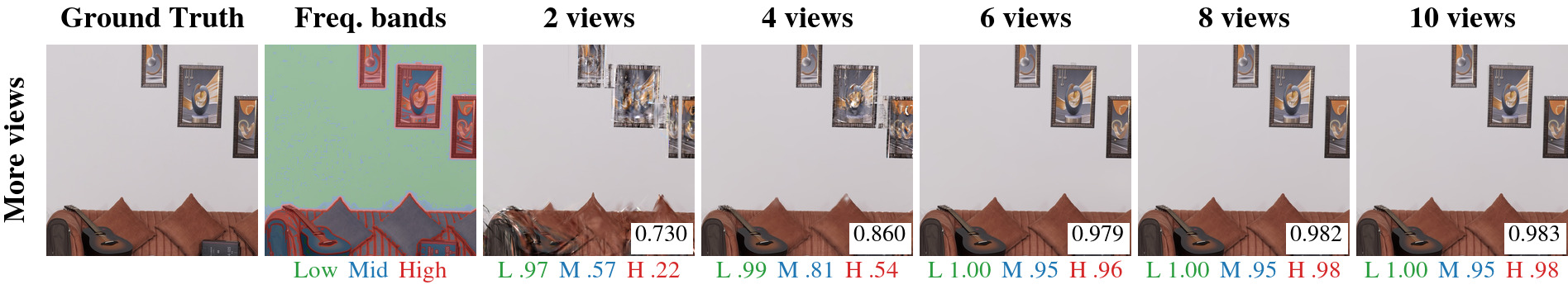}
    \caption{\textbf{Qualitative examples of frequency-dependent reconstruction quality.} Two Studio examples accompany Figure~\ref{fig:view-count-frequency}. For each example, the upper row increases the separation between two training views, and the lower row increases the number of training views while fixing the nearest pair. Ground-truth pixels are grouped by local contrast into low- (green), mid- (blue), and high-frequency (red) regions using the same thresholds as the quantitative analysis. Fine structures, including foliage, frames, and small objects, deteriorate as separation increases and improve substantially with additional observations. Insets report full-image SSIM, and L/M/H report SSIM within each frequency region.}
    \label{fig:view-count-frequency-qualitative}
\end{figure*}

\begin{figure*}[!tp]
    \centering
    \includegraphics[width=0.40\textwidth]{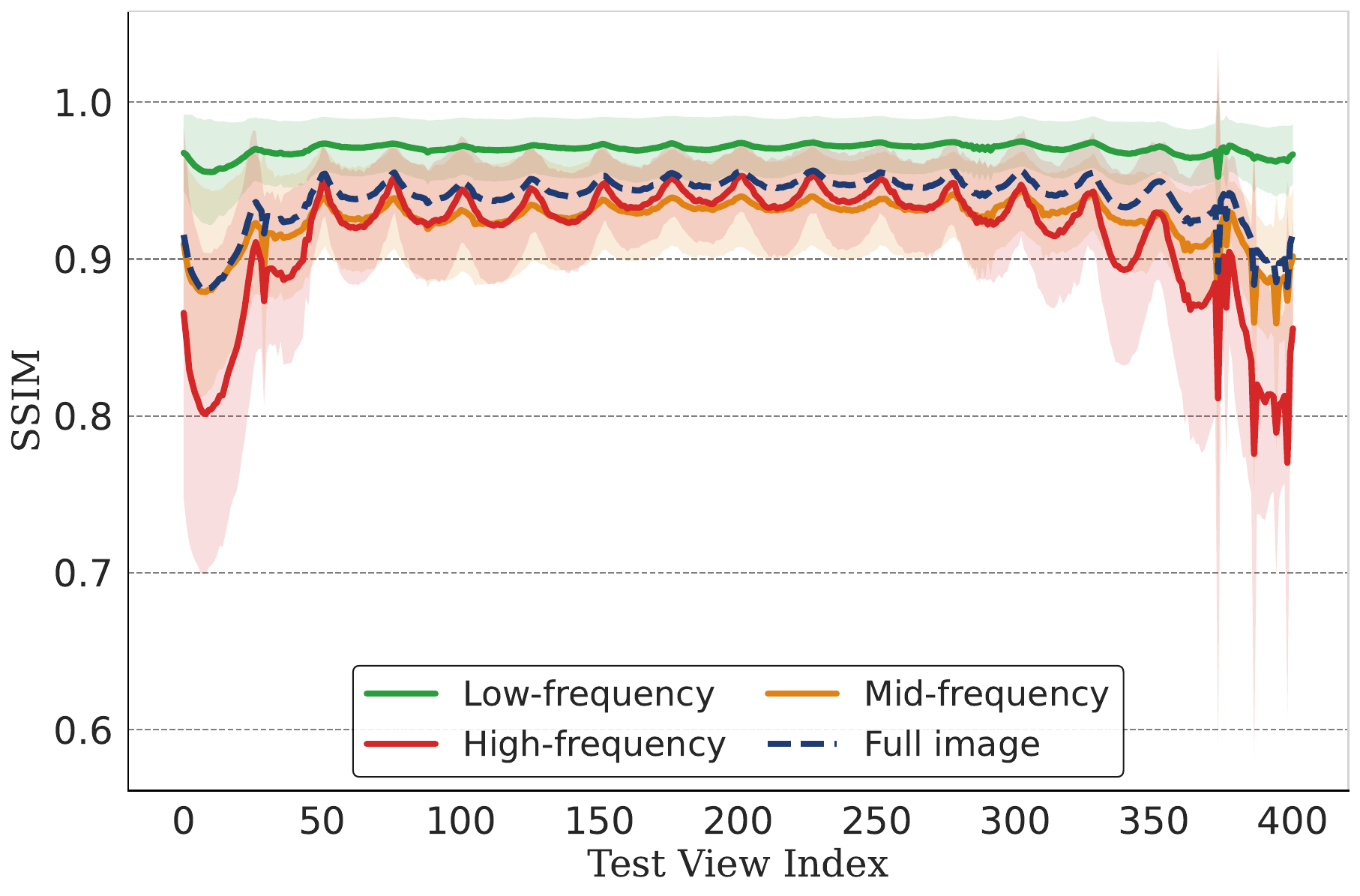}
    \hspace{0.04\textwidth}
    \includegraphics[width=0.40\textwidth]{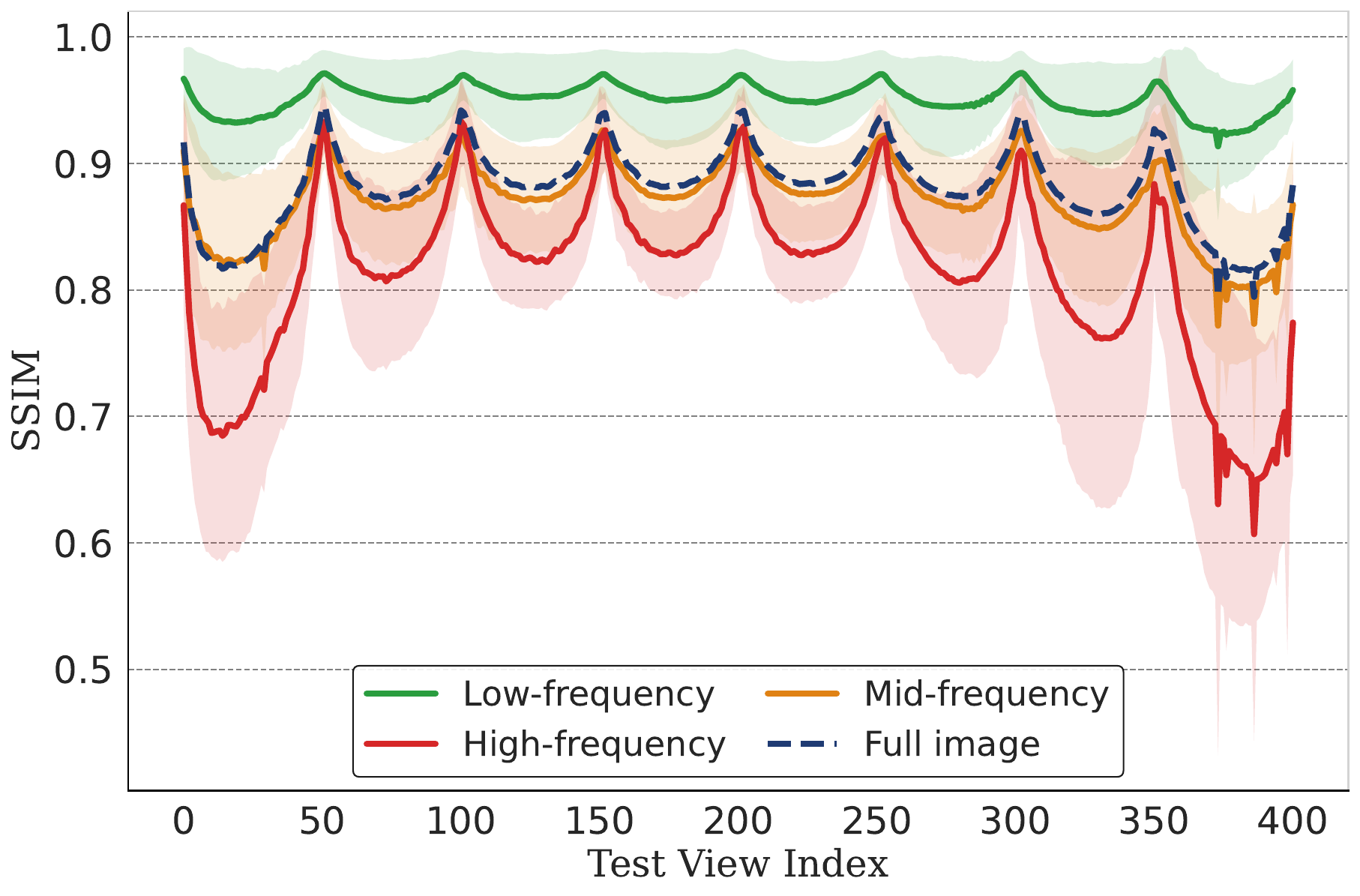}

    \vspace{0.15cm}

    \includegraphics[width=0.40\textwidth]{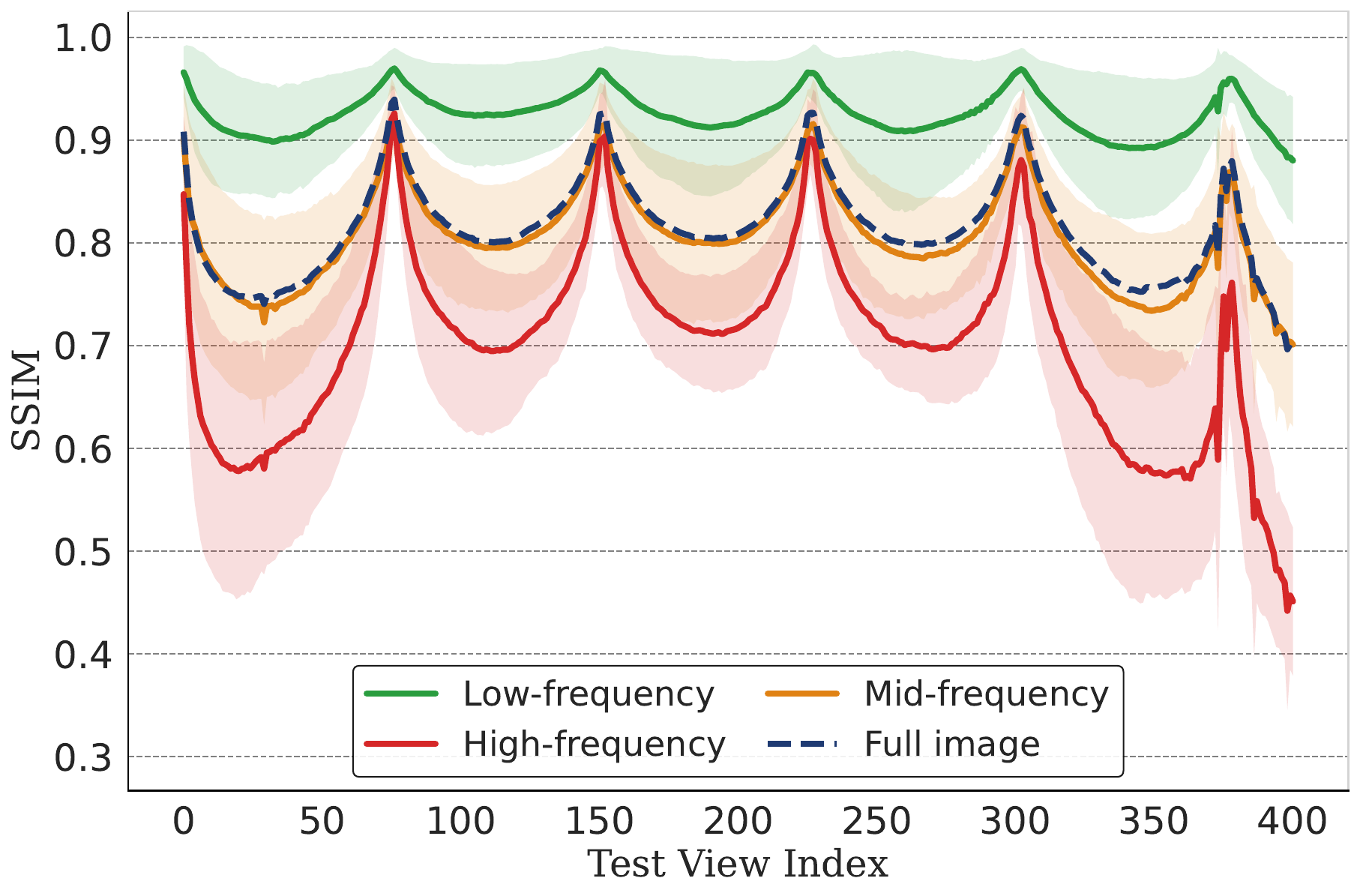}
    \hspace{0.04\textwidth}
    \includegraphics[width=0.40\textwidth]{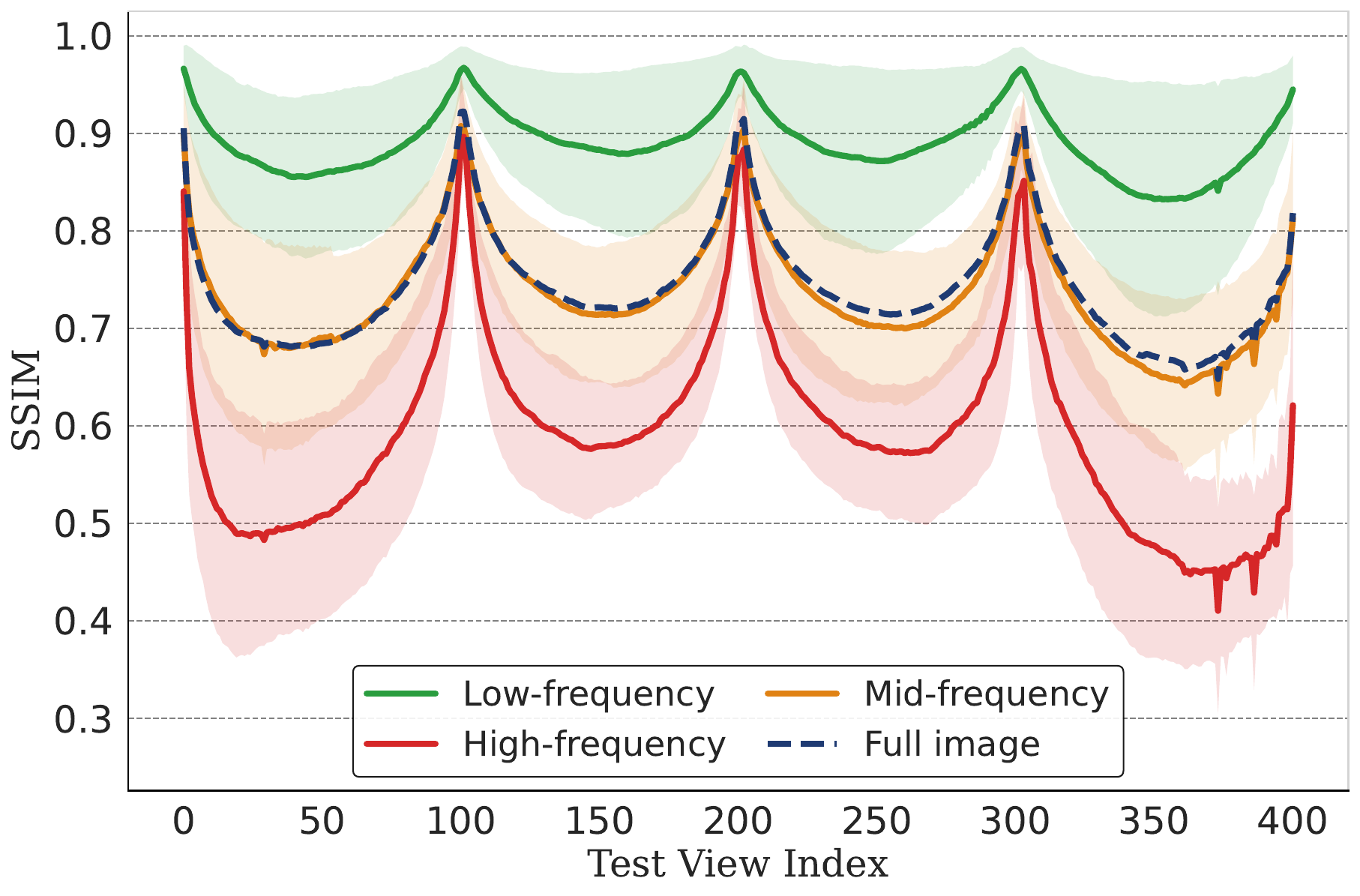}

    \caption{\textbf{High-frequency regions exhibit deeper quality valleys at wider camera spacings.} Extended SSIM analysis for Figure~\ref{fig:frequency-50cm}. We evaluate COLMAP-initialized 3DGS along the densely sampled test line near depth \(Z_0\), averaging per-view scores across scenes. Panels show training-camera spacings of 25\,cm (top left), 50\,cm (top right), 75\,cm (bottom left), and 100\,cm (bottom right). Low-frequency regions remain comparatively stable, whereas high-frequency regions show increasingly pronounced degradation between training viewpoints. Dashed curves report full-image SSIM. These are the SSIM panels of Figure~\ref{fig:frequency-spacing-profiles}, shown at a larger size.}
\label{fig:frequency-spacing-ssim}
\end{figure*}

\begin{figure*}[!tp]
    \centering
    \textbf{Example 1}\\[2pt]
    \includegraphics[width=0.66\textwidth]{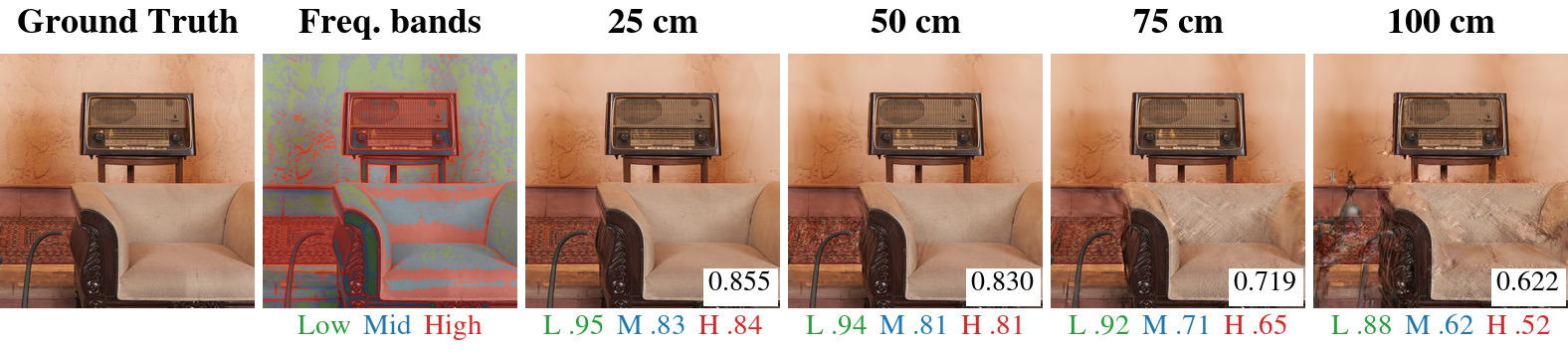}

    \vspace{0.25cm}

    \textbf{Example 2}\\[2pt]
    \includegraphics[width=0.66\textwidth]{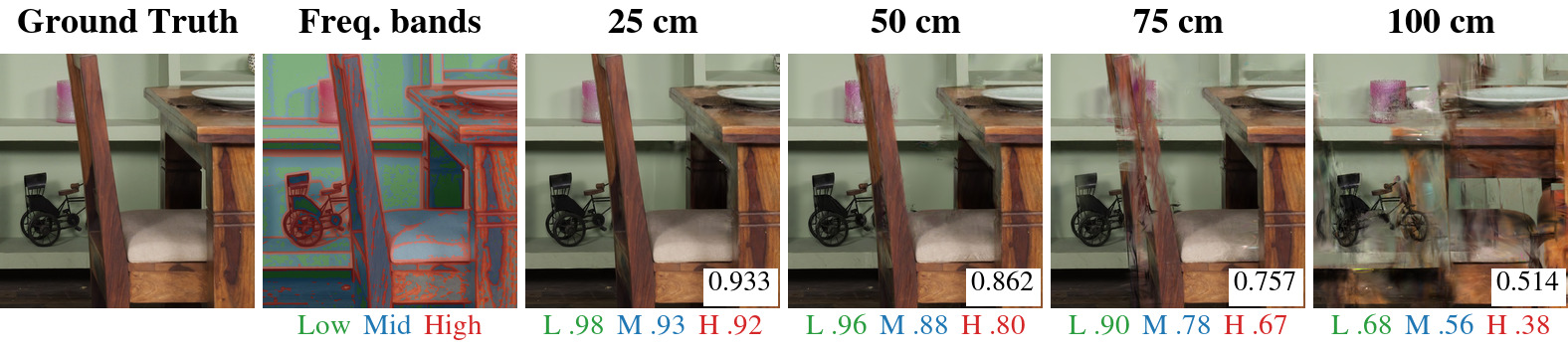}

    \vspace{0.25cm}

    \textbf{Example 3}\\[2pt]
    \includegraphics[width=0.66\textwidth]{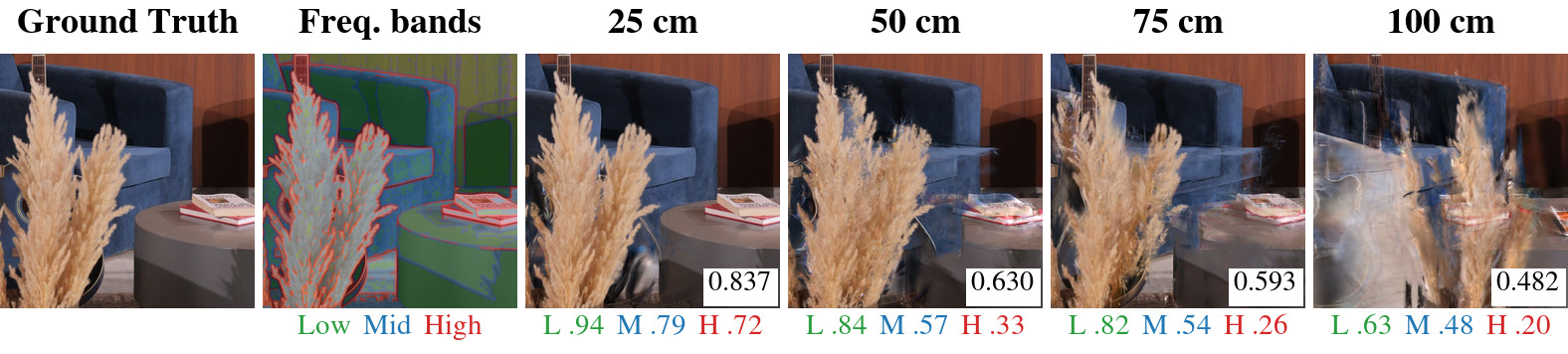}
    \caption{\textbf{Wider camera spacing disproportionately degrades fine scene detail.} Qualitative examples accompanying Figures~\ref{fig:frequency-spacing-profiles} and~\ref{fig:frequency-spacing-ssim}, showing Arched Hall, Kitchen, and Salon. Each row holds the target viewpoint fixed and compares 3DGS reconstructions trained at camera spacings of $25$, $50$, $75$, and $100$\,cm. Ground-truth pixels are grouped by local contrast into low- (green), mid- (blue), and high-frequency (red) regions. Increasing spacing progressively damages structures such as the radio and upholstery, chair and toy rickshaw, and pampas grass. Insets report full-image SSIM, and L/M/H report SSIM within each frequency region.}
\label{fig:frequency-spacing-qualitative}
\end{figure*}

\subsection{Fixed view count, increasing baseline}
\label{sec:appendix-view-count-separation}

\paragraph{Experimental setup.}
We extend the two-view experiment in Sec.~\ref{sec:analysis-sampling} and Figure~\ref{fig:view-count}a. A fixed target viewpoint is symmetrically bracketed by two training cameras on a densely sampled horizontal sequence. We increase their separation from $2$ to $90$\,cm, so the distance from the target to each training camera increases from $1$ to $45$\,cm. Every configuration uses exactly two training images and is evaluated at the same target viewpoint. %

\paragraph{Quantitative and qualitative results.}
Figure~\ref{fig:view-count-separation-metrics} extends the main-paper comparison with SSIM, PSNR, and LPIPS. Across these metrics, reconstruction generally deteriorates as separation increases, with different responses across methods. Figure~\ref{fig:view-count-separation-qualitative} illustrates these differences using the same target-view crop in Niche Room. NeRF loses substantial chair structure from approximately $10$\,cm onward, while DS-NeRF exhibits increasing fragmentation. The improved 3DGS and AD-GS configurations retain structure over a wider range, but also deteriorate at larger separations: 3DGS fragments the chair back, whereas AD-GS smooths away detail. %

\paragraph{Dependence on method configuration.}
Figure~\ref{fig:view-count-configuration-comparison} and~\ref{fig:view-count-configuration-qualitative} compare the original and improved configurations under the same two-view protocol. Original configurations use COLMAP initialization, while improved configurations use RoMa for 3DGS and AD-GS and DSM for DS-NeRF. At small separations, improved initialization substantially reduces the ghosting and fragmented geometry visible in the original Gaussian configurations. As separation grows, the improved configurations also deteriorate. Consequently, the observed response to camera separation reflects both the available observations and the reconstruction pipeline, and it should not be interpreted as an intrinsic sampling limit determined by view count alone.

\subsection{Fixed nearest views, increasing view count}
\label{sec:appendix-view-count-additional}

\paragraph{Experimental setup.}
We extend the second experiment in Sec.~\ref{sec:analysis-sampling} and Figure~\ref{fig:view-count}b. Starting with two training cameras positioned $5$\,cm on either side of a fixed target viewpoint, we add symmetric pairs outward at $1$\,cm increments. The resulting configurations contain two, four, six, eight, and ten training views, with total camera spans of $10$, $12$, $14$, $16$, and $18$\,cm, respectively. The target viewpoint and nearest training pair remain unchanged throughout.

\paragraph{Additional observations and optimization.}
The added views are close to existing observations and provide highly overlapping scene coverage, limiting the new scene content available for reconstructing the target. Nevertheless, they supply additional photometric constraints that can help optimization find a reconstruction consistent across viewpoints. Figure~\ref{fig:view-count-additional-views-metrics} reports SSIM, PSNR, and LPIPS for this experiment. NeRF benefits substantially from the first additional observations, followed by smaller gains. DS-NeRF changes comparatively little, while 3DGS and AD-GS improve more gradually. These results are consistent with additional observations helping optimization even when their contribution to scene coverage is limited. %

\paragraph{Qualitative results.}
Figure~\ref{fig:view-count-additional-views-qualitative} shows the same target-view crop in Staircase Lounge as the training set grows. With two views, NeRF exhibits severe artifacts, 3DGS duplicates the pillow, and AD-GS smooths its texture. Additional observations progressively reduce these errors and improve structural consistency and detail. The improvements differ across methods, illustrating that the benefit of additional views depends on how the reconstruction pipeline uses their constraints.

\subsection{Quality between captured viewpoints}
\label{sec:appendix-analysis-scalloping}

We extend the continuous-viewpoint analysis in Sec.~\ref{sec:analysis-sampling} and Figure~\ref{fig:analysis-scalloping}. We train 3DGS, AD-GS, and DropGaussian using camera spacings of $25$, $50$, and $100$\,cm and evaluate them along the same densely sampled horizontal test segment near depth \(Z_0\). Test images are sampled every $1$\,cm. Training-camera positions define the reference locations for distinguishing reconstruction near observations from synthesis between them.

\paragraph{Spatial variation across evaluation metrics.}
Figure~\ref{fig:analysis-scalloping-metrics} reports per-view SSIM, PSNR, and LPIPS averaged across scenes. SSIM and PSNR generally peak near training-camera positions and decline between them, while LPIPS exhibits corresponding increases in perceptual error. These variations become more pronounced at wider camera spacings. Figures~\ref{fig:pv100_staircase_lounge}--\ref{fig:pv100_auditorium} provide the SSIM profiles alongside the per-scene quantitative summaries.
A single average score does not describe where failures occur along a walkthrough, and evaluation concentrated near training viewpoints can understate their severity.

\paragraph{Qualitative differences between peaks and valleys.}
Figures~\ref{fig:analysis-scalloping-studio}, \ref{fig:analysis-scalloping-piano-lounge}, and~\ref{fig:analysis-scalloping-auditorium} compare training-aligned positions with positions midway between adjacent training cameras. At $25$\,cm spacing, reconstruction is comparatively consistent across these positions. At $100$\,cm, training-aligned views can remain accurate while intervening views exhibit substantial degradation. In Studio, chair legs and table supports fragment into floaters. In Piano Lounge, the cabinet and surrounding wall exhibit streaking, speckle, and smoothing. In Auditorium, nearby steps and seat boundaries become fragmented or blurred.

\paragraph{Method rankings depend on viewpoint.}
The qualitative comparisons also reveal a tradeoff between detail preservation and artifact suppression. In the displayed examples, 3DGS and DropGaussian often preserve sharper detail near training viewpoints, while AD-GS achieves higher SSIM between widely separated views by reducing some artifacts, sometimes at the cost of smoothing. Thus, the method preferred near a captured viewpoint need not be preferred along the intervening segment. Continuous evaluation exposes these differences and connects aggregate performance to the visual failures encountered during a walkthrough.

\subsection{Frequency-dependent reconstruction quality}
\label{sec:appendix-analysis-frequency}

\paragraph{Analysis protocol.}
We extend the frequency-region analysis in Sec.~\ref{sec:analysis-sampling} and Figure~\ref{fig:frequency-50cm}. Ground-truth pixels are grouped by local contrast into low-, mid-, and high-frequency regions. For each pixel, we compute the local standard deviation of the ground-truth image within a $11\times11$ Gaussian window ($\sigma=1.5$), averaged over the three color channels. We then bin pixels based on their standard deviation into three bins, corresponding to low-, mid-, and high-frequencies. In particular, we obtain thresholds $\tau_1$ and $\tau_2$, such that $\sigma<\tau_1$ corresponds to low-frequencies, $\tau_1\leq\sigma\leq\tau_2$ corresponds to mid-frequencies and $\sigma>\tau_2$ corresponds to high-frequencies. The thresholds are obtained by looking at all the standard deviations across the entire population of images in a scene and choosing the 33rd and 67th percentiles. The SSIM and PNSR are averaged over pixels belonging to the respective frequency bands. These groups help characterize local image detail instead of a global Fourier decomposition. We evaluate reconstruction within each group and compare the resulting scores with full-image scores. For each target image, the same ground-truth grouping is used across the compared reconstructions.

\paragraph{Fixed-target experiments.}
Figure~\ref{fig:view-count-frequency} reports frequency-region SSIM for the two experiments in Figure~\ref{fig:view-count}. With two training views, increasing camera separation disproportionately reduces quality in high-frequency regions. When the nearest pair remains fixed and additional views are introduced, these regions also receive the largest improvement. Low-frequency regions start at higher quality and change comparatively little. The Studio examples in Figure~\ref{fig:view-count-frequency-qualitative} illustrate these trends: small objects, frames, and foliage lose structure and detail as separation increases, while additional nearby observations substantially improve their reconstruction.

\paragraph{Quality along continuous test sequences.}
Figure~\ref{fig:frequency-spacing-profiles} extends the main-paper result to SSIM and PSNR at training-camera spacings of $25$, $50$, $75$, and $100$\,cm. Figure~\ref{fig:frequency-spacing-ssim} presents the corresponding SSIM profiles together. High-frequency regions exhibit more pronounced quality valleys between training viewpoints, particularly at wider spacings, while low-frequency regions remain comparatively stable. Full-image scores combine these different responses and therefore understate the degradation concentrated in fine-detail regions.

\paragraph{Qualitative evidence.}
Figure~\ref{fig:frequency-spacing-qualitative} shows fixed target views from Arched Hall, Kitchen, and Salon reconstructed at increasing camera spacings. The radio and upholstery, chair and toy rickshaw, and pampas grass progressively lose detail or develop fragmented geometry. These examples connect the frequency-region scores to visible reconstruction failures. Together, the results show that the effect of sparse observations depends on scene content as well as camera separation and viewpoint.

\paragraph{Summary.} The extended results support three conclusions from Sec.~\ref{sec:analysis-sampling}. {\bf First}, equal view counts can yield substantially different reconstruction quality when camera separation changes. {\bf Second}, additional nearby observations can improve reconstruction despite highly overlapping scene coverage. {\bf Third}, quality varies along a walkthrough, with fine-detail regions particularly vulnerable between widely spaced training viewpoints. \emph{These findings motivate reporting camera geometry alongside view count and evaluating continuous quality profiles in addition to aggregate scores}.

\begin{figure*}[!tp]
\centering
\includegraphics[width=0.70\textwidth]{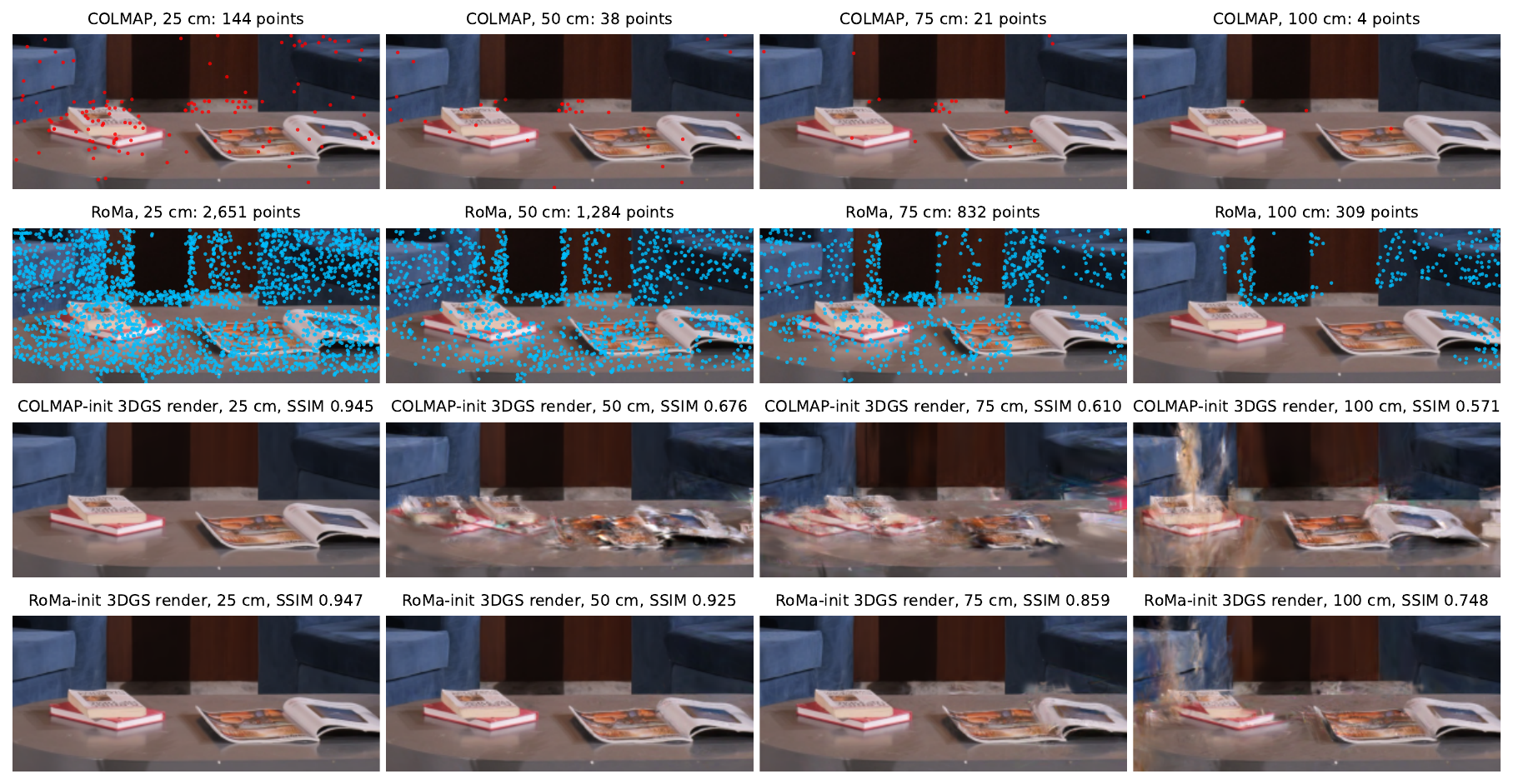}
\caption{\textbf{Initial points and renders in a valley region, COLMAP and RoMa.} One test view of \emph{Salon}, shown for training-camera spacings of 25 to 100\,cm. The view lies between training cameras at all four spacings. We show the region with the table, the books and the magazine. \textbf{Row 1:} COLMAP initial points that project into this region. \textbf{Row 2:} RoMa initial points for the same region, many more at every spacing. \textbf{Row 3:} 3DGS render with COLMAP initialization. From 50\,cm onwards, the books and the magazine are replicated and smeared across the table, and at 100\,cm a large floater also appears. \textbf{Row 4:} 3DGS render with RoMa initialization. The replication is removed at 50\,cm and largely reduced at 75\,cm, while the 100\,cm render still shows artifacts. SSIM is computed on the region shown.}
\label{fig:valley_region}
\end{figure*}

\begin{table}[!ht]
\centering
\small
\setlength{\tabcolsep}{4pt}
\begin{tabular}{@{}lrrrrr@{}}
\toprule
Pattern & 25\,cm & 50\,cm & 75\,cm & 100\,cm & Drop \\
\midrule
Line & 15,915 & 7,416 & 3,768 & 2,233 & 7.1$\times$ \\
Plane & 54,137 & 19,445 & 7,829 & 5,219 & 10.4$\times$ \\
3D grid & 130,524 & 46,655 & 17,356 & 13,292 & 9.8$\times$ \\
\bottomrule
\end{tabular}
\caption{\textbf{COLMAP initial points fall quickly with camera spacing.} Average number of COLMAP points over the nine scenes, for training cameras on a line, on a plane and on a 3D grid. Lines and planes are at depth $Z_0$. The last column is the drop from 25 to 100\,cm.}
\label{tab:init_points}
\end{table}

\subsection{Artifact diagnosis and geometric initialization}
\label{sec:appendix-initialization-diagnosis}

\paragraph{Observed failure patterns.}
We extend the initialization analysis in Sec.~\ref{sec:analysis-priors} by examining regions where reconstruction deteriorates between training viewpoints. A recurring artifact is replicated scene content: an object appears at multiple displaced locations, or its boundaries fragment into floaters. Such errors can remain inconspicuous near training viewpoints but become visible as the evaluation camera moves between them. Figure~\ref{fig:valley_region} compares initial point coverage and rendered results in the same affected region across camera spacings. Such replicated artifacts occur due to the presence of multiple Gaussians modeling the same object at different depths.
This occurs under sparse views, since the model overfits to the few training views by placing Gaussians at incorrect depths that still match the train images/pixels. 
These Gaussians render correctly from the training cameras, but appear displaced in the views between them.

\paragraph{Initial geometry becomes sparser with camera separation.}
Across the nine scenes, increasing spacing from 25 to 100\,cm reduces the average number of COLMAP initialization points from 15,915 to 2,233 for camera lines, from 54,137 to 5,219 for planes, and from 130,524 to 13,292 for volumetric grids. The local example in Figure~\ref{fig:valley_region} exhibits an especially pronounced reduction, from 144 to 4 points. These counts measure the amount of recovered geometry, rather than its accuracy.
The increasing sparsity with increasing camera separation leads to the replication artifacts discussed earlier. In particular, with fewer input images, 3DGS starts from a sparse point cloud and introduces new Gaussians through cloning and splitting during densification. 
Under sparse views, there are fewer constraints on where these new Gaussians need to be placed, and wrongly placed Gaussians can trigger further densification around them. 
This leads to overfitting of 3DGS while increasing its modeling capacity. 
The fewer the initial points, the larger the part of the scene that must be reconstructed through such uncontrolled densification, and the more likely it is to overfit and produce replicated content. 
This motivates examining whether more complete initial coverage can reduce the reconstruction burden placed on subsequent optimization and densification.

\paragraph{Constructing RoMa-based initialization.}
We obtain dense correspondences between neighboring training images using RoMa, retain matches with certainty above 0.5, and triangulate them using the known camera parameters. Each point receives the average color of its two corresponding pixels. We merge near-duplicate points and remove distant outliers relative to the point-cloud median. The resulting point cloud replaces the COLMAP initialization while retaining the same training images and camera configuration.

\paragraph{Effect on reconstruction.}
In the region shown in Figure~\ref{fig:valley_region}, RoMa provides 2,651 initialization points at 25\,cm spacing and 309 at 100\,cm. The resulting renders exhibit less replication and fragmentation than their COLMAP-initialized counterparts, although substantial errors remain at the widest spacing. This comparison supports initialization as a useful intervention. It does not isolate point density from correspondence quality or spatial coverage, all of which change when the initialization pipeline is replaced.

\begin{figure*}[!tp]%
    \centering
    \includegraphics[width=0.48\textwidth]{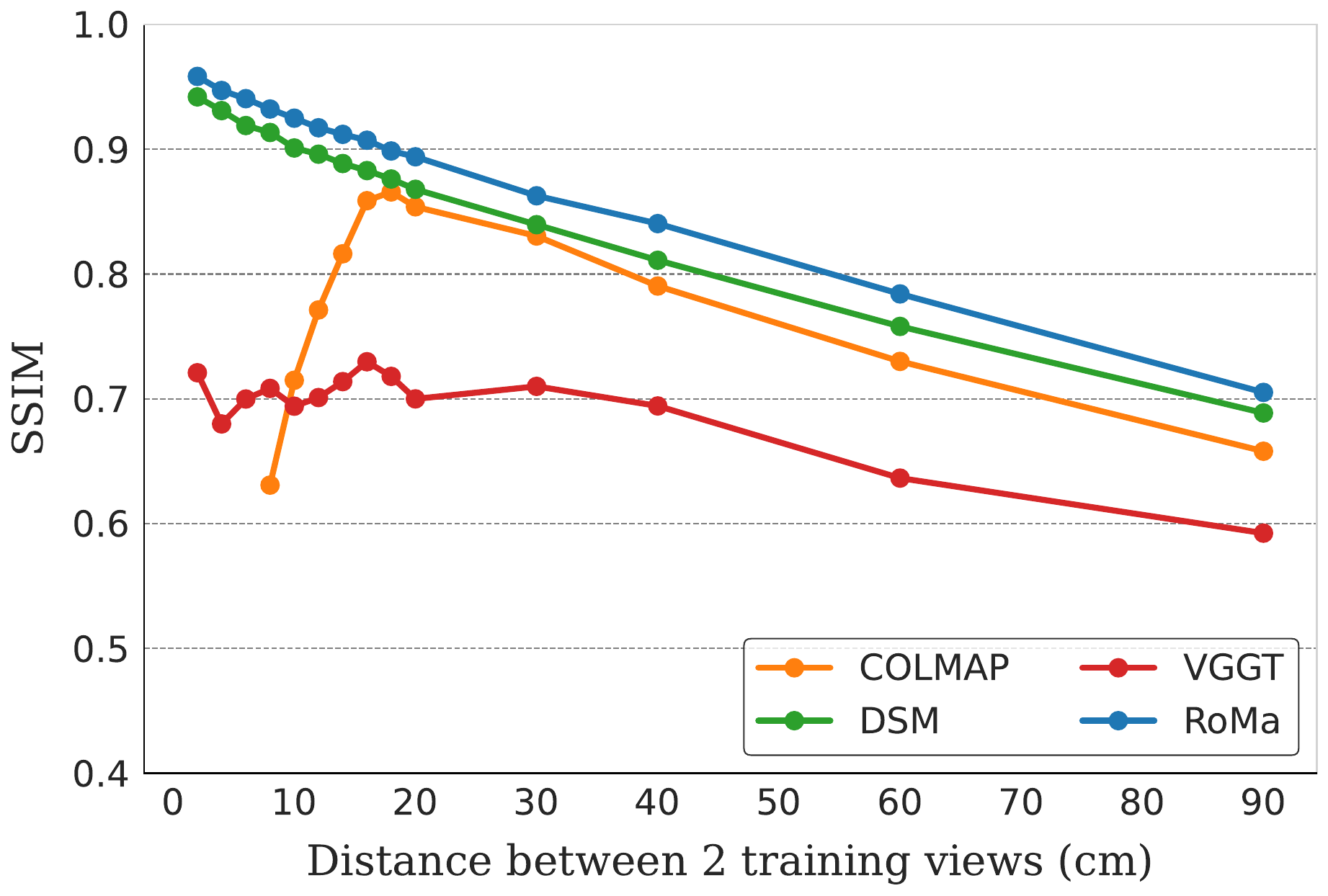}
    \caption{\textbf{Different initializations as the spacing between two cameras increases.} SSIM at the fixed test view of 3DGS with COLMAP, VGGT, DSM and RoMa initial points, averaged over the nine scenes.
    }
    \label{fig:3dgs-different-initializations}
\end{figure*}

\begin{figure*}[!tp]
    \centering
    \includegraphics[width=0.75\textwidth]{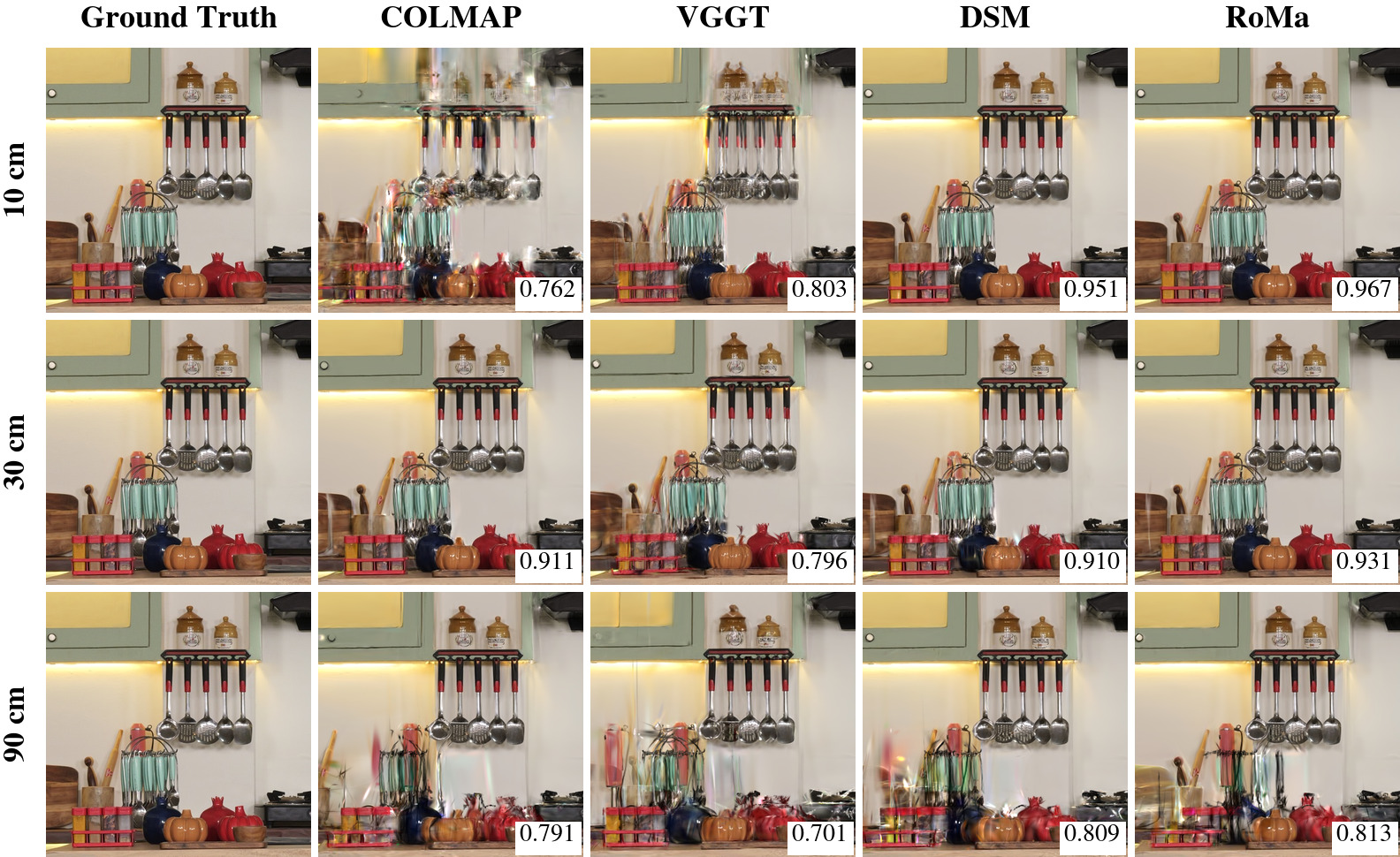}
    \caption{\textbf{Qualitative example for the different initializations of 3DGS in the two-views case} (\emph{Kitchen} scene, fixed test view).
    The same crop at 10, 30, and 90\,cm between the two training views, for COLMAP, VGGT, DSM, and RoMa initialization.
    With closely spaced views COLMAP initialization fails and VGGT ghosts the utensils, while DSM and RoMa stay close to the ground truth. RoMa gives the highest SSIM at every distance, and at 90\,cm all initializations degrade.
    }
    \label{fig:supp_init_effect_roma}
\end{figure*}

\subsection{Geometric priors and initialization}
\label{app:analysis-priors}
While we discussed RoMa intitilization in the previous section, we present a more detailed comparison of different initialization strategies for the two-view experiment set up below. 

\noindent\textbf{COLMAP initialization.}
We use COLMAP~\cite{schoenberger2016sfm} for structure-from-motion-based camera estimation and sparse geometry in the corresponding experiments. At very small baselines, triangulation fails in several configurations, preventing Gaussian training. The reported COLMAP rendering curves describe configurations for which initialization succeeds. Their variation should therefore be read together with the initialization-point counts, rather than interpreted as a complete account of pipeline reliability. The Gaussian setup also modifies hyperparameters to retain large Gaussians, following the sparse-view motivation of FSGS~\cite{zhu2024fsgs}.

\noindent\textbf{Stereo-derived geometry.}
The DSM prior uses hierarchical deep stereo matching~\cite{yang2019hsm}. A calibrated image pair is rectified and passed to the stereo model to estimate disparity. Let $K_L$ be the original left-camera intrinsic matrix, $R_L^{\mathrm{rect}}$ its rectification rotation, and $K'$ the rectified intrinsic matrix. The left-image rectification homography is
\begin{equation}
H_L=K'R_L^{\mathrm{rect}}K_L^{-1},
\end{equation}
with an analogous expression for the right image. For a valid positive disparity $d(u,v)$, rectified focal length $f'$, and baseline $b$, depth is
\begin{equation}
z(u,v)=\frac{f'b}{d(u,v)},\qquad
\mathbf{q}_{\mathrm{rect}}=z(u,v)(K')^{-1}[u,v,1]^\top.
\end{equation}
Using the world-to-camera convention $\mathbf{q}_L=R_L\mathbf{p}+\mathbf{t}_L$, the corresponding world point is
\begin{equation}
\mathbf{p}=R_L^\top\left((R_L^{\mathrm{rect}})^\top
\mathbf{q}_{\mathrm{rect}}-\mathbf{t}_L\right).
\end{equation}
The resulting geometry initializes 3DGS and AD-GS or provides depth supervision for DS-NeRF. For the Gaussian prior comparison, DSM point counts are fixed per scene to that scene's maximum COLMAP count across tested baselines. This is a control on initialization size, not a point-for-point or per-baseline match.

\noindent\textbf{VGGT comparison.}
We also examine VGGT~\cite{wang2025vggt} as an alternative geometric prior. In this experiment, camera poses are estimated by jointly processing training and test images, while the initialization point cloud is generated from training views. Test imagery therefore participates in pose estimation, and this setting must be distinguished from a pipeline restricted to training images throughout. The implementation outputs up to 100,000 points and filters them using depth confidence. When too few points remain, the confidence threshold is relaxed until at least 1,000 valid points are obtained. VGGT supports some small-baseline configurations where COLMAP fails, but the reported examples also exhibit edge misalignment and texture ghosting. DSM yields stronger results in the reported prior comparisons.

Figures~\ref{fig:3dgs-different-initializations} and \ref{fig:supp_init_effect_roma} provide quantitative and qualitative comparisons of different initialization strategies.

\subsection{NeRF parameterization and depth supervision}
\label{app:analysis-ndc}

\begin{figure*}[!tp]
    \centering
    
    \begin{subfigure}{0.32\textwidth}
        \includegraphics[width=\linewidth]{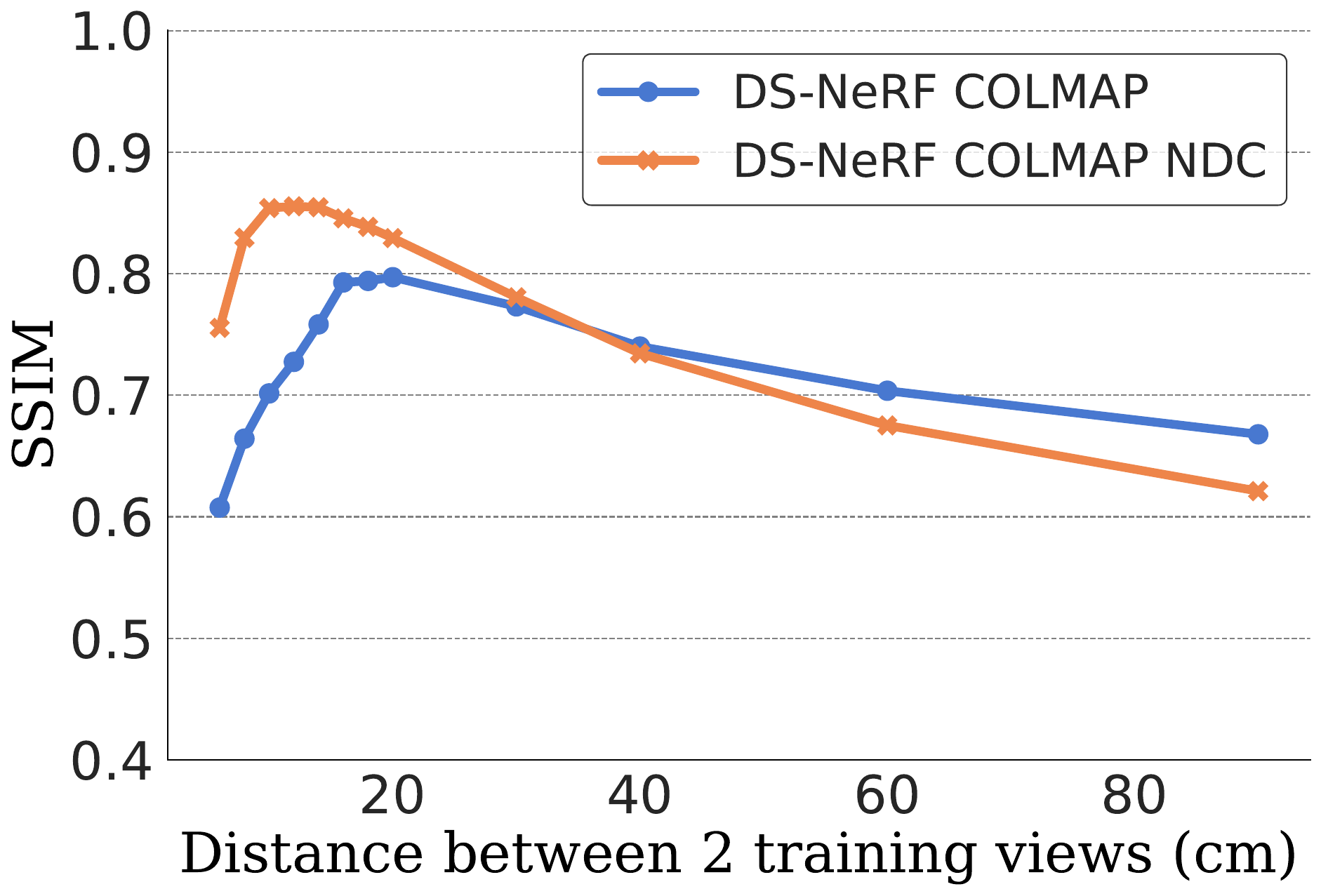}
    \end{subfigure}
    \hfill
    \begin{subfigure}{0.32\textwidth}
        \includegraphics[width=\linewidth]{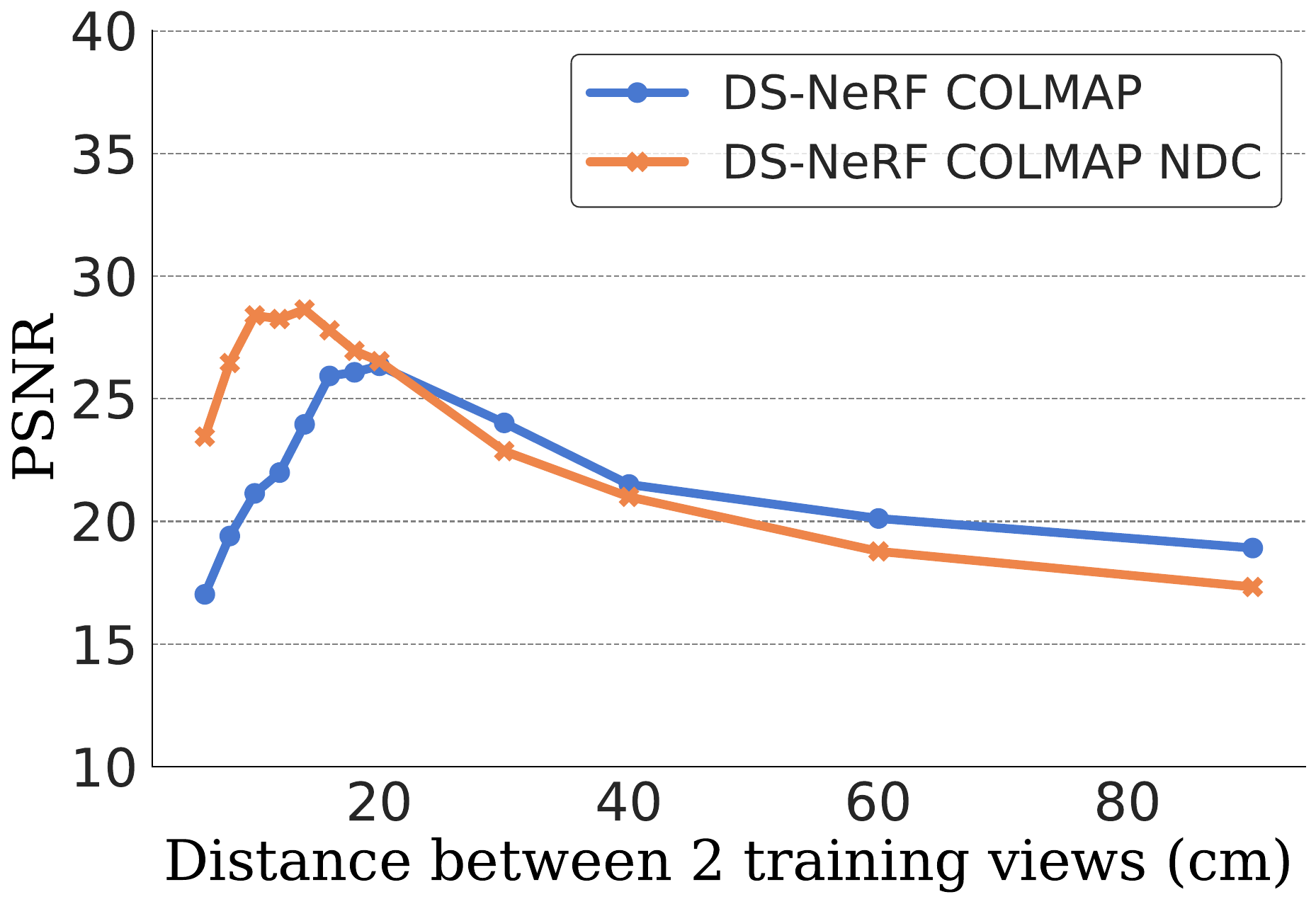}
    \end{subfigure}
     \hfill
    \begin{subfigure}{0.32\textwidth}
        \includegraphics[width=\linewidth]{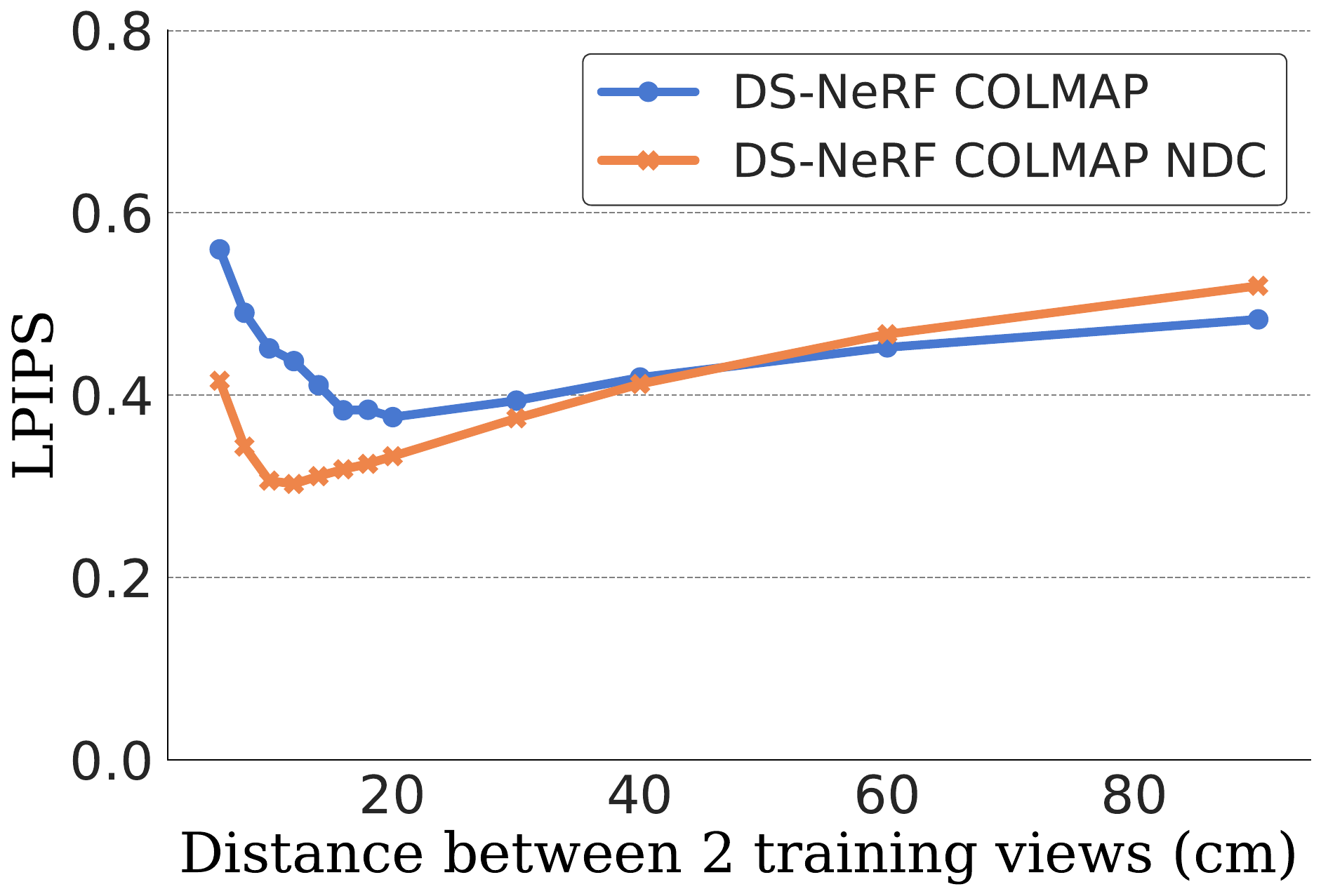}
    \end{subfigure}
    \caption{\textbf{DS-NeRF with and without normalized device coordinates (NDC).} SSIM, PSNR and LPIPS for two training views as the spacing between them increases. Using NDC gives more stable performance than the vanilla DS-NeRF baseline without NDC.}
    \label{fig:supp_expt1_dsnerf_ndc_vs_nondc_c7}
\end{figure*}

\begin{figure*}[!tp]%
    \centering

    \includegraphics[width=0.48\textwidth]{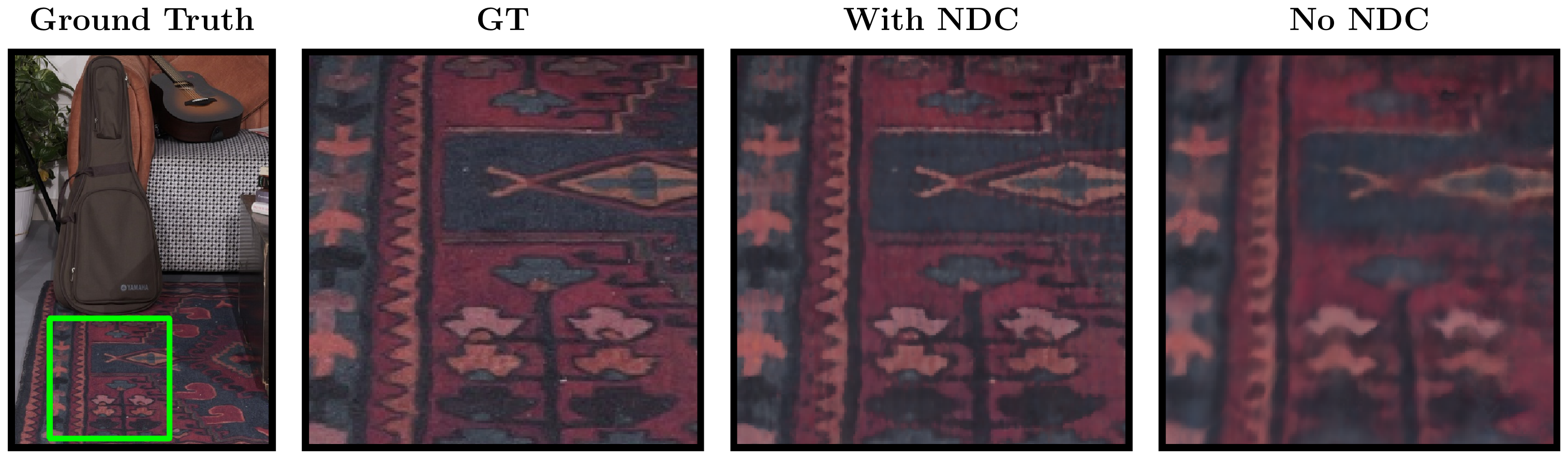}
    \caption{Effect of normalized device coordinates (NDC) in DS-NeRF. Using NDC preserves finer scene details, such as the carpet texture.}

    \label{fig:exp1_dsnerf_ndc_impact_c7}
\end{figure*}

\begin{figure*}[!tp]
    \centering
    
    \begin{subfigure}{0.32\textwidth}
        \includegraphics[width=\linewidth]{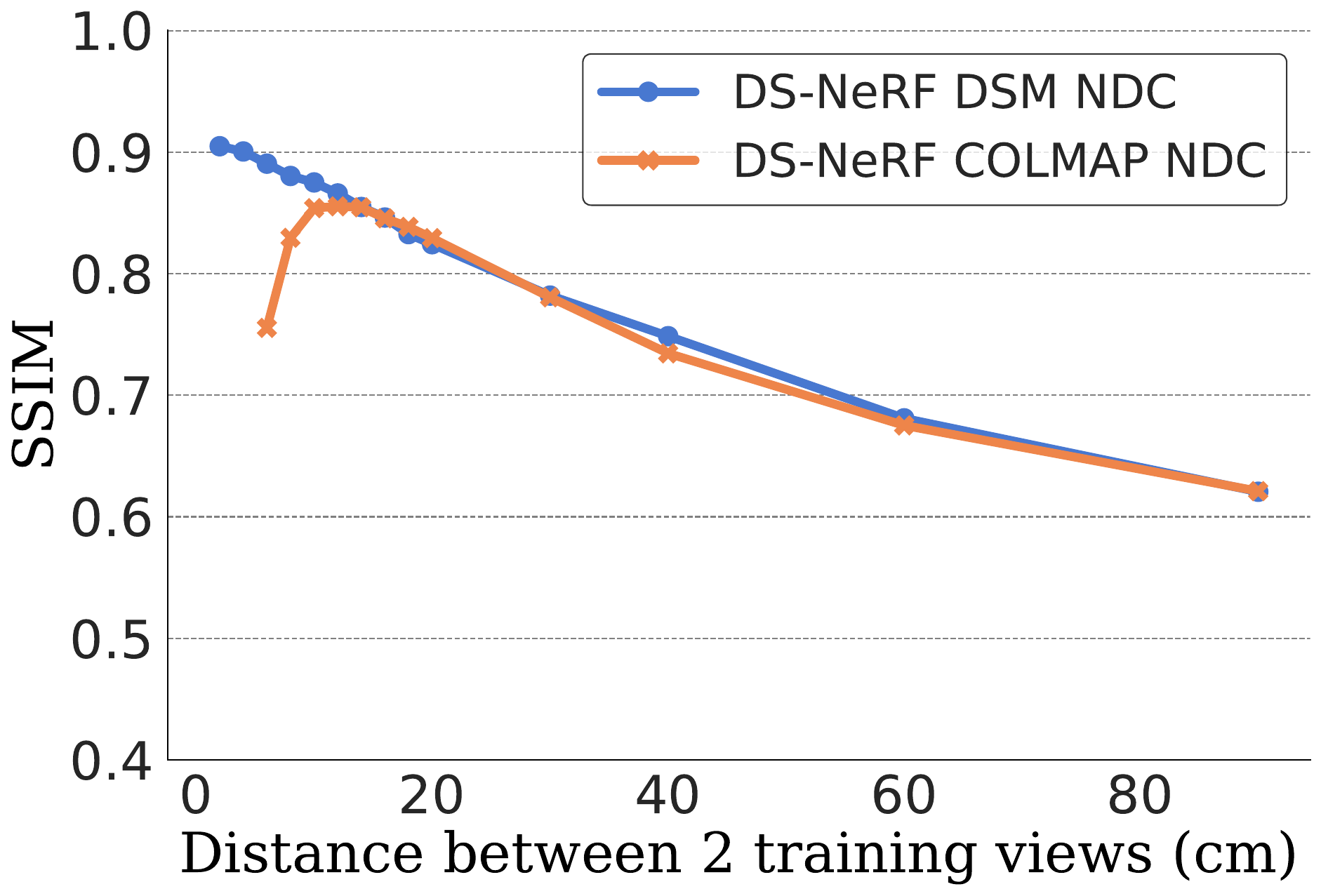}
    \end{subfigure}
    \hfill
    \begin{subfigure}{0.32\textwidth}
        \includegraphics[width=\linewidth]{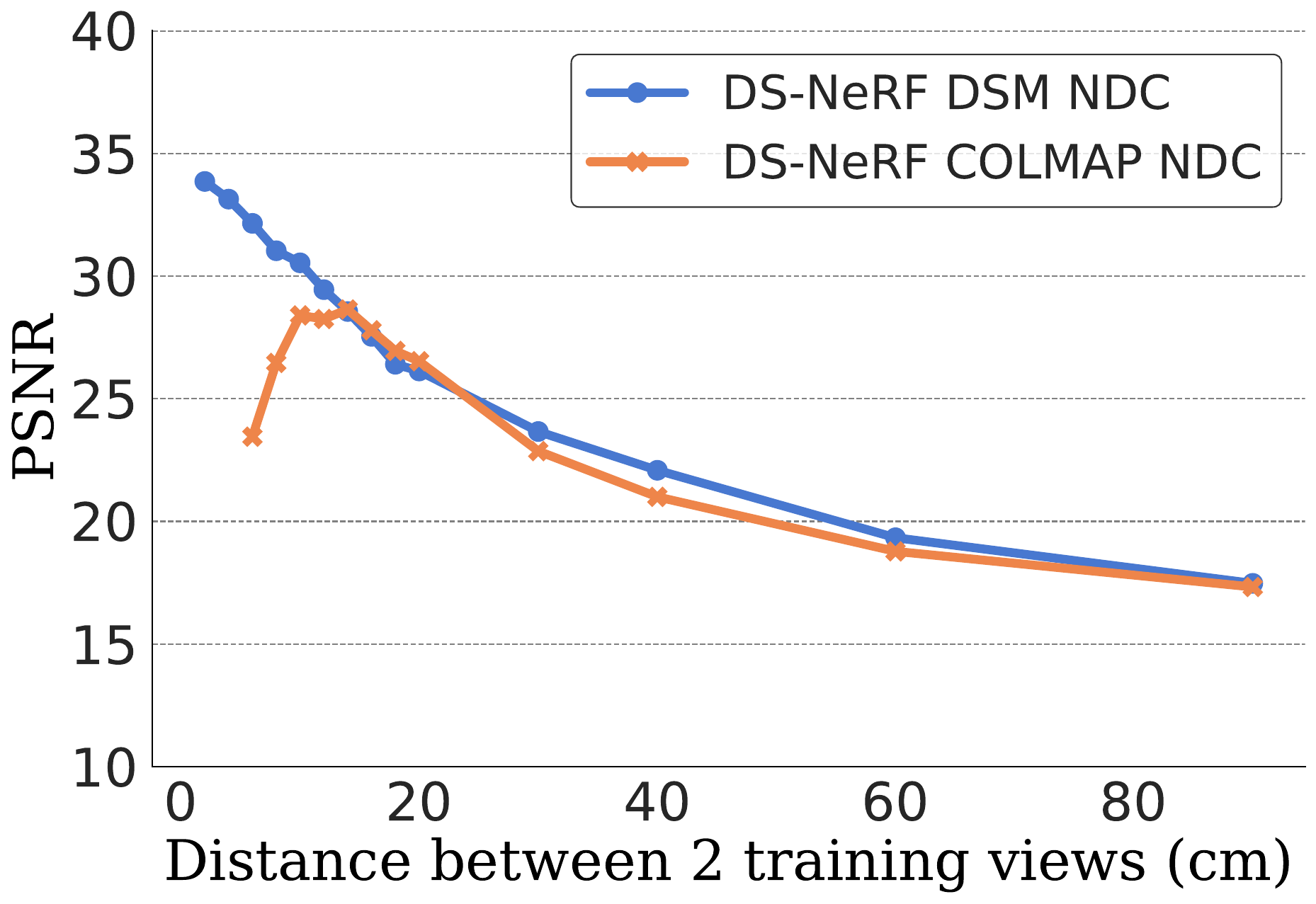}
    \end{subfigure}
    \hfill
    \begin{subfigure}{0.32\textwidth}
        \includegraphics[width=\linewidth]{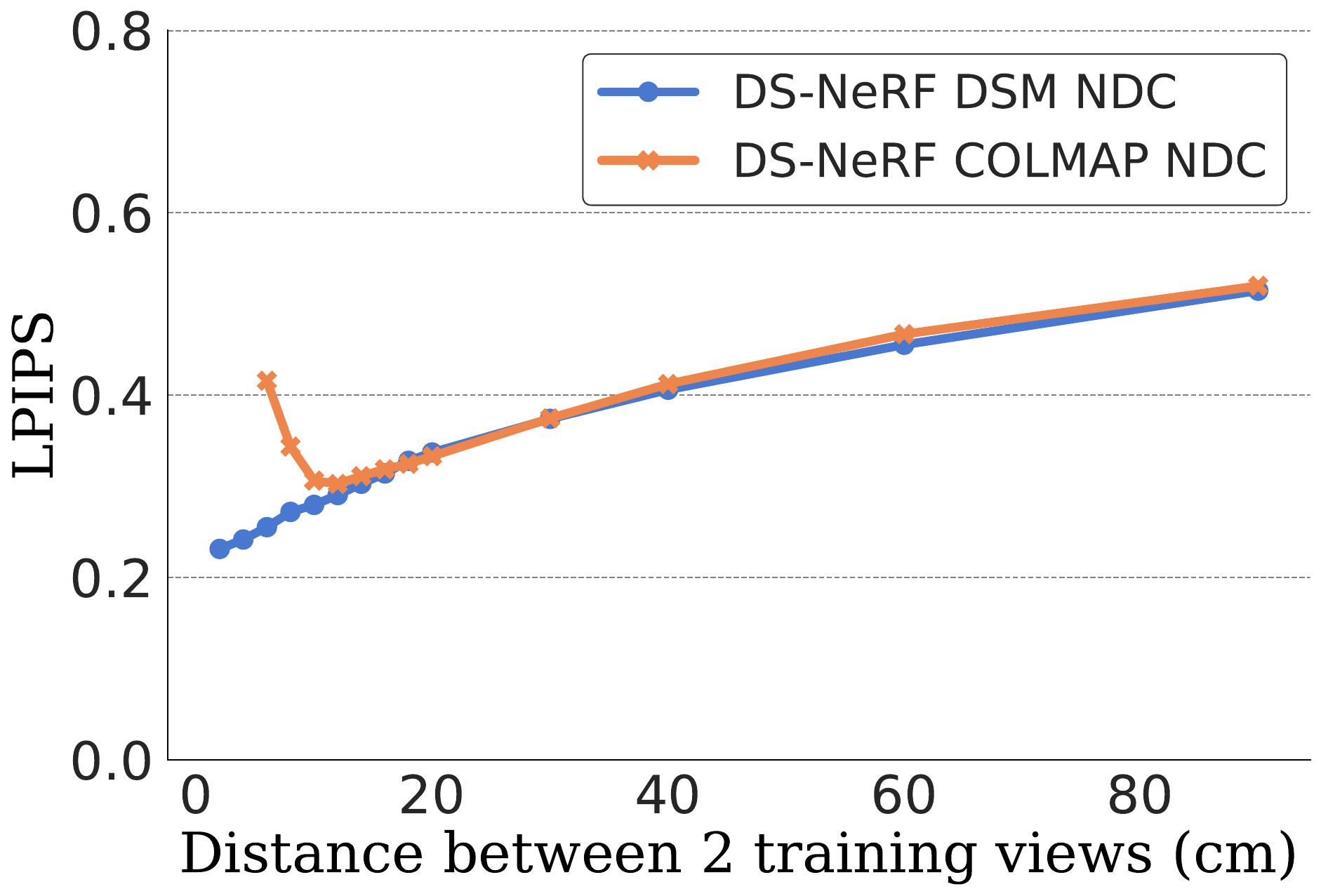}
    \end{subfigure}

    \caption{\textbf{DSM and COLMAP depth supervision in DS-NeRF.} SSIM, PSNR and LPIPS for two training views as the spacing between them increases. DSM supervision performs better than COLMAP supervision when the views are close and COLMAP gives too few points, while the two perform similarly at larger spacings.}
    \label{fig:supp_expt1_dsnerf_ndc_dsm_vs_colmap_c7}
\end{figure*}

\begin{figure*}[!tp]%
    \centering

    \includegraphics[width=0.48\textwidth]{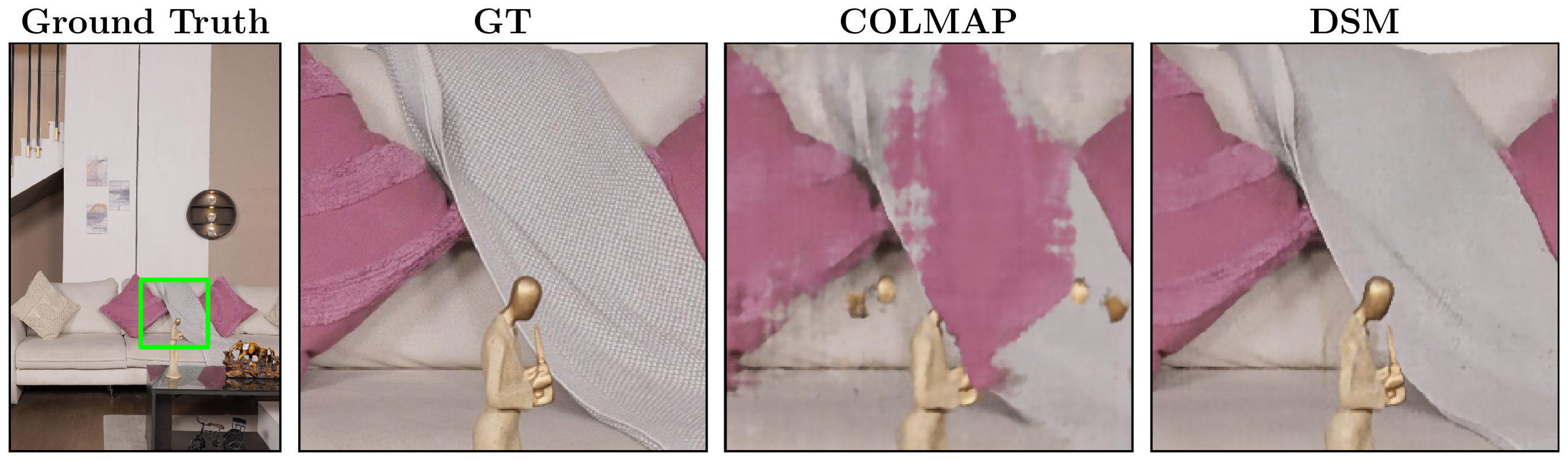}
    \caption{Effect of supervision quality in DS-NeRF at a two-view $8$\,cm baseline. DSM supervision produces more robust reconstructions than COLMAP supervision.}

    \label{fig:exp1_dsnerf_inits_impact_c7}
\end{figure*}

\noindent\textbf{Normalized device coordinates.}
The NeRF experiments use normalized device coordinates (NDC). DS-NeRF is adapted to use the same parameterization, including the depth regularizer. Ray sampling emphasizes nearby geometry through inverse-depth sampling, and near/far bounds are derived from the input views rather than all captured images. The ablation comparing DS-NeRF with and without NDC shows improved reconstruction with the NDC formulation. These choices are part of the evaluated implementation, rather than a new algorithmic contribution. Figure~\ref{fig:supp_expt1_dsnerf_ndc_vs_nondc_c7} and ~\ref{fig:exp1_dsnerf_ndc_impact_c7} provide quantitative and qualitative comparisons of NDC and without NDC for DS-NeRF. 

\noindent\textbf{Depth-prior comparison.}
With the NDC setting fixed, DSM-based depth supervision improves DS-NeRF relative to COLMAP supervision in the reported baseline sweep. COLMAP-supervised performance also varies with the availability of triangulated points, paralleling the behavior observed for Gaussian initialization. The outward-addition experiment further shows that the benefit of the stronger prior is most apparent in the minimal two-view configuration, while subsequent view additions provide smaller gains. These results separate the effect of supervision from the effect of changing camera placement.
Figures~\ref{fig:supp_expt1_dsnerf_ndc_dsm_vs_colmap_c7} and~\ref{fig:exp1_dsnerf_inits_impact_c7} provide quantitative and qualitative comparisons of DSM-based depth supervision as compared to COLMAP supervision in DS-NeRF. We see that DSM supervision helps over COLMAP initially when the spacing is very small and COLMAP does not provide sufficient points for supervision. Beyond a spacing threshold, we see that both supervision methods perform similarly. 

\renewcommand{\dblfloatpagefraction}{0.7}

\FloatBarrier%
\section{PSNR and LPIPS Analysis}
\label{app:other_metrics}

\begin{figure*}[!tp]
  \centering
  \begin{subfigure}{0.32\textwidth}\includegraphics[width=\linewidth]{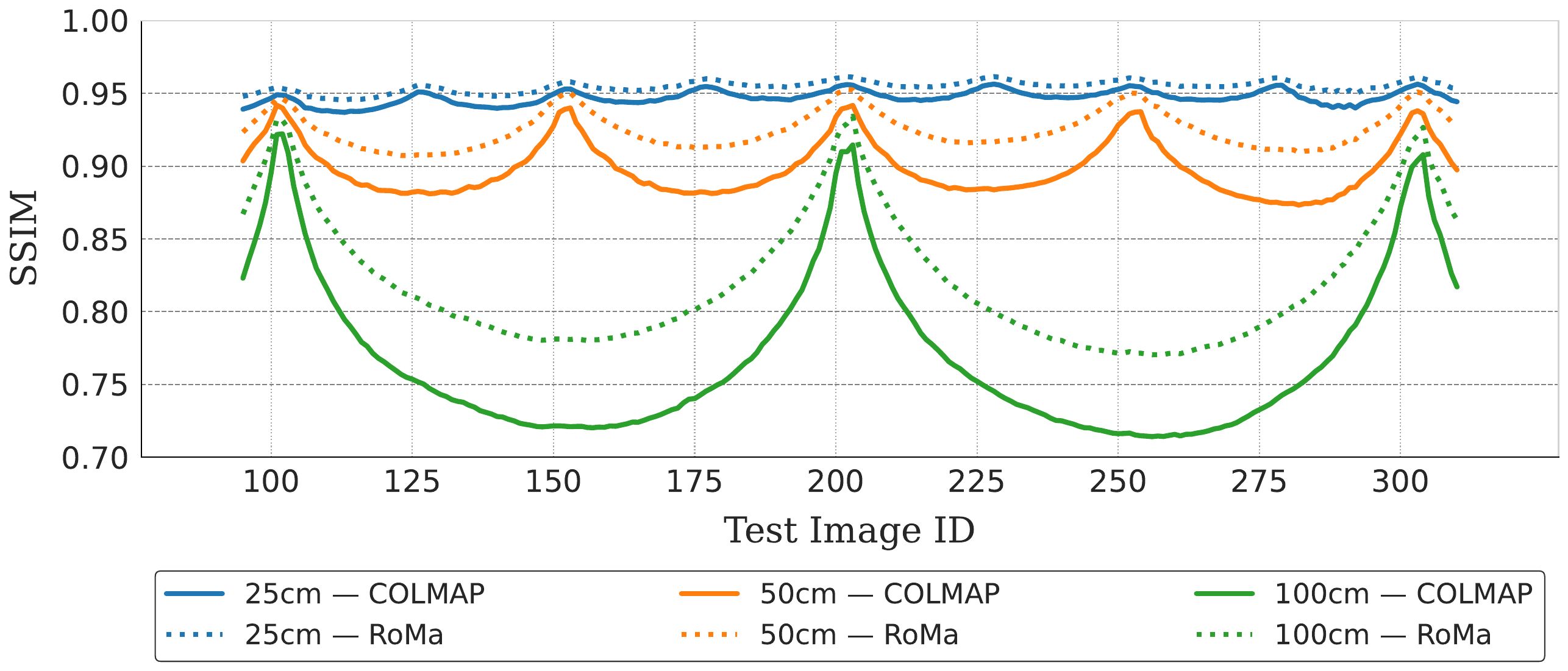}\caption{SSIM}\end{subfigure}\hfill
  \begin{subfigure}{0.32\textwidth}\includegraphics[width=\linewidth]{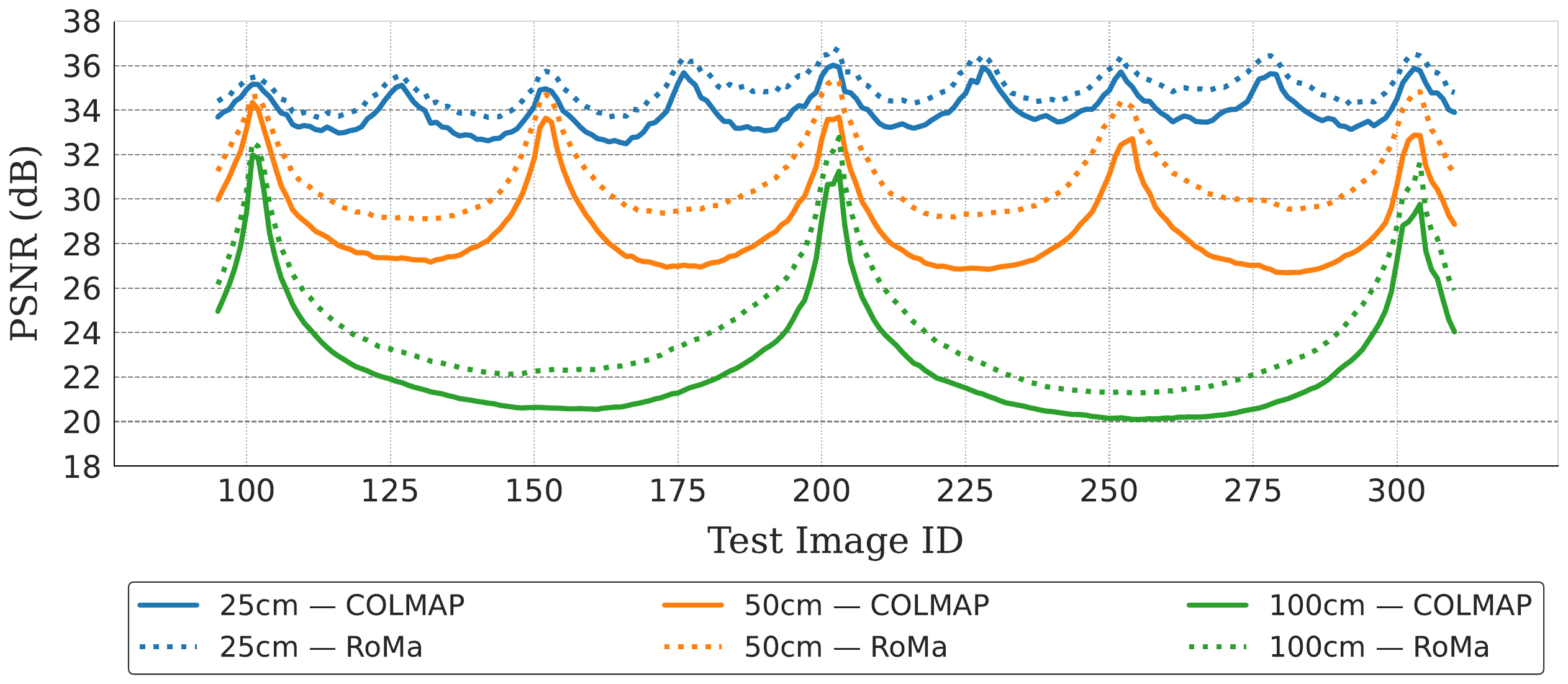}\caption{PSNR}\end{subfigure}\hfill
  \begin{subfigure}{0.32\textwidth}\includegraphics[width=\linewidth]{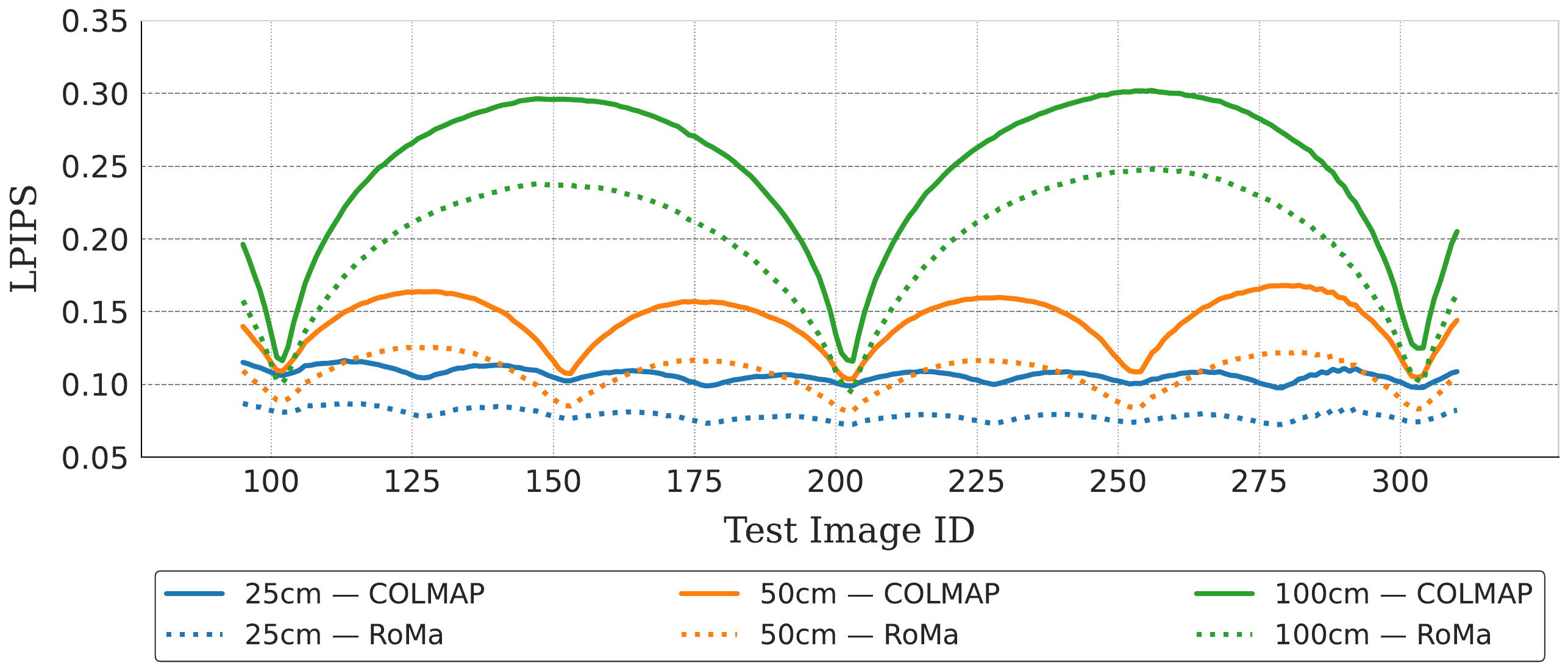}\caption{LPIPS}\end{subfigure}
    \caption{\textbf{COLMAP vs.\ RoMa initialization for 3DGS.} Full comparison across SSIM, PSNR and LPIPS for camera spacings of 25, 50, and 100\,cm along a line of cameras.
    The SSIM results are shown in Figure~\ref{fig:colmap_vs_roma_init} in the main paper.
    }
  \label{fig:om_colmap_vs_roma}
\end{figure*}

\begin{figure*}[!tp]
  \centering
  \begin{subfigure}{0.32\textwidth}\includegraphics[width=\linewidth]{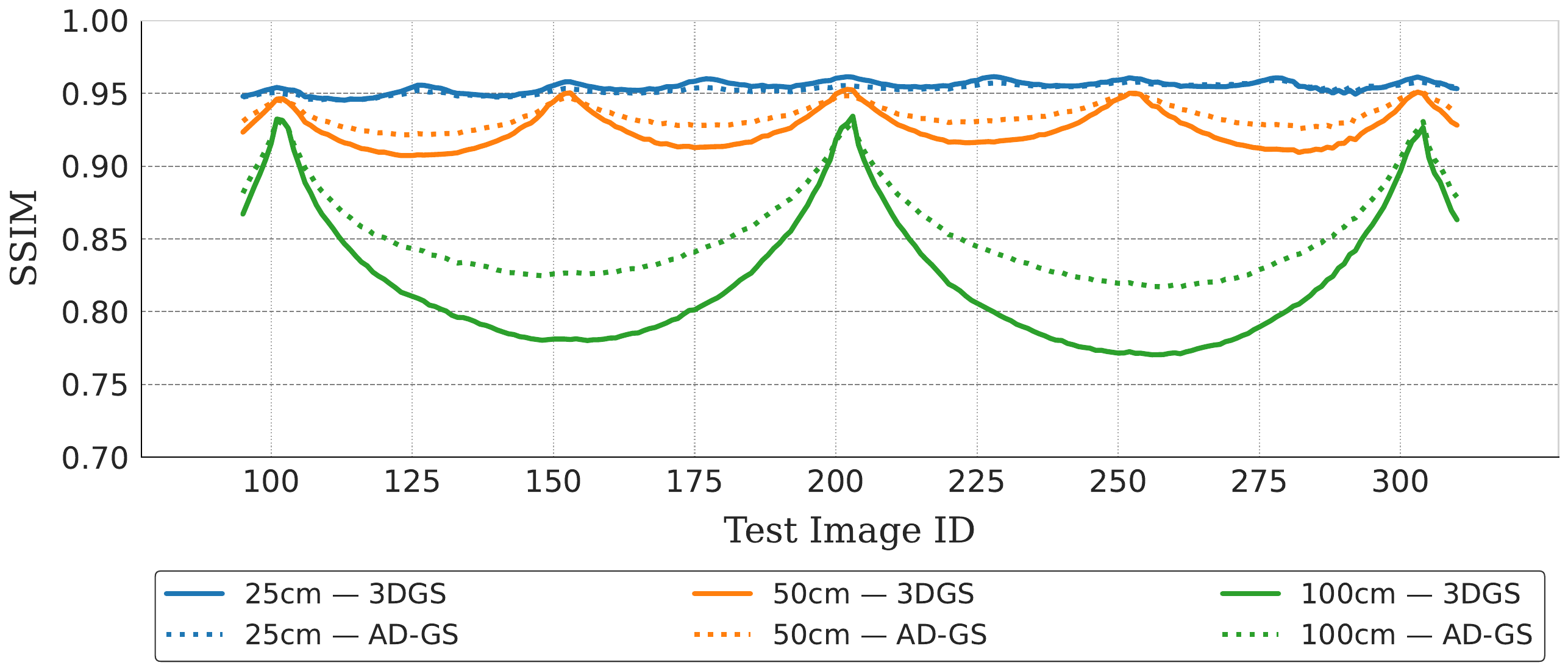}\caption{SSIM}\end{subfigure}\hfill
  \begin{subfigure}{0.32\textwidth}\includegraphics[width=\linewidth]{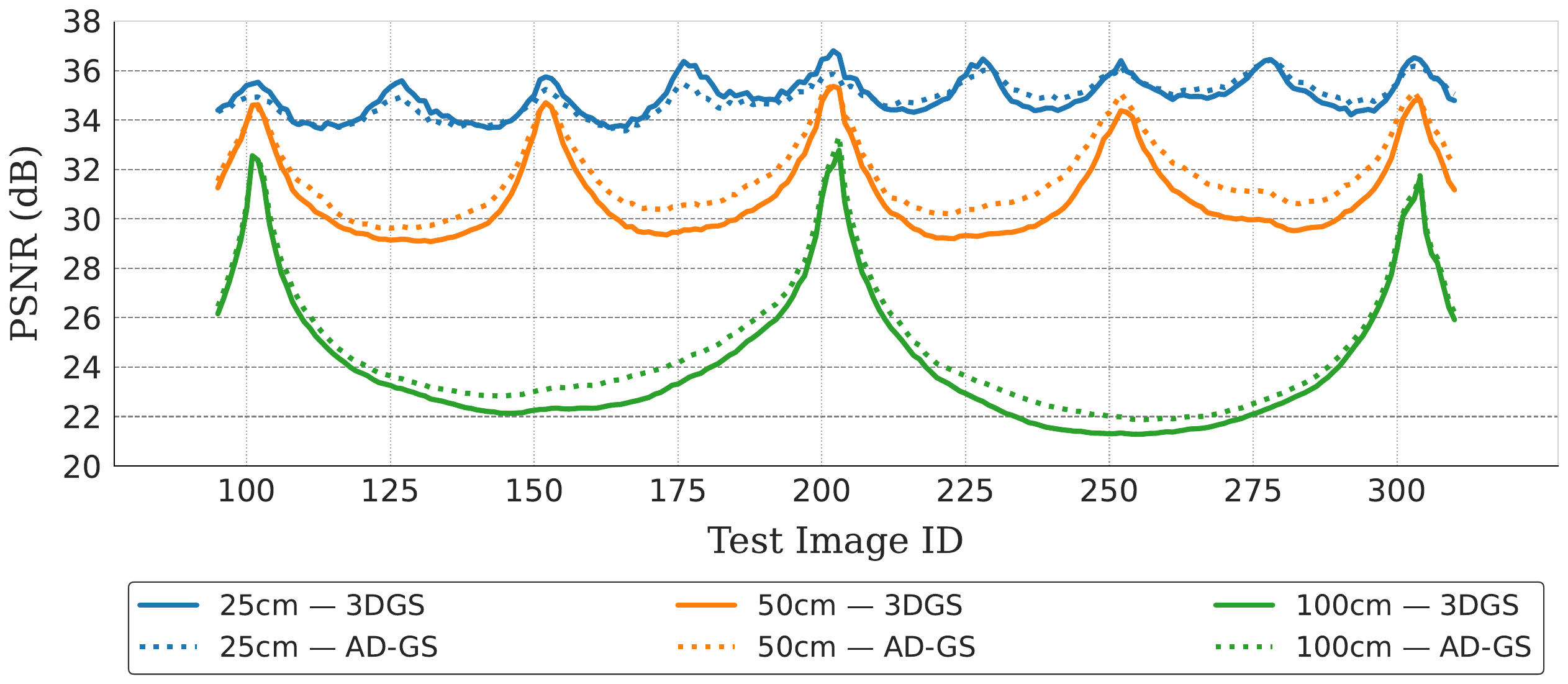}\caption{PSNR}\end{subfigure}\hfill
  \begin{subfigure}{0.32\textwidth}\includegraphics[width=\linewidth]{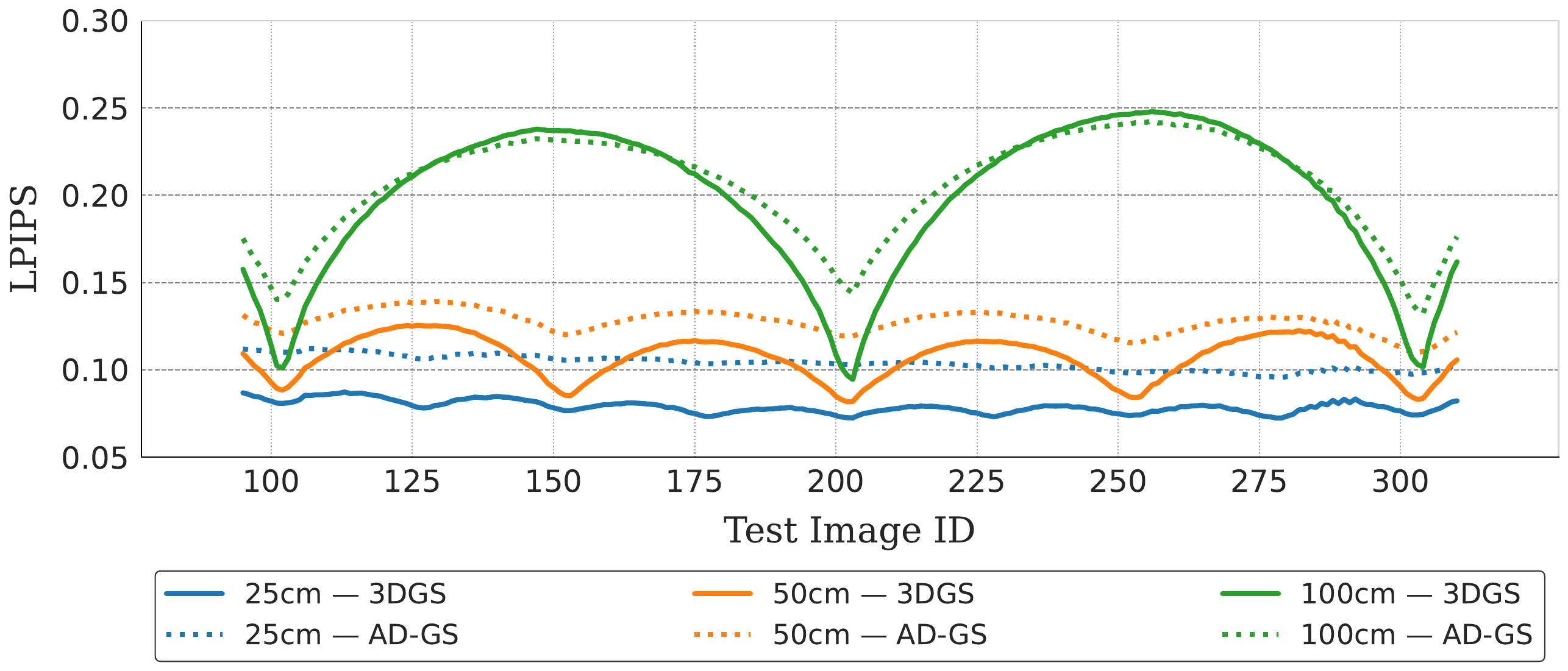}\caption{LPIPS}\end{subfigure}
    \caption{\textbf{3DGS vs.\ AD-GS with RoMa initialization.} Full comparison across SSIM, PSNR and LPIPS for camera spacings of 25, 50, and 100\,cm along a line of cameras.
    The SSIM results are shown in Figure~\ref{fig:colmap_vs_roma_init} in the main paper.
    }
  \label{fig:om_3dgs_vs_adgs}
\end{figure*}

\begin{figure*}[!tp]
  \centering
  \begin{subfigure}{0.25\textwidth}\includegraphics[width=\linewidth]{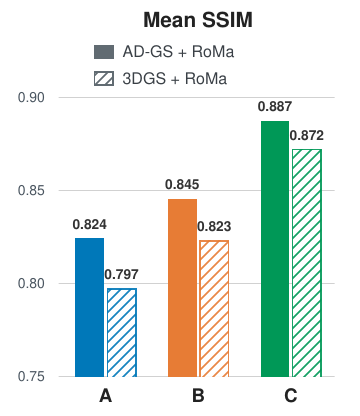}\caption{SSIM, test line}\end{subfigure}\hfill
  \begin{subfigure}{0.25\textwidth}\includegraphics[width=\linewidth]{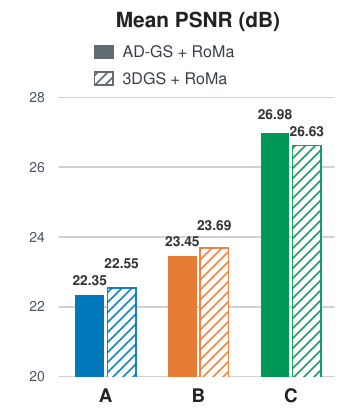}\caption{PSNR, test line}\end{subfigure}\hfill
  \begin{subfigure}{0.25\textwidth}\includegraphics[width=\linewidth]{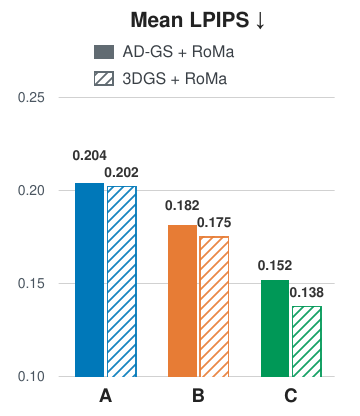}\caption{LPIPS, test line}\end{subfigure}\\[2pt]
  \begin{subfigure}{0.25\textwidth}\includegraphics[width=\linewidth]{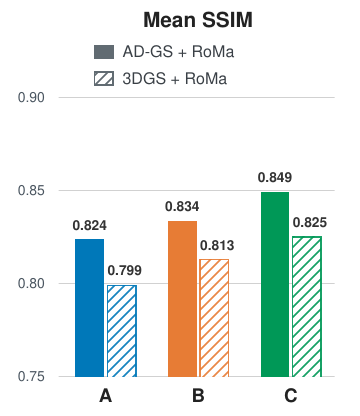}\caption{SSIM, camera plane}\end{subfigure}\hfill
  \begin{subfigure}{0.25\textwidth}\includegraphics[width=\linewidth]{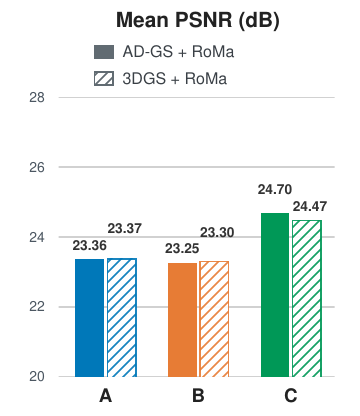}\caption{PSNR, camera plane}\end{subfigure}\hfill
  \begin{subfigure}{0.25\textwidth}\includegraphics[width=\linewidth]{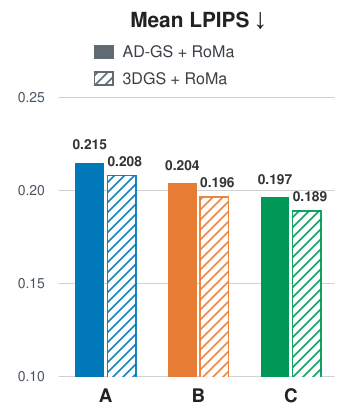}\caption{LPIPS, camera plane}\end{subfigure}
  \caption{\textbf{3DGS vs.\ AD-GS with RoMa initialization for planar camera layouts.} Full comparison across SSIM, PSNR and LPIPS for different camera placements in the \emph{Salon} scene. Top: evaluation on the dense test line. Bottom: evaluation on the 85 views of the camera plane $Z_0$. The corresponding SSIM results are shown in Figure~\ref{fig:analysis-spatial} in the main paper.}
  \label{fig:om_salon_bars}
\end{figure*}

\begin{figure*}[!tp]
  \centering
  \begin{subfigure}{0.24\textwidth}\includegraphics[width=\linewidth]{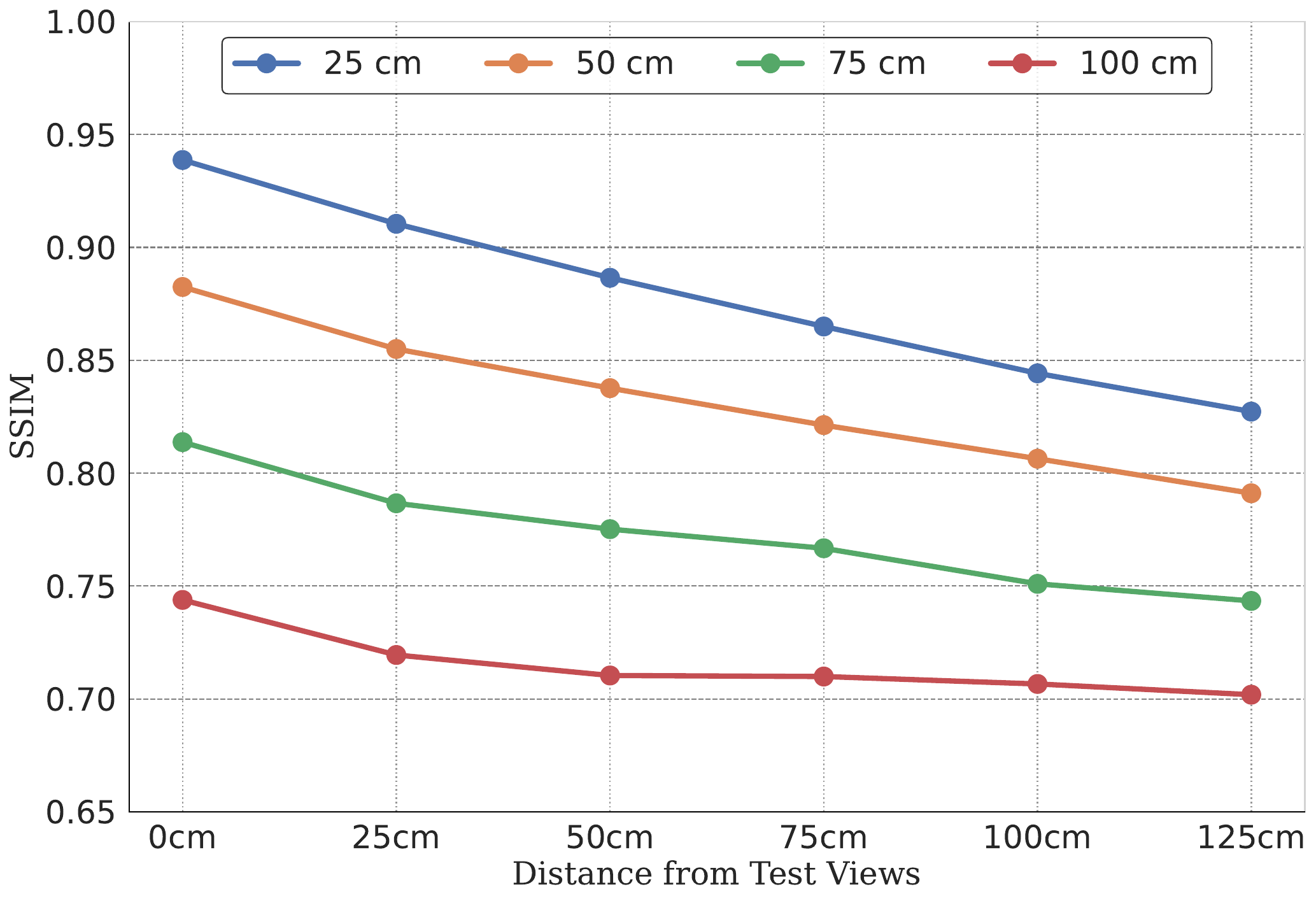}\caption{COLMAP, SSIM}\end{subfigure}\hfill
  \begin{subfigure}{0.24\textwidth}\includegraphics[width=\linewidth]{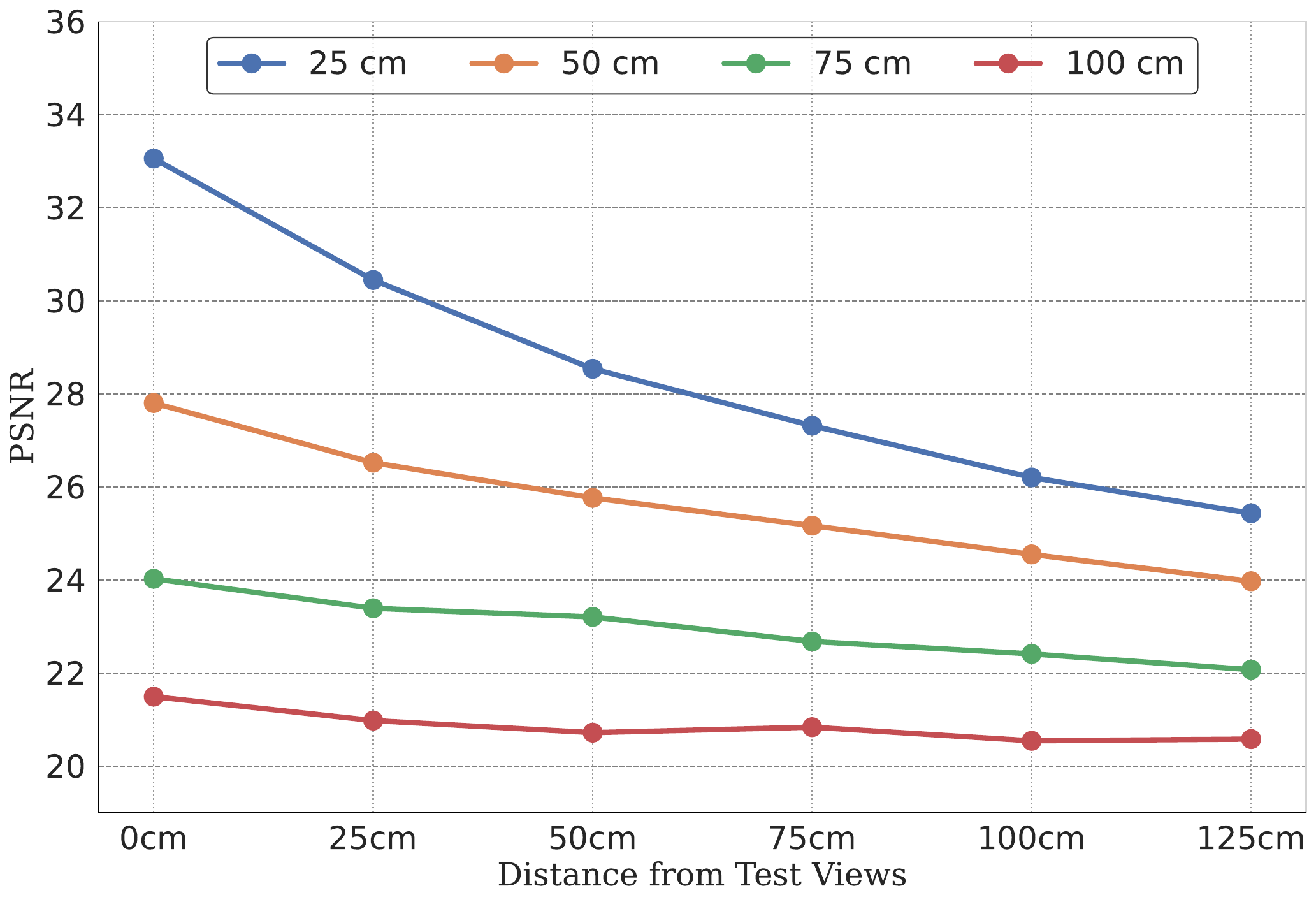}\caption{COLMAP, PSNR}\end{subfigure}\hfill
  \begin{subfigure}{0.24\textwidth}\includegraphics[width=\linewidth]{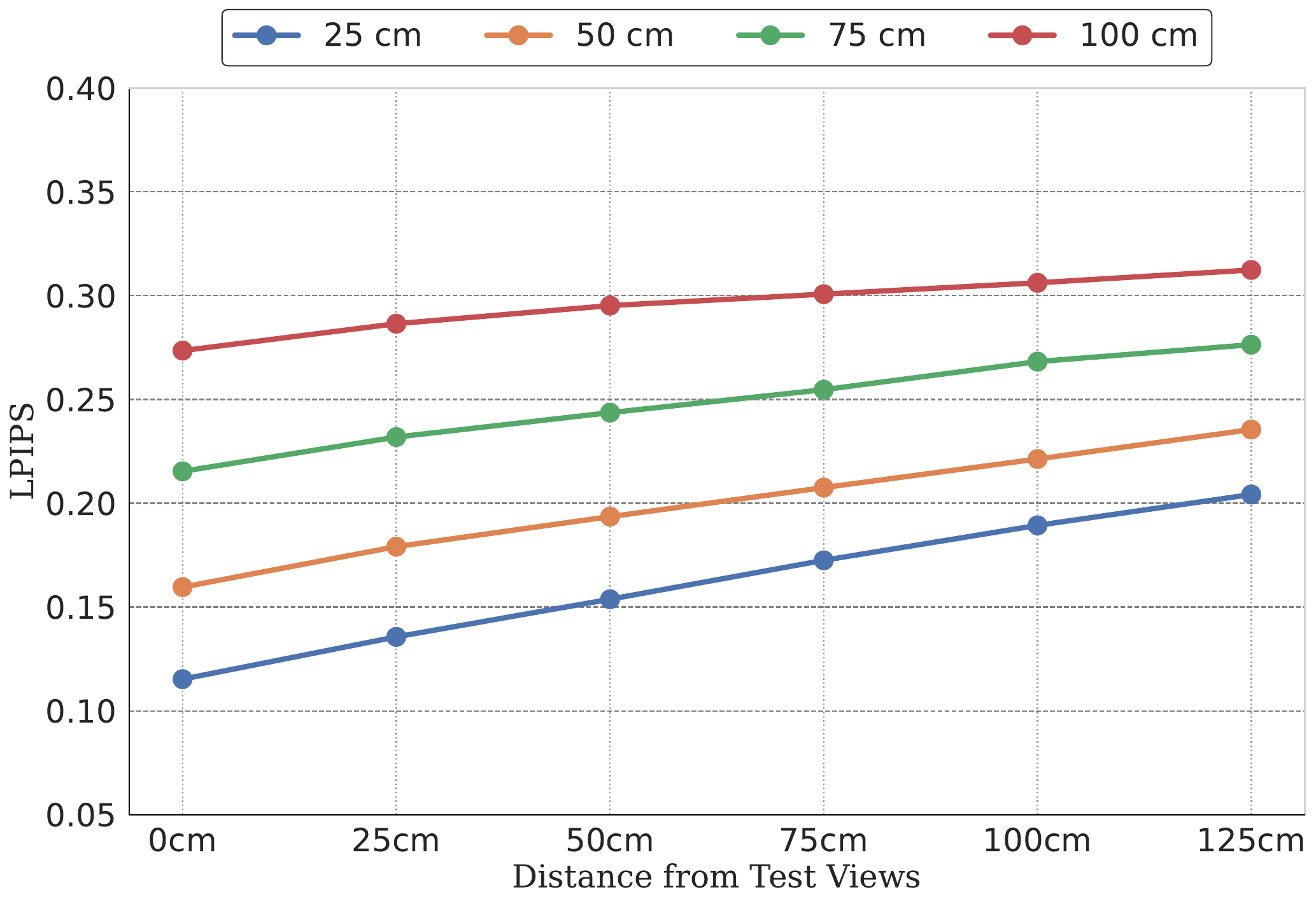}\caption{COLMAP, LPIPS}\end{subfigure}\\[2pt]
  \begin{subfigure}{0.24\textwidth}\includegraphics[width=\linewidth]{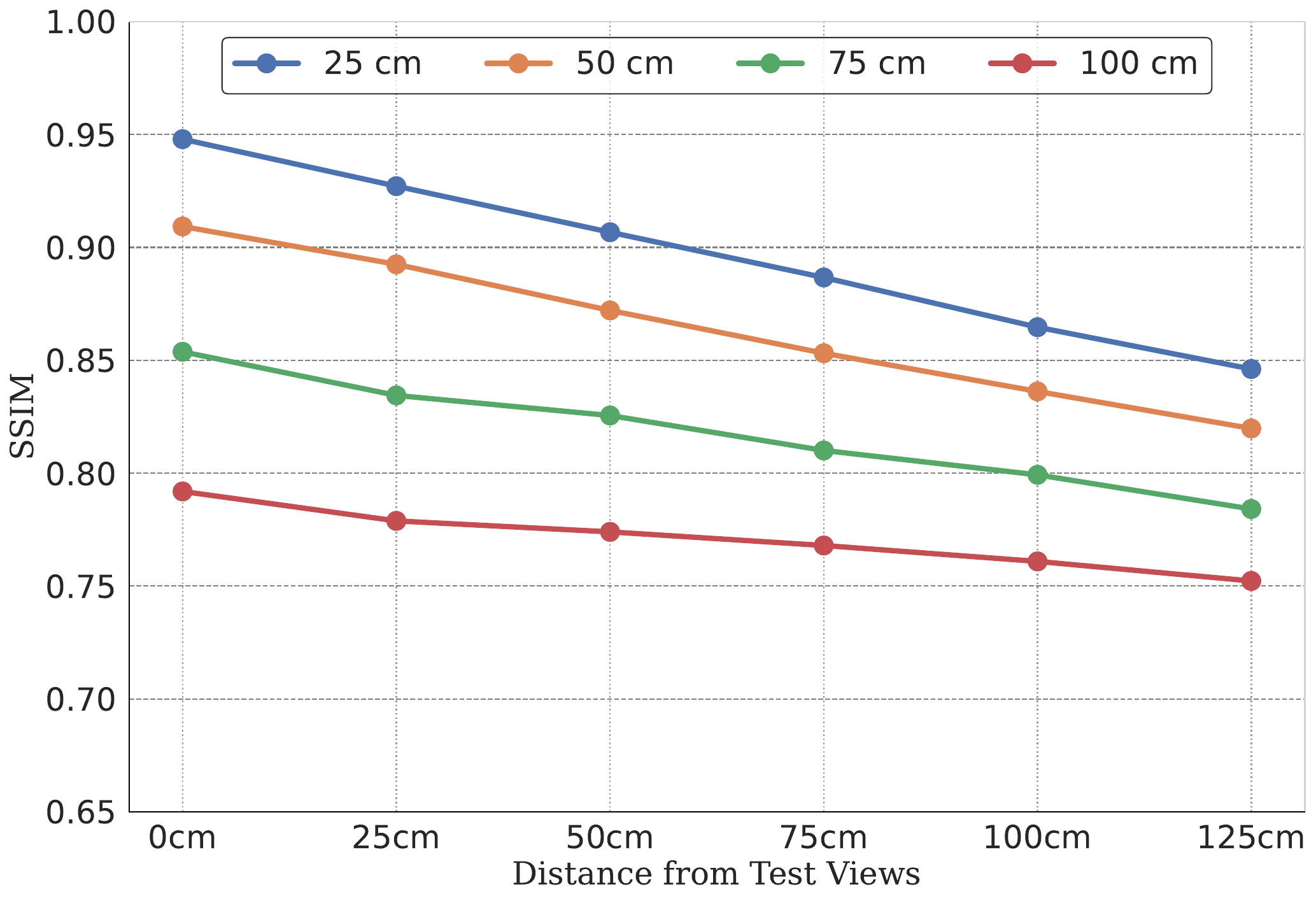}\caption{RoMa, SSIM}\end{subfigure}\hfill
  \begin{subfigure}{0.24\textwidth}\includegraphics[width=\linewidth]{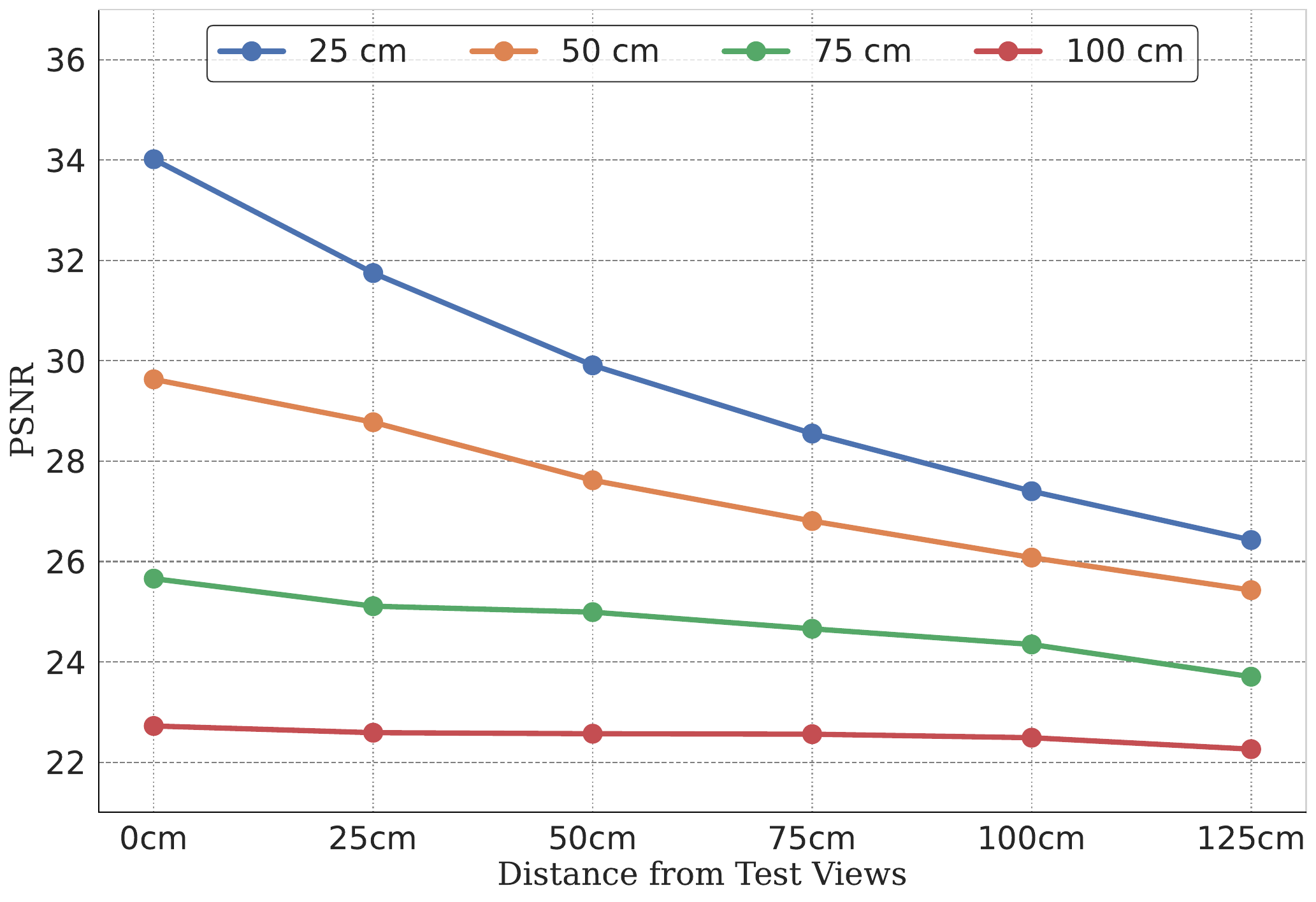}\caption{RoMa, PSNR}\end{subfigure}\hfill
  \begin{subfigure}{0.24\textwidth}\includegraphics[width=\linewidth]{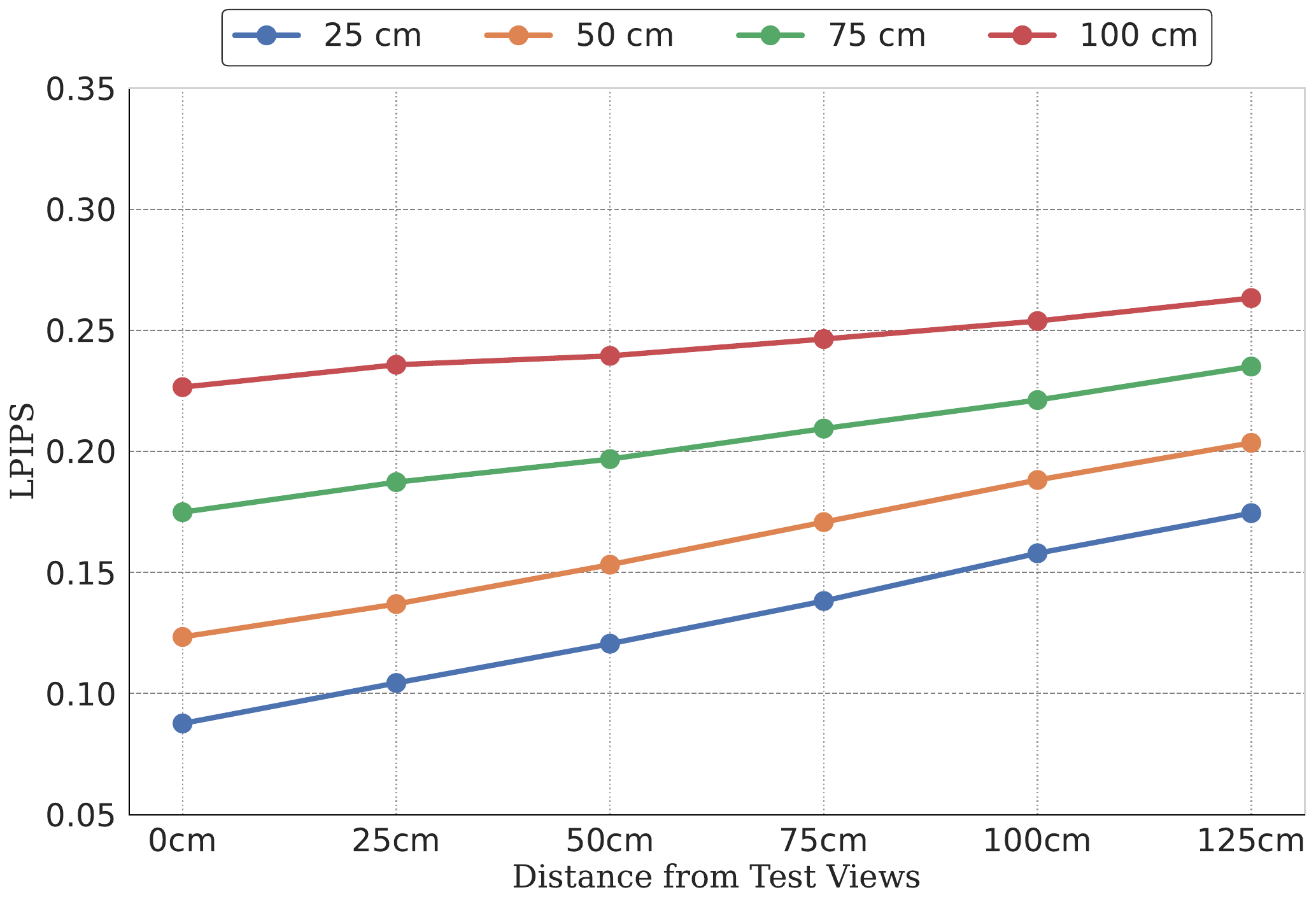}\caption{RoMa, LPIPS}\end{subfigure}\\[2pt]
  \begin{subfigure}{0.24\textwidth}\includegraphics[width=\linewidth]{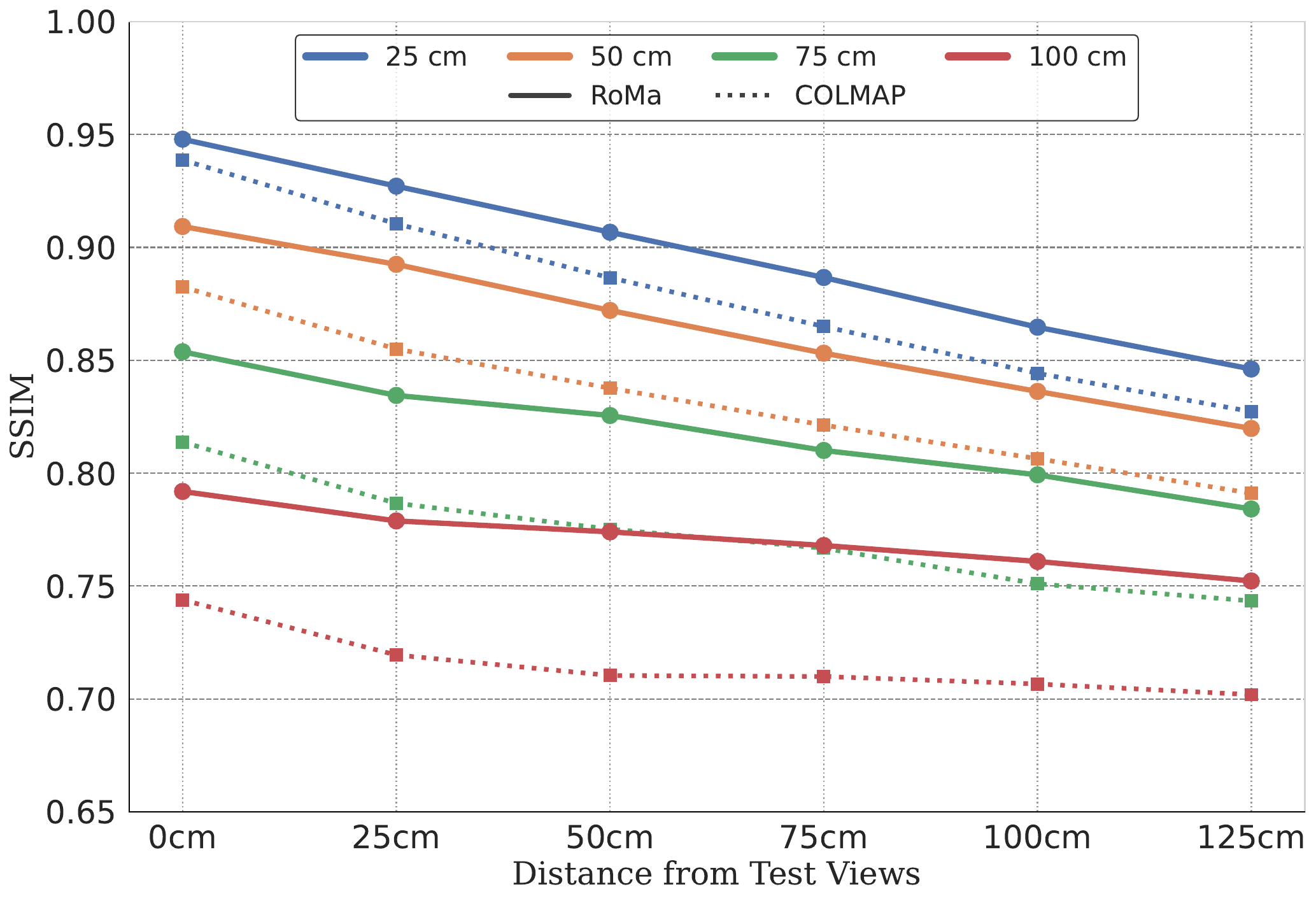}\caption{RoMa vs.\ COLMAP, SSIM}\end{subfigure}\hfill
  \begin{subfigure}{0.24\textwidth}\includegraphics[width=\linewidth]{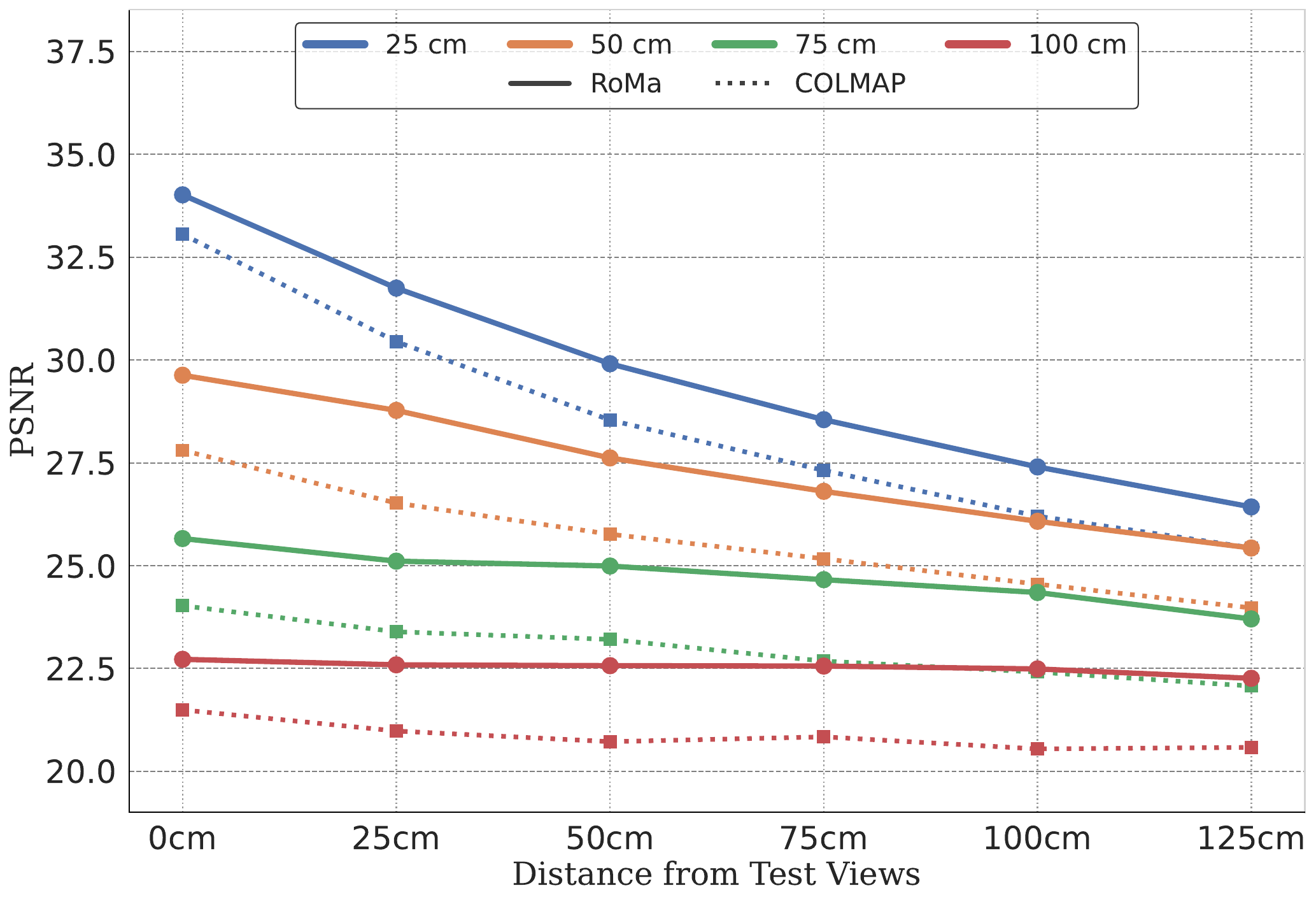}\caption{RoMa vs.\ COLMAP, PSNR}\end{subfigure}\hfill
  \begin{subfigure}{0.24\textwidth}\includegraphics[width=\linewidth]{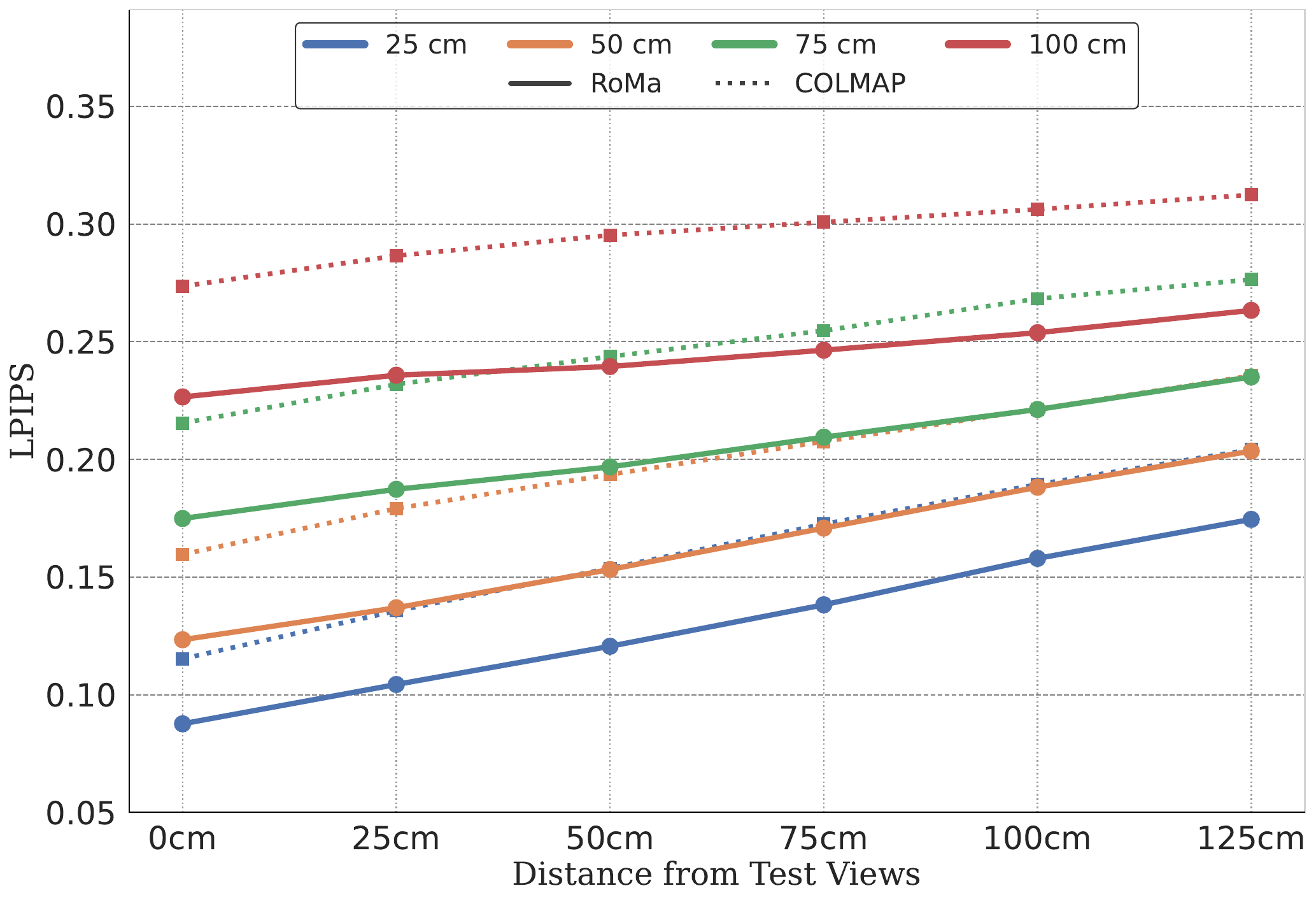}\caption{RoMa vs.\ COLMAP, LPIPS}\end{subfigure}
  \caption{\textbf{Placement vs.\ density for 3DGS across depth planes ($Z_0$--$Z_5$).} Full comparison across SSIM, PSNR and LPIPS for all four camera spacings. Rows show COLMAP initialization, RoMa initialization, and both overlaid (RoMa solid, COLMAP dotted). The corresponding SSIM results are shown in Figure~\ref{fig:placement-versus-density} in the main paper.}
  \label{fig:om_metric_vs_distance}
\end{figure*}

\begin{figure*}[!tp]
  \centering
  \begin{subfigure}{0.25\textwidth}\includegraphics[width=\linewidth]{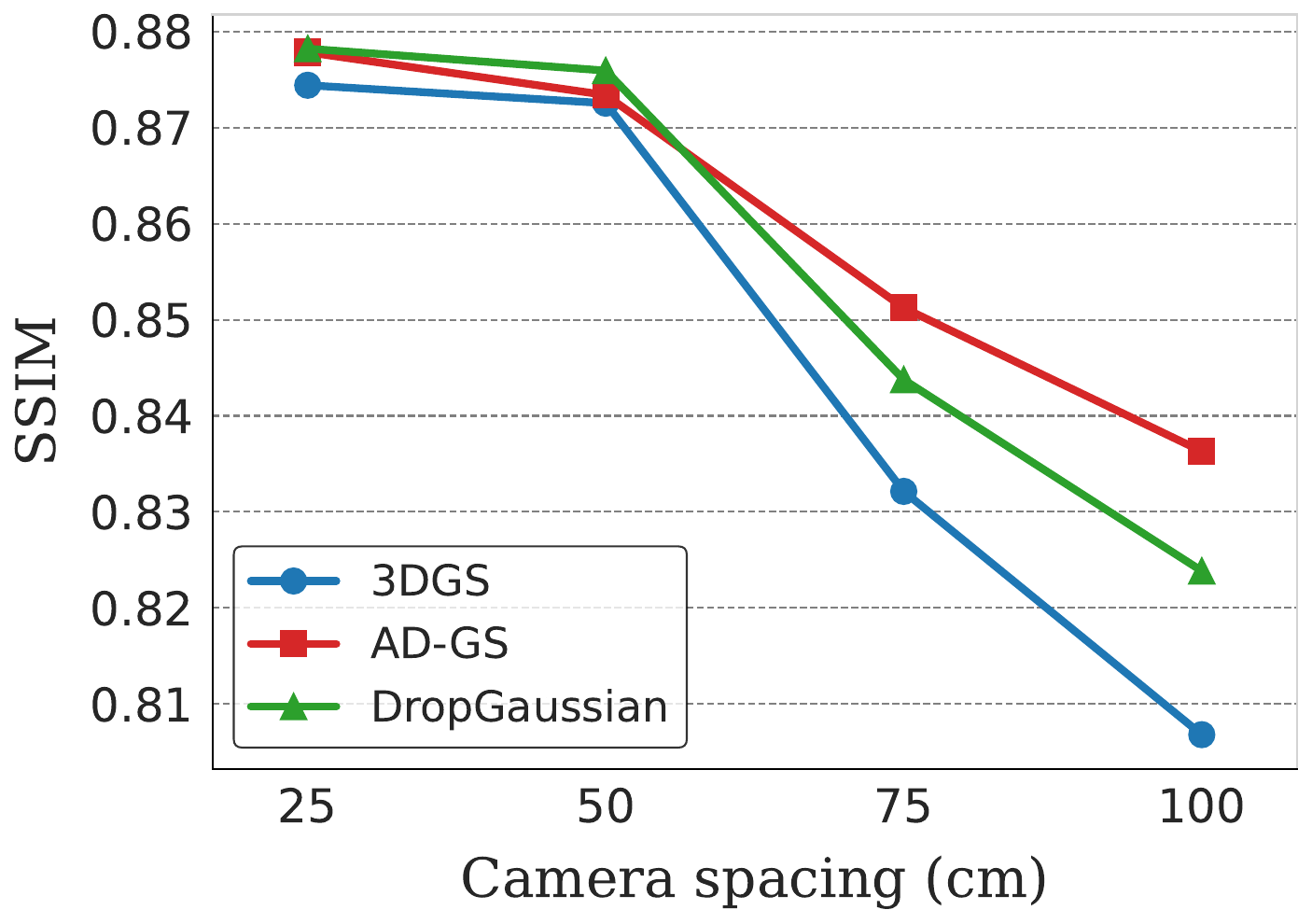}\caption{Off-grid views, SSIM}\end{subfigure}\hfill
  \begin{subfigure}{0.25\textwidth}\includegraphics[width=\linewidth]{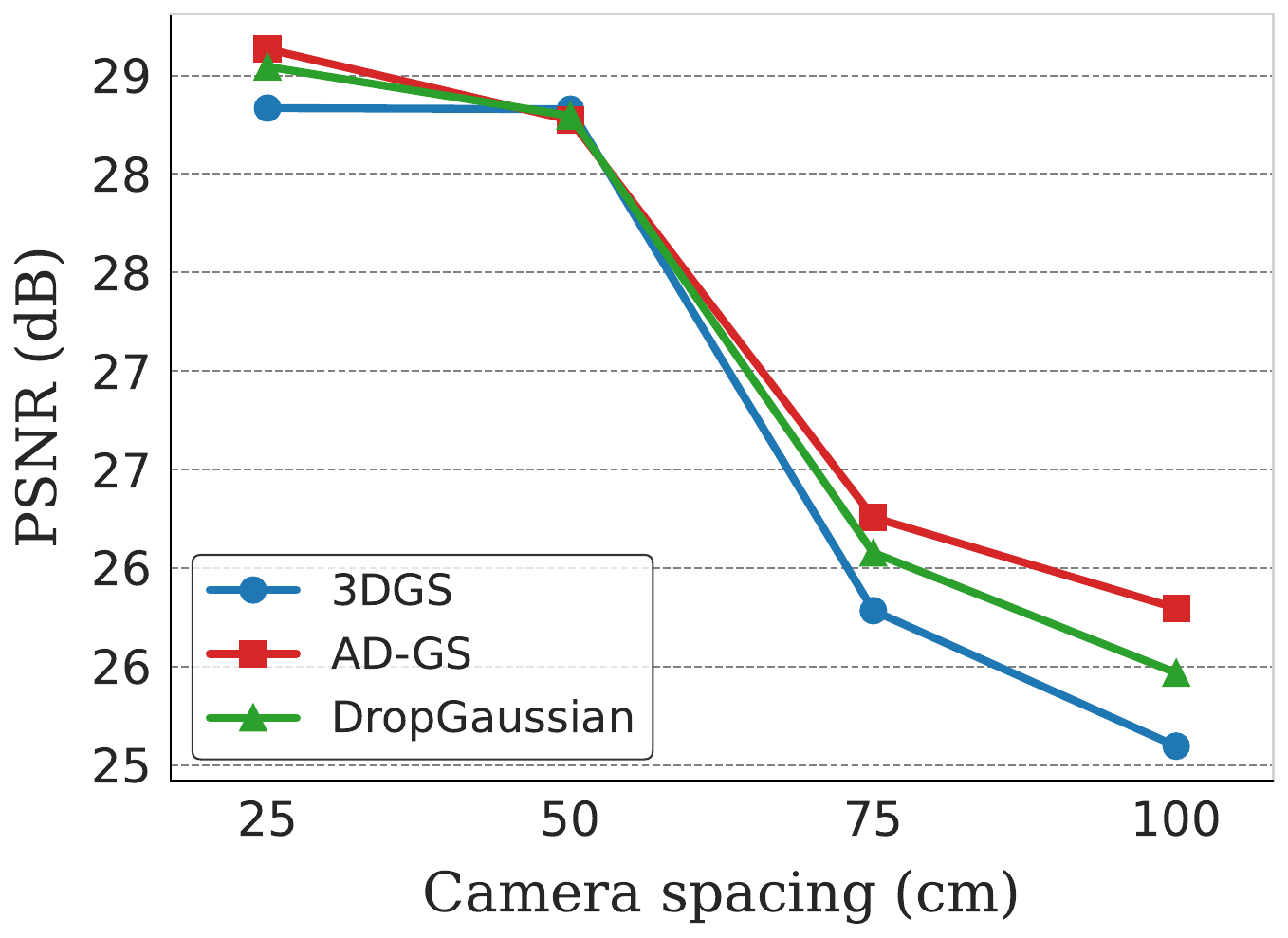}\caption{Off-grid views, PSNR}\end{subfigure}\hfill
  \begin{subfigure}{0.25\textwidth}\includegraphics[width=\linewidth]{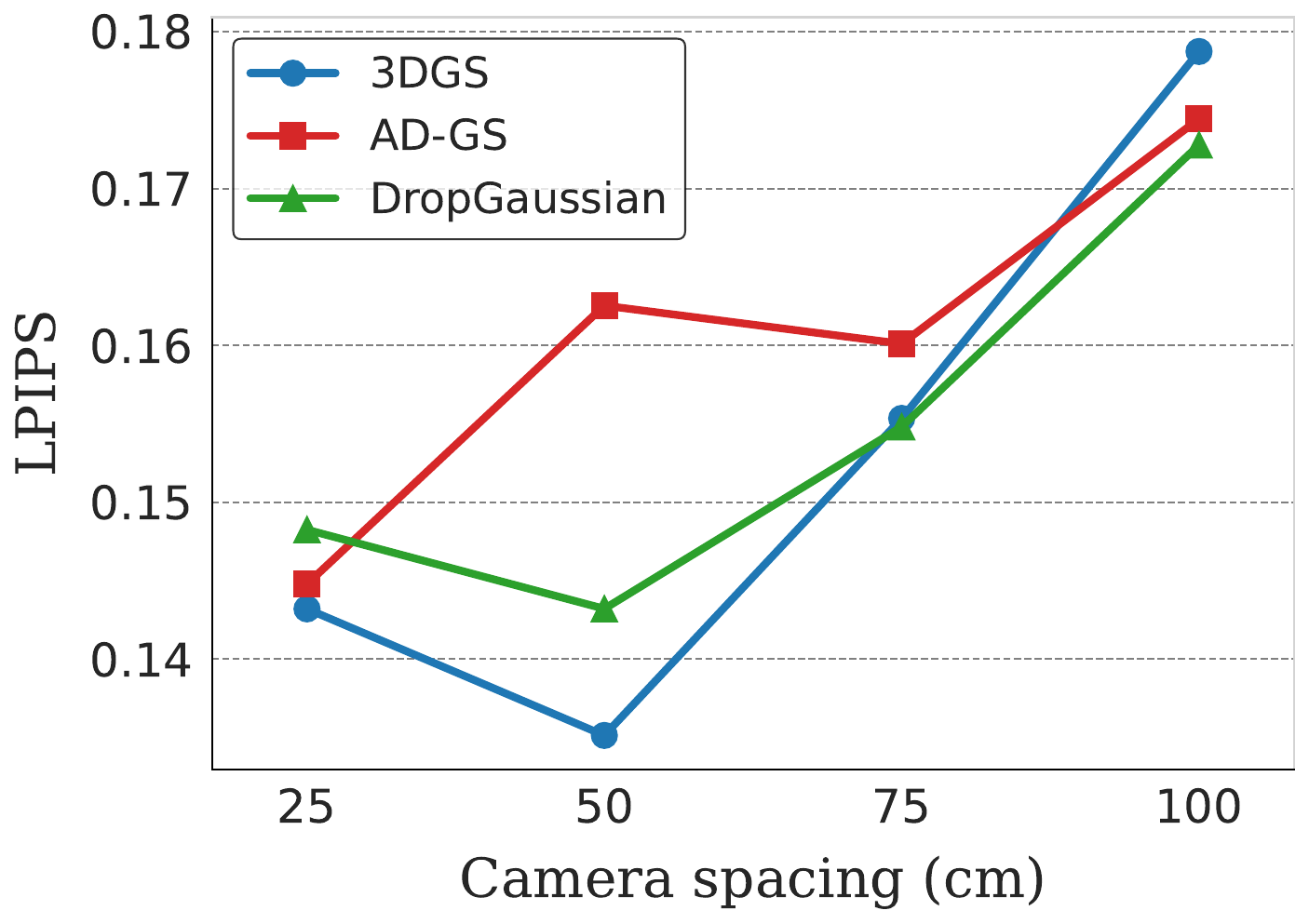}\caption{Off-grid views, LPIPS}\end{subfigure}\\[2pt]
  \begin{subfigure}{0.25\textwidth}\includegraphics[width=\linewidth]{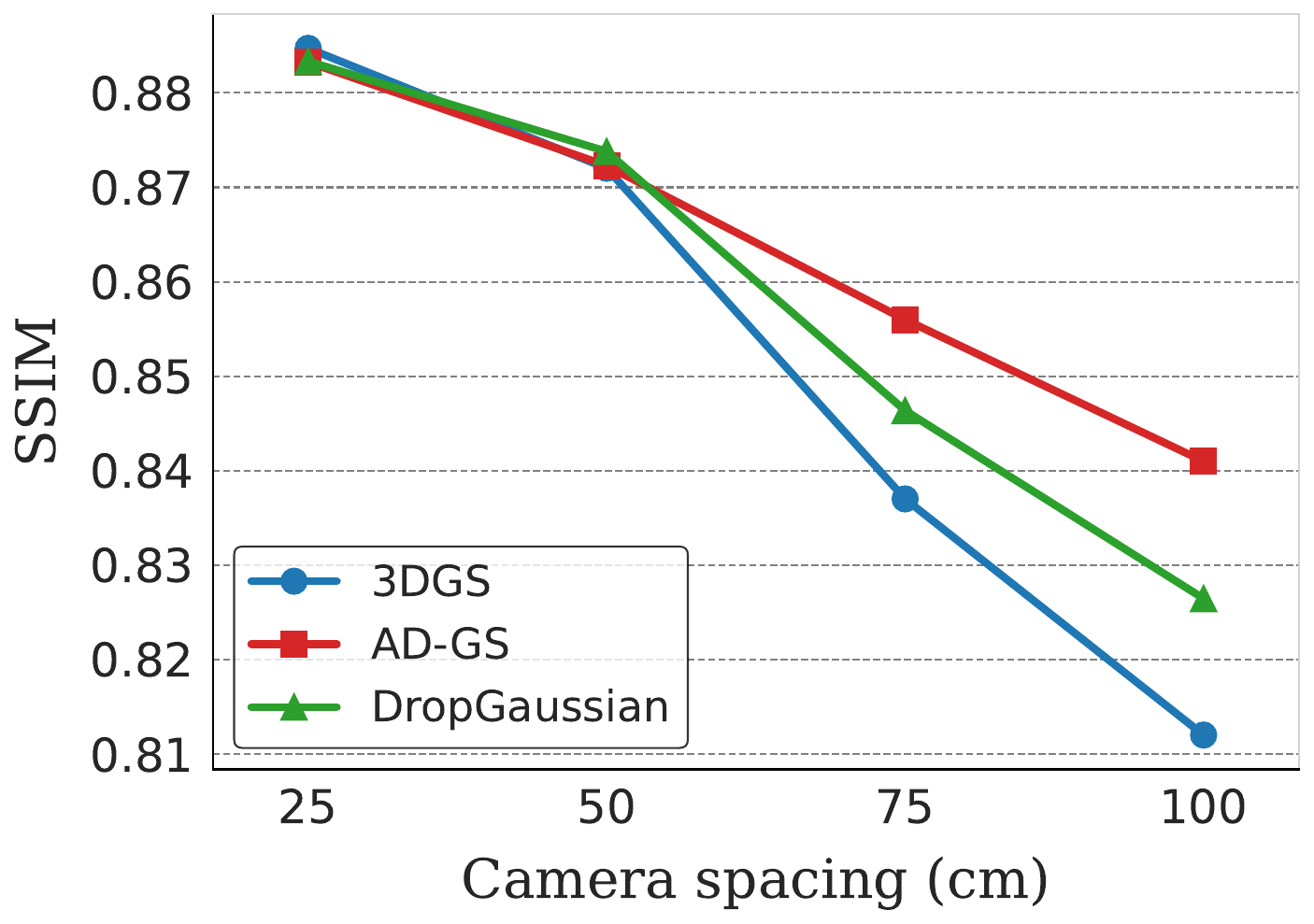}\caption{Trajectories, SSIM}\end{subfigure}\hfill
  \begin{subfigure}{0.25\textwidth}\includegraphics[width=\linewidth]{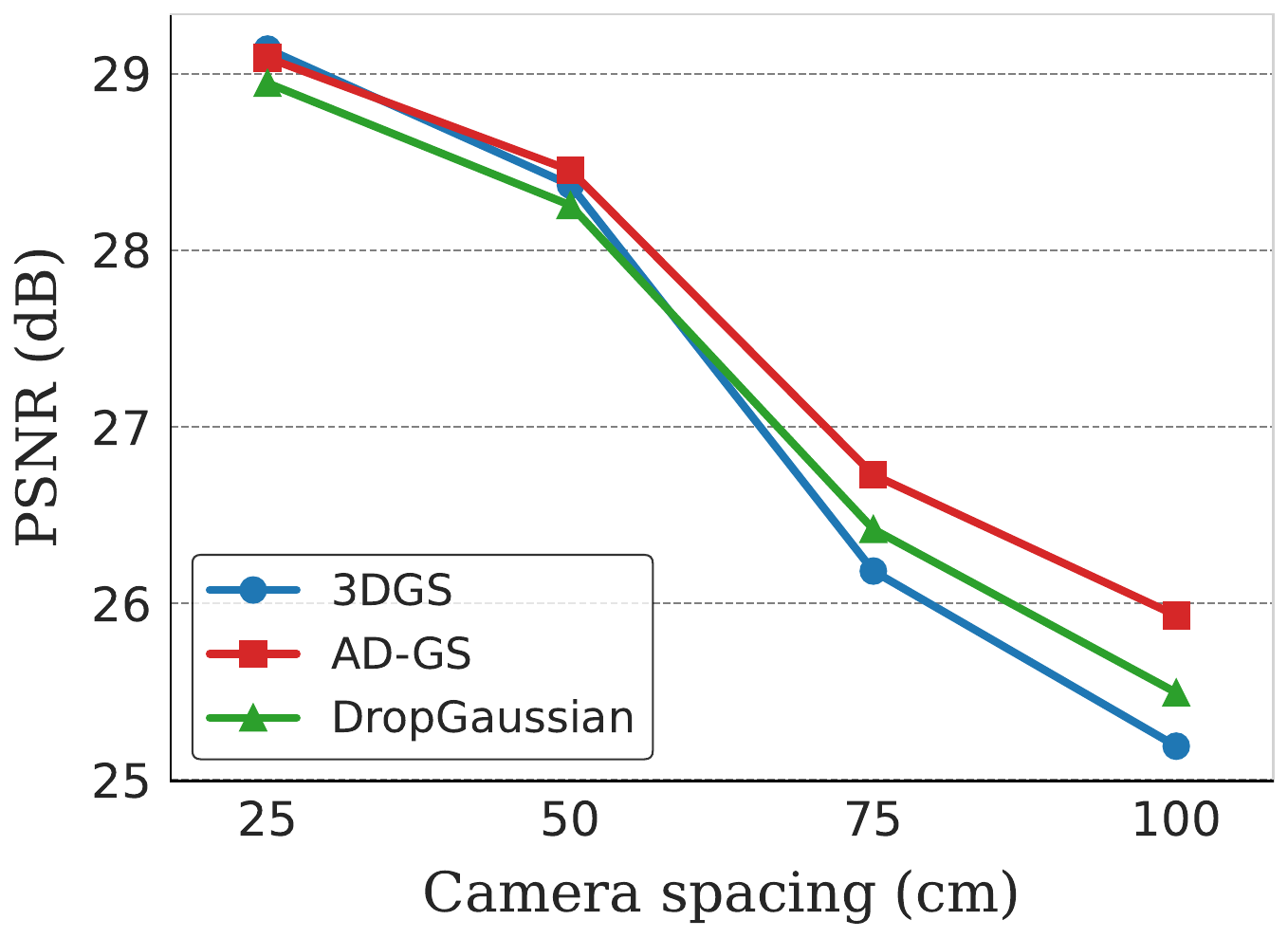}\caption{Trajectories, PSNR}\end{subfigure}\hfill
  \begin{subfigure}{0.25\textwidth}\includegraphics[width=\linewidth]{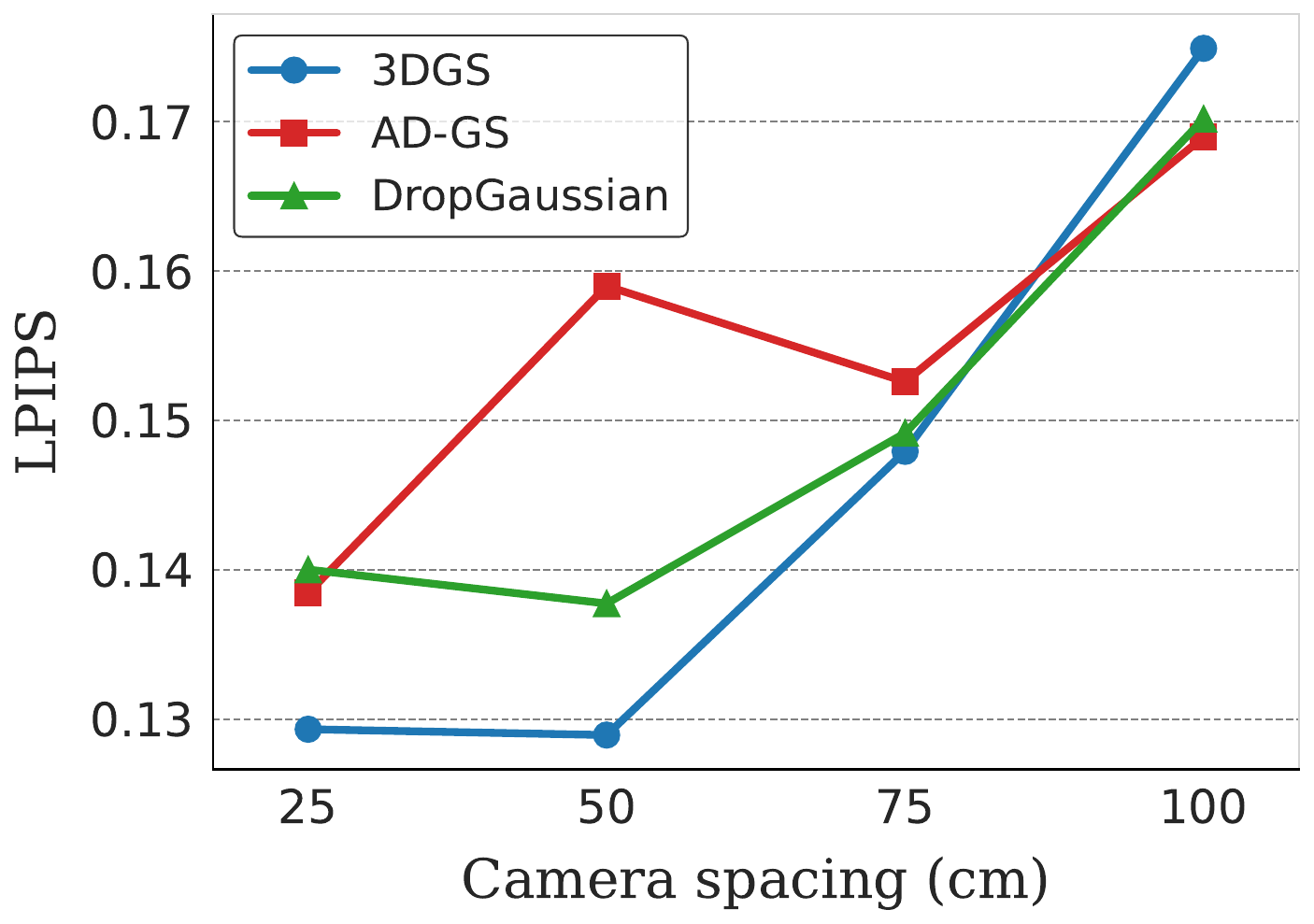}\caption{Trajectories, LPIPS}\end{subfigure}
  \caption{\textbf{3DGS, AD-GS, and DropGaussian across 3D camera grids with RoMa initialization.} Full comparison across SSIM, PSNR and LPIPS for varying grid spacings, averaged over nine scenes. Top: evaluation on 100 off-grid test views distributed throughout the capture volume. Bottom: evaluation on continuous test trajectories, averaged over five lines through the volume. The corresponding SSIM results are shown in Figure~\ref{fig:across-capture-volume-roma} in the main paper.}
  \label{fig:om_capture_volume}
\end{figure*}

The main paper reports SSIM in most of the analysis.
This section gives PSNR and LPIPS for the same experiments, with the SSIM plot repeated for reference.
Higher PSNR is better and lower LPIPS is better.
We first evaluate a line of cameras at 25, 50 and 100\,cm spacing.
Figure~\ref{fig:om_colmap_vs_roma} compares COLMAP and RoMa initial points for 3DGS, and Figure~\ref{fig:om_3dgs_vs_adgs} compares 3DGS and AD-GS when both start from RoMa initial points.
Next, Figure~\ref{fig:om_salon_bars} reports the planar camera layouts of the \emph{Salon} scene for 3DGS and AD-GS, on both the dense test line and the 85 views of the camera plane.
Figure~\ref{fig:om_metric_vs_distance} then shows how the metrics of 3DGS change as the training cameras move across the depth planes $Z_0$ to $Z_5$, for all four camera spacings and for both COLMAP and RoMa initial points.
Finally, Figure~\ref{fig:om_capture_volume} compares 3DGS, AD-GS and DropGaussian on 3D camera grids, averaged over nine scenes, using off-grid test views and continuous test trajectories.

\FloatBarrier%
\section{Camera Placement}
\label{sec:Camera-Placement-suppl}

\subsection{Frequency-aware same-plane camera placement}
\label{sec:Frequency-Aware Same-Plane Camera Placement}

We have a budget of 12 cameras, and we explore camera placement strategies on a single capture plane, here the $17\times5$ grid of positions at depth $Z_1$. Our idea is that regions with fine detail, such as books, plants or patterned fabric, are harder to reconstruct from few views than plain regions such as walls or the floor. We first take a few images to find where the detail lies, and then place the remaining cameras so that the detailed regions are well covered without leaving any part of the plane far from a camera.

\begin{figure}[!tbp]
    \centering
    \includegraphics[width=\columnwidth]{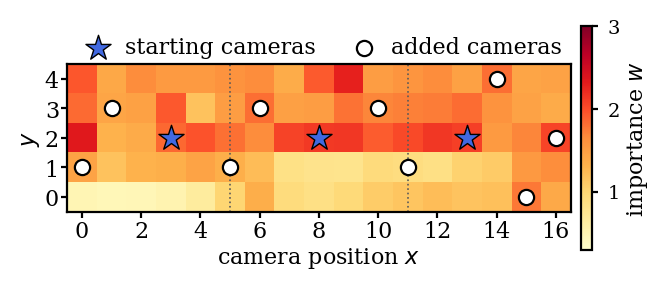}
    \caption{\textbf{Importance map and the resulting placement.} The map gives the importance $w$ of each of the 85 camera positions, built from the three starting images (stars). The dotted lines mark the two averaged columns. Circles show the nine cameras added by the greedy step.}
    \label{fig:importance_map}
\end{figure}

\paragraph{Step 1: Starting cameras.}
We first capture three images at fixed positions in the middle row of the grid, at $(x,y)=(3,2)$, $(8,2)$ and $(13,2)$. These positions do not depend on the scene, and they spread the three cameras evenly across the plane.

\paragraph{Step 2: Measuring detail in each image.}
For each of the three images, we measure the local contrast at every pixel, which is the standard deviation of the intensity in a small window around that pixel (an $11\times11$ Gaussian window with $\sigma=1.5$). The contrast is high on edges and texture, and low on flat regions. We then split the pixels of all the three images into three groups of equal size, with low, medium and high detail. Next, we divide each image into a $5\times5$ grid of blocks and give each block the score
\begin{equation}
s = 3\,h + 1\,m + 0.3\,l,
\end{equation}
where $h$, $m$ and $l$ are the fractions of its pixels with high, medium and low detail within each block. Thus, a block full of texture scores 3 and a completely flat block scores 0.3. Flat blocks still get a nonzero score, so that they are not ignored.

\paragraph{Step 3: From image blocks to camera positions.}
We now need one score for each of the 85 camera positions. For each camera, we determine one of the three images closest to it, and then obtain the block location closest to the field of view of the respective camera. For example, the left image corresponds to columns 0--4 of the camera grid, and each of the blocks in the $5\times 5$ grid of blocks within that image corresponds to the cameras in columns 0--4 and rows 0--4 of the camera grid. Similarly, the middle image corresponds to columns 6--10 of the camera grid and the right image corresponds to columns 12--16. Columns 5 and 11 lie between two images, and we take the average of the two neighboring border column blocks for these cameras. We now obtain an importance map $w(p)$ for every camera position $p$, where $w(p)$ is obtained as the score of the corresponding image block.

\paragraph{Step 4: Adding the remaining nine cameras.}
To take into account the detail visible in each camera as well as the spacing with respect to cameras already placed, let the currently chosen cameras be denoted by the set $S$. We add cameras to this set in an iterative manner. Every candidate camera is assigned an effective score
\begin{equation}
C(p,S) =  w(p) d(p,S),
\end{equation}
$d(p,S)$ is the distance from $p$ to the nearest camera in $S$. We add the cameras one at a time. At each step, we try every free position, include the camera with the highest score, update $S$ and repeat until all 12 cameras are placed. As a result, the new cameras move toward detailed regions. However, since every position also affects the distance of new candidate cameras, the cameras still spread over the whole plane, and no region is left far from a camera (Figure~\ref{fig:importance_map}). 

\begin{figure*}[!tp]
  \centering
  \includegraphics[width=0.9\textwidth]{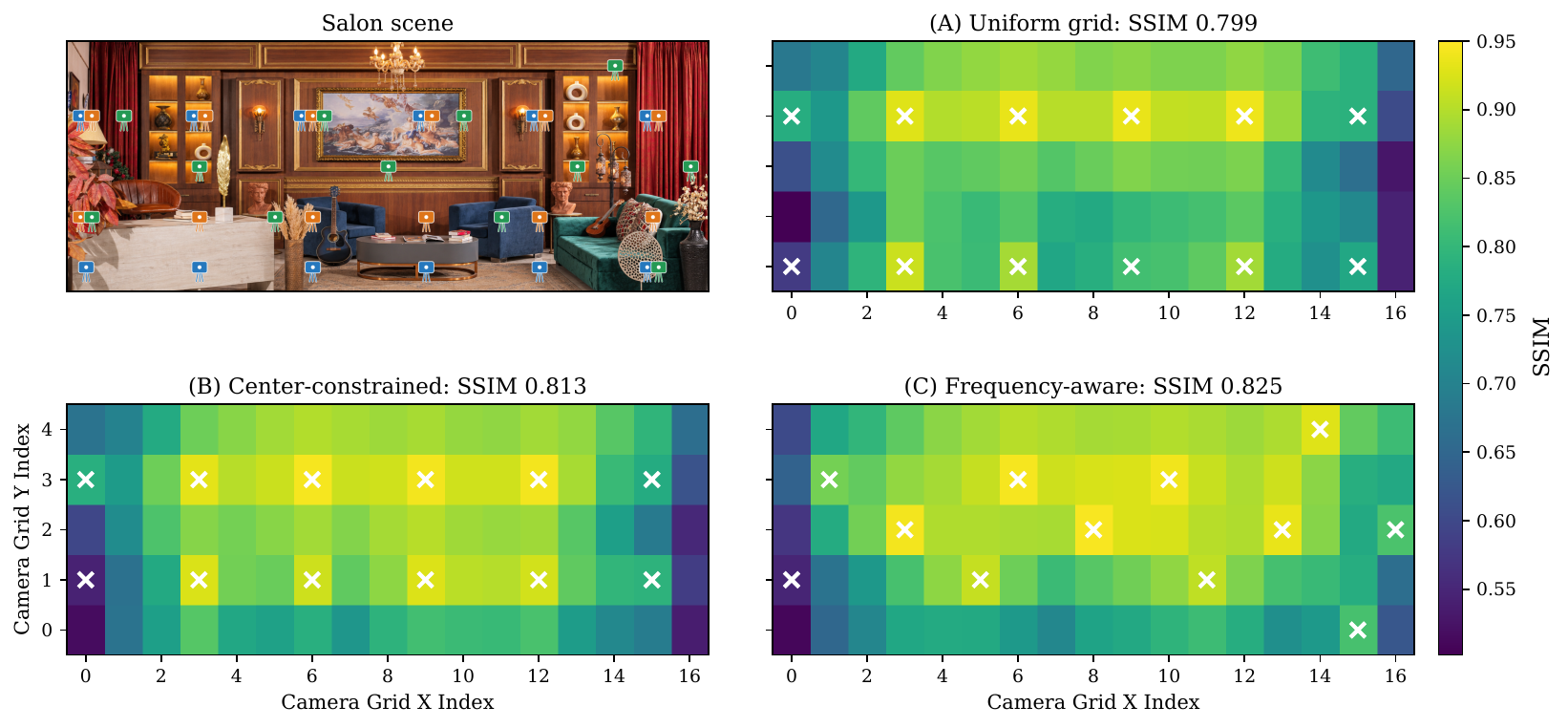}
  \caption{\textbf{Per-view SSIM for three camera placements in \emph{Salon}.} Top left: the training cameras of layouts (A) uniform grid (blue), (B) center-constrained (orange) and (C) frequency-aware (green). Other panels: per-view SSIM of 3DGS with RoMa initial points on the 85 test views of the $Z_0$ plane, with one color scale for all panels, and $\times$ marks a training camera. Frequency-aware placement (C) gives the highest mean SSIM and the brightest central band.
  }
  \label{fig:salon_ssim_cams}
\end{figure*}

\begin{figure*}[!tp]
    \centering
    \includegraphics[width=0.8\textwidth]{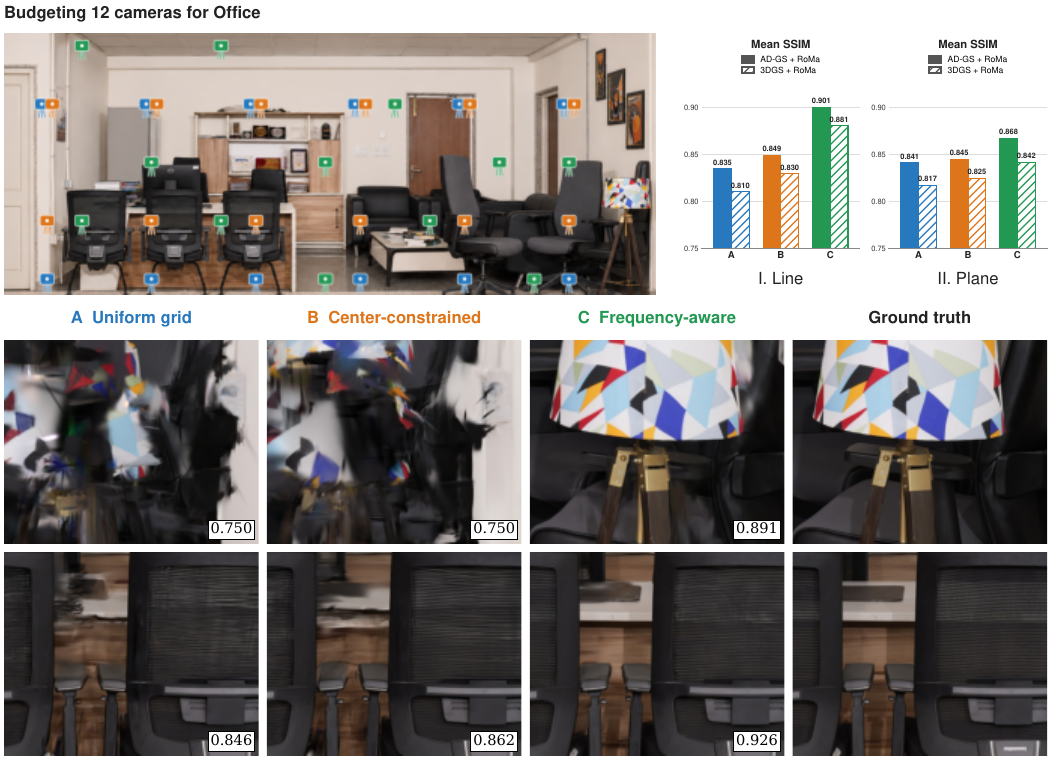}
    \caption{Better camera placement benefits different reconstruction methods. We compare uniform-grid (A), center-constrained (B), and frequency-aware (C) placements under the same 12-camera budget in \emph{Office}. Colors identify placements, and solid and hatched bars report mean SSIM for AD-GS and 3DGS, respectively, both initialized with RoMa. We evaluate along the same densely sampled test line (I) and on a plane of test views (II). Frequency-aware placement yields the highest mean SSIM for both methods on both test sets. The qualitative examples show AD-GS + RoMa results for these placements alongside ground truth, and inset numbers report per-view SSIM.}
    \label{fig:camera_budget_office}
\end{figure*}

Figure~\ref{fig:salon_ssim_cams} shows the SSIM heatmap for the three camera placement strategies.
Figure~\ref{fig:camera_budget_office} shows the comparison of the camera placement strategies for the \emph{Office} scene.

\begin{figure*}[!t]
    \centering
    \includegraphics[width=0.68\textwidth]{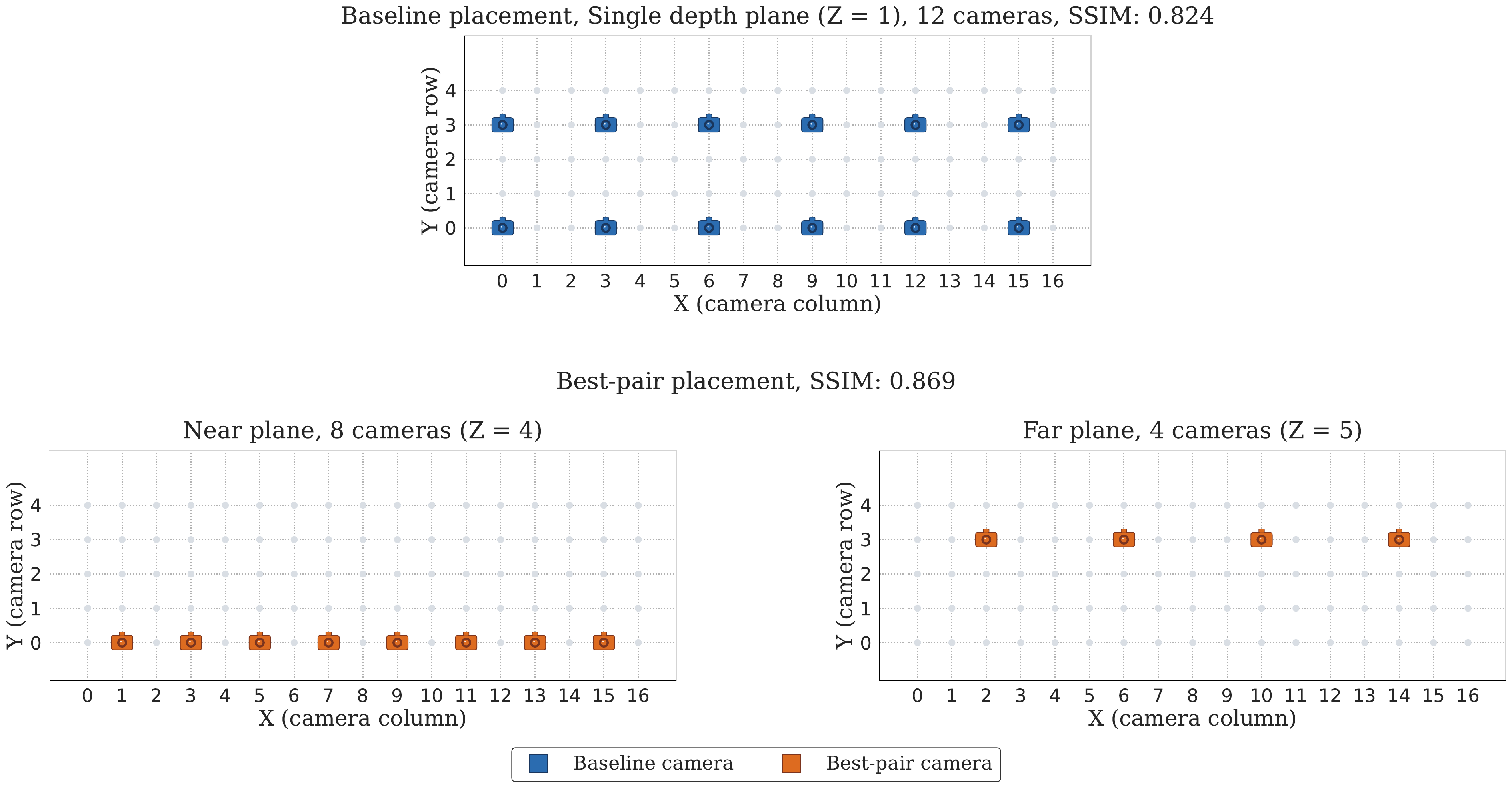}
    \caption{\textbf{Effect of splitting the camera budget across two depth planes instead of one, for the \emph{Salon} scene (12-camera budget).}
    \textbf{Top:} the baseline placement, with all 12 cameras uniformly spaced on a single depth plane $Z_1$ (SSIM $= 0.824$).
    \textbf{Bottom:} the best two-plane split found by sweeping depth pairs, with eight cameras on $Z_4$ and four on $Z_5$ (SSIM $= 0.869$), which outperforms the single-plane baseline.
    All variants are evaluated with AD-GS and RoMa initial points on a densely sampled test line near depth $Z_0$.
    }
    \label{fig:camera_placement_across_plane}
\end{figure*}

\begin{figure*}[!t]
    \centering
    \ContinuedFloat
    \includegraphics[width=0.72\textwidth]{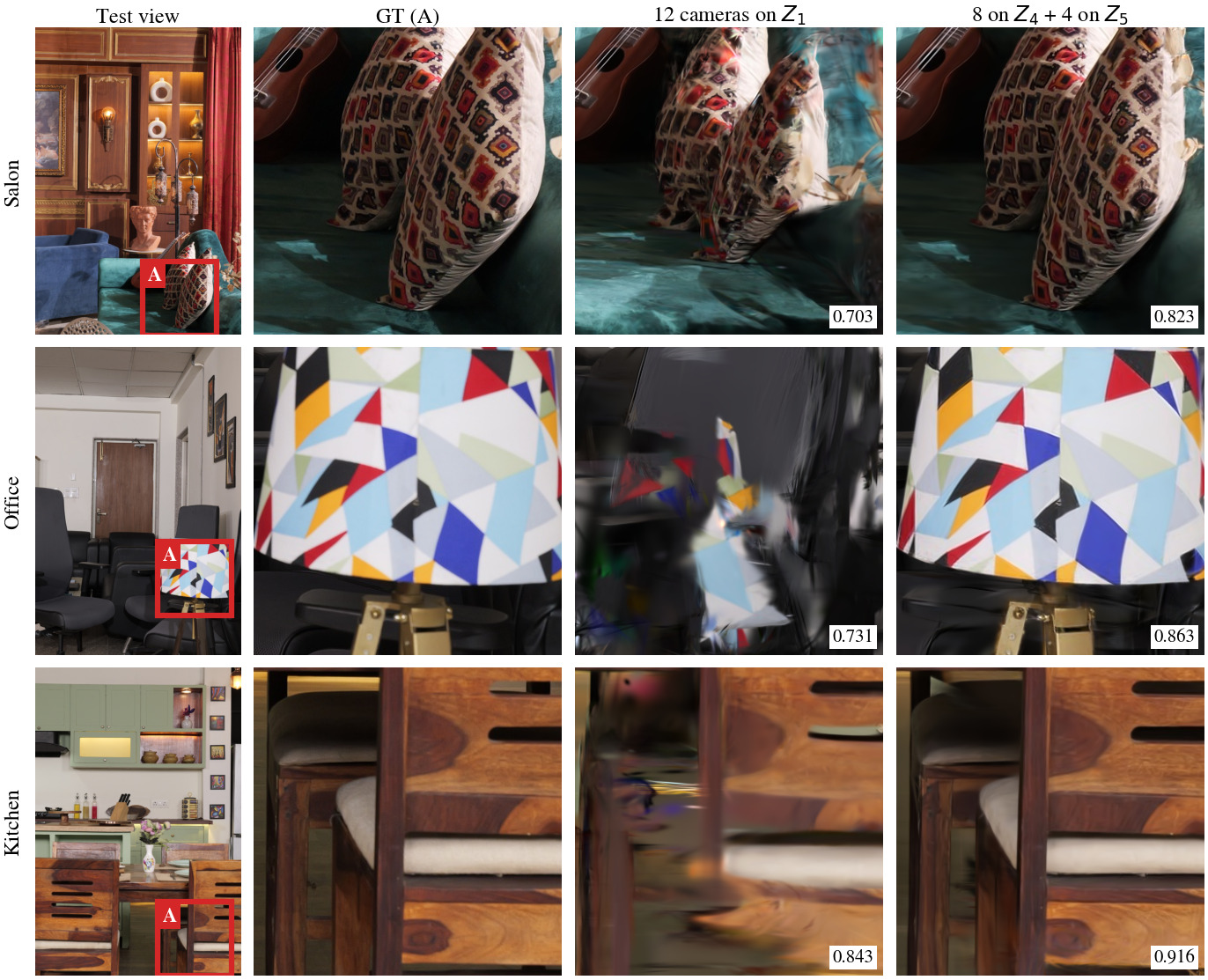}
    \caption{\textbf{Effect of splitting the camera budget across two depth planes (continued).} Test views rendered by AD-GS with RoMa initial points for the 12-camera baseline on $Z_1$ and for eight cameras on $Z_4$ with four on $Z_5$, which is the best pair for these three scenes. For each scene, we show a view with one of the largest gains in SSIM, and the number on each crop is the SSIM of the full view.}
\end{figure*}

\subsection{Across-plane camera placement}
\label{sec:Across-Plane Camera Placement}

Next, we test whether placing the cameras on different depth planes helps, compared with placing all of them on one plane. We do this experiment for the same 12-camera budget.
In the baseline, all 12 cameras lie on the plane nearest to the scene, $Z_1$, as shown in Figure~\ref{fig:camera_placement_across_plane}(top row).
To find better camera placement, we try a variant where eight cameras lie on one plane and the remaining four on a second plane, and we try all pairs of the five planes $Z_1$ to $Z_5$.
We train AD-GS with RoMa initial points for every placement and evaluate on the same densely sampled test line.
Figure~\ref{fig:camera_placement_across_plane}(bottom row) shows one such placement in \emph{Salon}, with eight cameras on $Z_4$ and four on $Z_5$, which raises SSIM from 0.824 to 0.869 over the baseline.
Figure~\ref{fig:camera_placement_across_plane} (continued) shows rendered test views for \emph{Salon}, \emph{Office} and \emph{Kitchen}, in which the best pair places eight cameras on $Z_4$ and four on $Z_5$.
The 12-camera baseline distorts foreground objects such as the cushions in \emph{Salon}, the lamp in \emph{Office} and the chair in \emph{Kitchen}, while the two-plane placement recovers their shape and texture.
However, the best pair depends on the scene, and this pair is the best in four of the nine scenes.

\twocolumn[{%
    \section{Per-Scene Analysis}
    \label{app:per_scene_peak_valley_100}
    \subsection{Staircase Lounge}
    \label{app:scene_staircase_lounge}
    \centering
    \includegraphics[width=0.66\textwidth]{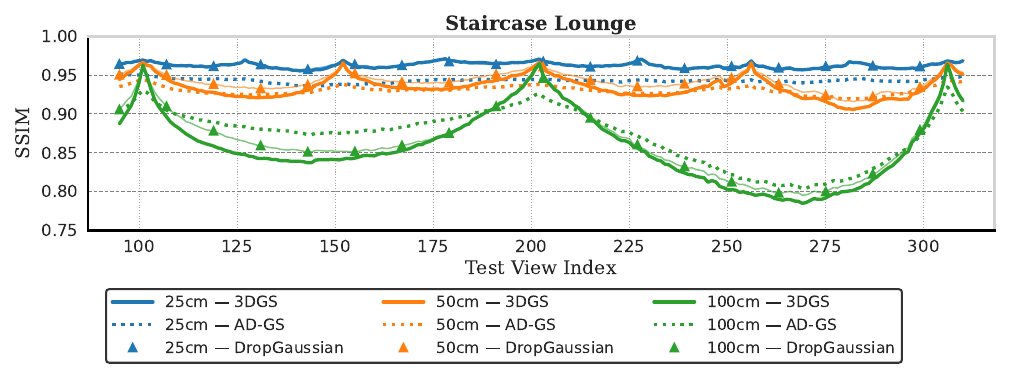}\\[2pt]
    \includegraphics[width=0.54\textwidth]{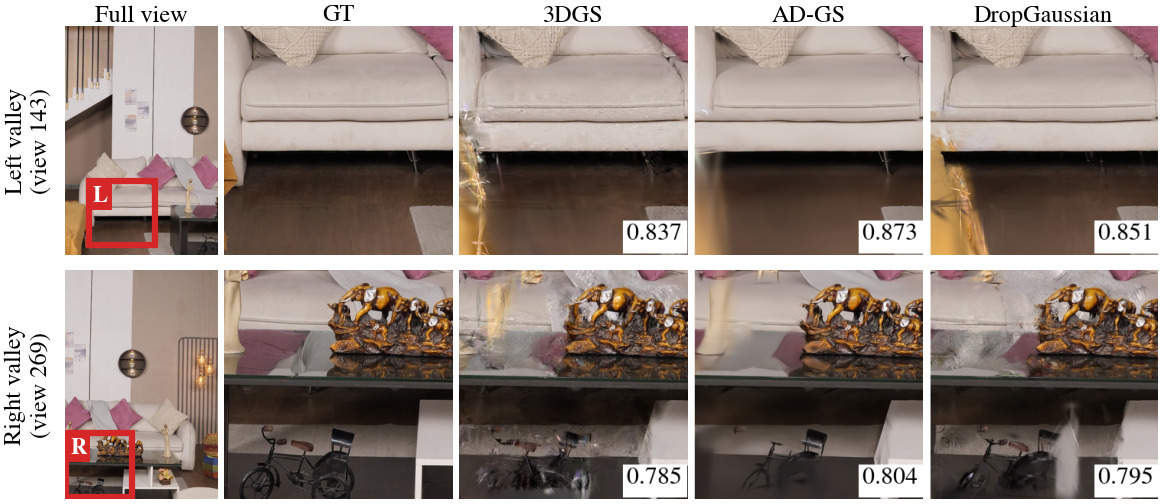}
    \captionof{figure}{\textbf{\emph{Staircase Lounge}: SSIM along the test line.}
    \textbf{Top:} all camera spacings.
    \textbf{Bottom:} the lowest view of the left and the right valley at 100\,cm, with crops of region L and R rendered by 3DGS, AD-GS and DropGaussian with cameras 100\,cm apart. The box in the full view marks the region shown in the crops. The number is the SSIM of the full view.}
    \label{fig:pv100_staircase_lounge}
    \vspace{0.8em}
    \captionsetup{type=figure}
    \subcaptionbox{Two views, increasing separation\label{fig:views_staircase_lounge_a}}{\includegraphics[width=0.26\textwidth]{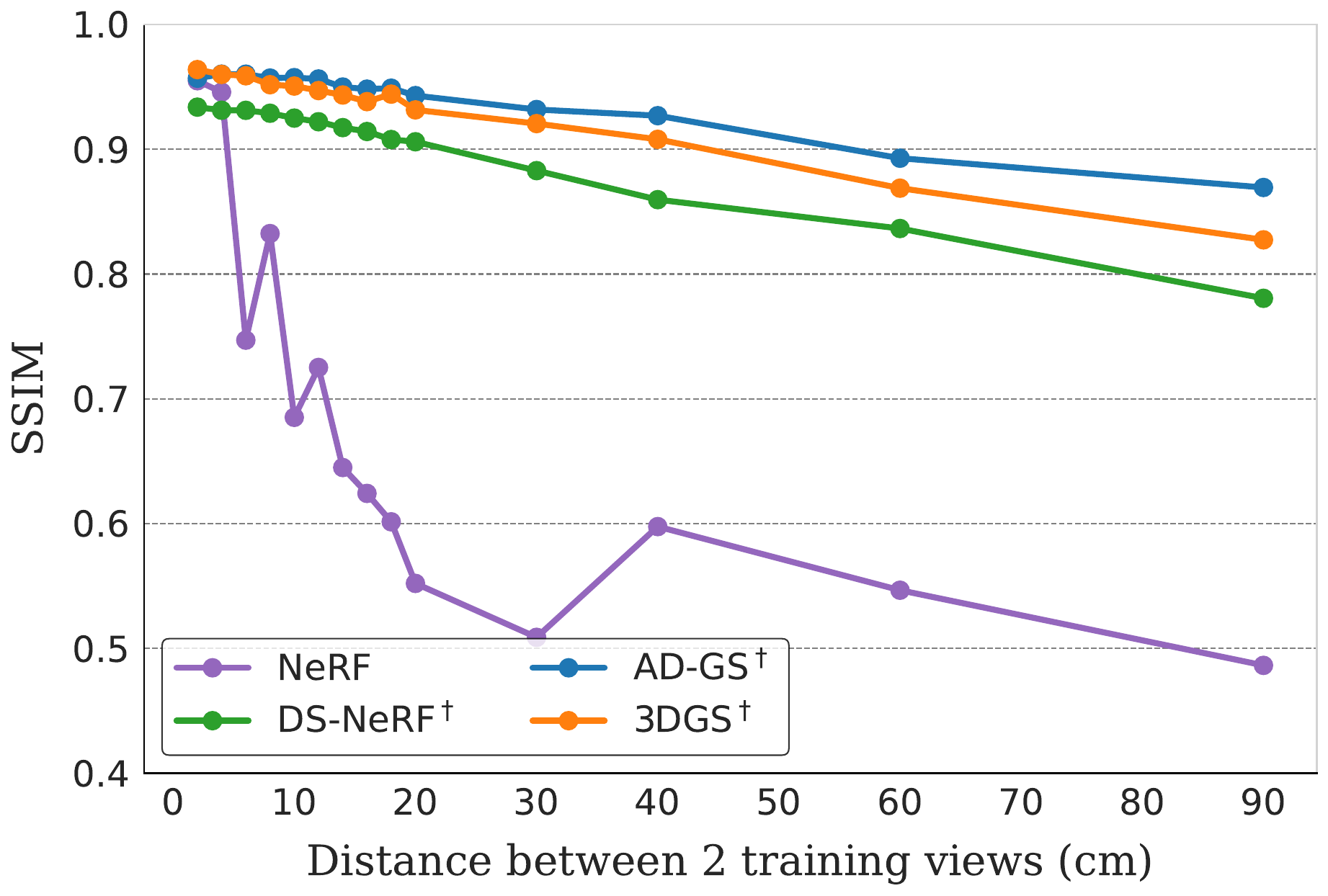}}
    \hspace{0.06\textwidth}
    \subcaptionbox{More views, fixed nearest pair\label{fig:views_staircase_lounge_b}}{\includegraphics[width=0.26\textwidth]{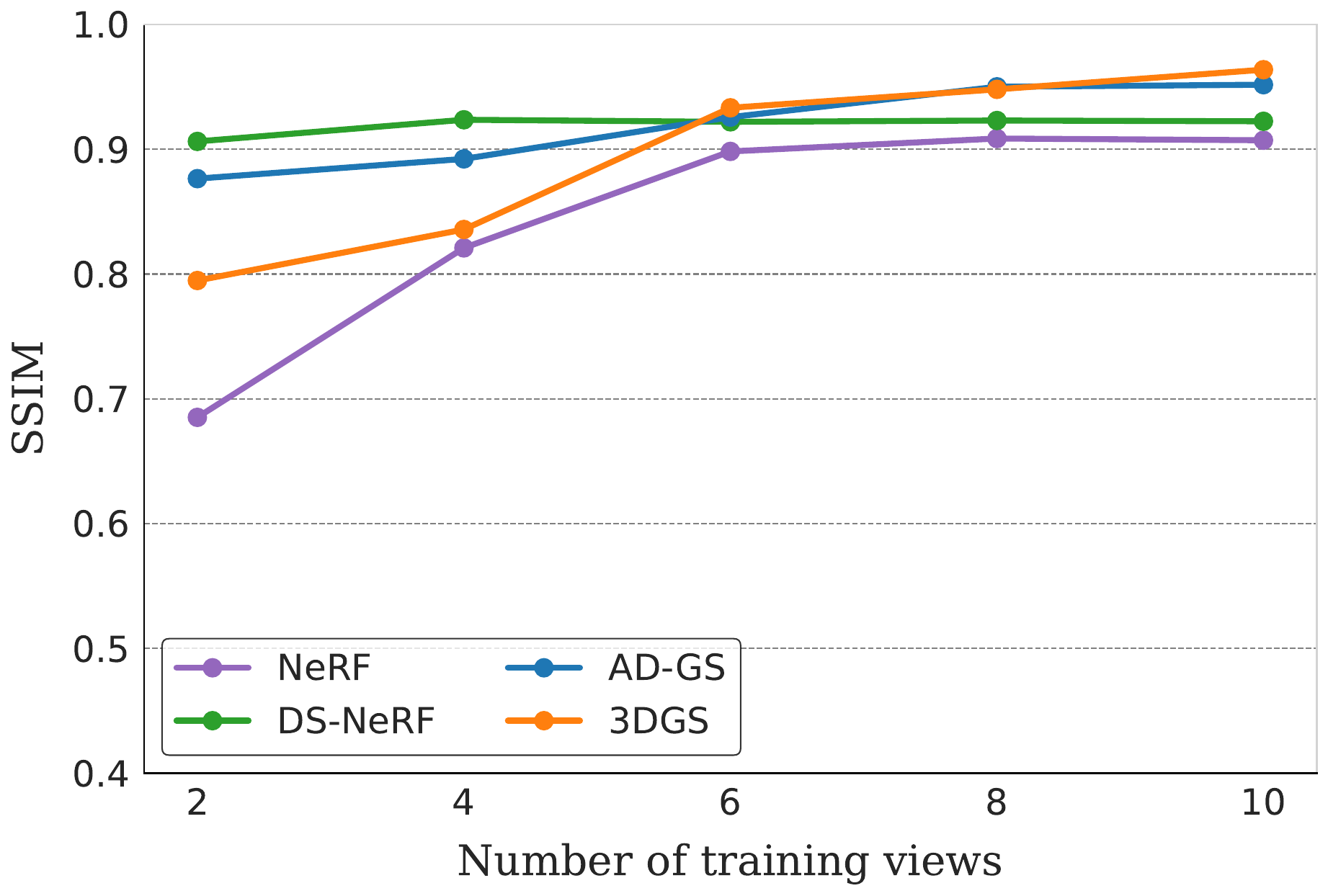}}\\[4pt]
    \subcaptionbox{Two views 90\,cm apart, region B\label{fig:views_staircase_lounge_c}}{\includegraphics[width=0.66\textwidth]{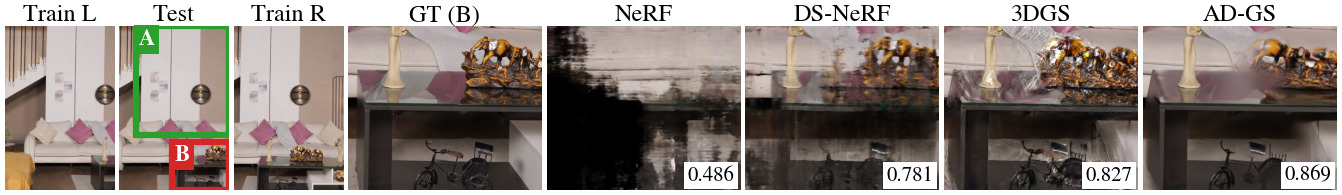}}\\[4pt]
    \subcaptionbox{Two views 10\,cm apart, region C\label{fig:views_staircase_lounge_d}}{\includegraphics[width=0.53\textwidth]{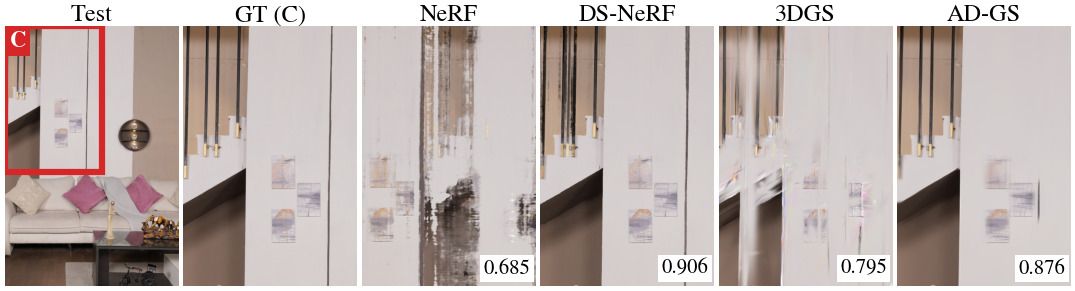}}
    \caption{\textbf{\emph{Staircase Lounge}: two views and more views.}
    \textbf{(a), (b):} SSIM at the fixed test view of this scene. $\dagger$ indicates the best variant of a method.
    \textbf{(c):} the two training views and the test view for the widest pair, with crops of region B.
    \textbf{(d):} the test view and crops of region C for the first point of (b), two views 10\,cm apart.
    The number in each crop is the SSIM of the full view.}
    \label{fig:views_staircase_lounge}
    
}]

\twocolumn[{%
    \centering
    \captionsetup{type=figure}
    \ContinuedFloat
    \subcaptionbox{SSIM of 3DGS for each depth group\label{fig:views_staircase_lounge_e}}{\includegraphics[width=0.34\textwidth]{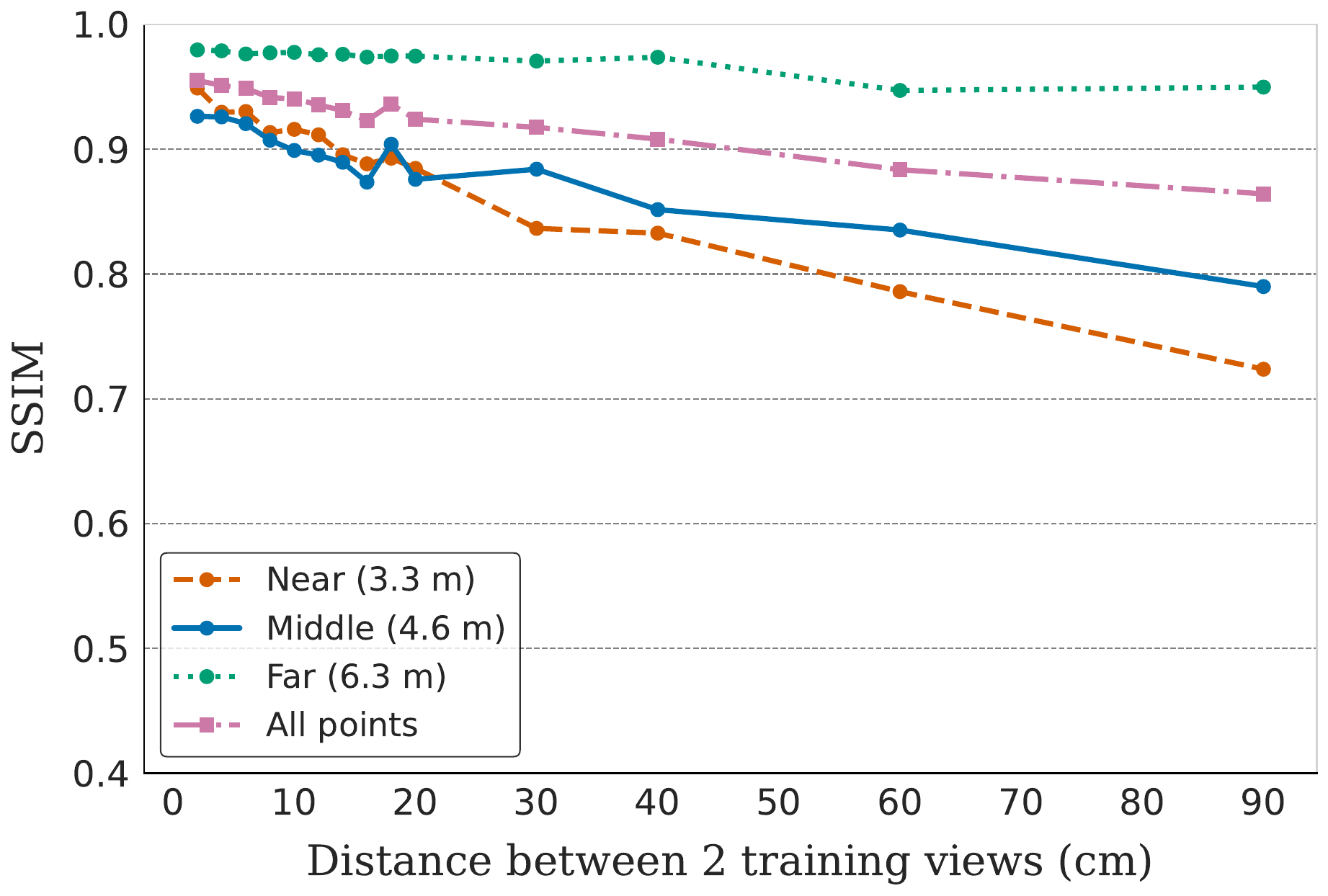}}\\[4pt]
    \subcaptionbox{Disparity between the middle view of a line of cameras and the other views\label{fig:views_staircase_lounge_f}}{\includegraphics[width=0.92\textwidth]{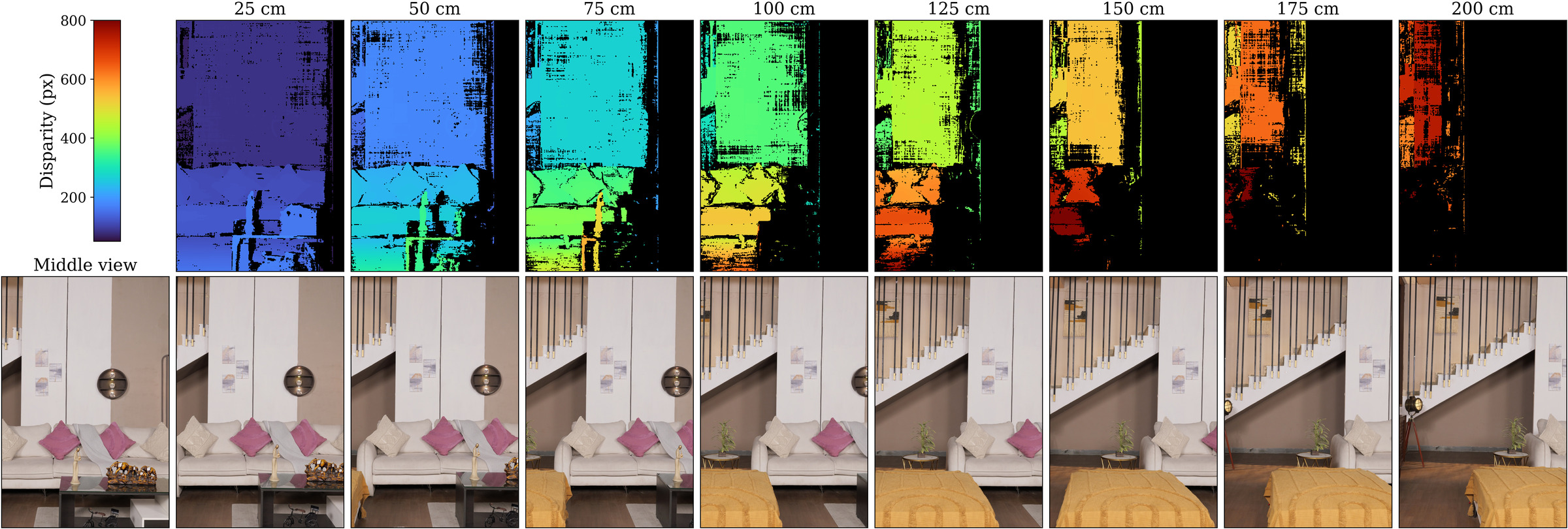}}
    \caption{\textbf{\emph{Staircase Lounge}: two views (continued).}
    \textbf{(e):} SSIM of 3DGS for each depth group. We use RoMa initial points of each run, placed in the test view and split by depth into near (the table, the bicycle and the elephant), middle (the sofa) and far (the frames on the wall, the lamp and the staircase). For every point, SSIM is computed in the $11\times11$ pixel window centered on it, and then averaged over the points of the group. ``All points'' uses the points of all three groups. The number in the legend is the median depth of each group.
    \textbf{(f):} disparity between two views on the plane $Z_0$. The reference view is fixed at the middle of the horizontal line of cameras at height $Y_2$, and the second view is taken from the same line, moving away from it in steps of 25\,cm up to 200\,cm. We compute the disparity with semi-global matching~\cite{hirschmuller2008sgm} after rectifying each pair and show all maps on one common scale, where black marks pixels without a match. The bottom row shows the reference view and the second view at each distance.}
    \vspace{1.0em}
}]

\begin{figure*}[!t]
    \centering
    \includegraphics[width=\textwidth]{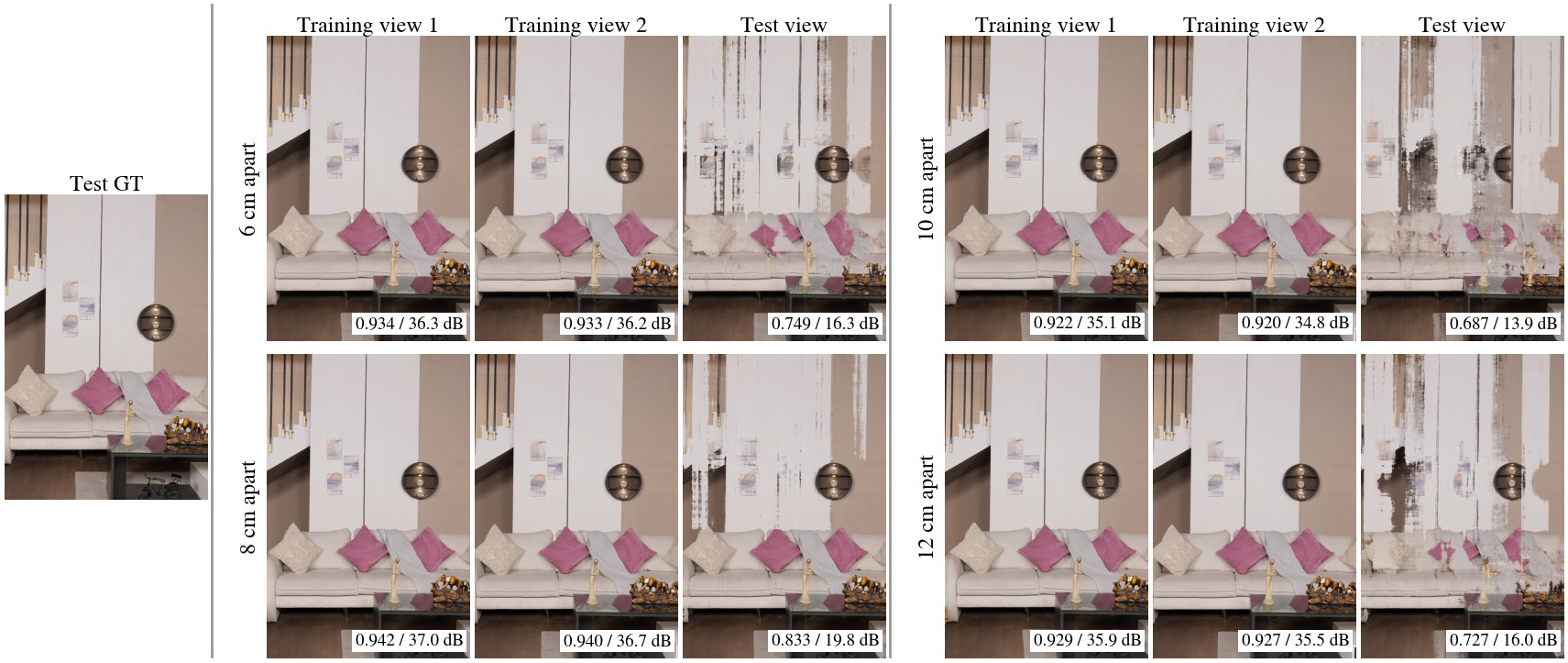}
    \caption{\textbf{\emph{Staircase Lounge}: NeRF with two views.}
    \textbf{Left:} the ground truth of the test view.
    Then the NeRF renders of the two training views and the test view, for two views 6 and 8\,cm apart (middle) and 10 and 12\,cm apart (right).
    The numbers are the SSIM and PSNR of each full view.}
    \label{fig:nerf_dips_staircase_lounge}
\end{figure*}

From the plot (Figure~\ref{fig:pv100_staircase_lounge}), we can clearly see that the right valley at 100\,cm is deeper than the left.
In the views corresponding to both valleys, the upper part is mostly a white wall, and the lower part contains many objects.
Around the left valley, there is a plain sofa and a wooden floor (region L), which are low-frequency objects, and thus every method stays above 0.8 SSIM.
Around the right valley, the glass table, the elephant sculpture and the toy bicycle (region R) are high-frequency objects.
The bicycle has thin spokes, so every method fails there, either with floaters or with blur. The gap between methods is small, and all methods perform poorly compared to the region in the left valley.

When training with two views, the quality drops slowly as the views move apart, since most of the target view is a plain wall (region A, Figure~\ref{fig:views_staircase_lounge}a).
The errors come from region B (Figure~\ref{fig:views_staircase_lounge}c), where the objects are not common to both training views.
Unlike the other methods in the two-views plot, the SSIM of NeRF does not drop smoothly as the views move apart, but oscillates between 6 and 30\,cm (Figure~\ref{fig:views_staircase_lounge}a).
These oscillations need a careful look, so we show the NeRF renders of both training views and the test view (Figure~\ref{fig:nerf_dips_staircase_lounge}).
Between 6 and 8\,cm, NeRF renders the training views better at 8\,cm, while the test view at 6\,cm has vertical stripes and dark spots on the white wall.
NeRF starts from random weights, and the training can settle at different local optima.
Thus, at 6\,cm, NeRF gets stuck at a worse local optimum, and the large gap appears in the test view.
At 10 and 12\,cm, the test view is broken in both cases and both images are roughly equally badly distorted.
Thus, the difference in SSIM and PSNR between them needs to be seen in this context.
NeRF learns only from the colors of the training images.
On a white wall without texture, a surface at almost any depth gives the same color in both training views, so the colors do not tell NeRF where the wall is.
Thus, at every spacing, NeRF renders both training views almost perfectly, but places parts of the wall at wrong depths.
Since the cameras move sideways, these parts shift sideways in the test view, and show up as vertical stripes.
In contrast, DS-NeRF uses sparse depth, and 3DGS and AD-GS start from initial points on the wall.
This fixes the depth of the wall, so their SSIM drops smoothly as the views move apart, without these dips.

In the plot that studies the improvement in performance as the number of views increases (Figure~\ref{fig:views_staircase_lounge}b), the staircase rails and the frames in region C break in the reconstruction (Figure~\ref{fig:views_staircase_lounge}d) of NeRF and 3DGS when trained with only two views.
As more views are added next to this pair, this high-frequency region is recovered better.

Next, for the two-views experiment, we analyze how the performance varies for objects at different depths as the distance between the views increases.
We first take the RoMa initial points, which are matched between the two training views, and obtain their depth in the test view. 
We then classify the points based on their depth into near (the table, the bicycle and the elephant), middle (the sofa), and far (the frames on the wall, the lamp and the staircase). In particular, we divide their inverse depths uniformly into three equally spaced bins between the minimum and maximum inverse depth. 
For every RoMa point, we compute the SSIM of 3DGS in the $11\times11$ pixel window centered on it, and average the SSIM scores over all the points in each group (Figure~\ref{fig:views_staircase_lounge}e). 
As the views move apart, the two views share less of the scene, and thus fewer points remain in each group. The values at large distances therefore rest on fewer points, which can make them less reliable.
We observed that for the near depth objects the SSIM drops more rapidly than the far depth objects in the scene. 

To understand this, we compute the disparity between views of this scene, that is, how many pixels a point shifts from one view to the other (Figure~\ref{fig:views_staircase_lounge}f). The table and the sofa shift much more than the wall behind them, and they are the first to leave the other view as the distance grows.

\twocolumn[{%
    \subsection{Studio}
    \label{app:scene_studio}
    \centering
    \includegraphics[width=0.72\textwidth]{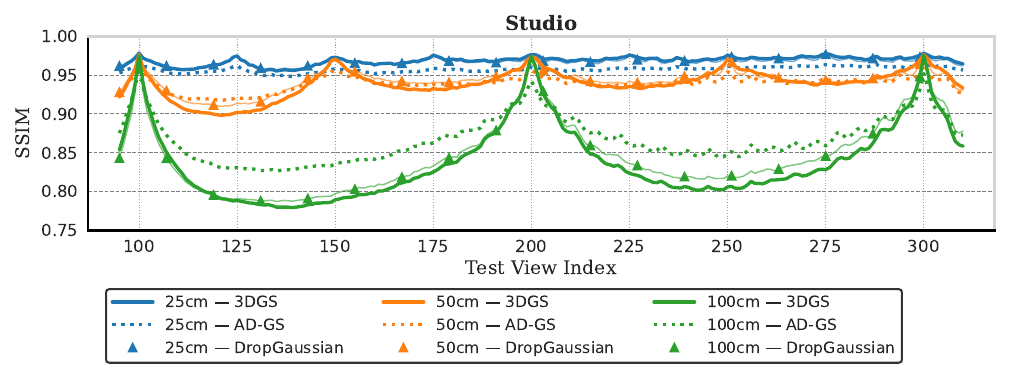}\\[2pt]
    \includegraphics[width=0.54\textwidth]{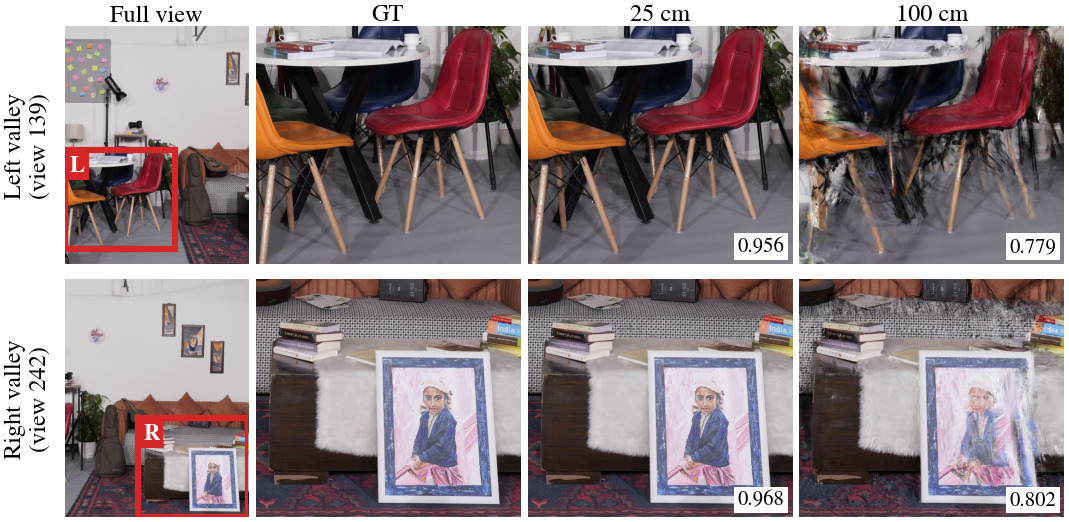}
    \captionof{figure}{\textbf{\emph{Studio}: SSIM along the test line.}
    \textbf{Top:} all camera spacings.
    \textbf{Bottom:} the lowest view of the left and the right valley at 100\,cm, with crops of region L and R rendered by 3DGS with cameras 25\,cm and 100\,cm apart. The number is the SSIM of the full view. The ceiling bar at the top of each view is cropped.}
    \label{fig:pv100_studio}
    \vspace{0.8em}
    \captionsetup{type=figure}
    \subcaptionbox{Two views, increasing separation\label{fig:views_studio_a}}{\includegraphics[width=0.29\textwidth]{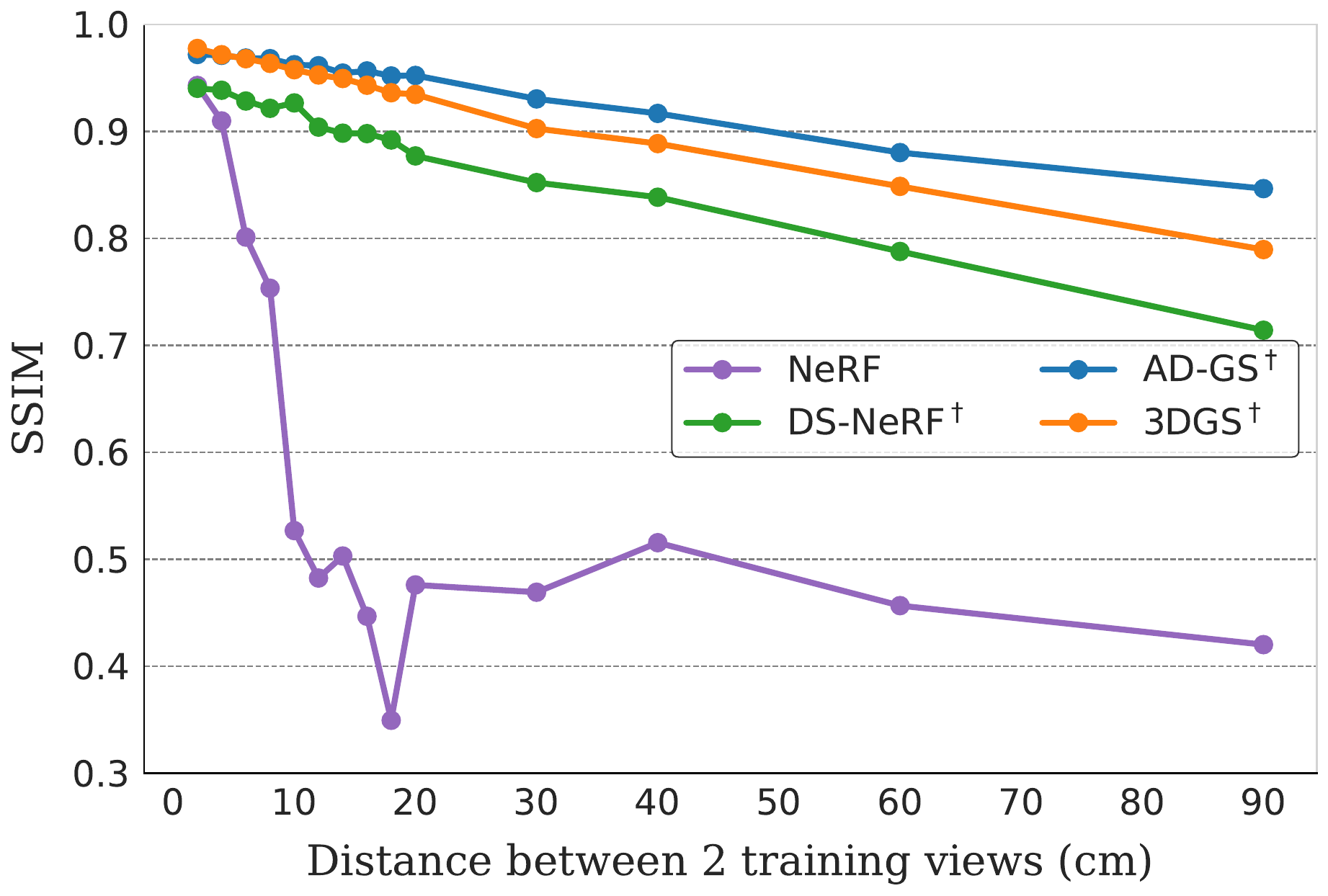}}
    \hspace{0.06\textwidth}
    \subcaptionbox{More views, fixed nearest pair\label{fig:views_studio_b}}{\includegraphics[width=0.29\textwidth]{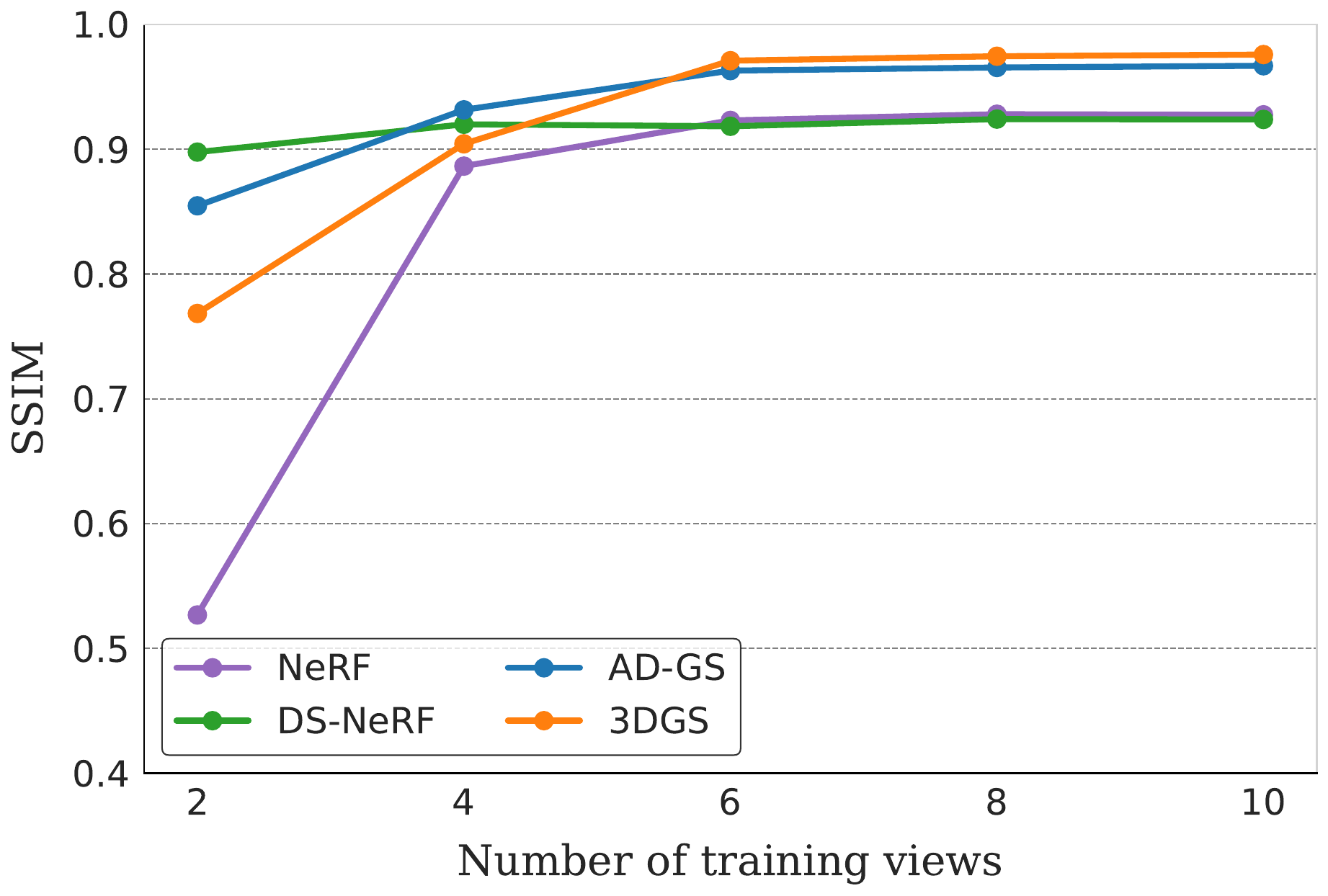}}\\[4pt]
    \subcaptionbox{Two views 2\,cm and 90\,cm apart, region B\label{fig:views_studio_c}}{\includegraphics[width=0.45\textwidth]{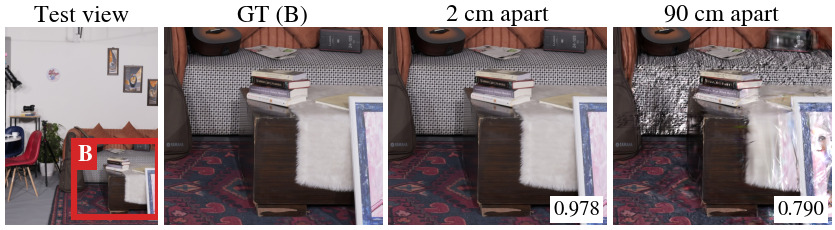}}\\[4pt]
    \subcaptionbox{2, 4 and 10 views, region C\label{fig:views_studio_d}}{\includegraphics[width=0.50\textwidth]{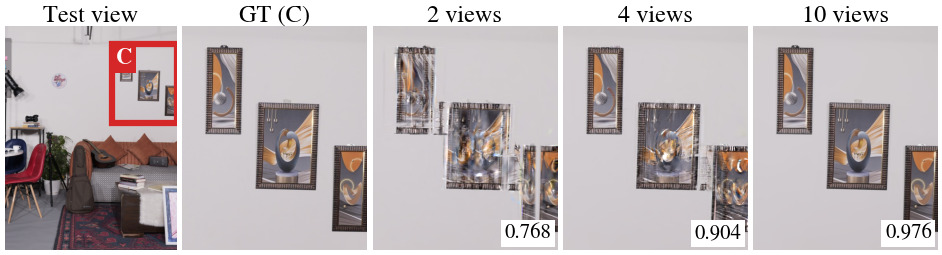}}
    \caption{\textbf{\emph{Studio}: two views and more views.}
    \textbf{(a), (b):} SSIM at the fixed test view of this scene. $\dagger$ indicates the best variant of a method.
    \textbf{(c):} the test view and crops of region B rendered by 3DGS from two views 2\,cm and 90\,cm apart.
    \textbf{(d):} the test view and crops of region C rendered by 3DGS from 2, 4 and 10 views.
    The number in each crop is the SSIM of the full view.}
    \label{fig:views_studio}
    
}]

\twocolumn[{%
    \centering
    \captionsetup{type=figure}
    \ContinuedFloat
    \subcaptionbox{SSIM of 3DGS for each depth group\label{fig:views_studio_e}}{\includegraphics[width=0.34\textwidth]{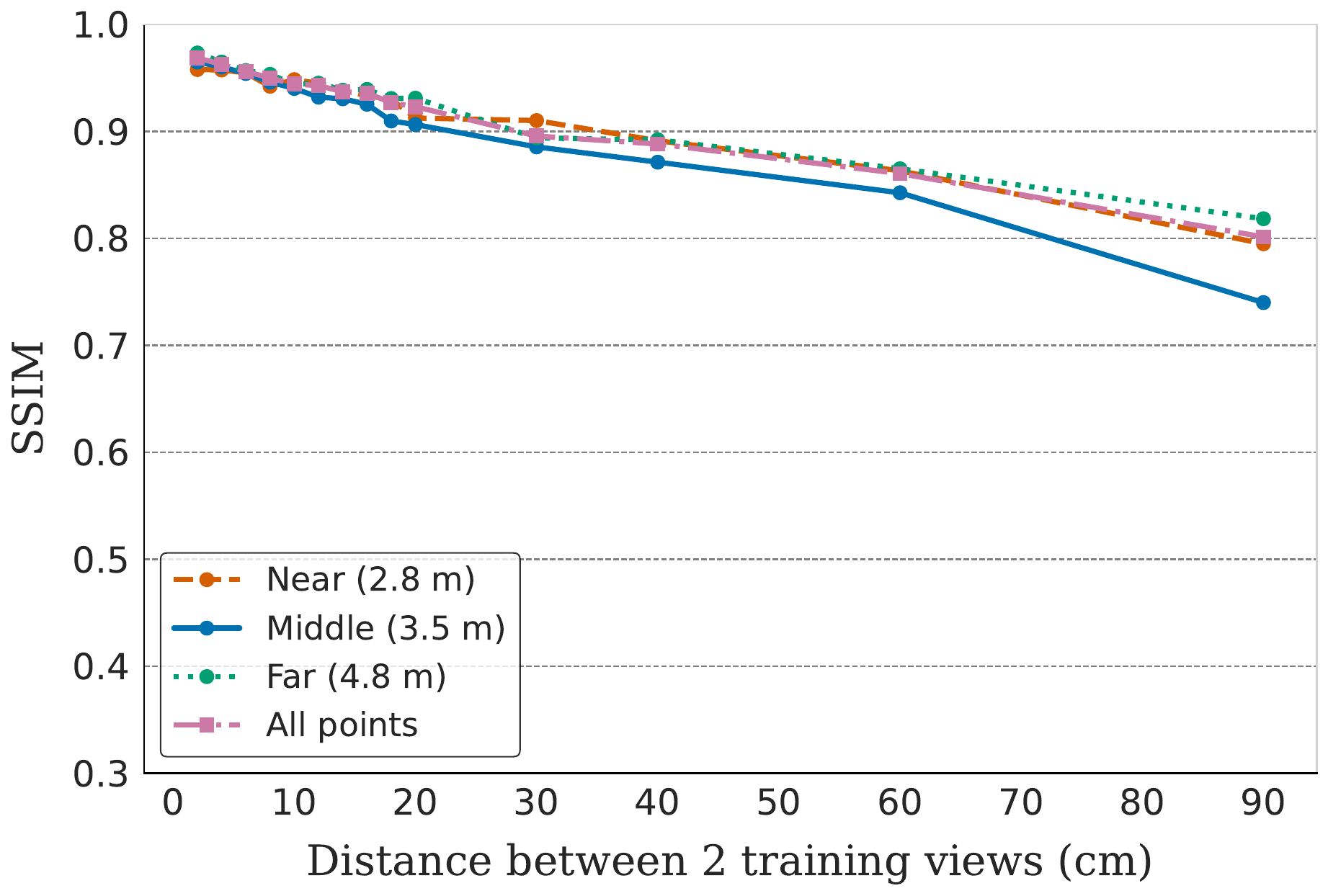}}\\[4pt]
    \subcaptionbox{Disparity between the middle view of a line of cameras and the other views\label{fig:views_studio_f}}{\includegraphics[width=0.92\textwidth]{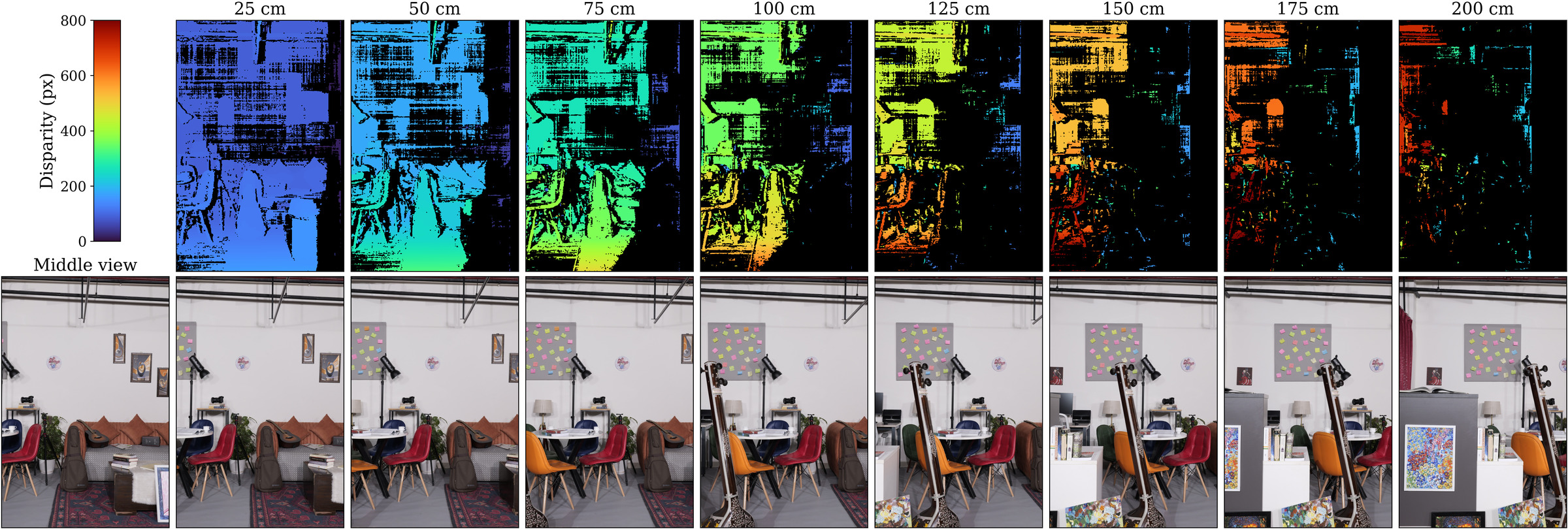}}
    \caption{\textbf{\emph{Studio}: two views (continued).} \textbf{(e):} SSIM of 3DGS for each depth group, computed as for the \emph{Staircase Lounge} (Figure~\ref{fig:views_staircase_lounge}e). \textbf{(f):} disparity between the middle view and the views 25 to 200\,cm away, computed as for the \emph{Staircase Lounge} (Figure~\ref{fig:views_staircase_lounge}f).}
    \vspace{1.0em}
}]

In the Studio, the upper part of every test view is a plain white wall, and the lower part is full of objects, such as chairs, a table, a guitar, plants, a sofa with a patterned blanket.
From the plot (Figure~\ref{fig:pv100_studio}), we see that the SSIM drops between every pair of training cameras as the spacing grows, and at 100\,cm the left and the right valleys are equally deep.
In the views at both these valleys, the wall is rendered almost as good as the ground truth even at 100\,cm, and the errors lie in the lower part.
Around the left valley, the chairs and the table (region L) break into floaters, and around the right valley, the patterned blanket and the framed picture (region R) become blurred.
At 25\,cm, both regions are rendered sharply.

With only two training views, the quality drops slowly as the views move apart, since most of the test view is a plain wall (Figure~\ref{fig:views_studio}a).
The errors come from region B, where the patterned blanket, textured sofa cover and the books are distorted when the views are far apart (Figure~\ref{fig:views_studio}c).
We also see that, as the number of views increases (Figure~\ref{fig:views_studio}b), the frames on the wall in region C which are broken and replicated (Figure~\ref{fig:views_studio}d) with just two views, are better recovered.

We repeat the depth analysis of the \emph{Staircase Lounge} for this scene, in which we split the RoMa initial points by depth and compute the SSIM of 3DGS for each group (Figure~\ref{fig:views_studio}e).
In this scene, the three groups drop at almost the same rate. At 90\,cm, the middle group drops slightly more, since it holds thin structures, such as the plant, the tripod and the chair legs, while the near group lies mostly on the flat rug.

We repeat the disparity analysis that we did for the \emph{Staircase Lounge} for this scene (Figure~\ref{fig:views_studio}f), in which we compute how many pixels a point shifts between the middle view and the views up to 200\,cm away. The chairs and the table in front shift much more than the white wall behind them, and they leave the other view first. The plain wall has few matches at every distance, because it has little texture.

\twocolumn[{%
    \subsection{Salon}
    \label{app:scene_salon}
    \centering
    \includegraphics[width=0.72\textwidth]{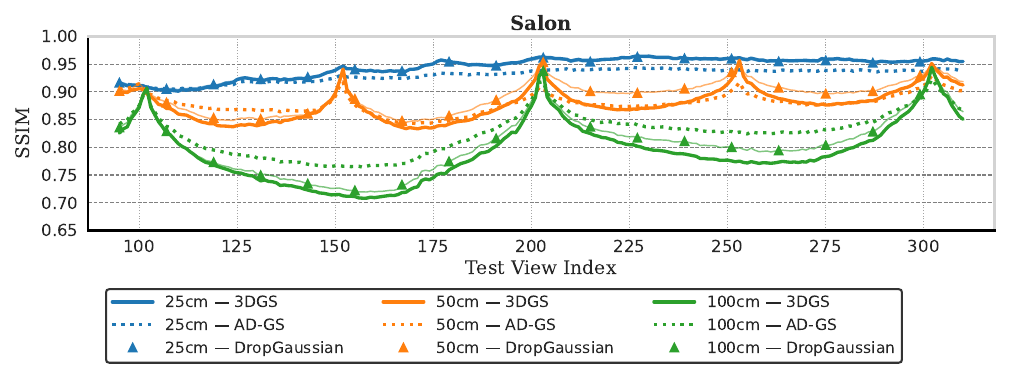}\\[2pt]
    \includegraphics[width=0.54\textwidth]{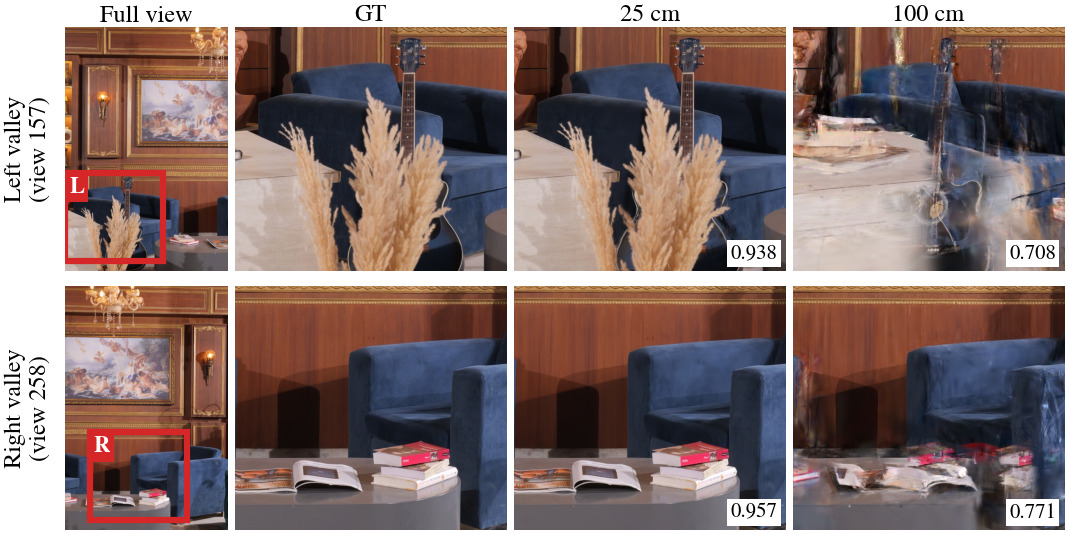}
    \captionof{figure}{\textbf{\emph{Salon}: SSIM along the test line.}
    \textbf{Top:} all camera spacings.
    \textbf{Bottom:} the lowest view of the left and the right valley at 100\,cm, with crops of region L and R rendered by 3DGS with cameras 25\,cm and 100\,cm apart. The number is the SSIM of the full view.}
    \label{fig:pv100_salon}
    \vspace{0.8em}
    \captionsetup{type=figure}
    \subcaptionbox{Two views, increasing separation\label{fig:views_salon_a}}{\includegraphics[width=0.29\textwidth]{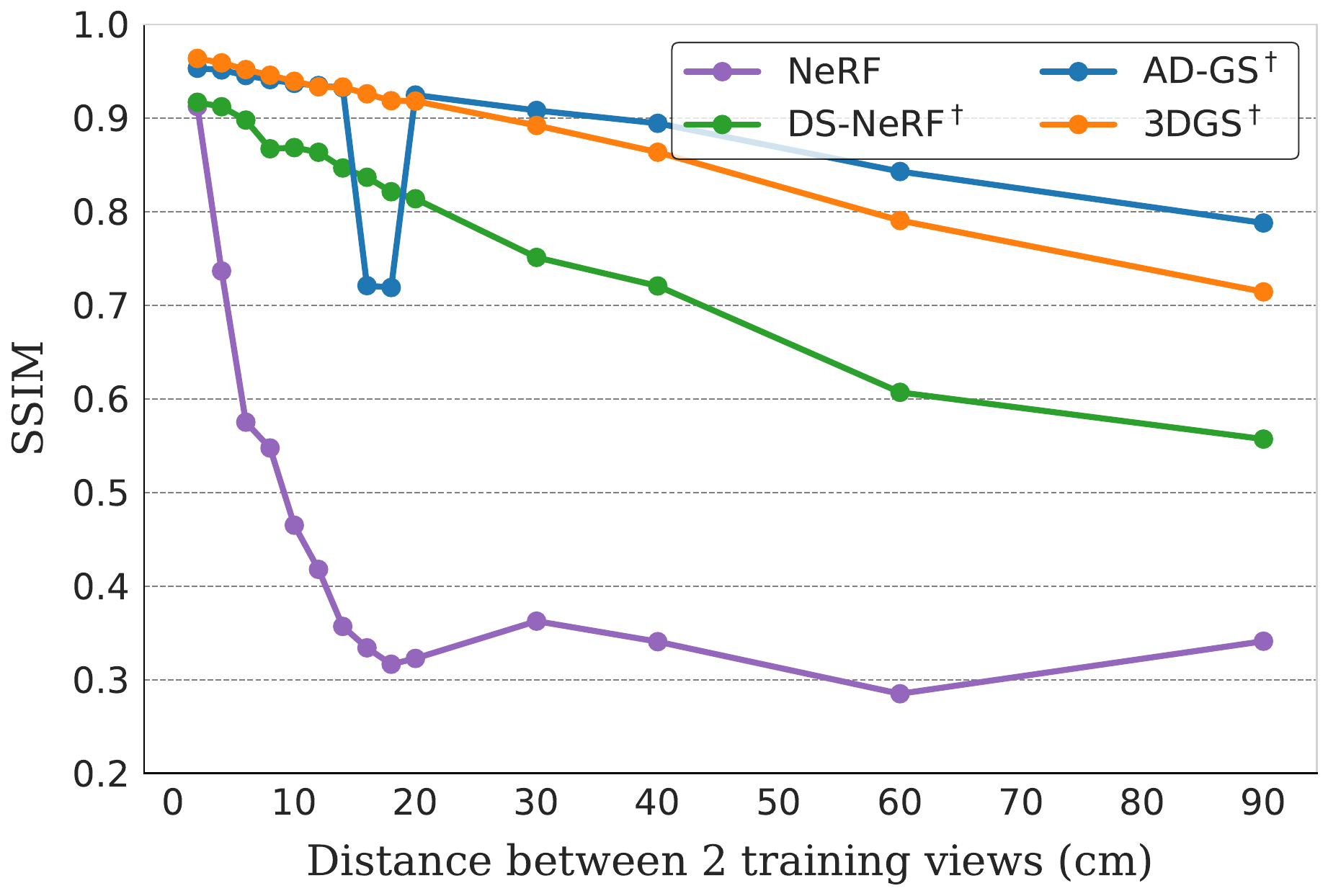}}
    \hspace{0.06\textwidth}
    \subcaptionbox{More views, fixed nearest pair\label{fig:views_salon_b}}{\includegraphics[width=0.29\textwidth]{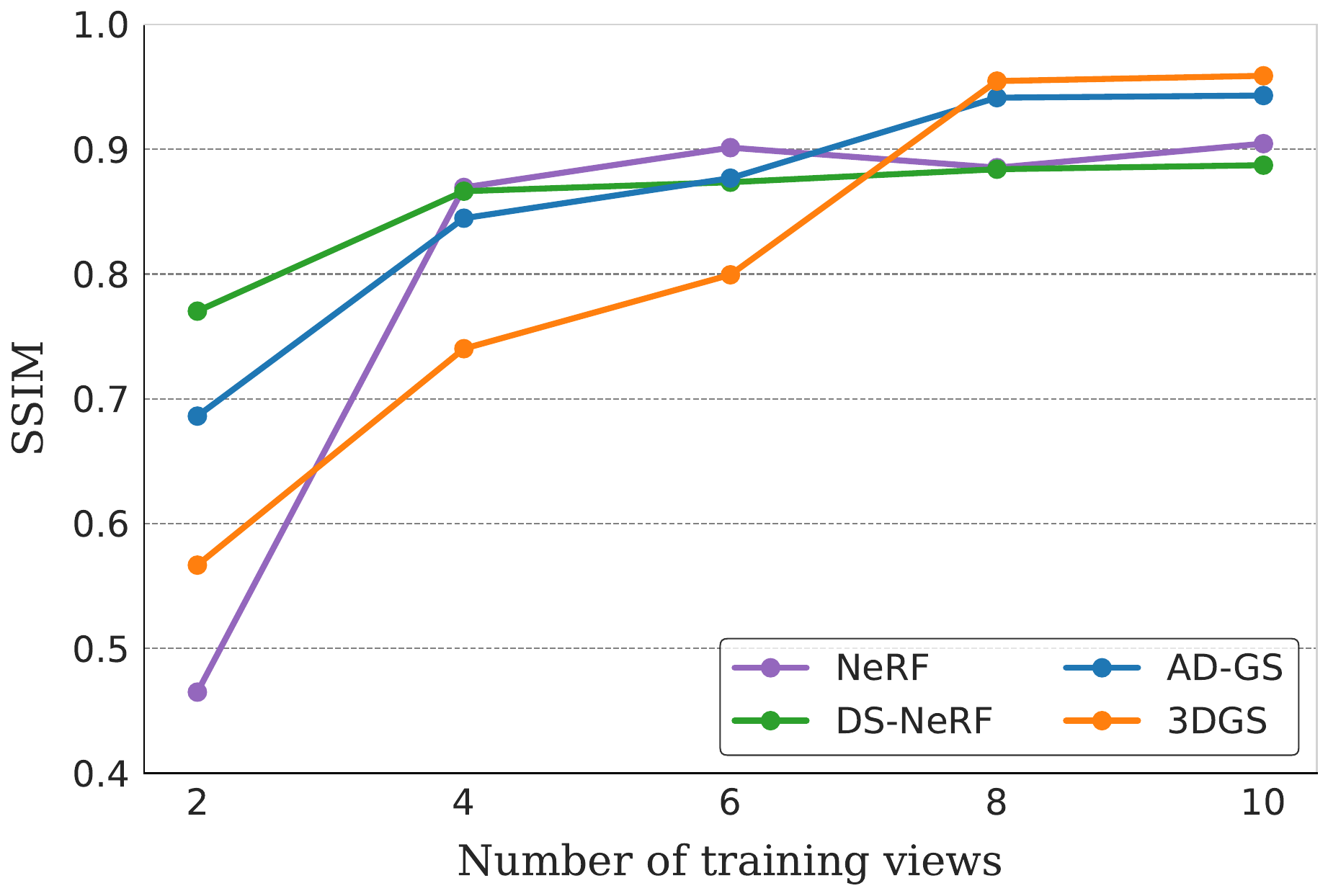}}\\[4pt]
    \subcaptionbox{Two views 2\,cm and 90\,cm apart, region B\label{fig:views_salon_c}}{\includegraphics[width=0.45\textwidth]{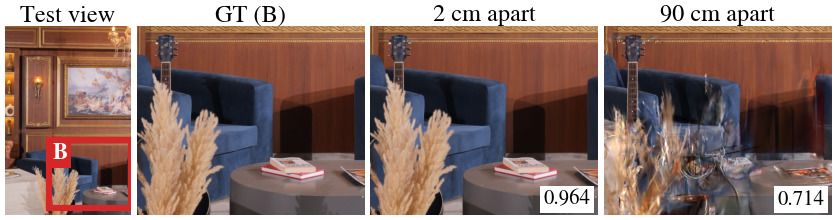}}\\[4pt]
    \subcaptionbox{2, 4 and 10 views, region C\label{fig:views_salon_d}}{\includegraphics[width=0.50\textwidth]{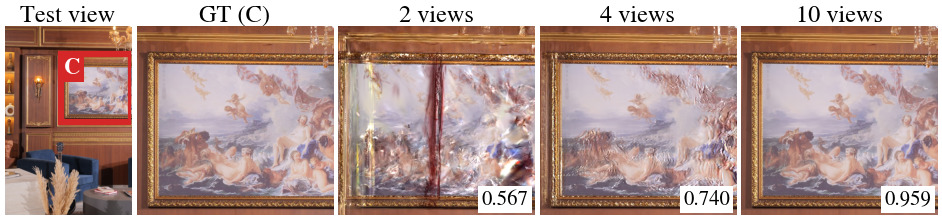}}
    \caption{\textbf{\emph{Salon}: two views and more views.}
    \textbf{(a), (b):} SSIM at the fixed test view of this scene. $\dagger$ indicates the best variant of a method.
    \textbf{(c):} the test view and crops of region B rendered by 3DGS from two views 2\,cm and 90\,cm apart.
    \textbf{(d):} the test view and crops of region C rendered by 3DGS from 2, 4 and 10 views.
    The number in each crop is the SSIM of the full view.}
    \label{fig:views_salon}
    
}]

\twocolumn[{%
    \centering
    \captionsetup{type=figure}
    \ContinuedFloat
    \subcaptionbox{SSIM of 3DGS for each depth group\label{fig:views_salon_e}}{\includegraphics[width=0.34\textwidth]{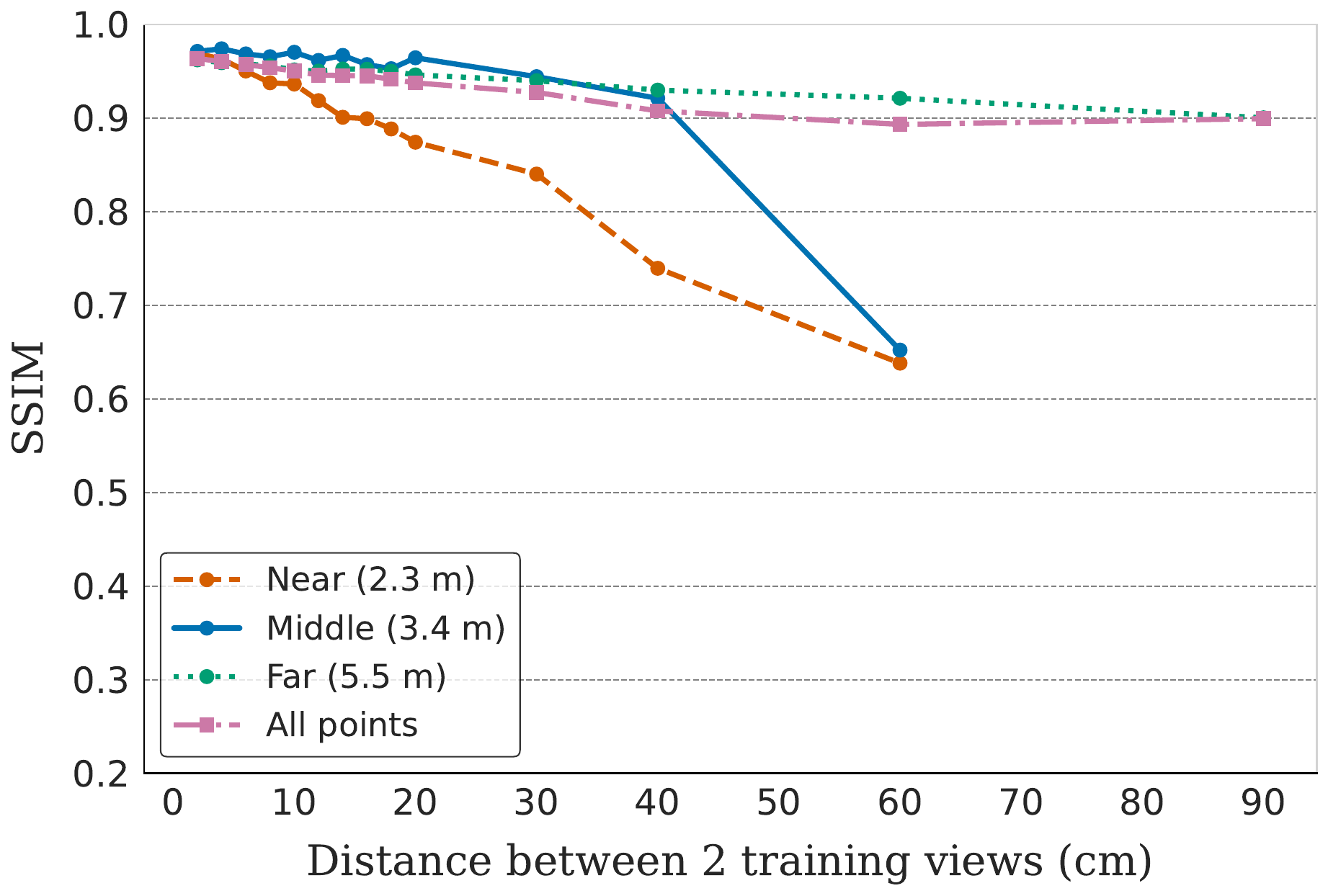}}\\[4pt]
    \subcaptionbox{Disparity between the middle view of a line of cameras and the other views\label{fig:views_salon_f}}{\includegraphics[width=0.92\textwidth]{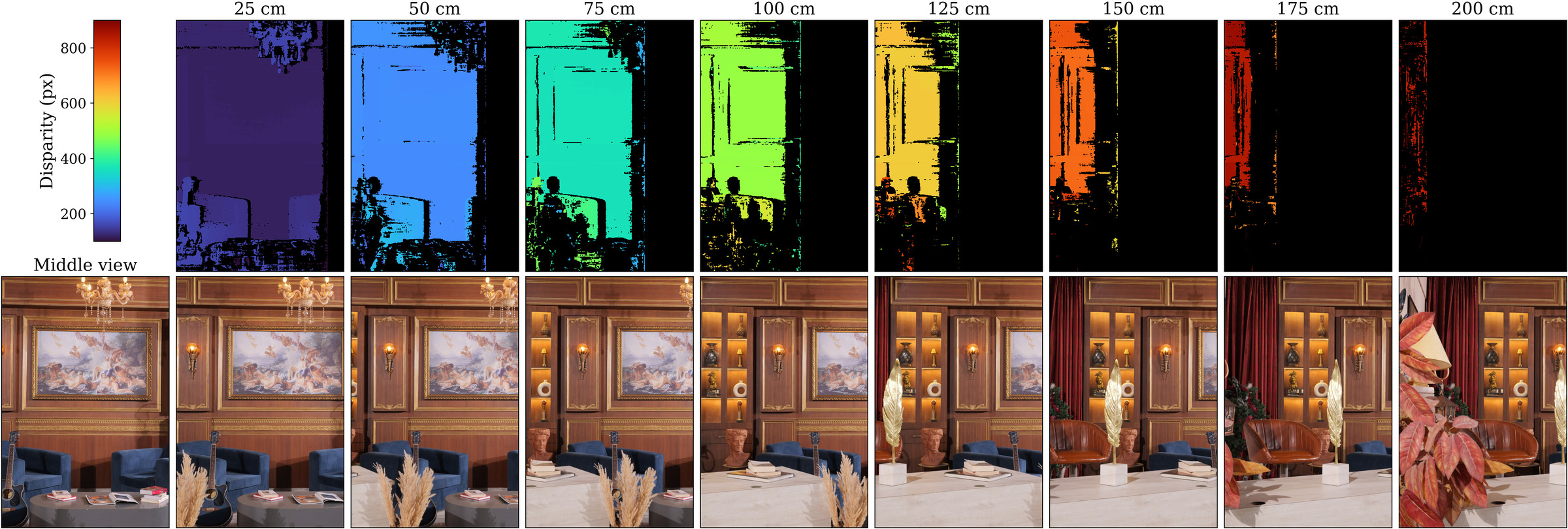}}
    \caption{\textbf{\emph{Salon}: two views (continued).} \textbf{(e):} SSIM of 3DGS for each depth group, computed as for the \emph{Staircase Lounge} (Figure~\ref{fig:views_staircase_lounge}e). \textbf{(f):} disparity between the middle view and the views 25 to 200\,cm away, computed as for the \emph{Staircase Lounge} (Figure~\ref{fig:views_staircase_lounge}f).}
    \vspace{1.0em}
}]

In the Salon, the upper part of every test view is a wooden wall with a large painting, wall lamps and a ceiling fixture, and the lower part contains blue armchairs, a coffee table with books and a tall dried-grass plant close to the camera.
From the plot (Figure~\ref{fig:pv100_salon}), we can see that the left valley at 100\,cm is deeper than the right one.
Around the left valley, the dried grass and the table (region L) are not reconstructed at all and replicas appear at 100\,cm.
Around the right valley, the books and the armchair (region R) become blurred and replicas. The wall and the painting are rendered well in both views, and at 25\,cm every region is rendered sharply.

With two training views, the dried grass and the armchair in region B break when the views are far apart (Figure~\ref{fig:views_salon}c).
In \emph{Salon}, AD-GS fails at 16 and 18\,cm and leaves large dark regions on the wall and the painting. However, 3DGS starts from the same RoMa initial points and does not show this drop, and thus we attribute it to the optimization of AD-GS rather than to the initial points.
In the plot that studies the improvement in performance as the number of views increases (Figure~\ref{fig:views_salon}b), even the painting in region C breaks with only two views (Figure~\ref{fig:views_salon}d).
As more views are added next to this pair, the painting is recovered.

We repeat the depth analysis for this scene (Figure~\ref{fig:views_salon}e).
The near group drops first, and the middle group follows beyond 40\,cm, while the far group stays almost unchanged. At 90\,cm, the two views share no near points and almost no middle points.
However, at 60\,cm the SSIM of the middle group is averaged over only 116 RoMa initial points, compared with about 230 at smaller distances (Table~\ref{tab:depth_group_points}), because the two views share little of this region. Thus, this average is less reliable than the others.

We repeat the disparity analysis for this scene (Figure~\ref{fig:views_salon}f). The armchairs and the table in front shift more than the paneled wall, and beyond 150\,cm only the left part of the wall is still matched.

\twocolumn[{%
    \subsection{Arched Hall}
    \label{app:scene_arched_hall}
    \centering
    \includegraphics[width=0.72\textwidth]{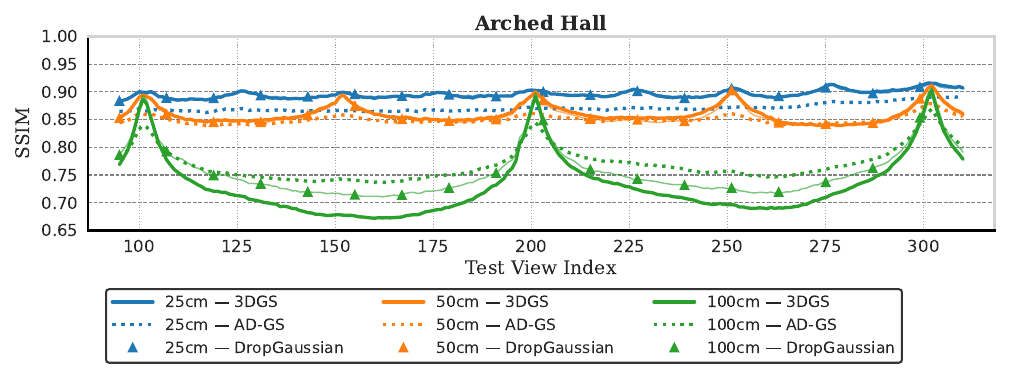}\\[2pt]
    \includegraphics[width=0.54\textwidth]{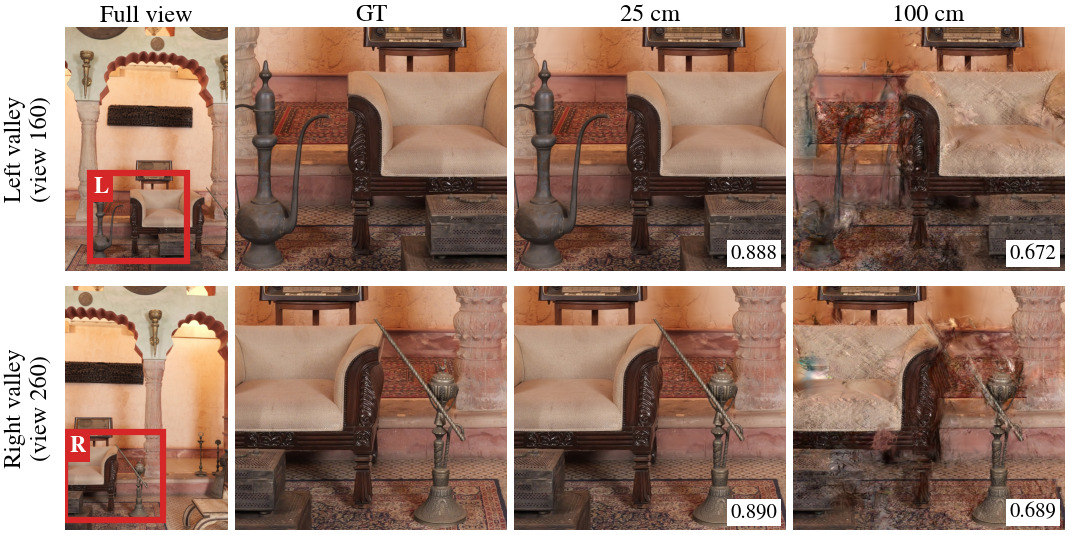}
    \captionof{figure}{\textbf{\emph{Arched Hall}: SSIM along the test line.}
    \textbf{Top:} all camera spacings.
    \textbf{Bottom:} the lowest view of the left and the right valley at 100\,cm, with crops of region L and R rendered by 3DGS with cameras 25\,cm and 100\,cm apart. The number is the SSIM of the full view.}
    \label{fig:pv100_arched_hall}
    \vspace{0.8em}
    \captionsetup{type=figure}
    \subcaptionbox{Two views, increasing separation\label{fig:views_arched_hall_a}}{\includegraphics[width=0.29\textwidth]{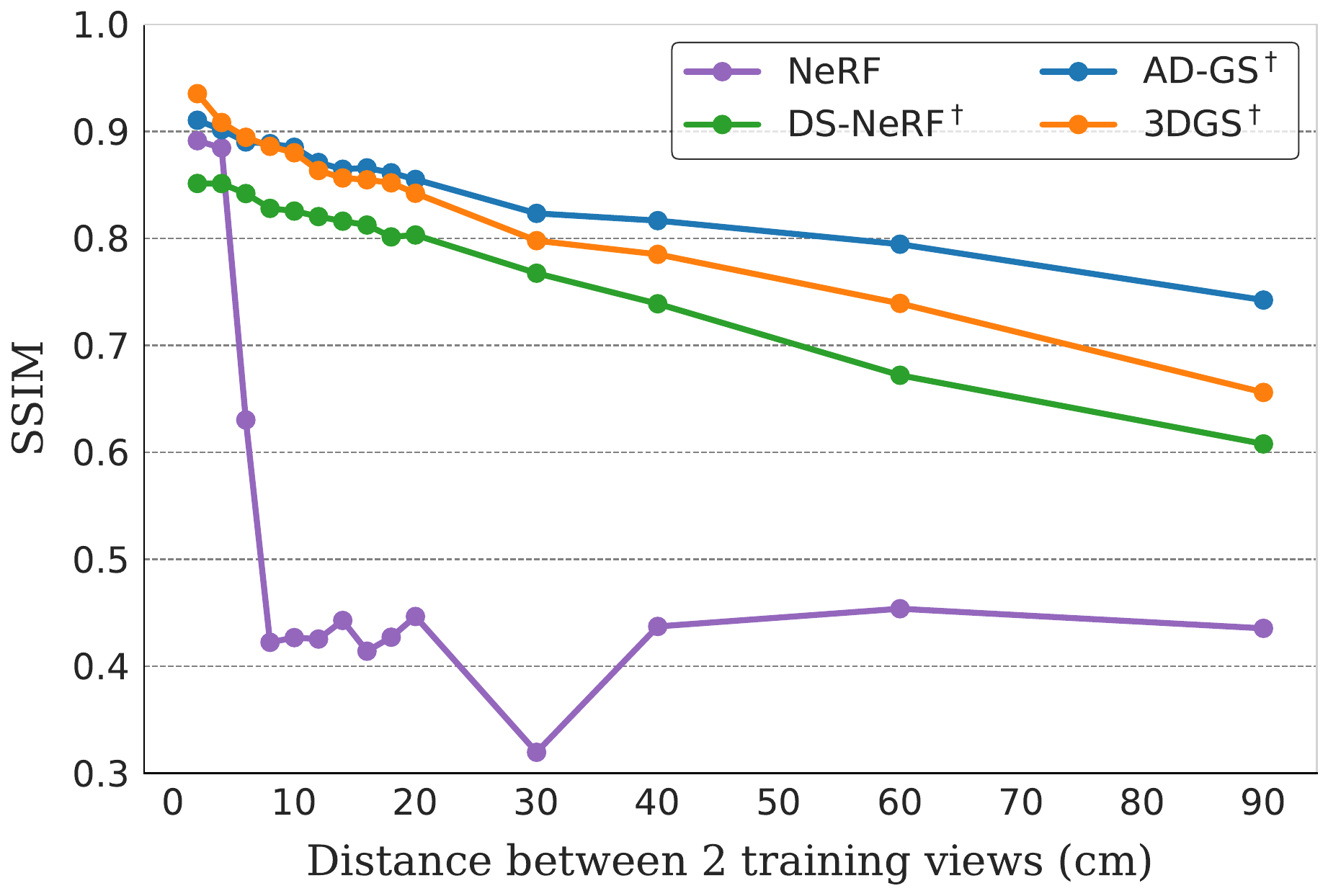}}
    \hspace{0.06\textwidth}
    \subcaptionbox{More views, fixed nearest pair\label{fig:views_arched_hall_b}}{\includegraphics[width=0.29\textwidth]{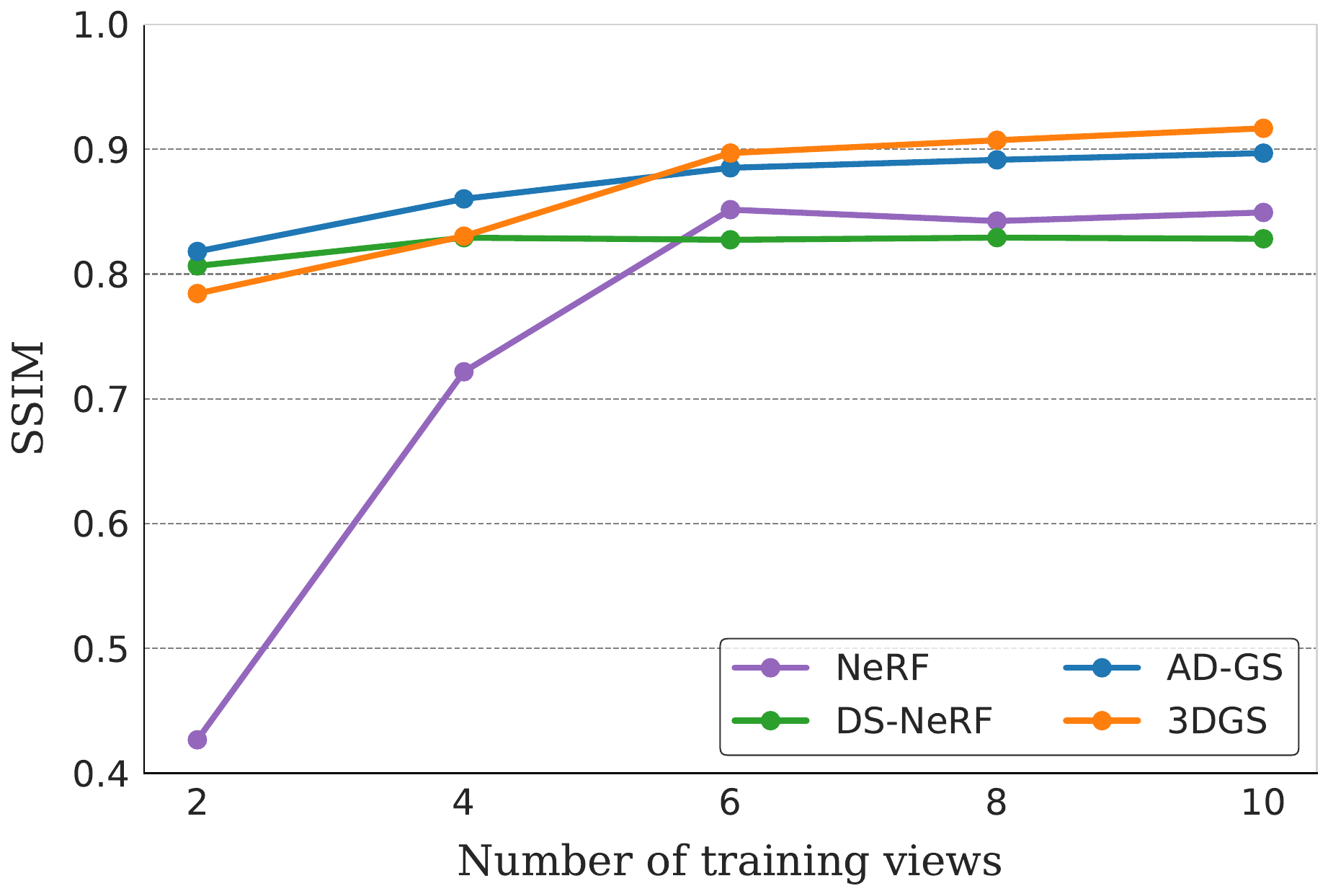}}\\[4pt]
    \subcaptionbox{Two views 2\,cm and 90\,cm apart, region B\label{fig:views_arched_hall_c}}{\includegraphics[width=0.45\textwidth]{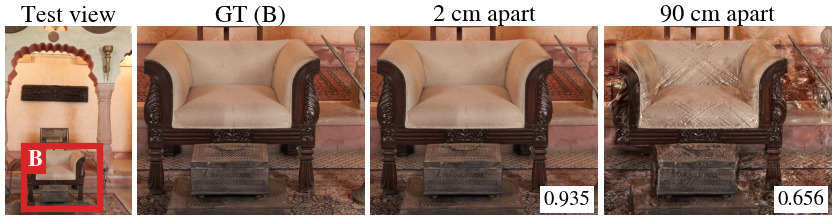}}\\[4pt]
    \subcaptionbox{2, 4 and 10 views, region C\label{fig:views_arched_hall_d}}{\includegraphics[width=0.50\textwidth]{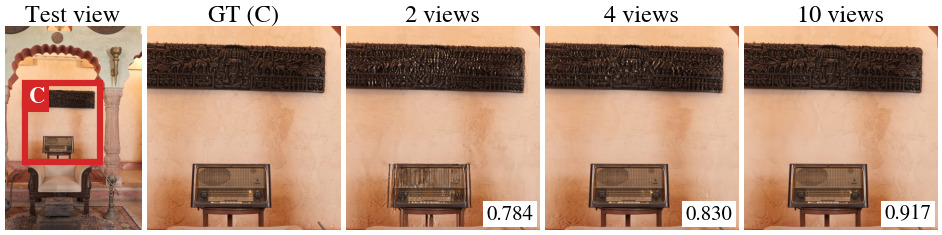}}
    \caption{\textbf{\emph{Arched Hall}: two views and more views.}
    \textbf{(a), (b):} SSIM at the fixed test view of this scene. $\dagger$ indicates the best variant of a method.
    \textbf{(c):} the test view and crops of region B rendered by 3DGS from two views 2\,cm and 90\,cm apart.
    \textbf{(d):} the test view and crops of region C rendered by 3DGS from 2, 4 and 10 views.
    The number in each crop is the SSIM of the full view.}
    \label{fig:views_arched_hall}
    
}]

\twocolumn[{%
    \centering
    \captionsetup{type=figure}
    \ContinuedFloat
    \subcaptionbox{SSIM of 3DGS for each depth group\label{fig:views_arched_hall_e}}{\includegraphics[width=0.34\textwidth]{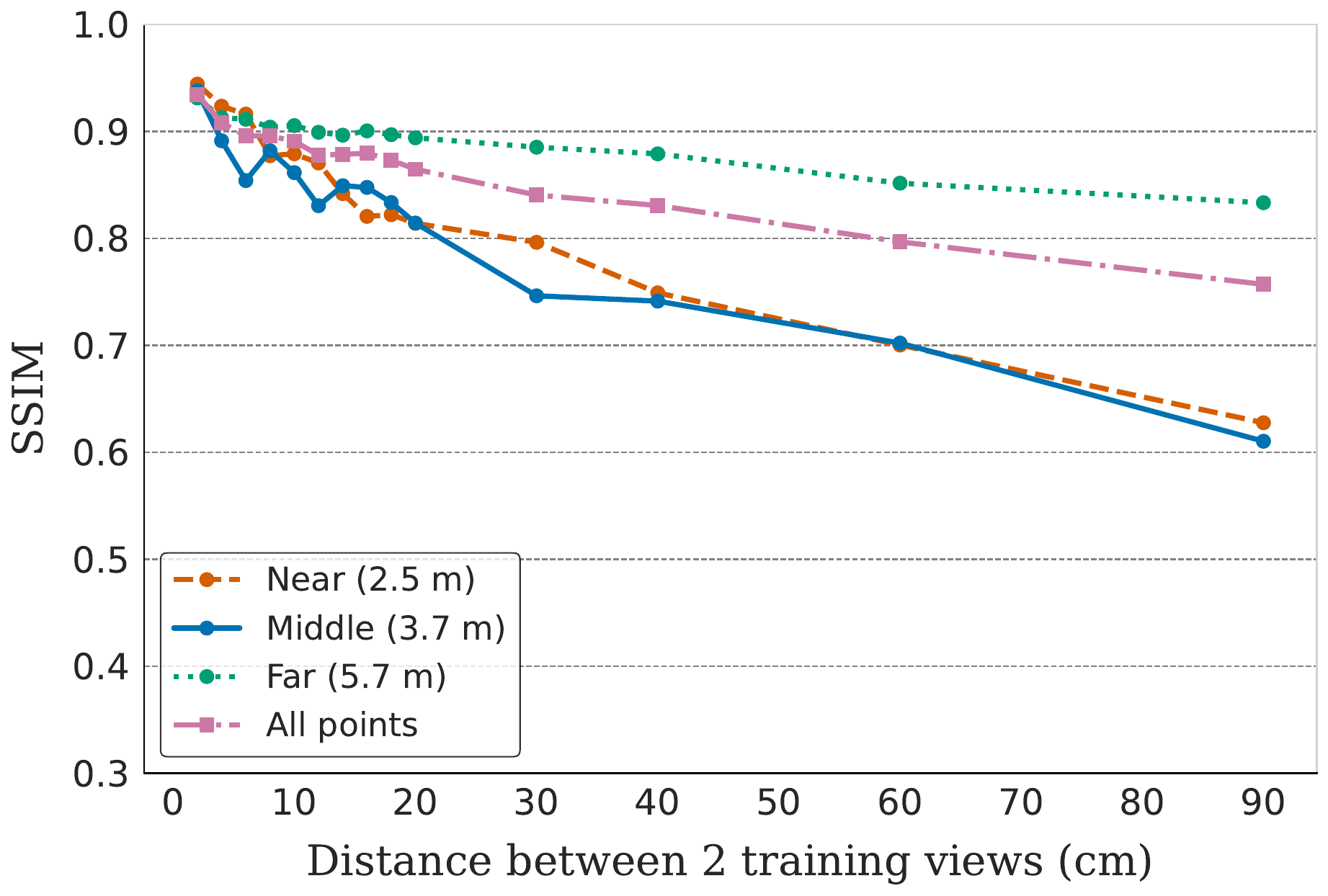}}\\[4pt]
    \subcaptionbox{Disparity between the middle view of a line of cameras and the other views\label{fig:views_arched_hall_f}}{\includegraphics[width=0.92\textwidth]{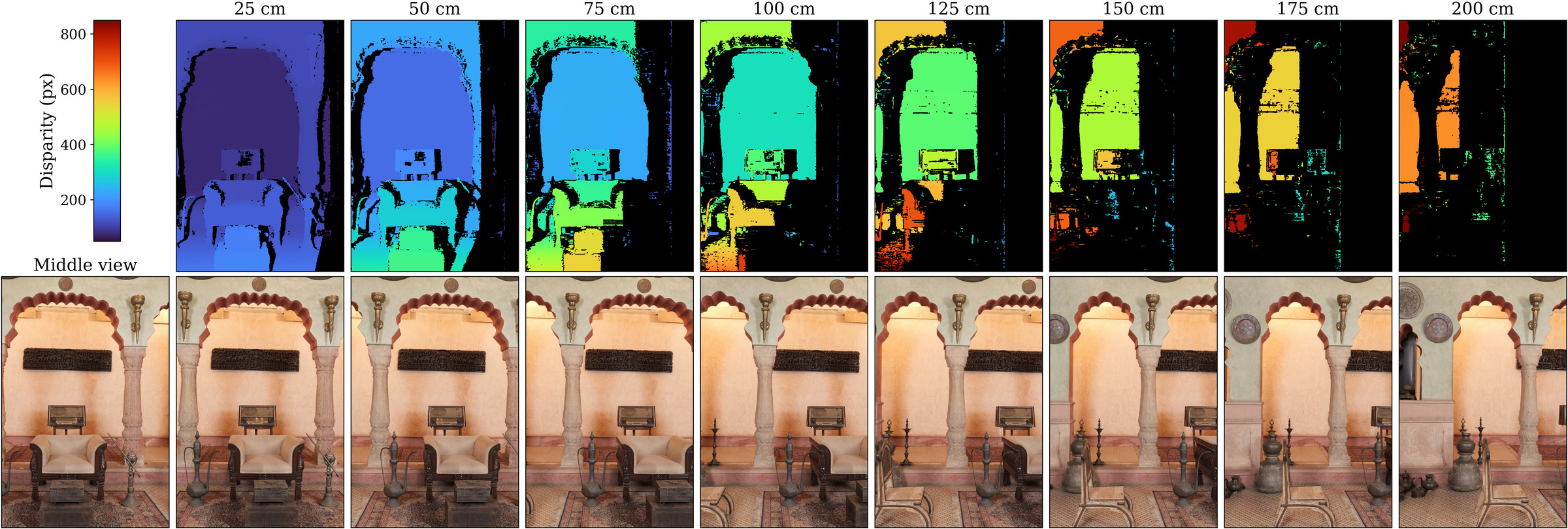}}
    \caption{\textbf{\emph{Arched Hall}: two views (continued).} \textbf{(e):} SSIM of 3DGS for each depth group, computed as for the \emph{Staircase Lounge} (Figure~\ref{fig:views_staircase_lounge}e). \textbf{(f):} disparity between the middle view and the views 25 to 200\,cm away, computed as for the \emph{Staircase Lounge} (Figure~\ref{fig:views_staircase_lounge}f).}
    \vspace{1.0em}
}]

In the Arched Hall, the upper part of every test view is a plastered wall inside an arch, with a carved wooden panel and two carved stone pillars, and the lower part contains an armchair, a metal box and a hookah.
From the plot (Figure~\ref{fig:pv100_arched_hall}), we can see that both valleys at 100\,cm are about equally deep.
Around both valleys, the armchair, the box and the hookah (region L and R) break into floaters at 100\,cm, while the plastered wall is rendered well.
At 25\,cm, both regions are rendered sharply.

With two training views, the armchair in region B breaks when the views are far apart (Figure~\ref{fig:views_arched_hall}c).
In the plot that studies the improvement in performance as the number of views increases (Figure~\ref{fig:views_arched_hall}b), the carving on the wooden panel and the old radio in region C are blurred with only two views (Figure~\ref{fig:views_arched_hall}d).
As more views are added next to this pair, they become sharp.

We repeat the depth analysis for this scene (Figure~\ref{fig:views_arched_hall}e).
The near and middle groups drop together, while the far group drops much less.

We repeat the disparity analysis for this scene (Figure~\ref{fig:views_arched_hall}f). The chair and the vessels on the floor shift more than the arched wall, and they lose their matches first. In contrast, the wall inside the arch is still matched at 200\,cm.

\twocolumn[{%
    \subsection{Office}
    \label{app:scene_office}
    \centering
    \includegraphics[width=0.66\textwidth]{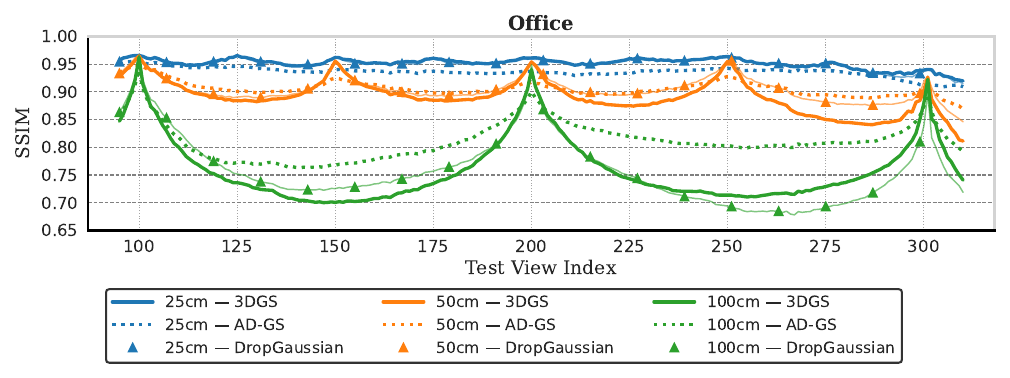}\\[2pt]
    \includegraphics[width=0.36\textwidth]{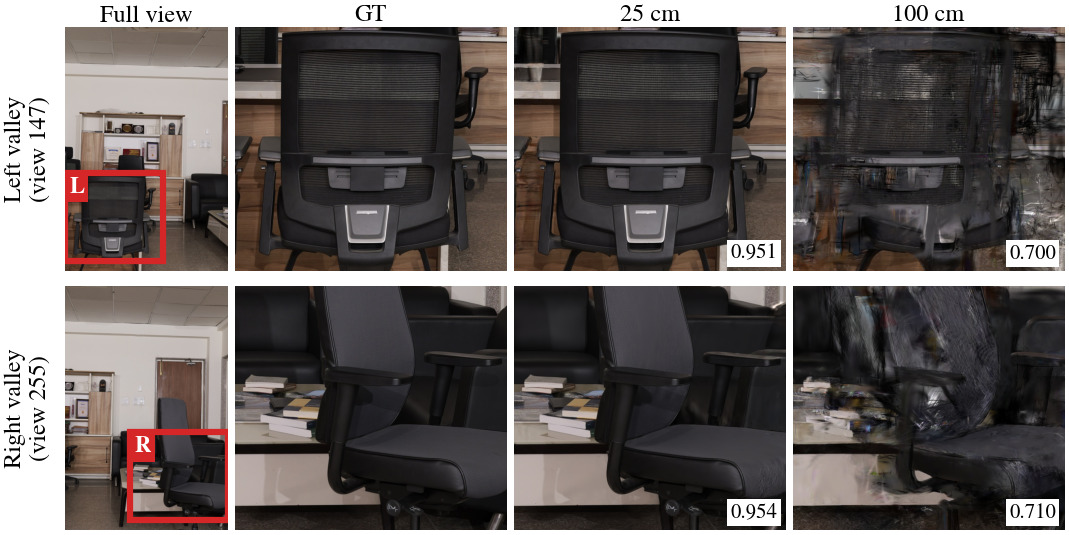}\\[2pt]
    \includegraphics[width=0.53\textwidth]{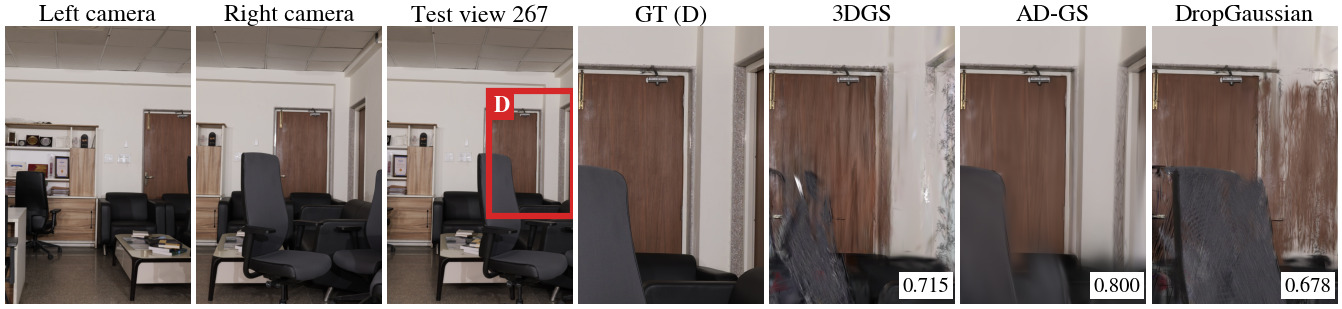}
    \captionof{figure}{\textbf{\emph{Office}: SSIM along the test line.}
    \textbf{Top:} all camera spacings.
    \textbf{Middle:} the lowest view of the left and the right valley at 100\,cm, with crops of region L and R rendered by 3DGS with cameras 25\,cm and 100\,cm apart.
    \textbf{Bottom:} the left and the right training camera of the right valley at 100\,cm, and crops of region D in the lowest DropGaussian view of this valley, rendered by each method.
    The number is the SSIM of the full view.}
    \label{fig:pv100_office}
    \vspace{0.8em}
    \captionsetup{type=figure}
    \subcaptionbox{Two views, increasing separation\label{fig:views_office_a}}{\includegraphics[width=0.26\textwidth]{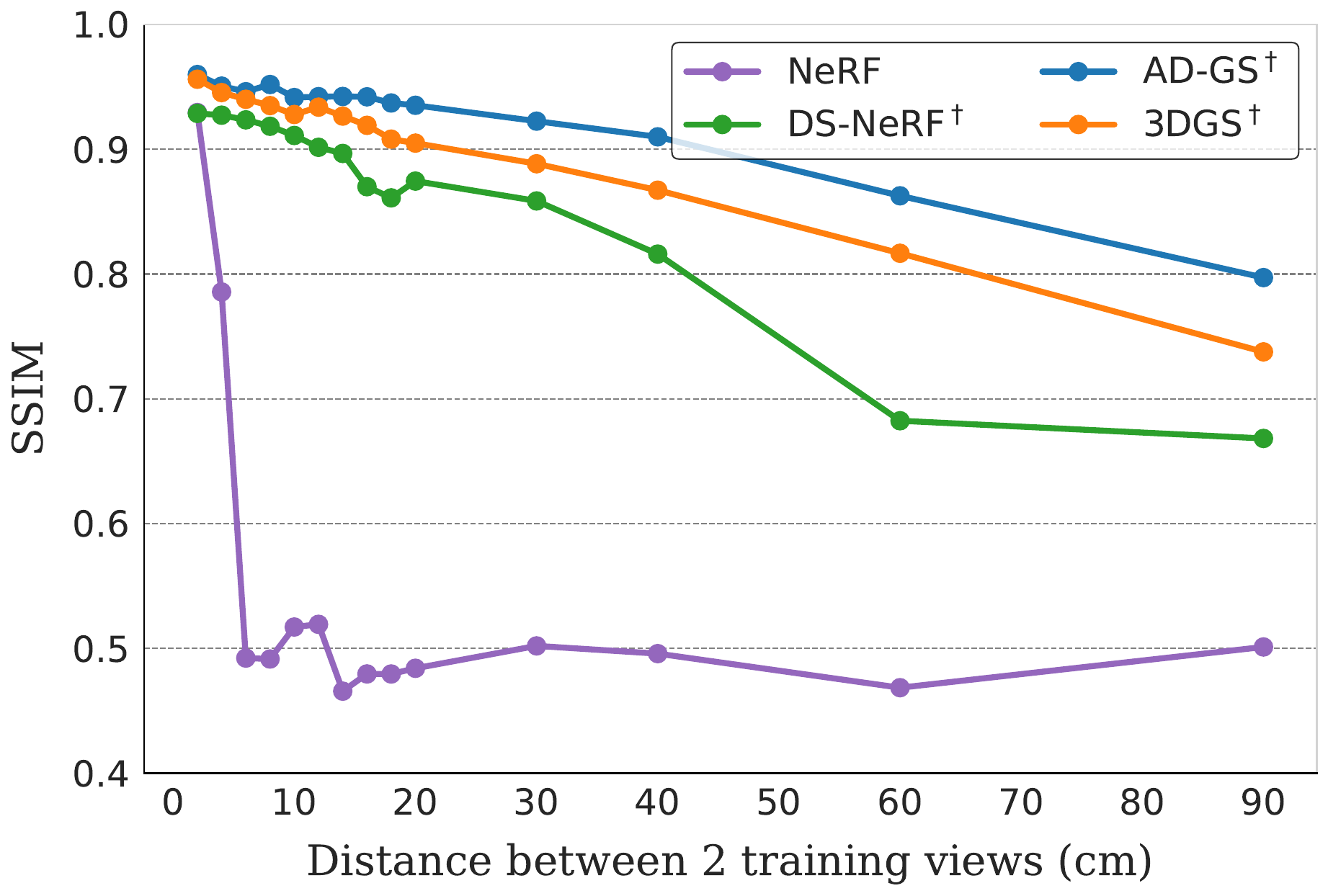}}
    \hspace{0.06\textwidth}
    \subcaptionbox{More views, fixed nearest pair\label{fig:views_office_b}}{\includegraphics[width=0.26\textwidth]{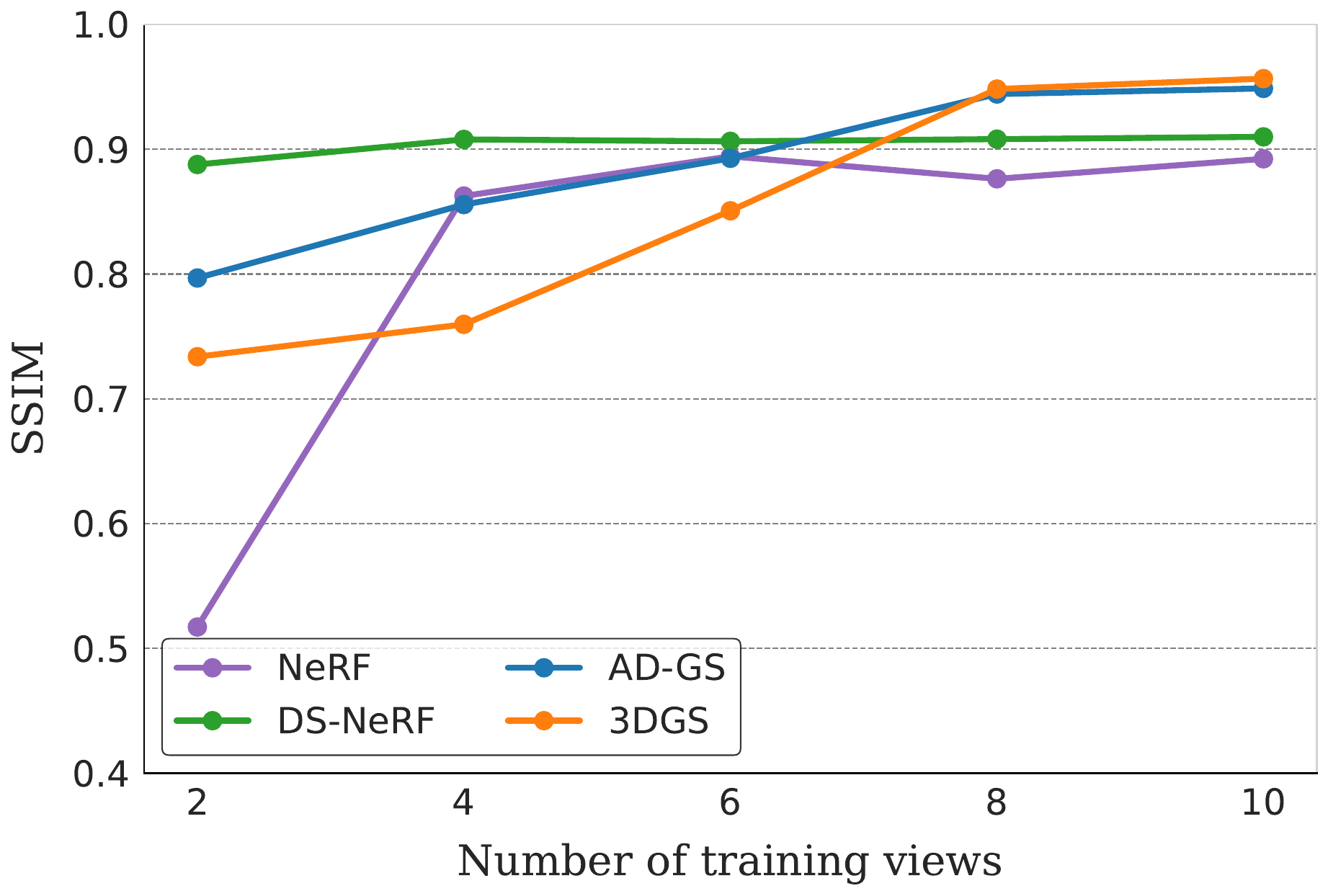}}\\[4pt]
    \subcaptionbox{Two views 2\,cm and 90\,cm apart, region B\label{fig:views_office_c}}{\includegraphics[width=0.41\textwidth]{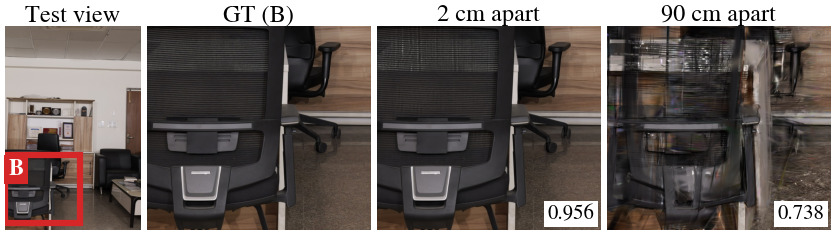}}\\[4pt]
    \subcaptionbox{2, 4 and 10 views, region C\label{fig:views_office_d}}{\includegraphics[width=0.46\textwidth]{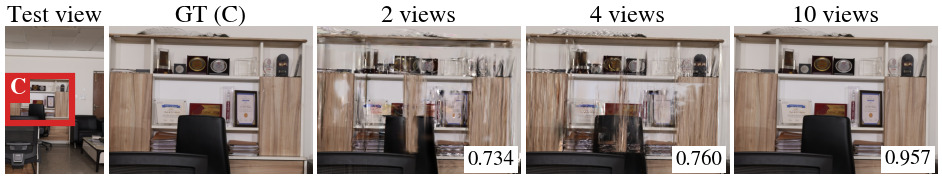}}
    \caption{\textbf{\emph{Office}: two views and more views.}
    \textbf{(a), (b):} SSIM at the fixed test view of this scene. $\dagger$ indicates the best variant of a method.
    \textbf{(c):} the test view and crops of region B rendered by 3DGS from two views 2\,cm and 90\,cm apart.
    \textbf{(d):} the test view and crops of region C rendered by 3DGS from 2, 4 and 10 views.
    The number in each crop is the SSIM of the full view.}
    \label{fig:views_office}
    
}]

\twocolumn[{%
    \centering
    \captionsetup{type=figure}
    \ContinuedFloat
    \subcaptionbox{SSIM of 3DGS for each depth group\label{fig:views_office_e}}{\includegraphics[width=0.34\textwidth]{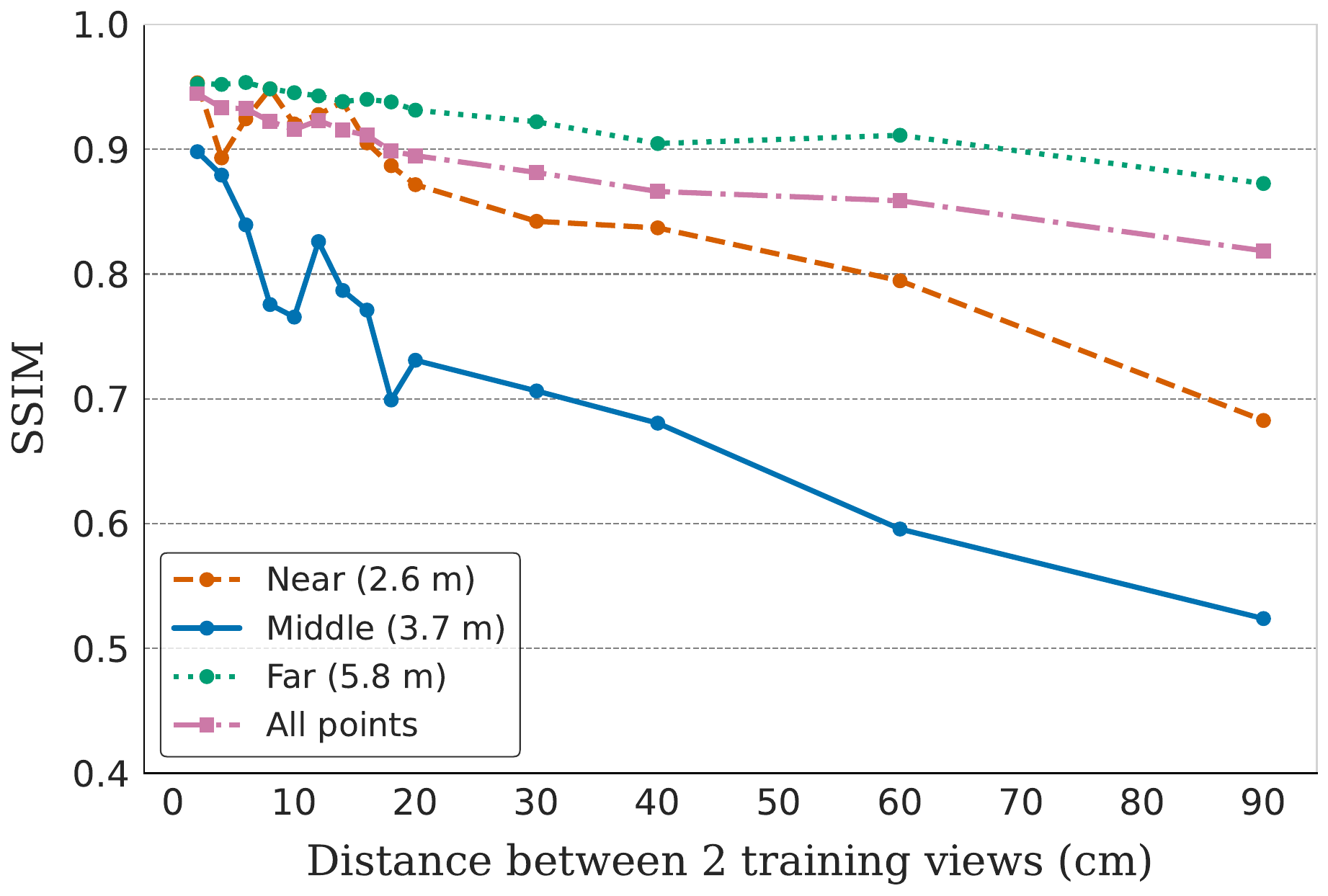}}\\[4pt]
    \subcaptionbox{Disparity between the middle view of a line of cameras and the other views\label{fig:views_office_f}}{\includegraphics[width=0.92\textwidth]{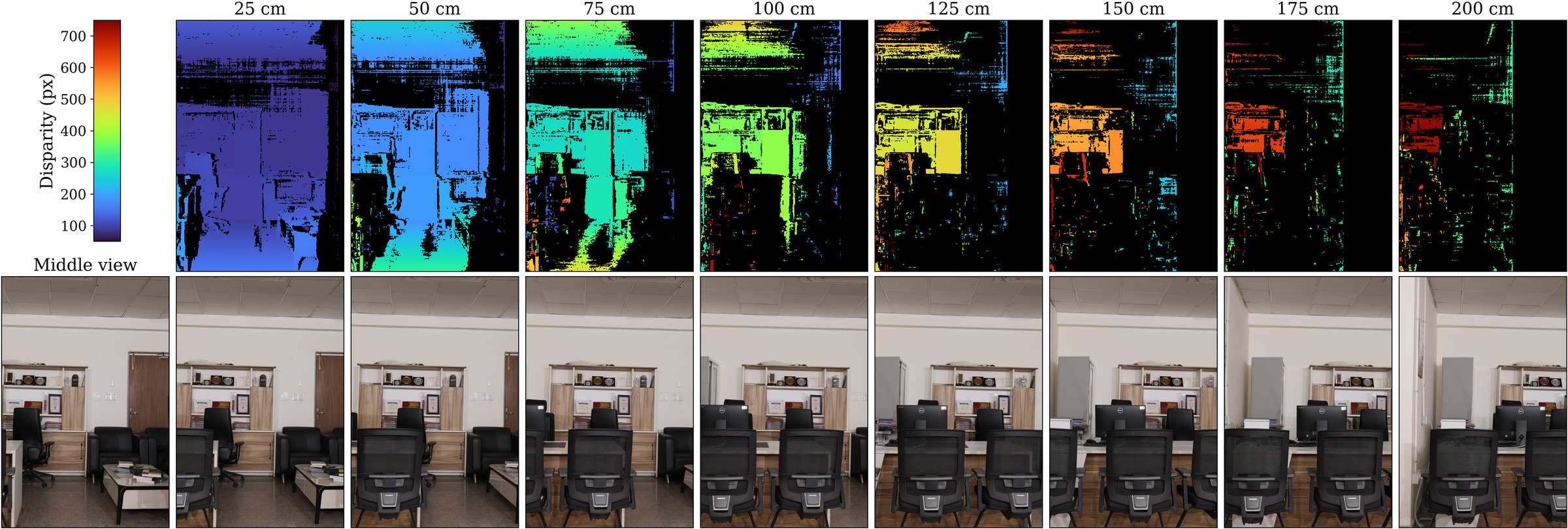}}
    \caption{\textbf{\emph{Office}: two views (continued).} \textbf{(e):} SSIM of 3DGS for each depth group, computed as for the \emph{Staircase Lounge} (Figure~\ref{fig:views_staircase_lounge}e). \textbf{(f):} disparity between the middle view and the views 25 to 200\,cm away, computed as for the \emph{Staircase Lounge} (Figure~\ref{fig:views_staircase_lounge}f).}
    \vspace{1.0em}
}]

In the Office, again the upper part of every test view is a plain wall and ceiling, and the lower part contains a wooden cabinet with shelves, armchairs and mesh office chairs close to the camera.
From the plot (Figure~\ref{fig:pv100_office}), we can see that both valleys at 100\,cm are about equally deep.
Around both valleys, the office chair closest to the camera (region L and R) breaks into floaters at 100\,cm, while the wall behind it is rendered well.
At 25\,cm, the chairs are rendered sharply.

In the right valley, unlike in the other scenes, DropGaussian is worse than 3DGS, while AD-GS is the best (Figure~\ref{fig:pv100_office}).
In this valley, a large chair close to the camera is seen only by the right training camera, where it hides the door, and the door is seen fully only by the left training camera (Figure~\ref{fig:pv100_office}, bottom).
In DropGaussian, the wood texture of the door is stretched over the plain wall next to it, and a dark copy of the chair covers the door in region D.
3DGS keeps the door in place and only adds noise on the wall, and AD-GS renders the door, the wall and the chair close to the ground truth.
We attribute these artifacts to the random dropping of Gaussians in DropGaussian. The chair is seen only by the right training camera, and so only a few Gaussians represent it. Dropping them at random during training places the chair at a wrong depth, which creates these artifacts in the test view.

With two training views, the mesh chair in region B breaks when the views are far apart (Figure~\ref{fig:views_office}c).
In the plot that studies the improvement in performance as the number of views increases (Figure~\ref{fig:views_office}b), we see replicas in the shelf with trophies in region C with only two views (Figure~\ref{fig:views_office}d).
As more views are added next to this pair, the shelf is recovered.

We repeat the depth analysis for this scene (Figure~\ref{fig:views_office}e).
The middle group drops the most, while the far group stays almost unchanged. Most middle points lie on the granite floor, whose fine speckled texture is lost first as the views move apart. In contrast, the office chair in the near group soon leaves one of the two training views, so only a few of its points remain at large distances.
This shows that the failure order depends on both depth and texture, and our database includes scenes where the near-first trend does not hold.

We repeat the disparity analysis for this scene (Figure~\ref{fig:views_office}f). The chairs and desks in front shift more than the cabinet on the back wall, and most of the view has no match beyond 125\,cm.

\twocolumn[{%
    \subsection{Niche Room}
    \label{app:scene_niche_room}
    \centering
    \includegraphics[width=0.72\textwidth]{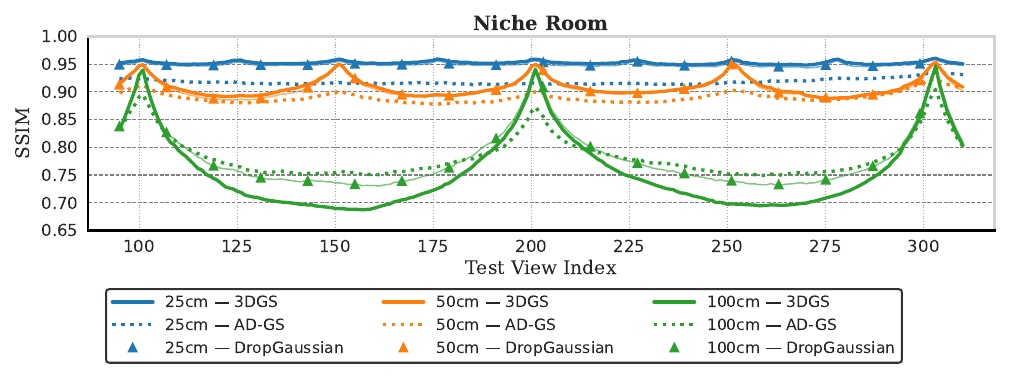}\\[2pt]
    \includegraphics[width=0.54\textwidth]{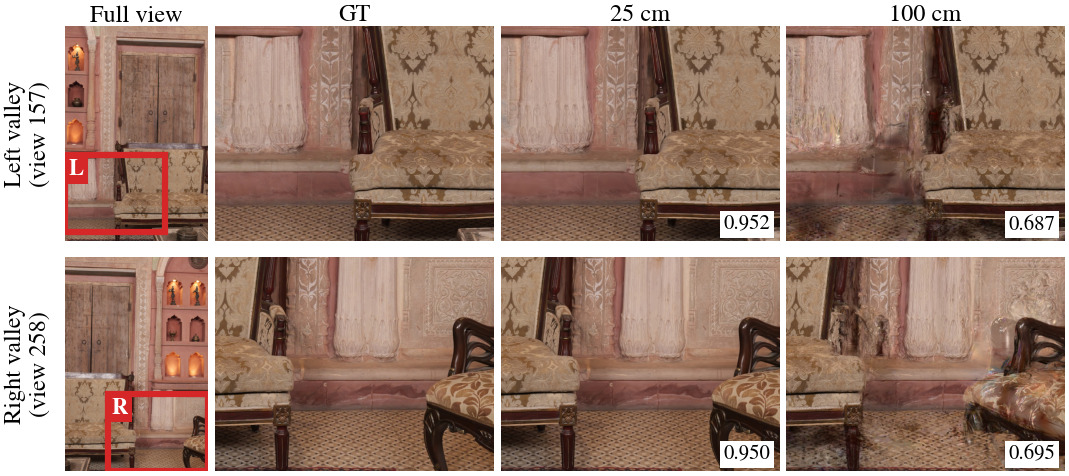}
    \captionof{figure}{\textbf{\emph{Niche Room}: SSIM along the test line.}
    \textbf{Top:} all camera spacings.
    \textbf{Bottom:} the lowest view of the left and the right valley at 100\,cm, with crops of region L and R rendered by 3DGS with cameras 25\,cm and 100\,cm apart. The number is the SSIM of the full view.}
    \label{fig:pv100_niche_room}
    \vspace{0.8em}
    \captionsetup{type=figure}
    \subcaptionbox{Two views, increasing separation\label{fig:views_niche_room_a}}{\includegraphics[width=0.29\textwidth]{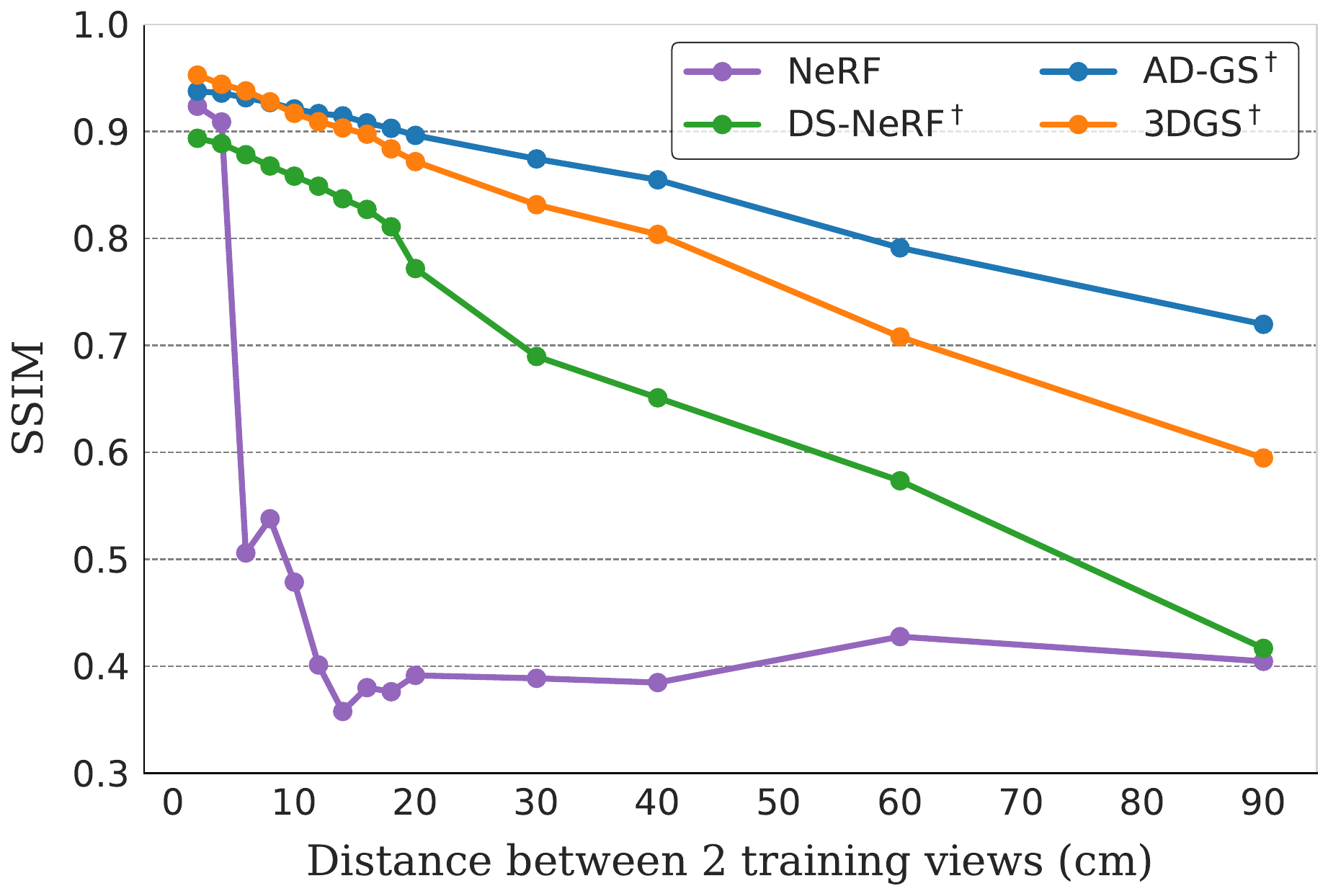}}
    \hspace{0.06\textwidth}
    \subcaptionbox{More views, fixed nearest pair\label{fig:views_niche_room_b}}{\includegraphics[width=0.29\textwidth]{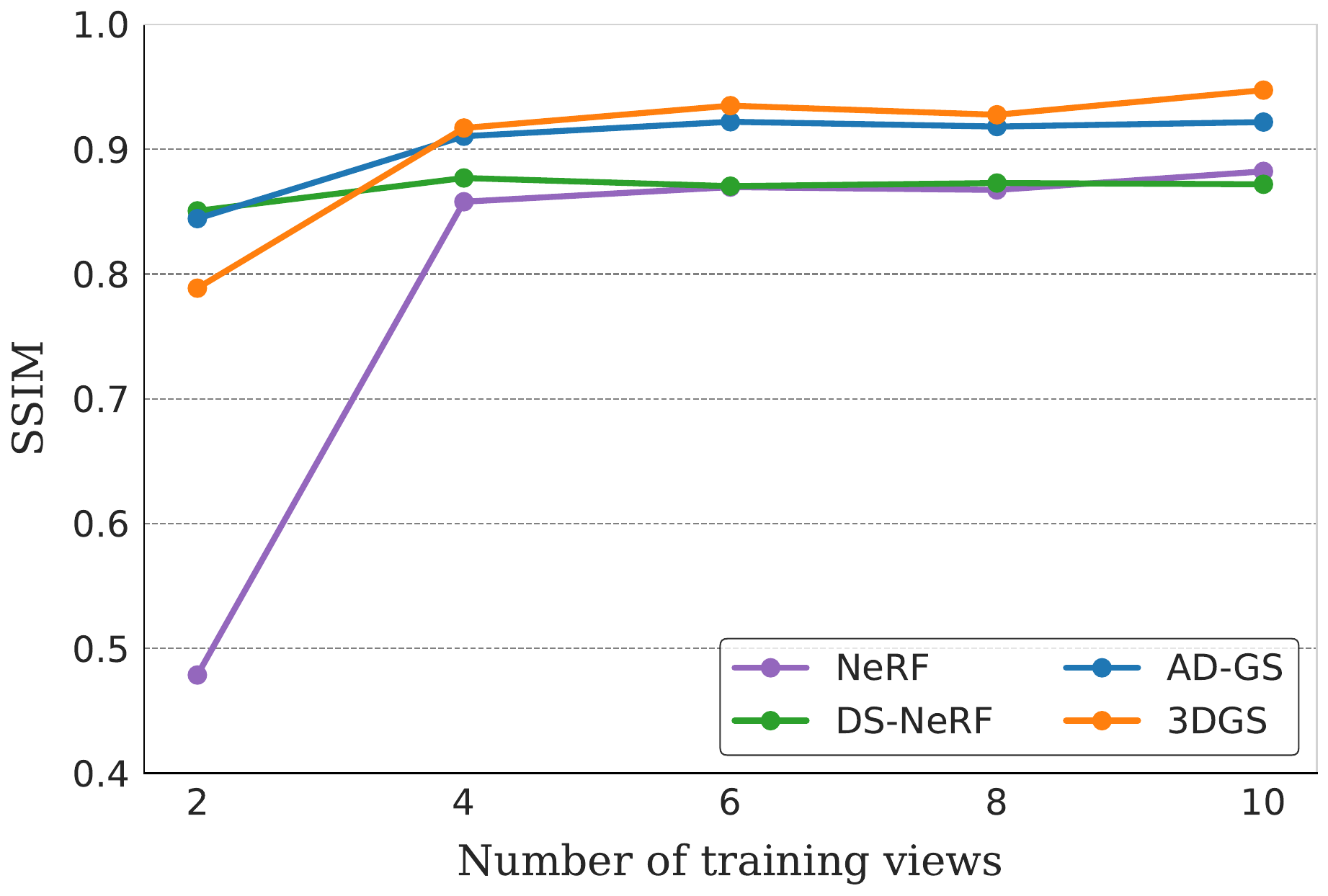}}\\[4pt]
    \subcaptionbox{Two views 2\,cm and 90\,cm apart, region B\label{fig:views_niche_room_c}}{\includegraphics[width=0.45\textwidth]{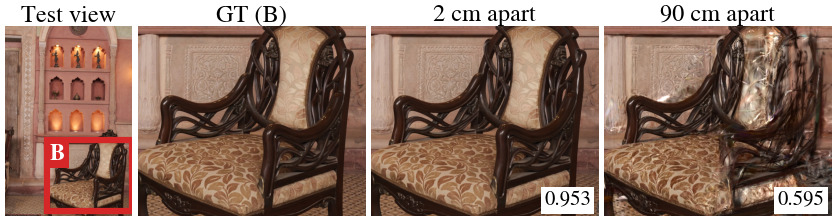}}\\[4pt]
    \subcaptionbox{2, 4 and 10 views, region C\label{fig:views_niche_room_d}}{\includegraphics[width=0.50\textwidth]{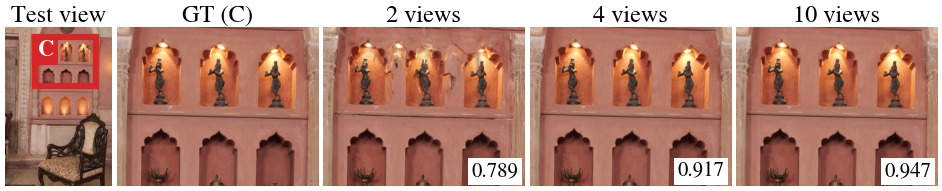}}
    \caption{\textbf{\emph{Niche Room}: two views and more views.}
    \textbf{(a), (b):} SSIM at the fixed test view of this scene. $\dagger$ indicates the best variant of a method.
    \textbf{(c):} the test view and crops of region B rendered by 3DGS from two views 2\,cm and 90\,cm apart.
    \textbf{(d):} the test view and crops of region C rendered by 3DGS from 2, 4 and 10 views.
    The number in each crop is the SSIM of the full view.}
    \label{fig:views_niche_room}
    
}]

\twocolumn[{%
    \centering
    \captionsetup{type=figure}
    \ContinuedFloat
    \subcaptionbox{SSIM of 3DGS for each depth group\label{fig:views_niche_room_e}}{\includegraphics[width=0.34\textwidth]{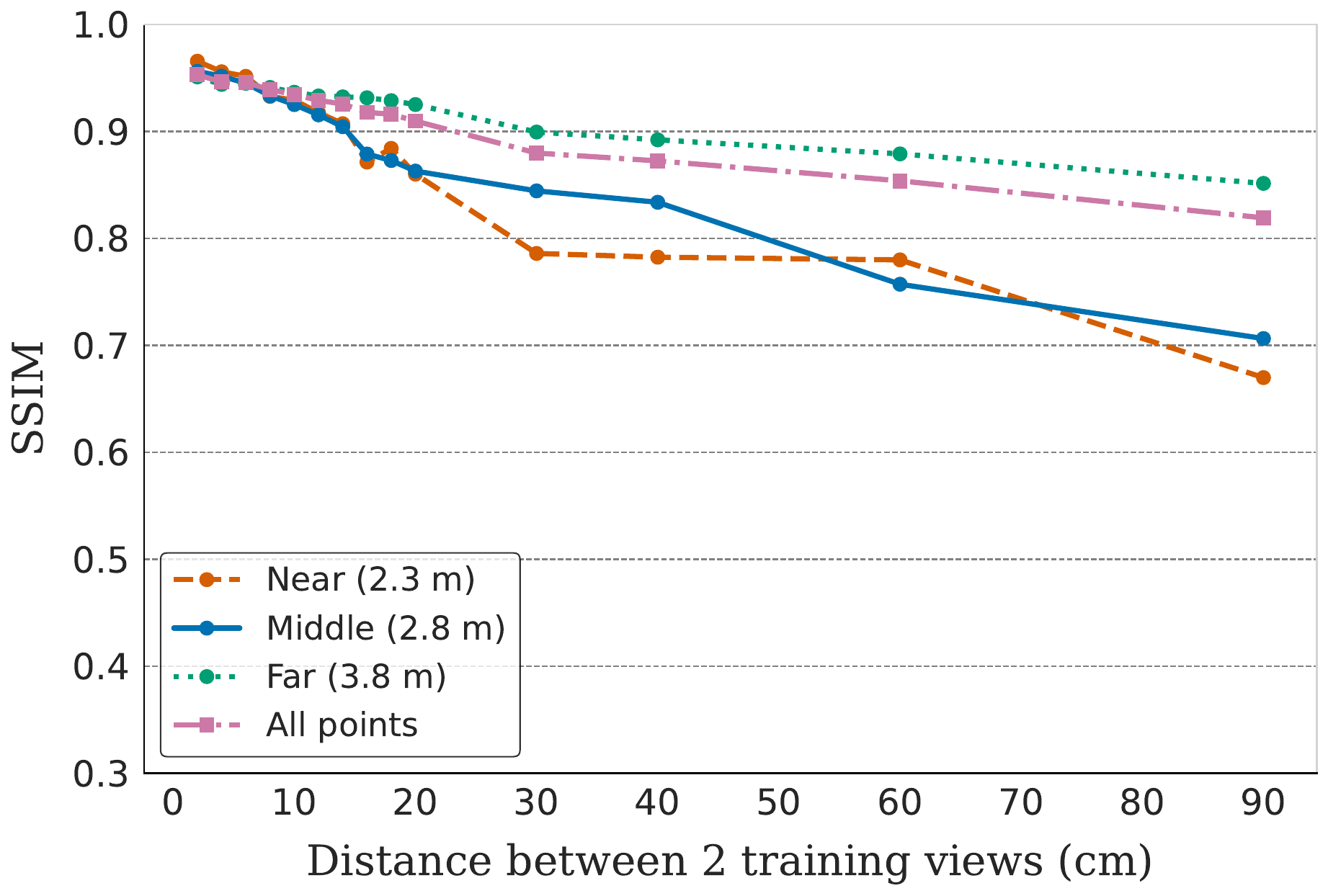}}\\[4pt]
    \subcaptionbox{Disparity between the middle view of a line of cameras and the other views\label{fig:views_niche_room_f}}{\includegraphics[width=0.92\textwidth]{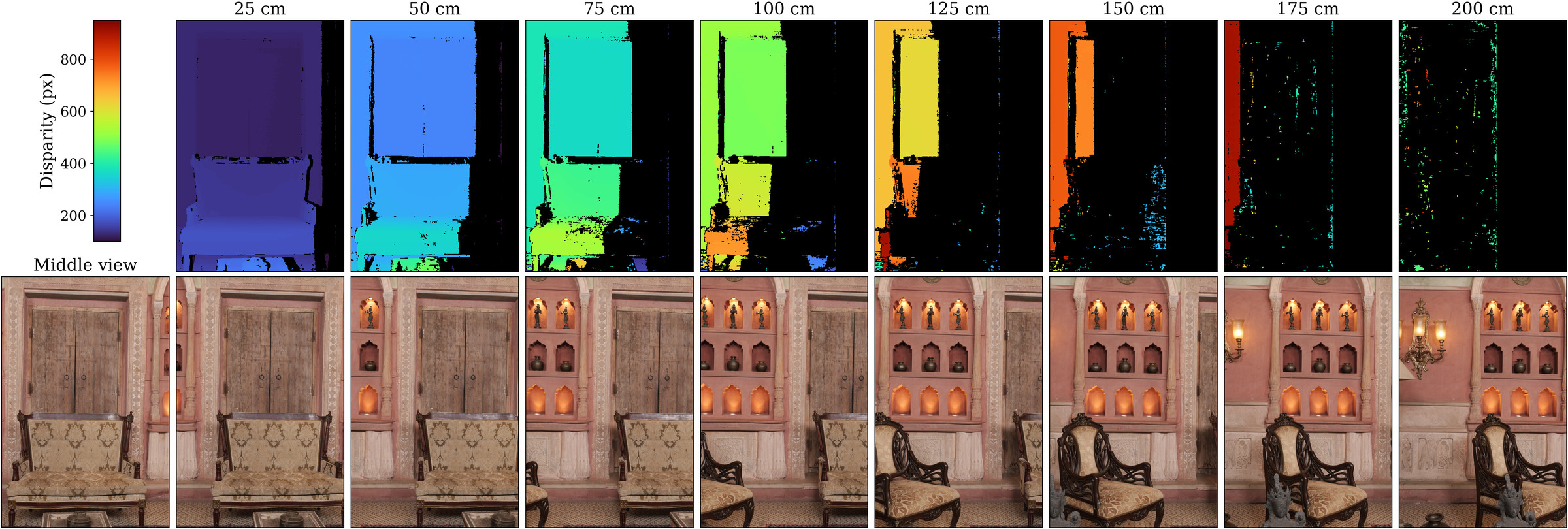}}
    \caption{\textbf{\emph{Niche Room}: two views (continued).} \textbf{(e):} SSIM of 3DGS for each depth group, computed as for the \emph{Staircase Lounge} (Figure~\ref{fig:views_staircase_lounge}e). \textbf{(f):} disparity between the middle view and the views 25 to 200\,cm away, computed as for the \emph{Staircase Lounge} (Figure~\ref{fig:views_staircase_lounge}f).}
    \vspace{1.0em}
}]

In the Niche Room, most of the test views are covered with detail, such as carved pillars, a wooden door, statues, a patterned sofa and chair.
From the plot (Figure~\ref{fig:pv100_niche_room}), we can see that both valleys at 100\,cm are about equally deep.
Around the left valley, the cloth hanging on the wall and the patterned floor next to the sofa (region L) are smeared at 100\,cm, and around the right valley, the chair (region R) breaks.
At 25\,cm, both regions are rendered sharply.

With two training views, the chair in region B breaks when the views are far apart (Figure~\ref{fig:views_niche_room}c).
In the plot that studies the improvement in performance as the number of views increases (Figure~\ref{fig:views_niche_room}b), the statues in region C are blurred with only two views (Figure~\ref{fig:views_niche_room}d).
As more views are added next to this pair, the statues become sharp.

We repeat the depth analysis for this scene (Figure~\ref{fig:views_niche_room}e).
The near and middle groups drop faster than the far group.

We repeat the disparity analysis for this scene (Figure~\ref{fig:views_niche_room}f). The sofa in front shifts more than the wooden door behind it, and almost no pixel is matched from 175\,cm onward.

\twocolumn[{%
    \subsection{Kitchen}
    \label{app:scene_kitchen}
    \centering
    \includegraphics[width=0.72\textwidth]{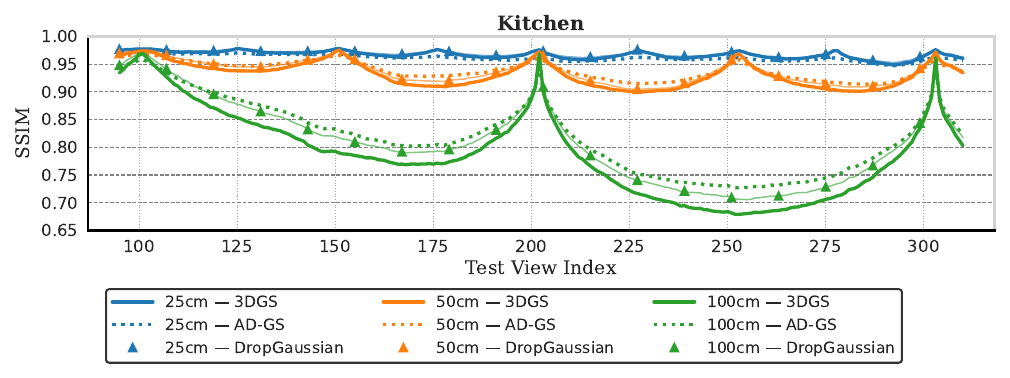}\\[2pt]
    \includegraphics[width=0.54\textwidth]{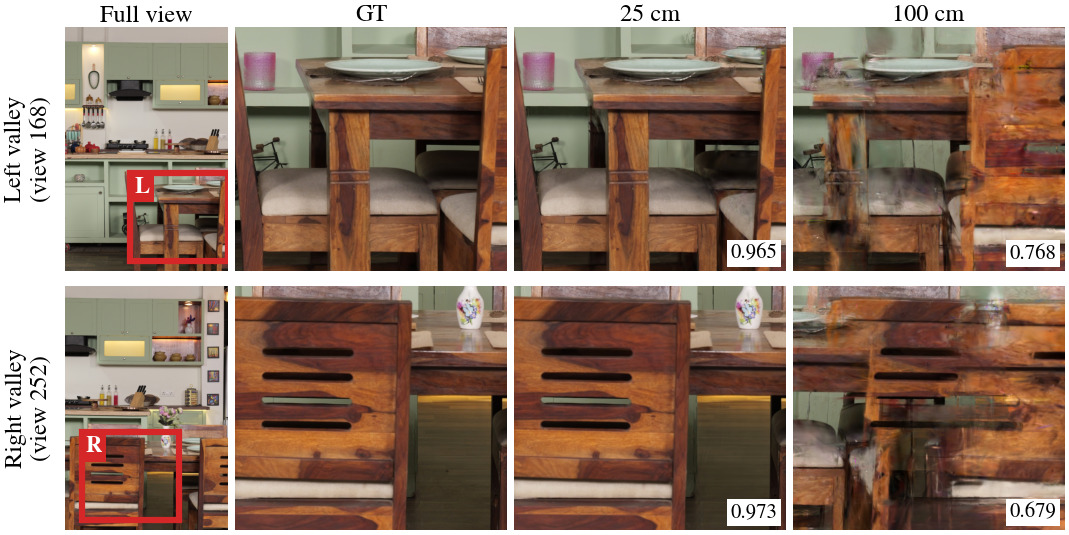}
    \captionof{figure}{\textbf{\emph{Kitchen}: SSIM along the test line.}
    \textbf{Top:} all camera spacings.
    \textbf{Bottom:} the lowest view of the left and the right valley at 100\,cm, with crops of region L and R rendered by 3DGS with cameras 25\,cm and 100\,cm apart. The number is the SSIM of the full view.}
    \label{fig:pv100_kitchen}
    \vspace{0.8em}
    \captionsetup{type=figure}
    \subcaptionbox{Two views, increasing separation\label{fig:views_kitchen_a}}{\includegraphics[width=0.29\textwidth]{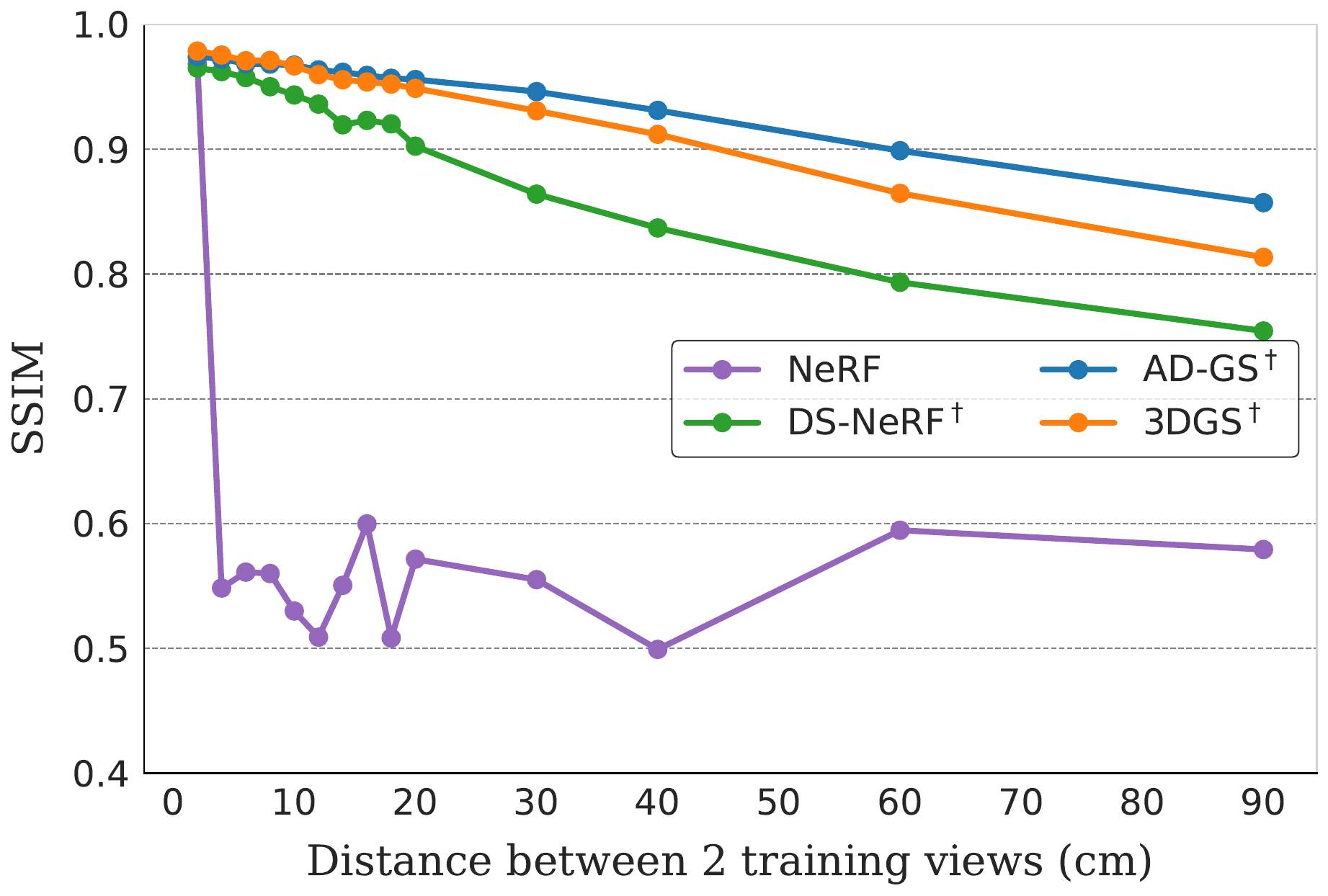}}
    \hspace{0.06\textwidth}
    \subcaptionbox{More views, fixed nearest pair\label{fig:views_kitchen_b}}{\includegraphics[width=0.29\textwidth]{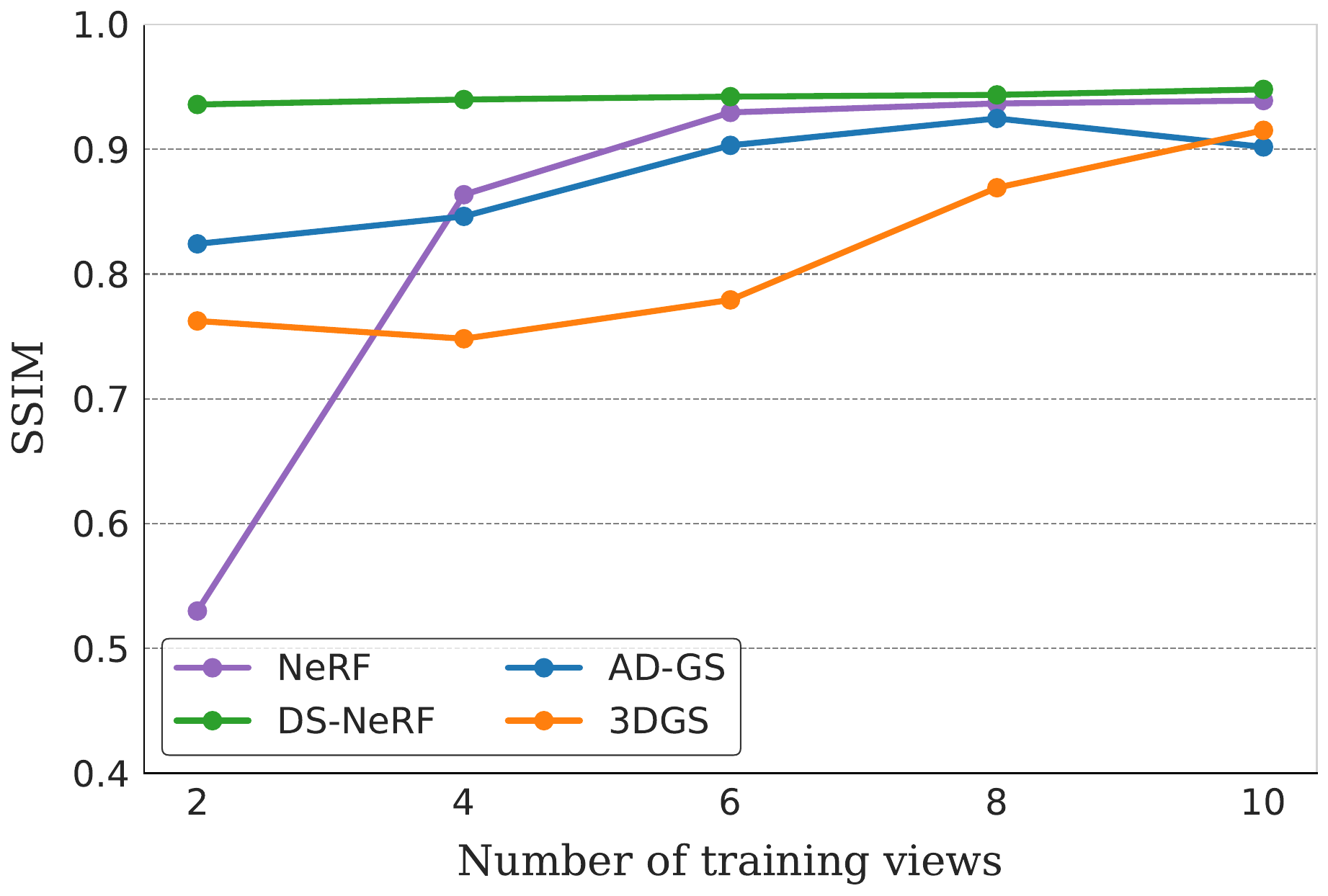}}\\[4pt]
    \subcaptionbox{Two views 2\,cm and 90\,cm apart, region B\label{fig:views_kitchen_c}}{\includegraphics[width=0.45\textwidth]{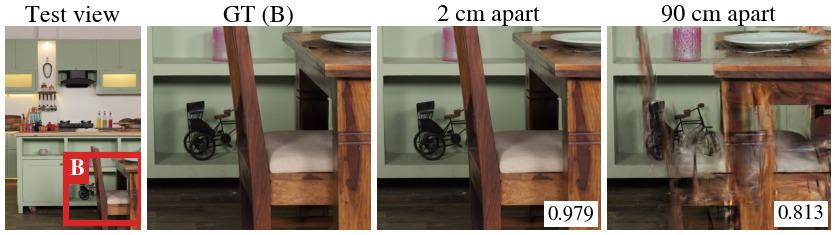}}\\[4pt]
    \subcaptionbox{2, 4 and 10 views, region C\label{fig:views_kitchen_d}}{\includegraphics[width=0.50\textwidth]{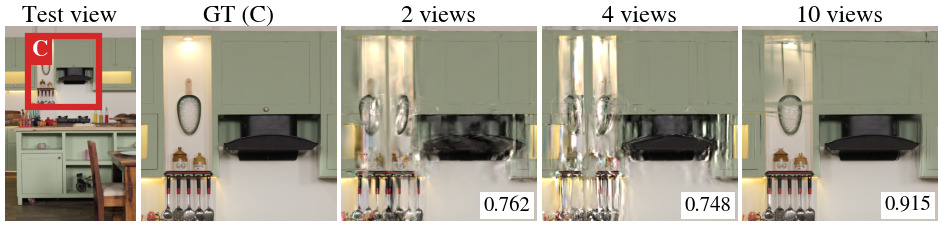}}
    \caption{\textbf{\emph{Kitchen}: two views and more views.}
    \textbf{(a), (b):} SSIM at the fixed test view of this scene. $\dagger$ indicates the best variant of a method.
    \textbf{(c):} the test view and crops of region B rendered by 3DGS from two views 2\,cm and 90\,cm apart.
    \textbf{(d):} the test view and crops of region C rendered by 3DGS from 2, 4 and 10 views.
    The number in each crop is the SSIM of the full view.}
    \label{fig:views_kitchen}
    
}]

\twocolumn[{%
    \centering
    \captionsetup{type=figure}
    \ContinuedFloat
    \subcaptionbox{SSIM of 3DGS for each depth group\label{fig:views_kitchen_e}}{\includegraphics[width=0.34\textwidth]{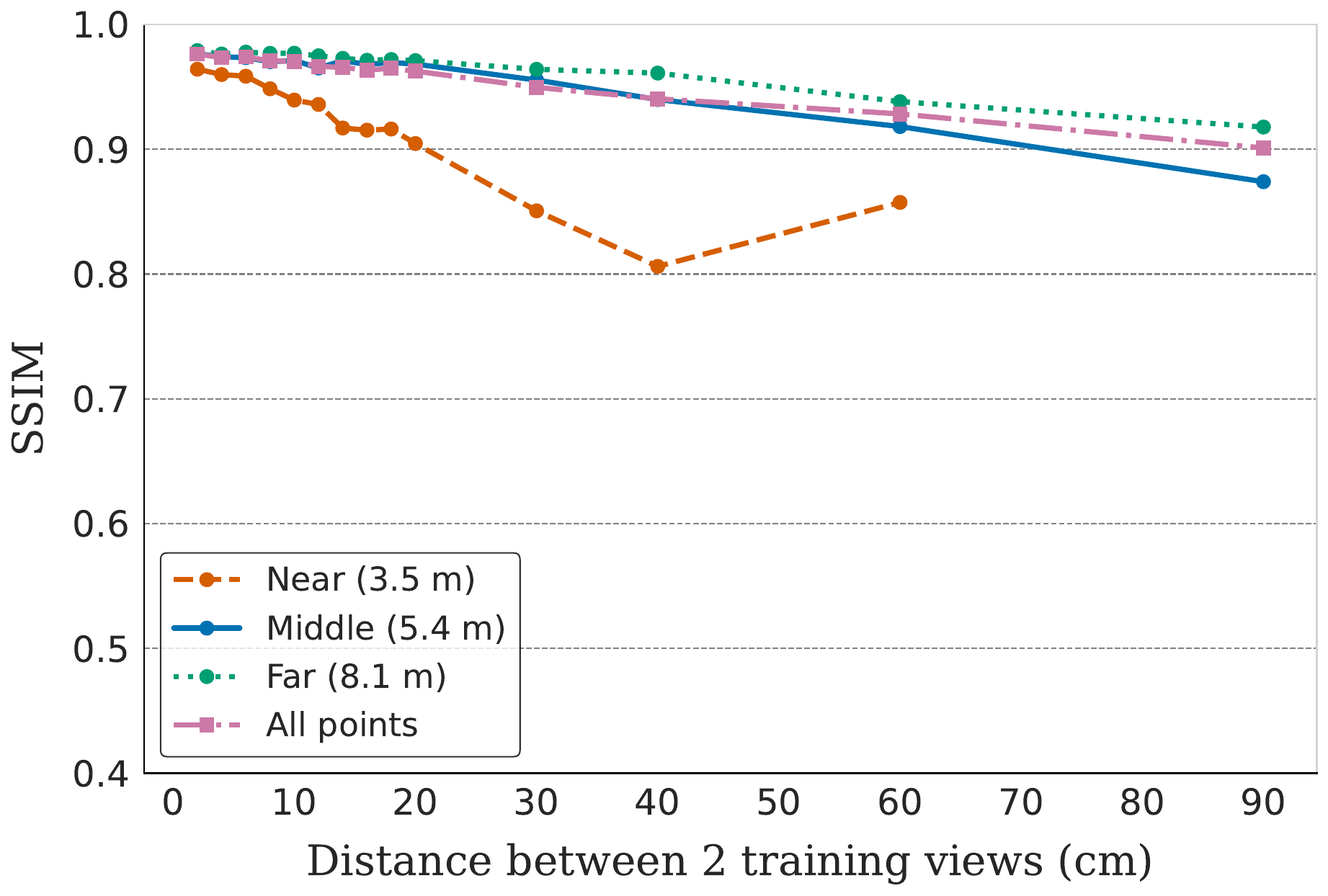}}\\[4pt]
    \subcaptionbox{Disparity between the middle view of a line of cameras and the other views\label{fig:views_kitchen_f}}{\includegraphics[width=0.92\textwidth]{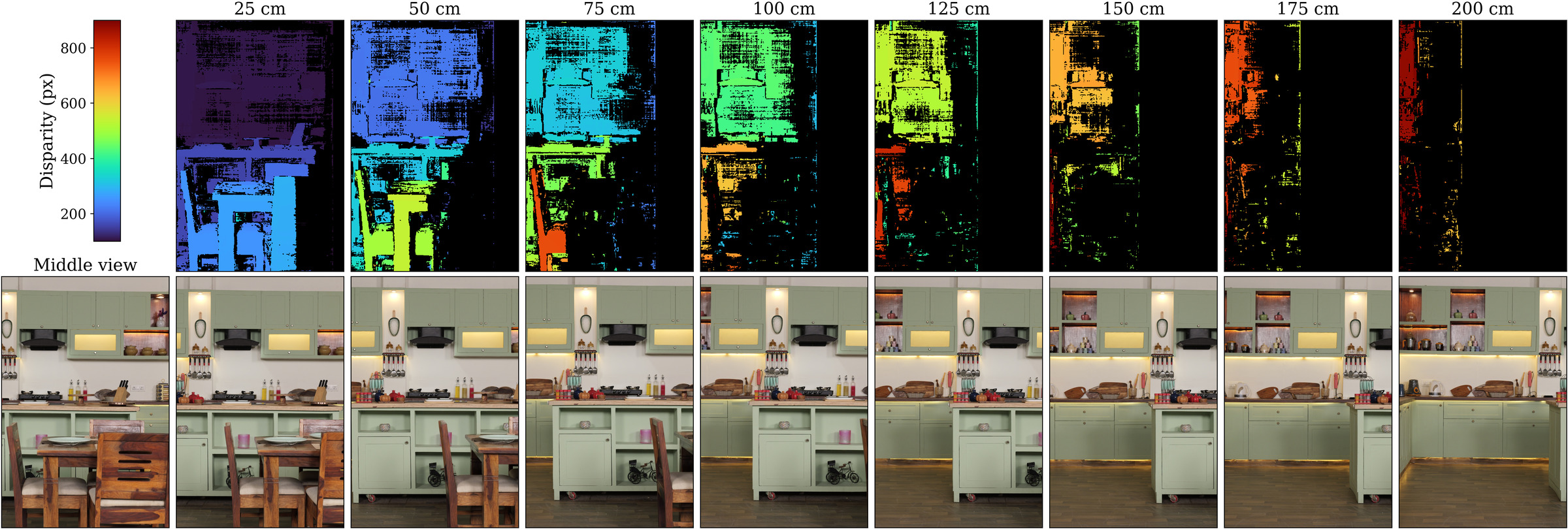}}
    \caption{\textbf{\emph{Kitchen}: two views (continued).} \textbf{(e):} SSIM of 3DGS for each depth group, computed as for the \emph{Staircase Lounge} (Figure~\ref{fig:views_staircase_lounge}e). \textbf{(f):} disparity between the middle view and the views 25 to 200\,cm away, computed as for the \emph{Staircase Lounge} (Figure~\ref{fig:views_staircase_lounge}f).}
    \vspace{1.0em}
}]

In the Kitchen scene, the upper part of every test view contains cabinets and kitchen tools on the counter, and the lower part contains wooden dining chairs and a table close to the camera.
From the plot (Figure~\ref{fig:pv100_kitchen}), we can see that the right valley at 100\,cm is clearly deeper than the left one.
Around the right valley, two large wooden chairs (region R) fill the lower part of the view, and they break at 100\,cm.
Around the left valley, the chair and the table (region L) cover a smaller part of the view.
The cabinets behind them are rendered well in both views, and at 25\,cm every region is rendered sharply.

With two training views, the chair, the table and the toy bicycle under the counter in region B break when the views are far apart (Figure~\ref{fig:views_kitchen}c).
In the plot that studies the improvement in performance as the number of views increases (Figure~\ref{fig:views_kitchen}b), we see replicas in the hanging ladles and the hood in region C with only two views (Figure~\ref{fig:views_kitchen}d).
As more views are added next to this pair, these replicas still remain with four views and are recovered with ten views.

We repeat the depth analysis for this scene (Figure~\ref{fig:views_kitchen}e).
The near group drops the most, while the middle and far groups stay high.
The near group rises again at 60\,cm. However, its SSIM at this distance is averaged over only 76 RoMa initial points, compared with about 600 up to 20\,cm (Table~\ref{tab:depth_group_points}), because the two views share little of the near region. Thus, this average is less reliable than the others.
At 90\,cm, the two views no longer share any near points.

We repeat the disparity analysis for this scene (Figure~\ref{fig:views_kitchen}f). The table and chairs in front shift much more than the cabinets behind them, and they lose their matches by 100\,cm, while the back cabinets stay matched up to 200\,cm.

\twocolumn[{%
    \subsection{Piano Lounge}
    \label{app:scene_piano_lounge}
    \centering
    \includegraphics[width=0.72\textwidth]{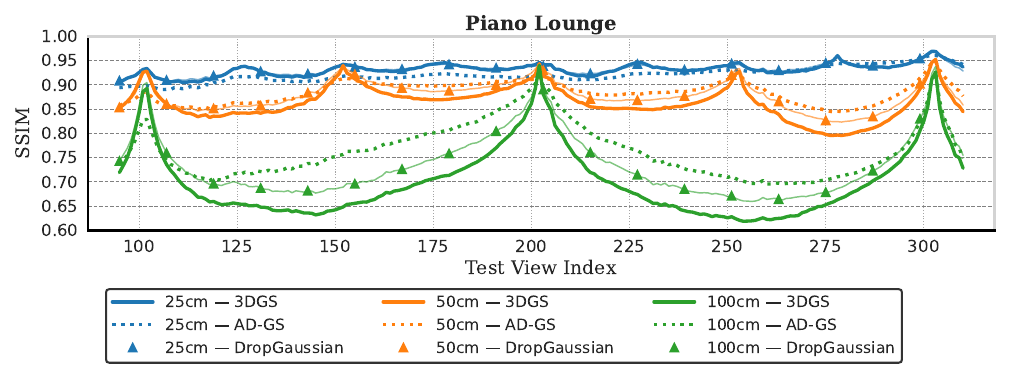}\\[2pt]
    \includegraphics[width=0.54\textwidth]{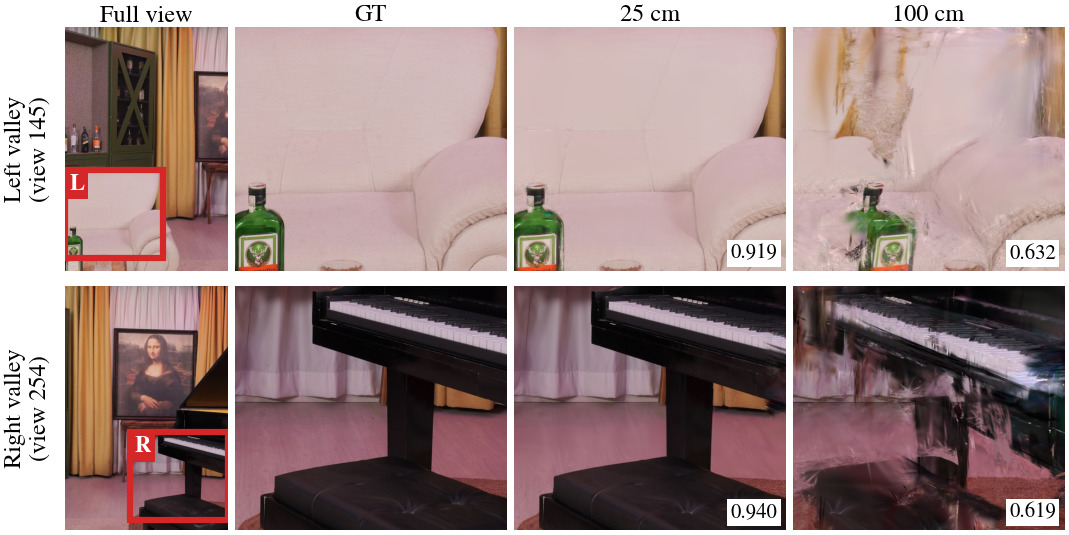}
    \captionof{figure}{\textbf{\emph{Piano Lounge}: SSIM along the test line.}
    \textbf{Top:} all camera spacings.
    \textbf{Bottom:} the lowest view of the left and the right valley at 100\,cm, with crops of region L and R rendered by 3DGS with cameras 25\,cm and 100\,cm apart. The number is the SSIM of the full view.}
    \label{fig:pv100_piano_lounge}
    \vspace{0.8em}
    \captionsetup{type=figure}
    \subcaptionbox{Two views, increasing separation\label{fig:views_piano_lounge_a}}{\includegraphics[width=0.29\textwidth]{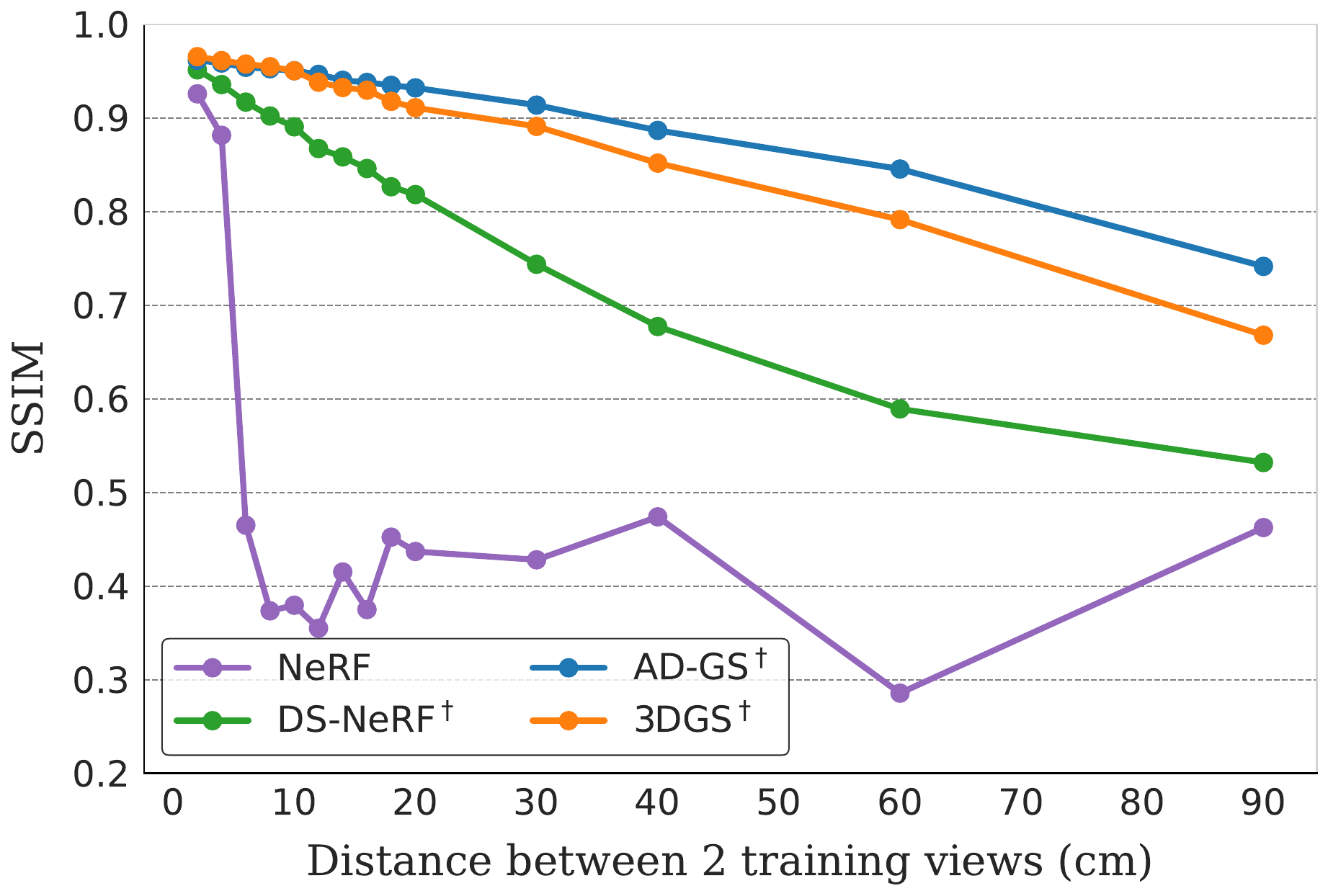}}
    \hspace{0.06\textwidth}
    \subcaptionbox{More views, fixed nearest pair\label{fig:views_piano_lounge_b}}{\includegraphics[width=0.29\textwidth]{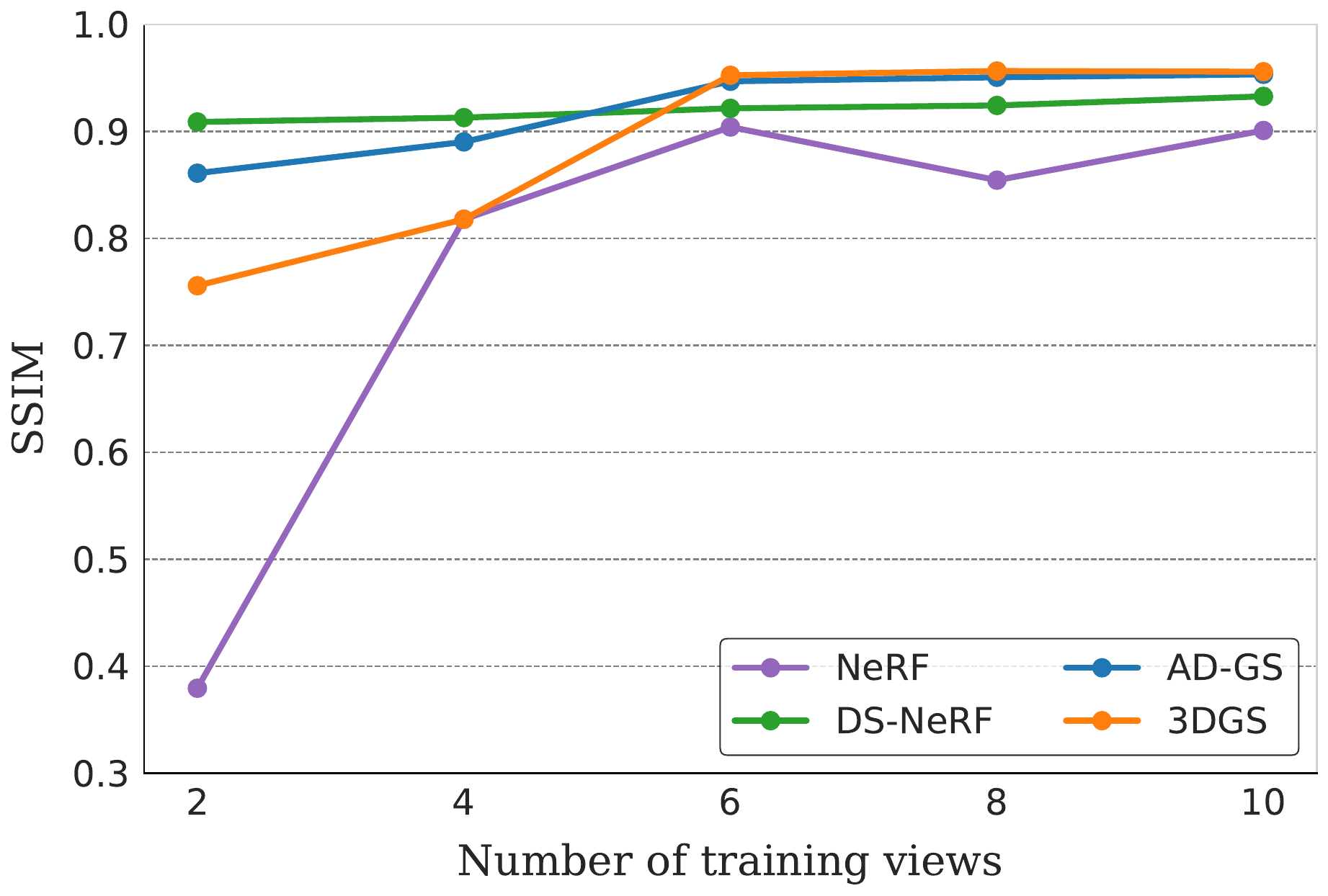}}\\[4pt]
    \subcaptionbox{Two views 2\,cm and 90\,cm apart, region B\label{fig:views_piano_lounge_c}}{\includegraphics[width=0.45\textwidth]{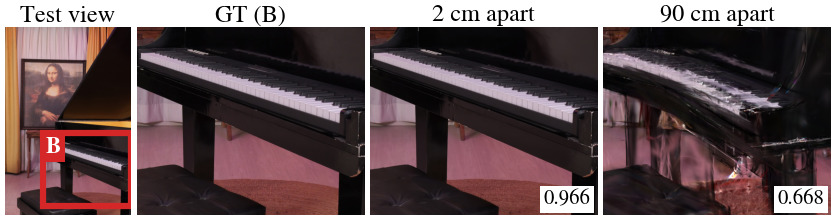}}\\[4pt]
    \subcaptionbox{2, 4 and 10 views, region C\label{fig:views_piano_lounge_d}}{\includegraphics[width=0.50\textwidth]{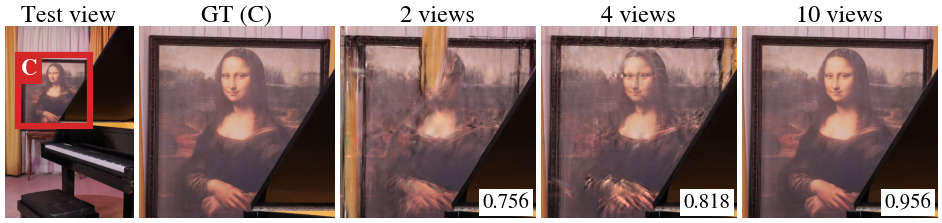}}
    \caption{\textbf{\emph{Piano Lounge}: two views and more views.}
    \textbf{(a), (b):} SSIM at the fixed test view of this scene. $\dagger$ indicates the best variant of a method.
    \textbf{(c):} the test view and crops of region B rendered by 3DGS from two views 2\,cm and 90\,cm apart.
    \textbf{(d):} the test view and crops of region C rendered by 3DGS from 2, 4 and 10 views.
    The number in each crop is the SSIM of the full view.}
    \label{fig:views_piano_lounge}
    
}]

\twocolumn[{%
    \centering
    \captionsetup{type=figure}
    \ContinuedFloat
    \subcaptionbox{SSIM of 3DGS for each depth group\label{fig:views_piano_lounge_e}}{\includegraphics[width=0.34\textwidth]{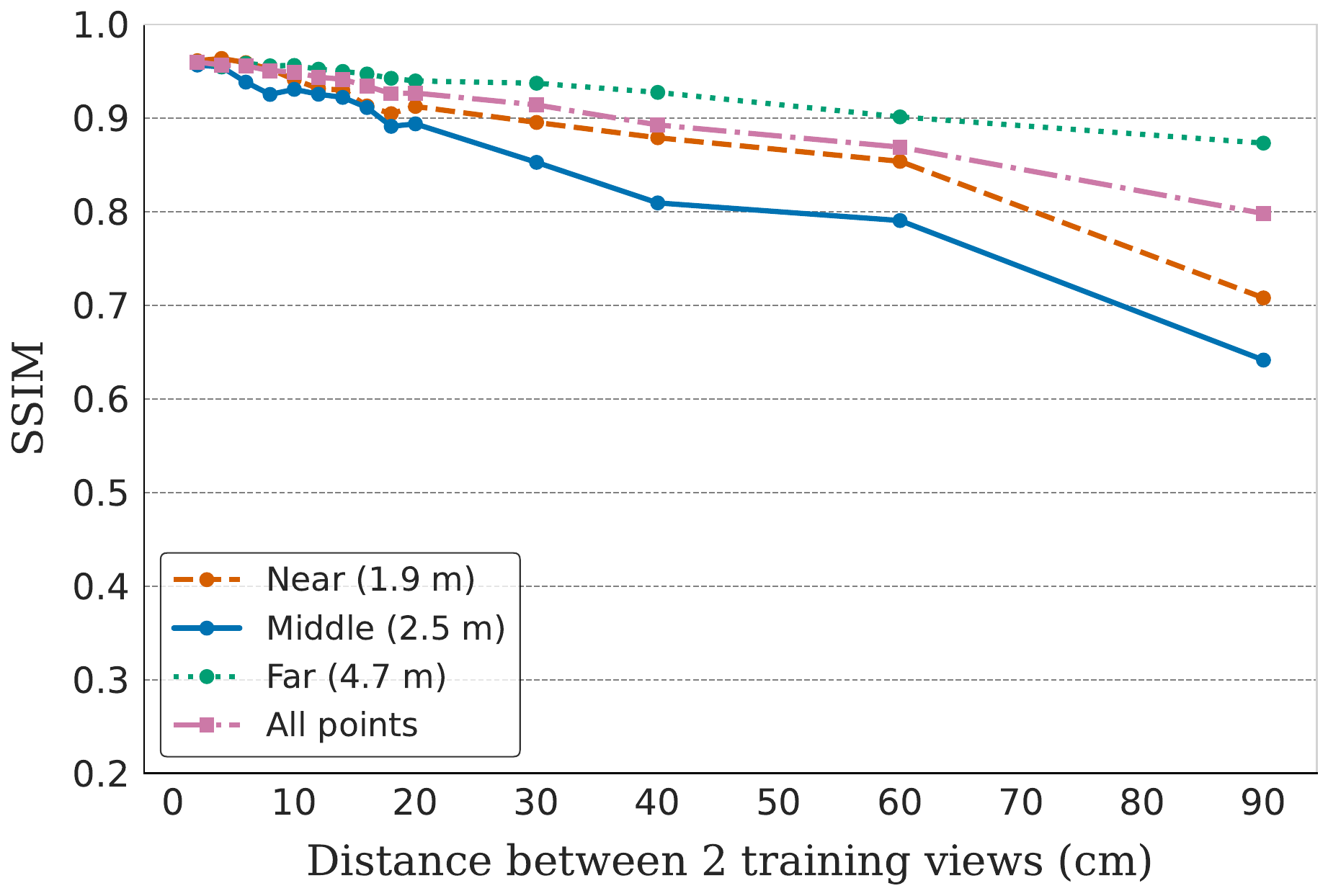}}\\[4pt]
    \subcaptionbox{Disparity between the middle view of a line of cameras and the other views\label{fig:views_piano_lounge_f}}{\includegraphics[width=0.92\textwidth]{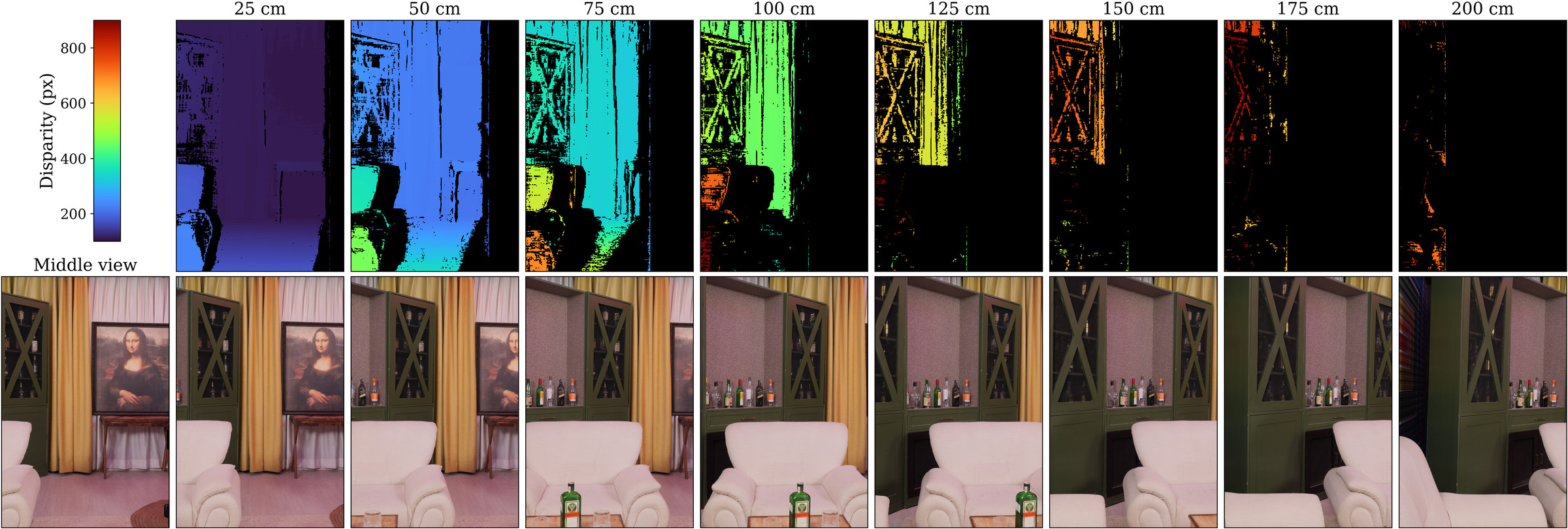}}
    \caption{\textbf{\emph{Piano Lounge}: two views (continued).} \textbf{(e):} SSIM of 3DGS for each depth group, computed as for the \emph{Staircase Lounge} (Figure~\ref{fig:views_staircase_lounge}e). \textbf{(f):} disparity between the middle view and the views 25 to 200\,cm away, computed as for the \emph{Staircase Lounge} (Figure~\ref{fig:views_staircase_lounge}f).}
    \vspace{1.0em}
}]

In the Piano Lounge, every test view contains curtains, a cabinet with bottles, a copy of the Mona Lisa and a grand piano, and the lower part contains a white armchair and the piano stool close to the camera.
From the plot (Figure~\ref{fig:pv100_piano_lounge}), we can see that both valleys at 100\,cm are about equally deep.
Around the left valley, the white armchair and green bottle (region L) break into floaters at 100\,cm.
Around the right valley, the piano keys and the stool (region R) break.
At 25\,cm, both regions are rendered sharply.

With two training views, the piano keys in region B break when the views are far apart (Figure~\ref{fig:views_piano_lounge}c).
In the plot that studies the improvement in performance as the number of views increases (Figure~\ref{fig:views_piano_lounge}b), the painting in region C is broken with only two views (Figure~\ref{fig:views_piano_lounge}d).
As more views are added next to this pair, the painting is recovered.

We repeat the depth analysis for this scene (Figure~\ref{fig:views_piano_lounge}e).
The far group drops the least, while the middle group drops the most when the views are far apart. At large distances, the middle group holds the piano keys, whose thin repeated black and white pattern is hard to render, while the near group keeps only a few points on the bench.

We repeat the disparity analysis for this scene (Figure~\ref{fig:views_piano_lounge}f). The armchair in front shifts more than the cabinet and the painting behind it, and beyond 125\,cm only the cabinet is still matched.

\twocolumn[{%
    \subsection{Auditorium}
    \label{app:scene_auditorium}
    \centering
    \includegraphics[width=0.72\textwidth]{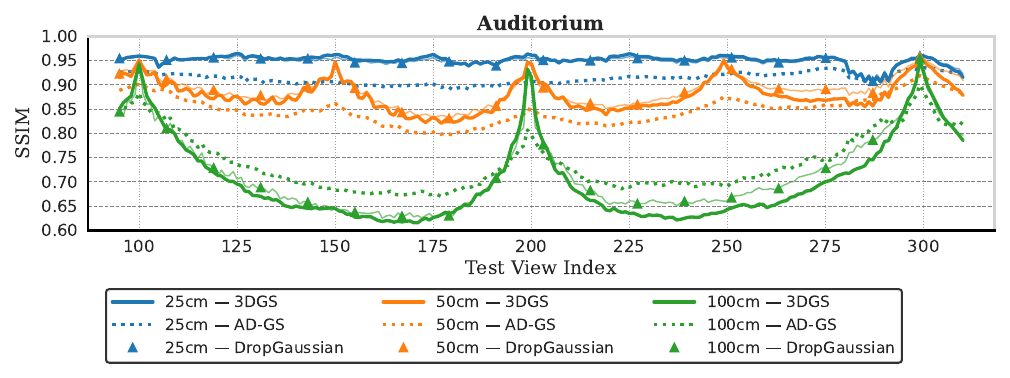}\\[2pt]
    \includegraphics[width=0.54\textwidth]{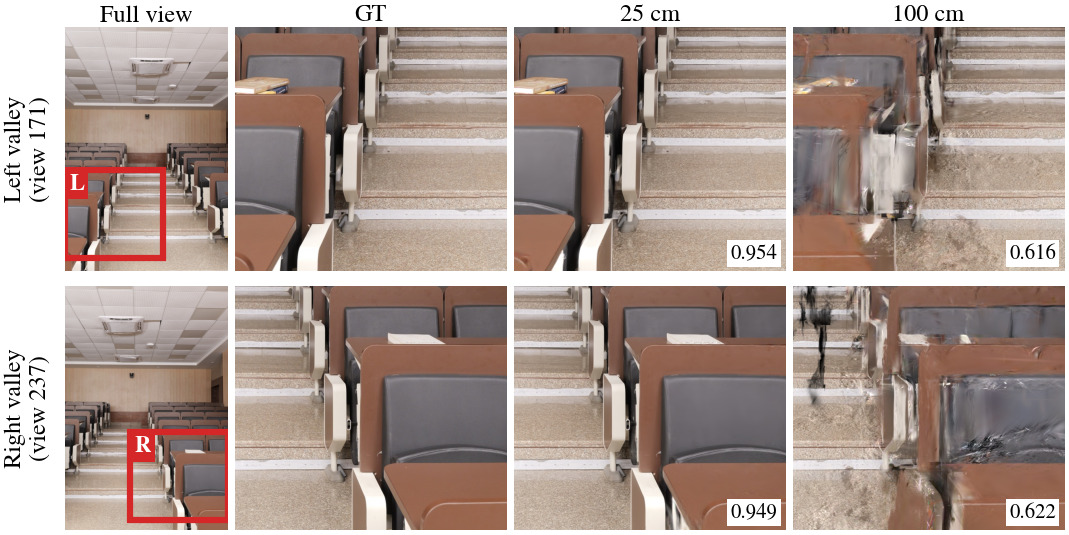}
    \captionof{figure}{\textbf{\emph{Auditorium}: SSIM along the test line.}
    \textbf{Top:} all camera spacings.
    \textbf{Bottom:} the lowest view of the left and the right valley at 100\,cm, with crops of region L and R rendered by 3DGS with cameras 25\,cm and 100\,cm apart. The number is the SSIM of the full view.}
    \label{fig:pv100_auditorium}
    \vspace{0.8em}
    \captionsetup{type=figure}
    \subcaptionbox{Two views, increasing separation\label{fig:views_auditorium_a}}{\includegraphics[width=0.29\textwidth]{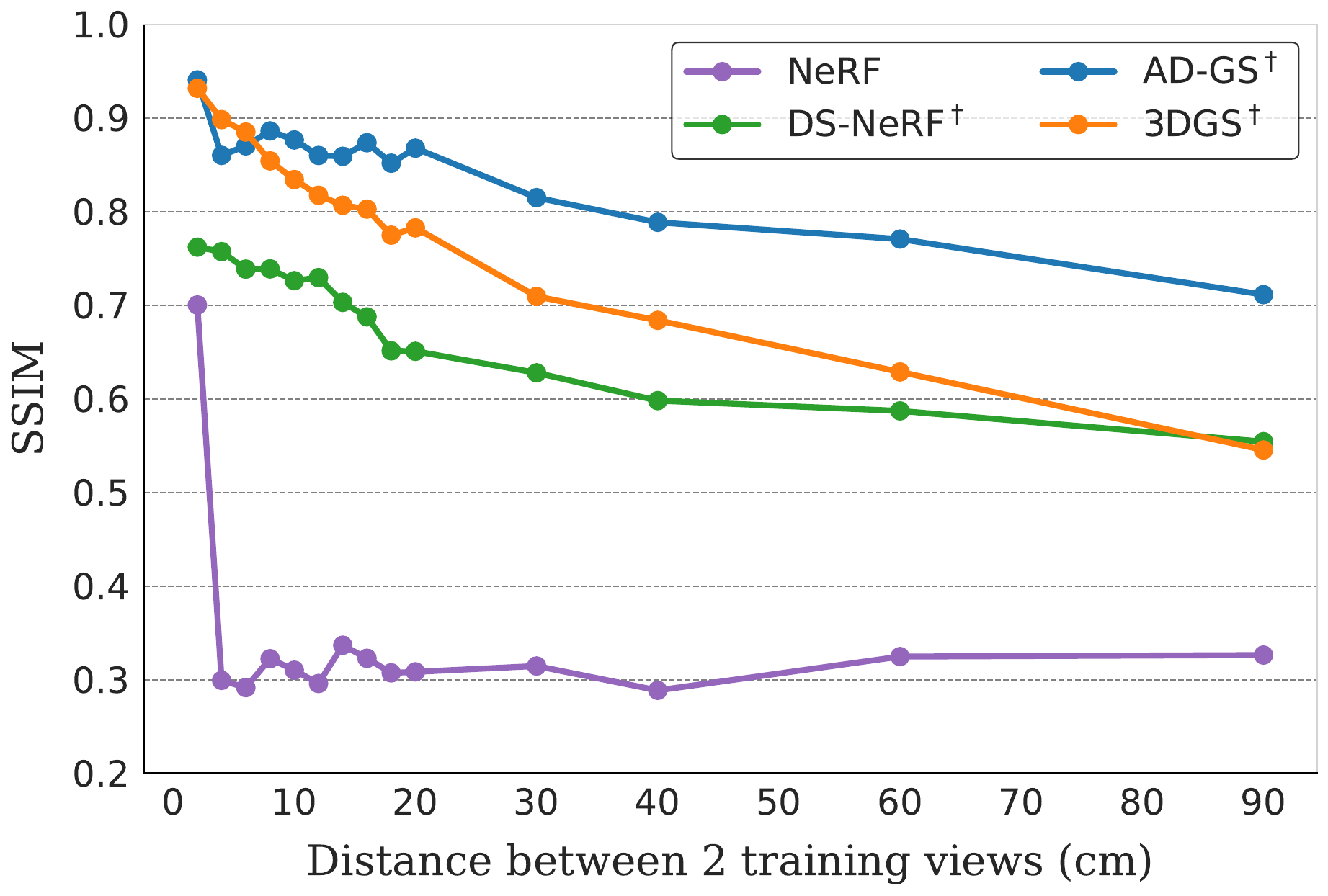}}
    \hspace{0.06\textwidth}
    \subcaptionbox{More views, fixed nearest pair\label{fig:views_auditorium_b}}{\includegraphics[width=0.29\textwidth]{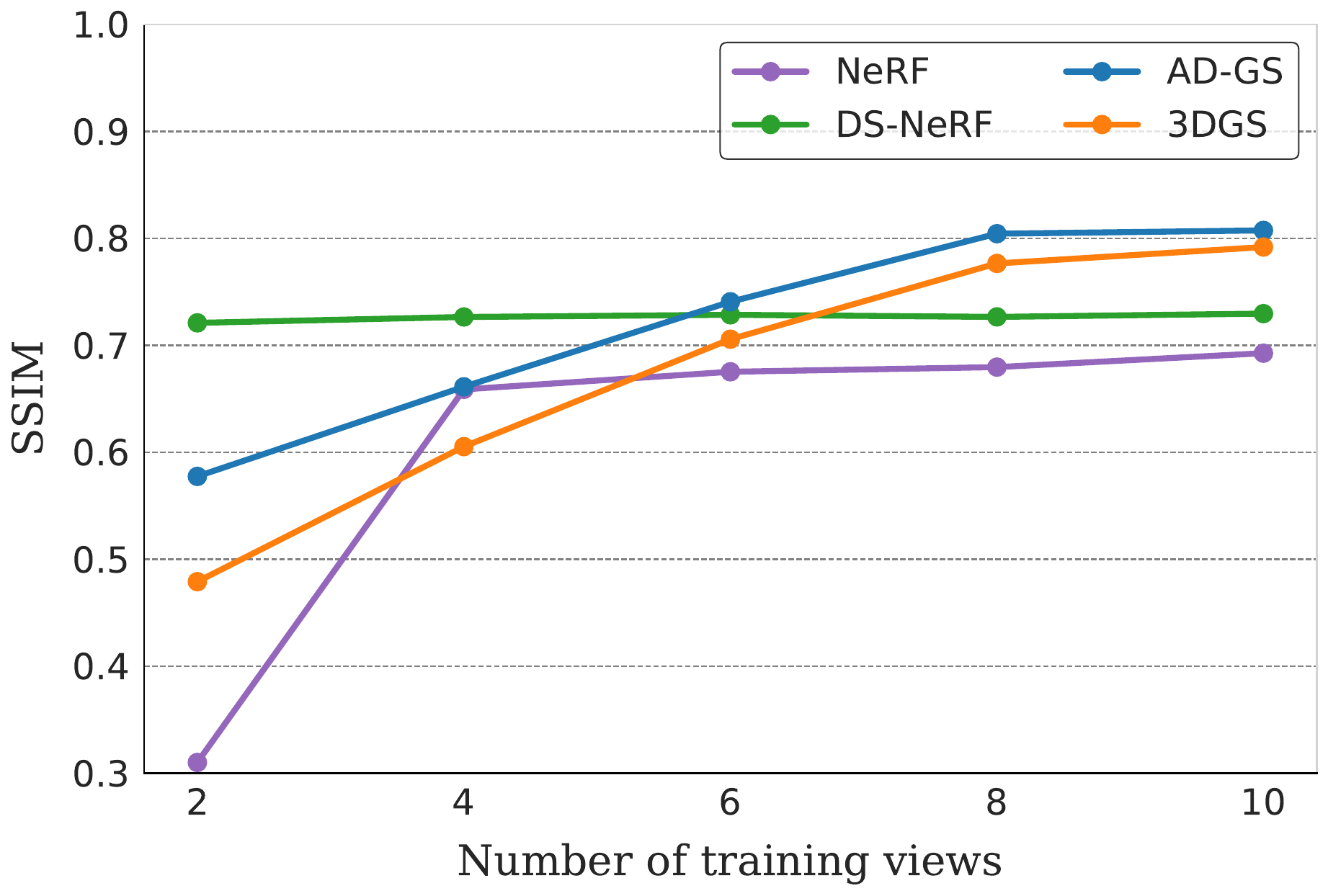}}\\[4pt]
    \subcaptionbox{Two views 2\,cm and 90\,cm apart, region B\label{fig:views_auditorium_c}}{\includegraphics[width=0.45\textwidth]{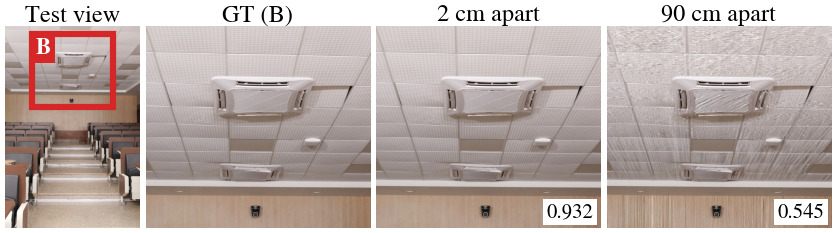}}\\[4pt]
    \subcaptionbox{2, 4 and 10 views, region C\label{fig:views_auditorium_d}}{\includegraphics[width=0.50\textwidth]{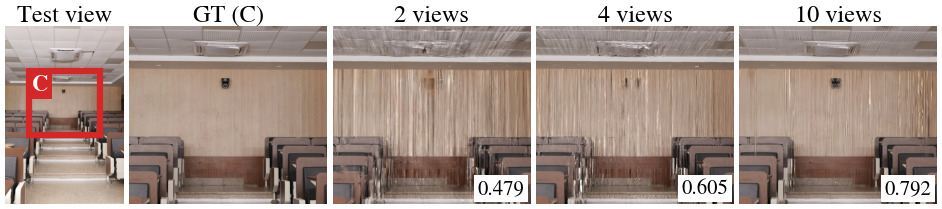}}
    \caption{\textbf{\emph{Auditorium}: two views and more views.}
    \textbf{(a), (b):} SSIM at the fixed test view of this scene. $\dagger$ indicates the best variant of a method.
    \textbf{(c):} the test view and crops of region B rendered by 3DGS from two views 2\,cm and 90\,cm apart.
    \textbf{(d):} the test view and crops of region C rendered by 3DGS from 2, 4 and 10 views.
    The number in each crop is the SSIM of the full view.}
    \label{fig:views_auditorium}
    
}]

\twocolumn[{%
    \centering
    \captionsetup{type=figure}
    \ContinuedFloat
    \subcaptionbox{SSIM of 3DGS for each depth group\label{fig:views_auditorium_e}}{\includegraphics[width=0.34\textwidth]{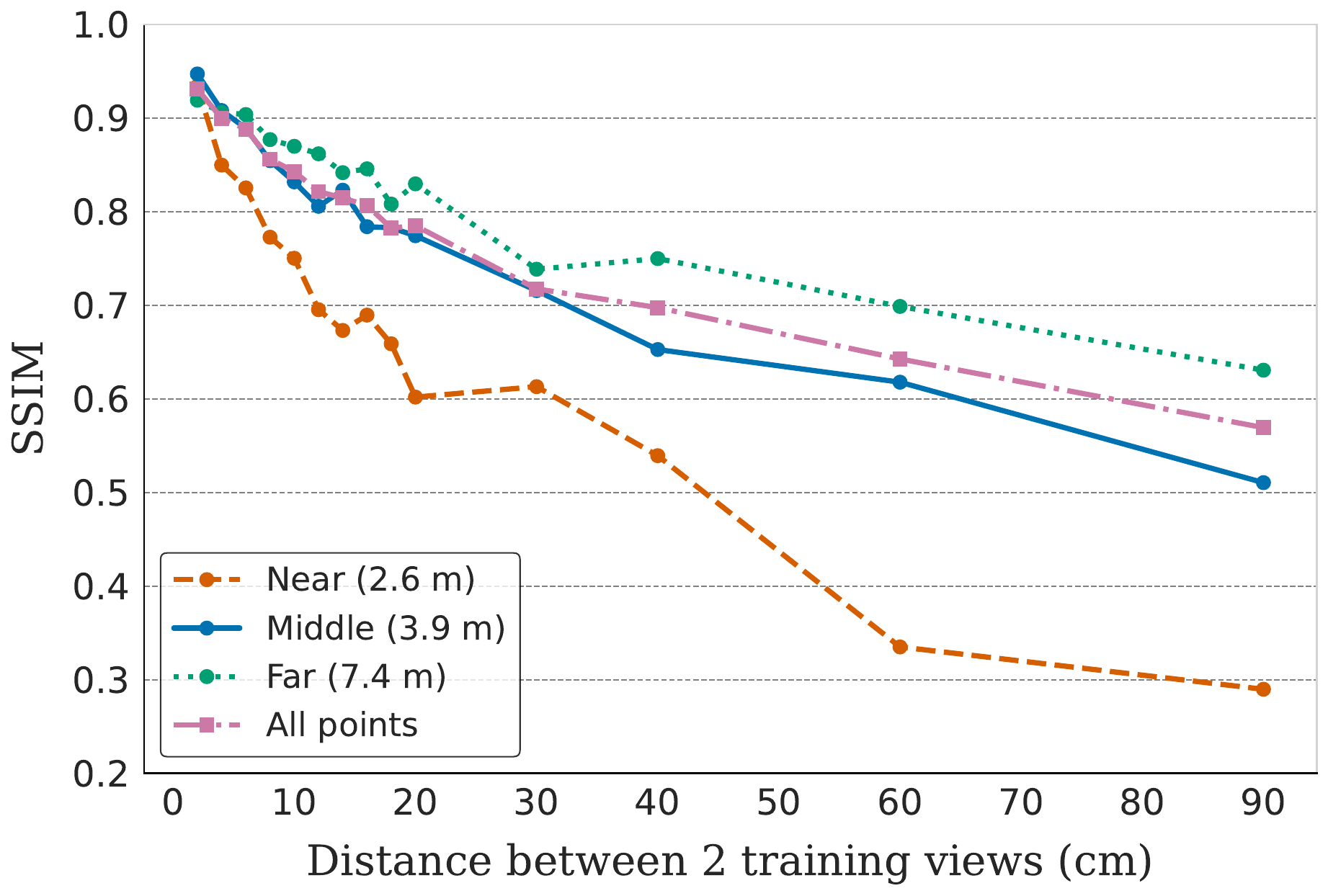}}\\[4pt]
    \subcaptionbox{Disparity between the middle view of a line of cameras and the other views\label{fig:views_auditorium_f}}{\includegraphics[width=0.92\textwidth]{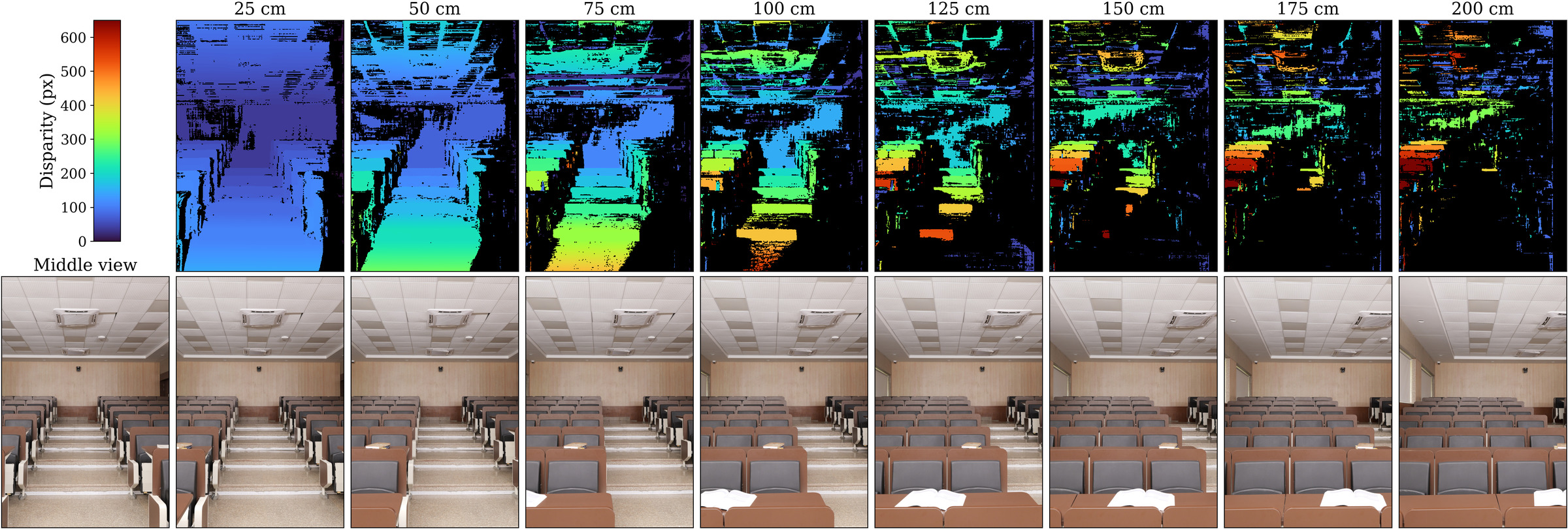}}
    \caption{\textbf{\emph{Auditorium}: two views (continued).} \textbf{(e):} SSIM of 3DGS for each depth group, computed as for the \emph{Staircase Lounge} (Figure~\ref{fig:views_staircase_lounge}e). \textbf{(f):} disparity between the middle view and the views 25 to 200\,cm away, computed as for the \emph{Staircase Lounge} (Figure~\ref{fig:views_staircase_lounge}f).}
    \vspace{1.0em}
}]

Unlike the other scenes, the Auditorium has no plain region.
Every test view contains a tiled ceiling, a wooden wall with fine grain and rows of seats on steps, and these structures repeat across the view.
From the plot (Figure~\ref{fig:pv100_auditorium}), we can see that both valleys at 100\,cm are about equally deep.
Around both valleys, the seats and desks closest to the camera (region L and R) break into floaters at 100\,cm, and the wooden wall shows vertical streaks.
At 25\,cm, every region is rendered sharply.

With two training views, the tiled ceiling in region B turns noisy when the views are far apart (Figure~\ref{fig:views_auditorium}c).
In the plot that studies the improvement in performance as the number of views increases (Figure~\ref{fig:views_auditorium}b), the wooden wall and the ceiling in region C are covered with streak artifacts with only two views (Figure~\ref{fig:views_auditorium}d).
As more views are added next to this pair, the streaks reduce.

We repeat the depth analysis for this scene (Figure~\ref{fig:views_auditorium}e).
The near group drops the most, while the far group drops the least.

We repeat the disparity analysis for this scene (Figure~\ref{fig:views_auditorium}f). The front rows of seats shift more than the back wall, and they lose their matches first. However, the repeated seats and ceiling panels also cause some wrong matches at large distances.

In five of the nine scenes, the near group drops the most, since near objects shift the most and leave the shared view first. However, in \emph{Studio}, \emph{Office} and \emph{Piano Lounge}, the middle group drops the most, since it holds fine texture or thin structures, such as the plant and the chair legs in \emph{Studio} and the granite floor in \emph{Office}. Thus, reconstruction quality depends on both the depth and the frequency content of a region. Table~\ref{tab:depth_group_points} lists the number of RoMa initial points in each depth group for every scene.

\begin{table*}[!t]
    \centering\footnotesize\setlength{\tabcolsep}{4.6pt}
    \caption{\textbf{Number of RoMa initial points in each depth group.} For each scene, the near, middle and far groups of the depth analysis, their depth range, and the number of RoMa initial points in each group for every distance between the two training views (cm). Groups with fewer than 50 points are not plotted in the depth-group figures.}
    \label{tab:depth_group_points}
    \begin{tabular}{lllrrrrrrrrrrrrrr}
    \toprule
    Scene & Group & Depth (m) & 2 & 4 & 6 & 8 & 10 & 12 & 14 & 16 & 18 & 20 & 30 & 40 & 60 & 90 \\
    \midrule
    \emph{Staircase Lounge} & Near & 3.1--3.9 & 862 & 812 & 786 & 841 & 800 & 773 & 821 & 858 & 801 & 790 & 791 & 752 & 706 & 588 \\
     & Middle & 3.9--5.2 & 1760 & 1806 & 1774 & 1747 & 1711 & 1844 & 1794 & 1767 & 1764 & 1796 & 1783 & 1764 & 1757 & 1690 \\
     & Far & 5.2--7.9 & 2270 & 2277 & 2341 & 2318 & 2419 & 2306 & 2301 & 2307 & 2359 & 2327 & 2332 & 2383 & 2423 & 2434 \\
    \midrule
    \emph{Studio} & Near & 2.6--3.1 & 977 & 1018 & 969 & 983 & 941 & 978 & 1004 & 940 & 981 & 942 & 937 & 874 & 821 & 685 \\
     & Middle & 3.1--3.9 & 834 & 820 & 857 & 794 & 832 & 819 & 844 & 841 & 857 & 883 & 772 & 888 & 913 & 825 \\
     & Far & 3.9--5.1 & 3093 & 3095 & 3126 & 3164 & 3187 & 3136 & 3081 & 3163 & 3096 & 3114 & 3222 & 3161 & 3183 & 3230 \\
    \midrule
    \emph{Salon} & Near & 2.2--2.8 & 685 & 701 & 721 & 668 & 707 & 740 & 740 & 670 & 688 & 647 & 629 & 566 & 375 & 0 \\
     & Middle & 2.8--3.7 & 240 & 230 & 211 & 231 & 228 & 237 & 223 & 232 & 249 & 234 & 210 & 208 & 116 & 7 \\
     & Far & 3.7--5.6 & 4046 & 4039 & 4046 & 4067 & 4032 & 3988 & 3998 & 4043 & 4006 & 4067 & 4098 & 4158 & 4424 & 4903 \\
    \midrule
    \emph{Arched Hall} & Near & 2.4--3.0 & 388 & 423 & 445 & 398 & 426 & 428 & 420 & 384 & 382 & 414 & 404 & 417 & 424 & 432 \\
     & Middle & 3.0--4.0 & 1607 & 1271 & 1390 & 1388 & 1389 & 1366 & 1407 & 1375 & 1418 & 1421 & 1337 & 1341 & 1387 & 1302 \\
     & Far & 4.0--5.9 & 2971 & 3290 & 3149 & 3180 & 3163 & 3178 & 3150 & 3214 & 3172 & 3144 & 3214 & 3188 & 3140 & 3233 \\
    \midrule
    \emph{Office} & Near & 2.5--3.2 & 695 & 696 & 679 & 693 & 682 & 647 & 666 & 654 & 651 & 639 & 580 & 569 & 337 & 162 \\
     & Middle & 3.2--4.2 & 723 & 713 & 737 & 750 & 721 & 750 & 749 & 711 & 677 & 711 & 719 & 675 & 680 & 665 \\
     & Far & 4.2--6.5 & 3512 & 3540 & 3534 & 3521 & 3560 & 3565 & 3550 & 3592 & 3629 & 3603 & 3655 & 3697 & 3821 & 4041 \\
    \midrule
    \emph{Niche Room} & Near & 2.2--2.6 & 484 & 510 & 502 & 579 & 541 & 559 & 569 & 568 & 609 & 564 & 543 & 530 & 526 & 477 \\
     & Middle & 2.6--3.1 & 632 & 655 & 614 & 618 & 638 & 648 & 685 & 638 & 644 & 643 & 658 & 678 & 597 & 501 \\
     & Far & 3.1--4.0 & 3871 & 3818 & 3862 & 3789 & 3806 & 3780 & 3719 & 3760 & 3725 & 3768 & 3777 & 3758 & 3834 & 3969 \\
    \midrule
    \emph{Kitchen} & Near & 3.3--4.2 & 599 & 614 & 586 & 616 & 592 & 592 & 577 & 577 & 545 & 544 & 482 & 385 & 76 & 0 \\
     & Middle & 4.2--5.8 & 1706 & 1701 & 1735 & 1763 & 1778 & 1893 & 1745 & 1807 & 1835 & 1822 & 1855 & 1919 & 2073 & 1865 \\
     & Far & 5.8--9.2 & 2511 & 2581 & 2596 & 2531 & 2546 & 2435 & 2570 & 2508 & 2533 & 2523 & 2550 & 2570 & 2689 & 3009 \\
    \midrule
    \emph{Piano Lounge} & Near & 1.6--2.1 & 1042 & 1043 & 1025 & 1019 & 942 & 989 & 926 & 912 & 955 & 952 & 872 & 852 & 623 & 171 \\
     & Middle & 2.1--2.9 & 647 & 663 & 719 & 726 & 825 & 810 & 835 & 910 & 867 & 828 & 903 & 1079 & 1145 & 1391 \\
     & Far & 2.9--4.8 & 3255 & 3258 & 3201 & 3206 & 3174 & 3133 & 3186 & 3095 & 3105 & 3155 & 3097 & 2922 & 3075 & 3101 \\
    \midrule
    \emph{Auditorium} & Near & 2.2--3.0 & 661 & 612 & 655 & 625 & 569 & 620 & 608 & 573 & 555 & 545 & 509 & 459 & 394 & 349 \\
     & Middle & 3.0--4.7 & 1748 & 1791 & 1769 & 1730 & 1758 & 1748 & 1723 & 1710 & 1768 & 1778 & 1784 & 1686 & 1672 & 1554 \\
     & Far & 4.7--10.2 & 2550 & 2582 & 2554 & 2625 & 2655 & 2616 & 2654 & 2703 & 2657 & 2664 & 2686 & 2827 & 2898 & 3076 \\
    \bottomrule
    \end{tabular}
\end{table*}
\clearpage
\makeatletter\global\@colroom\@colht\global\vsize\@colht\makeatother
\section*{Acknowledgments}
The sequences in our database were captured by a dedicated team at Pixophilia AI.

\section*{LLM Usage Statement}
We used LLM-based tools, including ChatGPT and Claude Opus 5.5 primarily for developing and refining plotting scripts, arranging figure layouts and automating experimental runs.
We also use it for refining code based on algorithms and workflows independently developed by the authors. 
LLM assistance in writing was limited to improving the grammar, clarity and readability of author-written drafts, with no content generated from scratch.
No LLM tools were used for data creation or for developing research ideas, hypotheses, claims or conclusions. The manuscript was not shared with an LLM provider for reviewer-style feedback. The authors take full responsibility for all submitted content, code, figures and experimental results.

{
    \small
    \bibliographystyle{ieeenat_fullname}
    \bibliography{main}
}

\end{document}